\documentclass[10pt,letterpaper]{article}
\usepackage[top=1.0cm,bottom=3.2cm,left=2.5cm,right=2.5cm]{geometry}
\usepackage{iftex}
\ifPDFTeX                                   %
  \usepackage[T1]{fontenc}
  \usepackage[utf8]{inputenc}
  \DeclareFontFamily{T1}{sans}{}
  \DeclareFontShape{T1}{sans}{m}{n}{<-> resources/sans}{}
  \DeclareFontShape{T1}{sans}{b}{n}{<-> resources/sans}{}
  \DeclareFontShape{T1}{sans}{bx}{n}{<-> resources/sans}{}
  \pdfmapline{+sans < resources/Bold.ttf <T1-WGL4.enc}
  
  \DeclareFontFamily{T1}{sansmedium}{}
  \DeclareFontShape{T1}{sansmedium}{m}{n}{<-> resources/sansmedium}{}
  \pdfmapline{+sansmedium < resources/Medium.ttf <T1-WGL4.enc}
  \newcommand{\mediumfont}{\fontfamily{sansmedium}\selectfont}
  \usepackage[varqu,scaled=0.95]{zi4}
\else                                       %
  \usepackage{fontspec}
  \newfontfamily\mediumfont{Medium}[Path=resources/,Extension=.ttf]
\fi
\usepackage{microtype}
\usepackage{amsmath,amssymb}
\usepackage{booktabs,tabularx,adjustbox}
\usepackage{placeins}
\usepackage{graphicx}
\usepackage[labelfont={sf,bf},labelsep=quad,font=normalsize,justification=justified,singlelinecheck=false,skip=6pt]{caption}
\usepackage{xspace,etoolbox}
\usepackage{enumitem}
\usepackage[most]{tcolorbox}
\usepackage{fontawesome5}
\usepackage{xcolor}
\usepackage[numbers,square,sort&compress]{natbib}
\PassOptionsToPackage{hyphens}{url}
\usepackage{url}
\usepackage{hyperref}
\definecolor{theme}{HTML}{5E2A8C}

\newcommand{\reporttitle}{TouchOrPose: Auditing Whether Vision-to-Touch\\Models See Force or Only Hand Pose}
\newcommand{\reporttitleplain}{TouchOrPose: Auditing Whether Vision-to-Touch Models See Force or Only Hand Pose}
\newcommand{\reportpdfauthors}{Zhuoyu Wu, Wenhui Ou, Yixing Zhang, Dongjun Wu, Xuhong Qiu, Jiachi Zhang, Pei-Sze Tan, Mingze Sun, Yu Sen To, Wenqi Fang, Dong Liu, Chuan Qin, Heshan Li}
\newcommand{\asup}[1]{{\normalfont\textsuperscript{#1}}}
\newcommand{\reportauthors}{%
  \mbox{Zhuoyu Wu\asup{1\ensuremath{,\dagger}}}\hspace{1em}%
  \mbox{Wenhui Ou\asup{2}}\hspace{1em}%
  \mbox{Yixing Zhang\asup{3}}\hspace{1em}%
  \mbox{Dongjun Wu\asup{2}}\hspace{1em}%
  \mbox{Xuhong Qiu\asup{4}}\\
  \mbox{Jiachi Zhang\asup{5}}\hspace{1em}%
  \mbox{Pei-Sze Tan\asup{1,6}}\hspace{1em}%
  \mbox{Mingze Sun\asup{1}}\hspace{1em}%
  \mbox{Yu Sen To\asup{2}}\\
  \mbox{Wenqi Fang\asup{7}}\hspace{1em}%
  \mbox{Dong Liu\asup{8}}\hspace{1em}%
  \mbox{Chuan Qin\asup{8}}\hspace{1em}%
  \mbox{Heshan Li\asup{8}}}
\newcommand{\reportaffiliations}{%
  \mbox{\asup{1}Monash University}\hspace{1em}%
  \mbox{\asup{2}The Hong Kong University of Science and Technology}\\
  \mbox{\asup{3}Peking University}\hspace{1em}%
  \mbox{\asup{4}Southeast University}\\
  \mbox{\asup{5}South China University of Technology}\hspace{1em}%
  \mbox{\asup{6}National Institute of Informatics}\\
  \mbox{\asup{7}Shenzhen Institutes of Advanced Technology, CAS}\hspace{1em}%
  \mbox{\asup{8}Infyness.ai}}
\newcommand{\reportnotes}{\asup{\ensuremath{\dagger}}Corresponding author}
\newcommand{\correspondingauthor}{Zhuoyu Wu}
\newcommand{\projectpage}{\href{https://reaganwu.github.io/TouchOrPose/}{https://reaganwu.github.io/TouchOrPose}}   %
\newcommand{\githubrepo}{\href{https://github.com/ReaganWu/TouchOrPose}{https://github.com/ReaganWu/TouchOrPose}}    %
\newcommand{\reportversion}{}    %
\newcommand{\viewerpage}{\href{https://huggingface.co/spaces/ReaganWZY/TouchOrPose-demo}{https://huggingface.co/spaces/ReaganWZY/TouchOrPose-demo}}   %

\hypersetup{colorlinks=true,linkcolor=theme,citecolor=theme,urlcolor=theme,pdftitle={\reporttitleplain},pdfauthor={\reportpdfauthors}}
\makeatletter
\renewcommand{\section}{\@startsection{section}{1}{\z@}{2.4ex plus 0.6ex minus 0.3ex}{1.0ex plus 0.2ex}{\fontsize{14.4}{17}\sffamily\bfseries\color{theme}\raggedright}}
\renewcommand{\subsection}{\@startsection{subsection}{2}{\z@}{2.0ex plus 0.5ex minus 0.2ex}{0.8ex plus 0.2ex}{\fontsize{12}{14.5}\sffamily\bfseries\color{theme}\raggedright}}
\renewcommand{\paragraph}{\@startsection{paragraph}{4}{\z@}{1.0ex plus 0.4ex minus 0.2ex}{-0.6em}{\normalsize\sffamily\bfseries}}
\def\@seccntformat#1{\csname the#1\endcsname\hspace{1.1em}}
\makeatother
\newcommand{\leadin}[1]{\textsf{\textbf{#1}}}
\newcommand{\sys}{TouchOrPose\xspace}
\newcommand{\dpalm}{d_{\mathrm{palm}}}
\newcommand{\linkline}[3]{#1\enspace{\fontsize{7.92}{10}\selectfont\sffamily\bfseries #2}\enspace{\fontsize{9}{11}\selectfont\ttfamily\color{theme}#3}}
\providecommand{\R}[1]{\csname r@#1\endcsname}
\providecommand{\CI}[1]{\csname c@#1\endcsname}
\expandafter\def\csname r@cl:matched:H1_hope-H1_hope_nopix:episode\endcsname{$+$0.082}
\expandafter\def\csname c@cl:matched:H1_hope-H1_hope_nopix:episode\endcsname{[$+$0.066, $+$0.097]}
\expandafter\def\csname r@cl:matched:H1_hope-H1_hope_nopix:task\endcsname{$+$0.082}
\expandafter\def\csname c@cl:matched:H1_hope-H1_hope_nopix:task\endcsname{[$+$0.067, $+$0.096]}
\expandafter\def\csname r@cl:matched:H1_hope-V_vis:episode\endcsname{$+$0.085}
\expandafter\def\csname c@cl:matched:H1_hope-V_vis:episode\endcsname{[$+$0.070, $+$0.100]}
\expandafter\def\csname r@cl:matched:H1_hope-V_vis:task\endcsname{$+$0.085}
\expandafter\def\csname c@cl:matched:H1_hope-V_vis:task\endcsname{[$+$0.062, $+$0.106]}
\expandafter\def\csname r@cl:matched:H1_hope_nopix-nopix_T1:episode\endcsname{$+$0.042}
\expandafter\def\csname c@cl:matched:H1_hope_nopix-nopix_T1:episode\endcsname{[$+$0.029, $+$0.055]}
\expandafter\def\csname r@cl:matched:H1_hope_nopix-nopix_T1:task\endcsname{$+$0.042}
\expandafter\def\csname c@cl:matched:H1_hope_nopix-nopix_T1:task\endcsname{[$+$0.026, $+$0.060]}
\expandafter\def\csname r@cl:matched:H1_hope_nopix-nopix_noRt:episode\endcsname{$+$0.018}
\expandafter\def\csname c@cl:matched:H1_hope_nopix-nopix_noRt:episode\endcsname{[$+$0.005, $+$0.031]}
\expandafter\def\csname r@cl:matched:H1_hope_nopix-nopix_noRt:task\endcsname{$+$0.018}
\expandafter\def\csname c@cl:matched:H1_hope_nopix-nopix_noRt:task\endcsname{[$-$0.001, $+$0.038]}
\expandafter\def\csname r@cl:matched:V_vis-GA_artic:episode\endcsname{$+$0.064}
\expandafter\def\csname c@cl:matched:V_vis-GA_artic:episode\endcsname{[$+$0.048, $+$0.081]}
\expandafter\def\csname r@cl:matched:V_vis-GA_artic:task\endcsname{$+$0.064}
\expandafter\def\csname c@cl:matched:V_vis-GA_artic:task\endcsname{[$+$0.047, $+$0.083]}
\expandafter\def\csname r@cl:matched:V_vis-GC_cam:episode\endcsname{$+$0.053}
\expandafter\def\csname c@cl:matched:V_vis-GC_cam:episode\endcsname{[$+$0.036, $+$0.070]}
\expandafter\def\csname r@cl:matched:V_vis-GC_cam:task\endcsname{$+$0.053}
\expandafter\def\csname c@cl:matched:V_vis-GC_cam:task\endcsname{[$+$0.035, $+$0.075]}
\expandafter\def\csname r@clpe:matched:H1_hope-H1_hope_nopix:episode\endcsname{$+$0.076}
\expandafter\def\csname c@clpe:matched:H1_hope-H1_hope_nopix:episode\endcsname{[$+$0.060, $+$0.092]}
\expandafter\def\csname r@clpe:matched:H1_hope-V_vis:episode\endcsname{$+$0.083}
\expandafter\def\csname c@clpe:matched:H1_hope-V_vis:episode\endcsname{[$+$0.069, $+$0.097]}
\expandafter\def\csname r@clpe:matched:H1_hope_nopix-nopix_T1:episode\endcsname{$+$0.044}
\expandafter\def\csname c@clpe:matched:H1_hope_nopix-nopix_T1:episode\endcsname{[$+$0.031, $+$0.056]}
\expandafter\def\csname r@clpe:matched:H1_hope_nopix-nopix_noRt:episode\endcsname{$+$0.018}
\expandafter\def\csname c@clpe:matched:H1_hope_nopix-nopix_noRt:episode\endcsname{[$+$0.004, $+$0.031]}
\expandafter\def\csname r@diff:matched:H1_hope-H1_hope_nopix\endcsname{$+$0.082}
\expandafter\def\csname c@diff:matched:H1_hope-H1_hope_nopix\endcsname{[$+$0.066, $+$0.097]}
\expandafter\def\csname r@diff:matched:H1_hope-H1_hope_nopix:b\endcsname{\textbf{\boldmath$+$0.082}}
\expandafter\def\csname r@diff:matched:H1_hope-TA_full\endcsname{$-$0.046}
\expandafter\def\csname c@diff:matched:H1_hope-TA_full\endcsname{[$-$0.058, $-$0.033]}
\expandafter\def\csname r@diff:matched:H1_hope_nopix-nopix_T1\endcsname{$+$0.042}
\expandafter\def\csname c@diff:matched:H1_hope_nopix-nopix_T1\endcsname{[$+$0.029, $+$0.055]}
\expandafter\def\csname r@diff:matched:H1_hope_nopix-nopix_T1:b\endcsname{\textbf{\boldmath$+$0.042}}
\expandafter\def\csname r@diff:matched:H1_hope_nopix-nopix_noRt\endcsname{$+$0.018}
\expandafter\def\csname c@diff:matched:H1_hope_nopix-nopix_noRt\endcsname{[$+$0.005, $+$0.031]}
\expandafter\def\csname r@diff:matched:H1_hope_nopix-nopix_noRt:b\endcsname{\textbf{\boldmath$+$0.018}}
\expandafter\def\csname r@diff:matched:TA_full-GA_artic\endcsname{$+$0.195}
\expandafter\def\csname c@diff:matched:TA_full-GA_artic\endcsname{[$+$0.178, $+$0.212]}
\expandafter\def\csname r@diff:matched:TA_full-GA_artic:b\endcsname{\textbf{\boldmath$+$0.195}}
\expandafter\def\csname r@diff:matched:TA_full-GC_cam:b\endcsname{\textbf{\boldmath$+$0.184}}
\expandafter\def\csname r@diff:matched:TA_full-TA_nopix\endcsname{$+$0.168}
\expandafter\def\csname c@diff:matched:TA_full-TA_nopix\endcsname{[$+$0.153, $+$0.184]}
\expandafter\def\csname r@diff:matched:TA_full-TA_nopix:b\endcsname{\textbf{\boldmath$+$0.168}}
\expandafter\def\csname r@diff:matched:V_vis-GA_artic\endcsname{$+$0.064}
\expandafter\def\csname c@diff:matched:V_vis-GA_artic\endcsname{[$+$0.048, $+$0.081]}
\expandafter\def\csname r@diff:matched:V_vis-GA_artic:b\endcsname{\textbf{\boldmath$+$0.064}}
\expandafter\def\csname r@diff:matched:V_vis-GA_artic:n\endcsname{128}
\expandafter\def\csname r@diff:matched:V_vis-GC_cam:b\endcsname{\textbf{\boldmath$+$0.053}}
\expandafter\def\csname r@diff:matched_both:H1_hope-H1_hope_nopix\endcsname{$+$0.067}
\expandafter\def\csname c@diff:matched_both:H1_hope-H1_hope_nopix\endcsname{[$+$0.034, $+$0.099]}
\expandafter\def\csname r@diff:matched_both:H1_hope-H1_hope_nopix:b\endcsname{\textbf{\boldmath$+$0.067}}
\expandafter\def\csname r@diff:matched_both:H1_hope-TA_full\endcsname{$-$0.057}
\expandafter\def\csname c@diff:matched_both:H1_hope-TA_full\endcsname{[$-$0.094, $-$0.019]}
\expandafter\def\csname r@diff:matched_both:H1_hope_nopix-nopix_T1\endcsname{$+$0.045}
\expandafter\def\csname c@diff:matched_both:H1_hope_nopix-nopix_T1\endcsname{[$+$0.017, $+$0.074]}
\expandafter\def\csname r@diff:matched_both:H1_hope_nopix-nopix_T1:b\endcsname{\textbf{\boldmath$+$0.045}}
\expandafter\def\csname r@diff:matched_both:H1_hope_nopix-nopix_noRt\endcsname{$+$0.015}
\expandafter\def\csname c@diff:matched_both:H1_hope_nopix-nopix_noRt\endcsname{[$-$0.017, $+$0.047]}
\expandafter\def\csname r@diff:matched_both:H1_hope_nopix-nopix_noRt:b\endcsname{$+$0.015}
\expandafter\def\csname r@diff:matched_both:TA_full-GA_artic\endcsname{$+$0.187}
\expandafter\def\csname c@diff:matched_both:TA_full-GA_artic\endcsname{[$+$0.147, $+$0.225]}
\expandafter\def\csname r@diff:matched_both:TA_full-GA_artic:b\endcsname{\textbf{\boldmath$+$0.187}}
\expandafter\def\csname r@diff:matched_both:TA_full-GC_cam\endcsname{$+$0.158}
\expandafter\def\csname c@diff:matched_both:TA_full-GC_cam\endcsname{[$+$0.118, $+$0.197]}
\expandafter\def\csname r@diff:matched_both:TA_full-GC_cam:b\endcsname{\textbf{\boldmath$+$0.158}}
\expandafter\def\csname r@diff:matched_both:TA_full-TA_nopix\endcsname{$+$0.169}
\expandafter\def\csname c@diff:matched_both:TA_full-TA_nopix\endcsname{[$+$0.138, $+$0.199]}
\expandafter\def\csname r@diff:matched_both:TA_full-TA_nopix:b\endcsname{\textbf{\boldmath$+$0.169}}
\expandafter\def\csname r@diff:matched_both:TA_nopix-GC_cam\endcsname{$-$0.011}
\expandafter\def\csname c@diff:matched_both:TA_nopix-GC_cam\endcsname{[$-$0.050, $+$0.026]}
\expandafter\def\csname r@diff:matched_both:V_vis-GA_artic\endcsname{$+$0.037}
\expandafter\def\csname c@diff:matched_both:V_vis-GA_artic\endcsname{[$+$0.003, $+$0.073]}
\expandafter\def\csname r@diff:matched_both:V_vis-GA_artic:b\endcsname{\textbf{\boldmath$+$0.037}}
\expandafter\def\csname r@diff:matched_both:V_vis-GA_artic:n\endcsname{41}
\expandafter\def\csname r@diff:matched_both:V_vis-GC_cam\endcsname{$+$0.008}
\expandafter\def\csname c@diff:matched_both:V_vis-GC_cam\endcsname{[$-$0.037, $+$0.052]}
\expandafter\def\csname r@diff:matched_both:V_vis-GC_cam:b\endcsname{$+$0.008}
\expandafter\def\csname r@diff:matched_mesh:H1_hope-H1_hope_nopix:b\endcsname{\textbf{\boldmath$+$0.093}}
\expandafter\def\csname r@diff:matched_mesh:H1_hope_nopix-nopix_T1:b\endcsname{\textbf{\boldmath$+$0.048}}
\expandafter\def\csname r@diff:matched_mesh:H1_hope_nopix-nopix_noRt:b\endcsname{\textbf{\boldmath$+$0.022}}
\expandafter\def\csname r@diff:matched_mesh:TA_full-GA_artic:b\endcsname{\textbf{\boldmath$+$0.188}}
\expandafter\def\csname r@diff:matched_mesh:TA_full-GC_cam:b\endcsname{\textbf{\boldmath$+$0.175}}
\expandafter\def\csname r@diff:matched_mesh:TA_full-TA_nopix:b\endcsname{\textbf{\boldmath$+$0.165}}
\expandafter\def\csname r@diff:matched_mesh:V_vis-GA_artic:b\endcsname{\textbf{\boldmath$+$0.059}}
\expandafter\def\csname r@diff:matched_mesh:V_vis-GA_artic:n\endcsname{127}
\expandafter\def\csname r@diff:matched_mesh:V_vis-GC_cam:b\endcsname{\textbf{\boldmath$+$0.046}}
\expandafter\def\csname r@diff:positive_control:H1_hope-H1_hope_nopix\endcsname{$+$0.059}
\expandafter\def\csname c@diff:positive_control:H1_hope-H1_hope_nopix\endcsname{[$+$0.050, $+$0.068]}
\expandafter\def\csname r@diff:positive_control:TA_full-TA_nopix\endcsname{$+$0.128}
\expandafter\def\csname c@diff:positive_control:TA_full-TA_nopix\endcsname{[$+$0.113, $+$0.142]}
\expandafter\def\csname r@diff:sens_eps0.10:H1_hope-H1_hope_nopix\endcsname{$+$0.058}
\expandafter\def\csname c@diff:sens_eps0.10:H1_hope-H1_hope_nopix\endcsname{[$+$0.028, $+$0.086]}
\expandafter\def\csname r@diff:sens_eps0.10:H1_hope-H1_hope_nopix:b\endcsname{\textbf{\boldmath$+$0.058}}
\expandafter\def\csname r@diff:sens_eps0.10:H1_hope-TA_full\endcsname{$-$0.045}
\expandafter\def\csname c@diff:sens_eps0.10:H1_hope-TA_full\endcsname{[$-$0.078, $-$0.013]}
\expandafter\def\csname r@diff:sens_eps0.10:H1_hope_nopix-nopix_T1\endcsname{$+$0.051}
\expandafter\def\csname c@diff:sens_eps0.10:H1_hope_nopix-nopix_T1\endcsname{[$+$0.025, $+$0.076]}
\expandafter\def\csname r@diff:sens_eps0.10:H1_hope_nopix-nopix_T1:b\endcsname{\textbf{\boldmath$+$0.051}}
\expandafter\def\csname r@diff:sens_eps0.10:H1_hope_nopix-nopix_noRt\endcsname{$+$0.033}
\expandafter\def\csname c@diff:sens_eps0.10:H1_hope_nopix-nopix_noRt\endcsname{[$+$0.007, $+$0.059]}
\expandafter\def\csname r@diff:sens_eps0.10:H1_hope_nopix-nopix_noRt:b\endcsname{\textbf{\boldmath$+$0.033}}
\expandafter\def\csname r@diff:sens_eps0.10:TA_full-GA_artic\endcsname{$+$0.204}
\expandafter\def\csname c@diff:sens_eps0.10:TA_full-GA_artic\endcsname{[$+$0.172, $+$0.235]}
\expandafter\def\csname r@diff:sens_eps0.10:TA_full-GA_artic:b\endcsname{\textbf{\boldmath$+$0.204}}
\expandafter\def\csname r@diff:sens_eps0.10:TA_full-GC_cam\endcsname{$+$0.159}
\expandafter\def\csname c@diff:sens_eps0.10:TA_full-GC_cam\endcsname{[$+$0.124, $+$0.192]}
\expandafter\def\csname r@diff:sens_eps0.10:TA_full-GC_cam:b\endcsname{\textbf{\boldmath$+$0.159}}
\expandafter\def\csname r@diff:sens_eps0.10:TA_full-TA_nopix\endcsname{$+$0.163}
\expandafter\def\csname c@diff:sens_eps0.10:TA_full-TA_nopix\endcsname{[$+$0.131, $+$0.194]}
\expandafter\def\csname r@diff:sens_eps0.10:TA_full-TA_nopix:b\endcsname{\textbf{\boldmath$+$0.163}}
\expandafter\def\csname r@diff:sens_eps0.10:TA_nopix-GC_cam\endcsname{$-$0.004}
\expandafter\def\csname c@diff:sens_eps0.10:TA_nopix-GC_cam\endcsname{[$-$0.040, $+$0.031]}
\expandafter\def\csname r@diff:sens_eps0.10:V_vis-GA_artic\endcsname{$+$0.070}
\expandafter\def\csname c@diff:sens_eps0.10:V_vis-GA_artic\endcsname{[$+$0.042, $+$0.100]}
\expandafter\def\csname r@diff:sens_eps0.10:V_vis-GA_artic:b\endcsname{\textbf{\boldmath$+$0.070}}
\expandafter\def\csname r@diff:sens_eps0.10:V_vis-GA_artic:n\endcsname{43}
\expandafter\def\csname r@diff:sens_eps0.10:V_vis-GC_cam\endcsname{$+$0.025}
\expandafter\def\csname c@diff:sens_eps0.10:V_vis-GC_cam\endcsname{[$-$0.009, $+$0.060]}
\expandafter\def\csname r@diff:sens_eps0.10:V_vis-GC_cam:b\endcsname{$+$0.025}
\expandafter\def\csname r@dose:GA_artic:0\endcsname{0.521}
\expandafter\def\csname r@dose:GA_artic:0:n\endcsname{43}
\expandafter\def\csname r@dose:GA_artic:6\endcsname{0.747}
\expandafter\def\csname r@env:Home:H1_hope-H1_hope_nopix\endcsname{$+$0.077}
\expandafter\def\csname c@env:Home:H1_hope-H1_hope_nopix\endcsname{[$+$0.055, $+$0.099]}
\expandafter\def\csname r@env:Home:V_vis-GA_artic\endcsname{$+$0.060}
\expandafter\def\csname c@env:Home:V_vis-GA_artic\endcsname{[$+$0.038, $+$0.082]}
\expandafter\def\csname r@env:Home:V_vis-GA_artic:n\endcsname{70}
\expandafter\def\csname r@env:Office:H1_hope-H1_hope_nopix\endcsname{$+$0.113}
\expandafter\def\csname c@env:Office:H1_hope-H1_hope_nopix\endcsname{[$+$0.067, $+$0.159]}
\expandafter\def\csname r@env:Office:V_vis-GA_artic\endcsname{$+$0.089}
\expandafter\def\csname c@env:Office:V_vis-GA_artic\endcsname{[$+$0.020, $+$0.154]}
\expandafter\def\csname r@env:Office:V_vis-GA_artic:n\endcsname{13}
\expandafter\def\csname r@env:Outdoor:H1_hope-H1_hope_nopix\endcsname{$+$0.086}
\expandafter\def\csname c@env:Outdoor:H1_hope-H1_hope_nopix\endcsname{[$+$0.019, $+$0.159]}
\expandafter\def\csname r@env:Outdoor:V_vis-GA_artic\endcsname{$+$0.052}
\expandafter\def\csname c@env:Outdoor:V_vis-GA_artic\endcsname{[$+$0.019, $+$0.081]}
\expandafter\def\csname r@env:Outdoor:V_vis-GA_artic:n\endcsname{12}
\expandafter\def\csname r@env:Retail:H1_hope-H1_hope_nopix\endcsname{$+$0.097}
\expandafter\def\csname c@env:Retail:H1_hope-H1_hope_nopix\endcsname{[$+$0.073, $+$0.119]}
\expandafter\def\csname r@env:Retail:V_vis-GA_artic\endcsname{$+$0.093}
\expandafter\def\csname c@env:Retail:V_vis-GA_artic\endcsname{[$+$0.053, $+$0.135]}
\expandafter\def\csname r@env:Retail:V_vis-GA_artic:n\endcsname{22}
\expandafter\def\csname r@env:Workbench:H1_hope-H1_hope_nopix\endcsname{$+$0.039}
\expandafter\def\csname c@env:Workbench:H1_hope-H1_hope_nopix\endcsname{[$-$0.005, $+$0.081]}
\expandafter\def\csname r@env:Workbench:V_vis-GA_artic\endcsname{$+$0.021}
\expandafter\def\csname c@env:Workbench:V_vis-GA_artic\endcsname{[$-$0.013, $+$0.055]}
\expandafter\def\csname r@env:Workbench:V_vis-GA_artic:n\endcsname{11}
\expandafter\def\csname r@eps_mesh_mm\endcsname{16.6}
\expandafter\def\csname r@et:bare:matched:GA_artic\endcsname{0.681}
\expandafter\def\csname c@et:bare:matched:GA_artic\endcsname{[0.643, 0.716]}
\expandafter\def\csname r@et:bare:matched:GC_cam\endcsname{0.602}
\expandafter\def\csname c@et:bare:matched:GC_cam\endcsname{[0.564, 0.642]}
\expandafter\def\csname r@et:bare:matched:GC_cam-GA_artic\endcsname{$-$0.079}
\expandafter\def\csname c@et:bare:matched:GC_cam-GA_artic\endcsname{[$-$0.120, $-$0.036]}
\expandafter\def\csname r@et:bare:matched:V_vis\endcsname{0.705}
\expandafter\def\csname c@et:bare:matched:V_vis\endcsname{[0.672, 0.736]}
\expandafter\def\csname r@et:bare:matched:V_vis-GA_artic\endcsname{$+$0.024}
\expandafter\def\csname c@et:bare:matched:V_vis-GA_artic\endcsname{[$-$0.012, $+$0.056]}
\expandafter\def\csname r@et:bare:matched:V_vis-GC_cam\endcsname{$+$0.102}
\expandafter\def\csname c@et:bare:matched:V_vis-GC_cam\endcsname{[$+$0.054, $+$0.149]}
\expandafter\def\csname r@et:gloved:matched:GA_artic\endcsname{0.559}
\expandafter\def\csname c@et:gloved:matched:GA_artic\endcsname{[0.542, 0.577]}
\expandafter\def\csname r@et:gloved:matched:GC_cam\endcsname{0.558}
\expandafter\def\csname c@et:gloved:matched:GC_cam\endcsname{[0.540, 0.576]}
\expandafter\def\csname r@et:gloved:matched:GC_cam-GA_artic\endcsname{$-$0.002}
\expandafter\def\csname c@et:gloved:matched:GC_cam-GA_artic\endcsname{[$-$0.021, $+$0.019]}
\expandafter\def\csname r@et:gloved:matched:V_vis\endcsname{0.679}
\expandafter\def\csname c@et:gloved:matched:V_vis\endcsname{[0.659, 0.700]}
\expandafter\def\csname r@et:gloved:matched:V_vis-GA_artic\endcsname{$+$0.120}
\expandafter\def\csname c@et:gloved:matched:V_vis-GA_artic\endcsname{[$+$0.094, $+$0.147]}
\expandafter\def\csname r@et:gloved:matched:V_vis-GC_cam\endcsname{$+$0.122}
\expandafter\def\csname c@et:gloved:matched:V_vis-GC_cam\endcsname{[$+$0.094, $+$0.150]}
\expandafter\def\csname r@et:gloved:sens_eps0.10:GA_artic\endcsname{0.547}
\expandafter\def\csname c@et:gloved:sens_eps0.10:GA_artic\endcsname{[0.524, 0.569]}
\expandafter\def\csname r@et:gloved:sens_eps0.10:GC_cam\endcsname{0.538}
\expandafter\def\csname c@et:gloved:sens_eps0.10:GC_cam\endcsname{[0.514, 0.562]}
\expandafter\def\csname r@et:gloved:sens_eps0.10:GC_cam-GA_artic\endcsname{$-$0.009}
\expandafter\def\csname c@et:gloved:sens_eps0.10:GC_cam-GA_artic\endcsname{[$-$0.038, $+$0.019]}
\expandafter\def\csname r@et:gloved:sens_eps0.10:V_vis\endcsname{0.649}
\expandafter\def\csname c@et:gloved:sens_eps0.10:V_vis\endcsname{[0.619, 0.679]}
\expandafter\def\csname r@et:gloved:sens_eps0.10:V_vis-GA_artic\endcsname{$+$0.102}
\expandafter\def\csname c@et:gloved:sens_eps0.10:V_vis-GA_artic\endcsname{[$+$0.065, $+$0.139]}
\expandafter\def\csname r@et:gloved:sens_eps0.10:V_vis-GC_cam\endcsname{$+$0.111}
\expandafter\def\csname c@et:gloved:sens_eps0.10:V_vis-GC_cam\endcsname{[$+$0.070, $+$0.152]}
\expandafter\def\csname r@ets:blob_share_matched_pairs\endcsname{0.64}
\expandafter\def\csname r@ets:log_all:V_vis-GA_artic\endcsname{$+$0.120}
\expandafter\def\csname c@ets:log_all:V_vis-GA_artic\endcsname{[$+$0.094, $+$0.147]}
\expandafter\def\csname r@ets:log_all:V_vis-GC_cam\endcsname{$+$0.122}
\expandafter\def\csname c@ets:log_all:V_vis-GC_cam\endcsname{[$+$0.094, $+$0.150]}
\expandafter\def\csname r@ets:log_det1:V_vis-GA_artic\endcsname{$+$0.106}
\expandafter\def\csname c@ets:log_det1:V_vis-GA_artic\endcsname{[$+$0.063, $+$0.147]}
\expandafter\def\csname r@ets:log_det1:V_vis-GC_cam\endcsname{$+$0.139}
\expandafter\def\csname c@ets:log_det1:V_vis-GC_cam\endcsname{[$+$0.094, $+$0.182]}
\expandafter\def\csname r@ets:raw_all:V_vis-GA_artic\endcsname{$+$0.132}
\expandafter\def\csname c@ets:raw_all:V_vis-GA_artic\endcsname{[$+$0.107, $+$0.158]}
\expandafter\def\csname r@ets:raw_all:V_vis-GC_cam\endcsname{$+$0.129}
\expandafter\def\csname c@ets:raw_all:V_vis-GC_cam\endcsname{[$+$0.102, $+$0.157]}
\expandafter\def\csname r@ets:raw_det1:V_vis-GA_artic\endcsname{$+$0.125}
\expandafter\def\csname c@ets:raw_det1:V_vis-GA_artic\endcsname{[$+$0.082, $+$0.166]}
\expandafter\def\csname r@ets:raw_det1:V_vis-GC_cam\endcsname{$+$0.163}
\expandafter\def\csname c@ets:raw_det1:V_vis-GC_cam\endcsname{[$+$0.118, $+$0.205]}
\expandafter\def\csname r@ets:sign_agreement_log_vs_raw_matched\endcsname{0.93}
\expandafter\def\csname r@etsub:p008:V_vis-GA_artic\endcsname{$+$0.014}
\expandafter\def\csname c@etsub:p008:V_vis-GA_artic\endcsname{[$-$0.040, $+$0.066]}
\expandafter\def\csname r@etsub:p008:V_vis-GA_artic:n\endcsname{57}
\expandafter\def\csname r@etsub:p009:V_vis-GA_artic\endcsname{$+$0.100}
\expandafter\def\csname c@etsub:p009:V_vis-GA_artic\endcsname{[$+$0.053, $+$0.146]}
\expandafter\def\csname r@etsub:p009:V_vis-GA_artic:n\endcsname{51}
\expandafter\def\csname r@etsub:p010:V_vis-GA_artic\endcsname{$+$0.147}
\expandafter\def\csname c@etsub:p010:V_vis-GA_artic\endcsname{[$+$0.094, $+$0.195]}
\expandafter\def\csname r@etsub:p010:V_vis-GA_artic:n\endcsname{46}
\expandafter\def\csname r@etsub:p011:V_vis-GA_artic\endcsname{$+$0.225}
\expandafter\def\csname c@etsub:p011:V_vis-GA_artic\endcsname{[$+$0.177, $+$0.272]}
\expandafter\def\csname r@etsub:p011:V_vis-GA_artic:n\endcsname{55}
\expandafter\def\csname r@mask:matched:delta[H1_hope]/background-clean\endcsname{$-$0.003}
\expandafter\def\csname c@mask:matched:delta[H1_hope]/background-clean\endcsname{[$-$0.006, 0.000]}
\expandafter\def\csname r@mask:matched:delta[H1_hope]/contact-clean\endcsname{$-$0.040}
\expandafter\def\csname c@mask:matched:delta[H1_hope]/contact-clean\endcsname{[$-$0.049, $-$0.031]}
\expandafter\def\csname r@mask:matched:delta[H1_hope]/crop_bg-clean\endcsname{$-$0.001}
\expandafter\def\csname c@mask:matched:delta[H1_hope]/crop_bg-clean\endcsname{[$-$0.005, $+$0.003]}
\expandafter\def\csname r@mask:matched:delta[H1_hope]/dorsal-clean\endcsname{$-$0.040}
\expandafter\def\csname c@mask:matched:delta[H1_hope]/dorsal-clean\endcsname{[$-$0.050, $-$0.031]}
\expandafter\def\csname r@mask:matched:delta[V_vis]/background-clean\endcsname{$-$0.005}
\expandafter\def\csname c@mask:matched:delta[V_vis]/background-clean\endcsname{[$-$0.011, $+$0.001]}
\expandafter\def\csname r@mask:matched:delta[V_vis]/contact-clean\endcsname{$-$0.022}
\expandafter\def\csname c@mask:matched:delta[V_vis]/contact-clean\endcsname{[$-$0.031, $-$0.013]}
\expandafter\def\csname r@mask:matched:delta[V_vis]/crop_bg-clean\endcsname{$-$0.008}
\expandafter\def\csname c@mask:matched:delta[V_vis]/crop_bg-clean\endcsname{[$-$0.013, $-$0.003]}
\expandafter\def\csname r@mask:matched:delta[V_vis]/dorsal-clean\endcsname{$-$0.024}
\expandafter\def\csname c@mask:matched:delta[V_vis]/dorsal-clean\endcsname{[$-$0.032, $-$0.017]}
\expandafter\def\csname r@mask:matched:gain[H1_hope-H1_hope_nopix]/clean\endcsname{$+$0.082}
\expandafter\def\csname c@mask:matched:gain[H1_hope-H1_hope_nopix]/clean\endcsname{[$+$0.067, $+$0.097]}
\expandafter\def\csname r@mask:matched:gain[V_vis-GA_artic]/clean\endcsname{$+$0.061}
\expandafter\def\csname c@mask:matched:gain[V_vis-GA_artic]/clean\endcsname{[$+$0.045, $+$0.077]}
\expandafter\def\csname r@mask:matched:rerun-main/H1_hope\endcsname{0.000}
\expandafter\def\csname c@mask:matched:rerun-main/H1_hope\endcsname{[$-$0.002, $+$0.002]}
\expandafter\def\csname r@mask:matched:rerun-main/V_vis\endcsname{$-$0.004}
\expandafter\def\csname c@mask:matched:rerun-main/V_vis\endcsname{[$-$0.009, $+$0.002]}
\expandafter\def\csname r@mask:matched_mesh:delta[H1_hope]/background-clean\endcsname{$-$0.002}
\expandafter\def\csname c@mask:matched_mesh:delta[H1_hope]/background-clean\endcsname{[$-$0.005, $+$0.001]}
\expandafter\def\csname r@mask:matched_mesh:delta[H1_hope]/contact-clean\endcsname{$-$0.049}
\expandafter\def\csname c@mask:matched_mesh:delta[H1_hope]/contact-clean\endcsname{[$-$0.059, $-$0.039]}
\expandafter\def\csname r@mask:matched_mesh:delta[H1_hope]/crop_bg-clean\endcsname{$-$0.001}
\expandafter\def\csname c@mask:matched_mesh:delta[H1_hope]/crop_bg-clean\endcsname{[$-$0.006, $+$0.004]}
\expandafter\def\csname r@mask:matched_mesh:delta[H1_hope]/dorsal-clean\endcsname{$-$0.042}
\expandafter\def\csname c@mask:matched_mesh:delta[H1_hope]/dorsal-clean\endcsname{[$-$0.052, $-$0.033]}
\expandafter\def\csname r@mask:matched_mesh:delta[V_vis]/background-clean\endcsname{$-$0.006}
\expandafter\def\csname c@mask:matched_mesh:delta[V_vis]/background-clean\endcsname{[$-$0.012, 0.000]}
\expandafter\def\csname r@mask:matched_mesh:delta[V_vis]/contact-clean\endcsname{$-$0.027}
\expandafter\def\csname c@mask:matched_mesh:delta[V_vis]/contact-clean\endcsname{[$-$0.036, $-$0.018]}
\expandafter\def\csname r@mask:matched_mesh:delta[V_vis]/crop_bg-clean\endcsname{$-$0.013}
\expandafter\def\csname c@mask:matched_mesh:delta[V_vis]/crop_bg-clean\endcsname{[$-$0.020, $-$0.006]}
\expandafter\def\csname r@mask:matched_mesh:delta[V_vis]/dorsal-clean\endcsname{$-$0.027}
\expandafter\def\csname c@mask:matched_mesh:delta[V_vis]/dorsal-clean\endcsname{[$-$0.035, $-$0.018]}
\expandafter\def\csname r@mask:matched_mesh:gain[H1_hope-H1_hope_nopix]/clean\endcsname{$+$0.093}
\expandafter\def\csname c@mask:matched_mesh:gain[H1_hope-H1_hope_nopix]/clean\endcsname{[$+$0.077, $+$0.108]}
\expandafter\def\csname r@mask:matched_mesh:gain[V_vis-GA_artic]/clean\endcsname{$+$0.060}
\expandafter\def\csname c@mask:matched_mesh:gain[V_vis-GA_artic]/clean\endcsname{[$+$0.042, $+$0.079]}
\expandafter\def\csname r@maskstat:contact_pct\endcsname{2.3}
\expandafter\def\csname r@maskstat:dorsal_ratio\endcsname{0.86}
\expandafter\def\csname r@matched:GA_artic\endcsname{0.552}
\expandafter\def\csname c@matched:GA_artic\endcsname{[0.539, 0.565]}
\expandafter\def\csname r@matched:GA_artic:n\endcsname{128}
\expandafter\def\csname r@matched:GC_cam\endcsname{0.563}
\expandafter\def\csname c@matched:GC_cam\endcsname{[0.550, 0.577]}
\expandafter\def\csname r@matched:H1_hope\endcsname{0.701}
\expandafter\def\csname c@matched:H1_hope\endcsname{[0.685, 0.717]}
\expandafter\def\csname r@matched:H1_hope_nopix\endcsname{0.620}
\expandafter\def\csname c@matched:H1_hope_nopix\endcsname{[0.603, 0.636]}
\expandafter\def\csname r@matched:TA_full\endcsname{0.747}
\expandafter\def\csname c@matched:TA_full\endcsname{[0.731, 0.762]}
\expandafter\def\csname r@matched:TA_nopix\endcsname{0.579}
\expandafter\def\csname c@matched:TA_nopix\endcsname{[0.565, 0.593]}
\expandafter\def\csname r@matched:VG_vis_geo\endcsname{0.595}
\expandafter\def\csname c@matched:VG_vis_geo\endcsname{[0.582, 0.609]}
\expandafter\def\csname r@matched:V_vis\endcsname{0.616}
\expandafter\def\csname c@matched:V_vis\endcsname{[0.603, 0.630]}
\expandafter\def\csname r@matched:nopix_T1\endcsname{0.578}
\expandafter\def\csname c@matched:nopix_T1\endcsname{[0.562, 0.593]}
\expandafter\def\csname r@matched:nopix_T1_noRt\endcsname{0.568}
\expandafter\def\csname c@matched:nopix_T1_noRt\endcsname{[0.552, 0.583]}
\expandafter\def\csname r@matched:nopix_noRt\endcsname{0.602}
\expandafter\def\csname c@matched:nopix_noRt\endcsname{[0.586, 0.617]}
\expandafter\def\csname r@matched_both:GA_artic\endcsname{0.533}
\expandafter\def\csname c@matched_both:GA_artic\endcsname{[0.508, 0.557]}
\expandafter\def\csname r@matched_both:GC_cam\endcsname{0.562}
\expandafter\def\csname c@matched_both:GC_cam\endcsname{[0.532, 0.592]}
\expandafter\def\csname r@matched_both:H1_hope\endcsname{0.663}
\expandafter\def\csname c@matched_both:H1_hope\endcsname{[0.632, 0.692]}
\expandafter\def\csname r@matched_both:H1_hope_nopix\endcsname{0.596}
\expandafter\def\csname c@matched_both:H1_hope_nopix\endcsname{[0.566, 0.623]}
\expandafter\def\csname r@matched_both:TA_full\endcsname{0.720}
\expandafter\def\csname c@matched_both:TA_full\endcsname{[0.690, 0.748]}
\expandafter\def\csname r@matched_both:TA_nopix\endcsname{0.551}
\expandafter\def\csname c@matched_both:TA_nopix\endcsname{[0.526, 0.574]}
\expandafter\def\csname r@matched_both:VG_vis_geo\endcsname{0.562}
\expandafter\def\csname c@matched_both:VG_vis_geo\endcsname{[0.538, 0.587]}
\expandafter\def\csname r@matched_both:V_vis\endcsname{0.570}
\expandafter\def\csname c@matched_both:V_vis\endcsname{[0.542, 0.598]}
\expandafter\def\csname r@matched_both:nopix_T1\endcsname{0.551}
\expandafter\def\csname c@matched_both:nopix_T1\endcsname{[0.520, 0.580]}
\expandafter\def\csname r@matched_both:nopix_T1_noRt\endcsname{0.527}
\expandafter\def\csname c@matched_both:nopix_T1_noRt\endcsname{[0.498, 0.555]}
\expandafter\def\csname r@matched_both:nopix_noRt\endcsname{0.580}
\expandafter\def\csname c@matched_both:nopix_noRt\endcsname{[0.547, 0.612]}
\expandafter\def\csname r@matched_mesh:GA_artic\endcsname{0.554}
\expandafter\def\csname c@matched_mesh:GA_artic\endcsname{[0.539, 0.569]}
\expandafter\def\csname r@matched_mesh:GC_cam\endcsname{0.567}
\expandafter\def\csname c@matched_mesh:GC_cam\endcsname{[0.553, 0.581]}
\expandafter\def\csname r@matched_mesh:H1_hope\endcsname{0.705}
\expandafter\def\csname c@matched_mesh:H1_hope\endcsname{[0.688, 0.722]}
\expandafter\def\csname r@matched_mesh:H1_hope_nopix\endcsname{0.612}
\expandafter\def\csname c@matched_mesh:H1_hope_nopix\endcsname{[0.598, 0.627]}
\expandafter\def\csname r@matched_mesh:TA_full\endcsname{0.742}
\expandafter\def\csname c@matched_mesh:TA_full\endcsname{[0.726, 0.758]}
\expandafter\def\csname r@matched_mesh:TA_nopix\endcsname{0.577}
\expandafter\def\csname c@matched_mesh:TA_nopix\endcsname{[0.562, 0.593]}
\expandafter\def\csname r@matched_mesh:VG_vis_geo\endcsname{0.596}
\expandafter\def\csname c@matched_mesh:VG_vis_geo\endcsname{[0.581, 0.610]}
\expandafter\def\csname r@matched_mesh:V_vis\endcsname{0.613}
\expandafter\def\csname c@matched_mesh:V_vis\endcsname{[0.598, 0.628]}
\expandafter\def\csname r@matched_mesh:nopix_T1\endcsname{0.565}
\expandafter\def\csname c@matched_mesh:nopix_T1\endcsname{[0.550, 0.579]}
\expandafter\def\csname r@matched_mesh:nopix_T1_noRt\endcsname{0.548}
\expandafter\def\csname c@matched_mesh:nopix_T1_noRt\endcsname{[0.535, 0.561]}
\expandafter\def\csname r@matched_mesh:nopix_noRt\endcsname{0.591}
\expandafter\def\csname c@matched_mesh:nopix_noRt\endcsname{[0.576, 0.606]}
\expandafter\def\csname r@mc:hand_pct\endcsname{95}
\expandafter\def\csname r@mc:placed_pct\endcsname{98}
\expandafter\def\csname r@mo:iou\endcsname{0.41}
\expandafter\def\csname r@n_test_eps\endcsname{250}
\expandafter\def\csname r@npairs:matched\endcsname{99{,}374}
\expandafter\def\csname r@occ:force_det\endcsname{11.0}
\expandafter\def\csname r@occ:force_undet\endcsname{10.3}
\expandafter\def\csname r@occ:share\endcsname{11.7}
\expandafter\def\csname r@pair_fraction_pct\endcsname{2.2}
\expandafter\def\csname r@positive_control:GA_artic\endcsname{0.706}
\expandafter\def\csname c@positive_control:GA_artic\endcsname{[0.686, 0.726]}
\expandafter\def\csname r@positive_control:GC_cam\endcsname{0.718}
\expandafter\def\csname c@positive_control:GC_cam\endcsname{[0.702, 0.735]}
\expandafter\def\csname r@positive_control:H1_hope\endcsname{0.810}
\expandafter\def\csname c@positive_control:H1_hope\endcsname{[0.796, 0.825]}
\expandafter\def\csname r@positive_control:H1_hope_nopix\endcsname{0.752}
\expandafter\def\csname c@positive_control:H1_hope_nopix\endcsname{[0.736, 0.767]}
\expandafter\def\csname r@positive_control:TA_full\endcsname{0.837}
\expandafter\def\csname c@positive_control:TA_full\endcsname{[0.823, 0.850]}
\expandafter\def\csname r@positive_control:TA_nopix\endcsname{0.709}
\expandafter\def\csname c@positive_control:TA_nopix\endcsname{[0.691, 0.727]}
\expandafter\def\csname r@positive_control:VG_vis_geo\endcsname{0.755}
\expandafter\def\csname c@positive_control:VG_vis_geo\endcsname{[0.738, 0.771]}
\expandafter\def\csname r@positive_control:V_vis\endcsname{0.759}
\expandafter\def\csname c@positive_control:V_vis\endcsname{[0.741, 0.776]}
\expandafter\def\csname r@positive_control:nopix_T1\endcsname{0.712}
\expandafter\def\csname c@positive_control:nopix_T1\endcsname{[0.696, 0.727]}
\expandafter\def\csname r@positive_control:nopix_T1_noRt\endcsname{0.705}
\expandafter\def\csname c@positive_control:nopix_T1_noRt\endcsname{[0.688, 0.721]}
\expandafter\def\csname r@positive_control:nopix_noRt\endcsname{0.728}
\expandafter\def\csname c@positive_control:nopix_noRt\endcsname{[0.711, 0.745]}
\expandafter\def\csname r@power:matched_both:V_vis-GC_cam\endcsname{65}
\expandafter\def\csname r@scale160:matched:H1_hope-H1_hope_nopix\endcsname{$+$0.067}
\expandafter\def\csname c@scale160:matched:H1_hope-H1_hope_nopix\endcsname{[$+$0.052, $+$0.082]}
\expandafter\def\csname r@scale160:matched:V_vis-GA_artic\endcsname{$+$0.038}
\expandafter\def\csname c@scale160:matched:V_vis-GA_artic\endcsname{[$+$0.020, $+$0.055]}
\expandafter\def\csname r@scale40:matched:H1_hope-H1_hope_nopix\endcsname{$+$0.035}
\expandafter\def\csname c@scale40:matched:H1_hope-H1_hope_nopix\endcsname{[$+$0.017, $+$0.052]}
\expandafter\def\csname r@scale40:matched:V_vis-GA_artic\endcsname{$+$0.002}
\expandafter\def\csname c@scale40:matched:V_vis-GA_artic\endcsname{[$-$0.014, $+$0.018]}
\expandafter\def\csname r@scale640:matched:H1_hope-H1_hope_nopix\endcsname{$+$0.074}
\expandafter\def\csname c@scale640:matched:H1_hope-H1_hope_nopix\endcsname{[$+$0.059, $+$0.088]}
\expandafter\def\csname r@scale640:matched:V_vis-GA_artic\endcsname{$+$0.059}
\expandafter\def\csname c@scale640:matched:V_vis-GA_artic\endcsname{[$+$0.041, $+$0.076]}
\expandafter\def\csname r@scalecap160:matched:H1_hope-H1_hope_nopix\endcsname{$+$0.071}
\expandafter\def\csname c@scalecap160:matched:H1_hope-H1_hope_nopix\endcsname{[$+$0.055, $+$0.085]}
\expandafter\def\csname r@scalecap160:matched:V_vis-GA_artic\endcsname{$+$0.038}
\expandafter\def\csname c@scalecap160:matched:V_vis-GA_artic\endcsname{[$+$0.020, $+$0.056]}
\expandafter\def\csname r@scalecap40:matched:H1_hope-H1_hope_nopix\endcsname{$+$0.039}
\expandafter\def\csname c@scalecap40:matched:H1_hope-H1_hope_nopix\endcsname{[$+$0.024, $+$0.054]}
\expandafter\def\csname r@scalecap40:matched:V_vis-GA_artic\endcsname{$-$0.013}
\expandafter\def\csname c@scalecap40:matched:V_vis-GA_artic\endcsname{[$-$0.030, $+$0.004]}
\expandafter\def\csname r@sens:delta1.5:all:GA_time-GA_artic\endcsname{$+$0.013}
\expandafter\def\csname c@sens:delta1.5:all:GA_time-GA_artic\endcsname{[$+$0.002, $+$0.025]}
\expandafter\def\csname r@sens:delta1.5:all:H1_hope-H1_hope_nopix\endcsname{$+$0.074}
\expandafter\def\csname c@sens:delta1.5:all:H1_hope-H1_hope_nopix\endcsname{[$+$0.060, $+$0.088]}
\expandafter\def\csname r@sens:delta1.5:all:H1_hope-TA_full\endcsname{$-$0.041}
\expandafter\def\csname c@sens:delta1.5:all:H1_hope-TA_full\endcsname{[$-$0.053, $-$0.028]}
\expandafter\def\csname r@sens:delta1.5:all:H1_hope_nopix-nopix_T1\endcsname{$+$0.036}
\expandafter\def\csname c@sens:delta1.5:all:H1_hope_nopix-nopix_T1\endcsname{[$+$0.025, $+$0.047]}
\expandafter\def\csname r@sens:delta1.5:all:H1_hope_nopix-nopix_noRt\endcsname{$+$0.013}
\expandafter\def\csname c@sens:delta1.5:all:H1_hope_nopix-nopix_noRt\endcsname{[$+$0.001, $+$0.025]}
\expandafter\def\csname r@sens:delta1.5:all:TA_full-GA_artic\endcsname{$+$0.167}
\expandafter\def\csname c@sens:delta1.5:all:TA_full-GA_artic\endcsname{[$+$0.151, $+$0.183]}
\expandafter\def\csname r@sens:delta1.5:all:TA_full-GC_cam\endcsname{$+$0.158}
\expandafter\def\csname c@sens:delta1.5:all:TA_full-GC_cam\endcsname{[$+$0.142, $+$0.174]}
\expandafter\def\csname r@sens:delta1.5:all:TA_full-TA_nopix\endcsname{$+$0.145}
\expandafter\def\csname c@sens:delta1.5:all:TA_full-TA_nopix\endcsname{[$+$0.132, $+$0.158]}
\expandafter\def\csname r@sens:delta1.5:all:TA_nopix-GC_cam\endcsname{$+$0.013}
\expandafter\def\csname c@sens:delta1.5:all:TA_nopix-GC_cam\endcsname{[$-$0.003, $+$0.028]}
\expandafter\def\csname r@sens:delta1.5:all:V_vis-GA_artic\endcsname{$+$0.055}
\expandafter\def\csname c@sens:delta1.5:all:V_vis-GA_artic\endcsname{[$+$0.041, $+$0.069]}
\expandafter\def\csname r@sens:delta1.5:all:V_vis-GA_artic:n\endcsname{134}
\expandafter\def\csname r@sens:delta1.5:all:V_vis-GC_cam\endcsname{$+$0.045}
\expandafter\def\csname c@sens:delta1.5:all:V_vis-GC_cam\endcsname{[$+$0.031, $+$0.060]}
\expandafter\def\csname r@sens:delta6.0:all:GA_time-GA_artic\endcsname{$+$0.016}
\expandafter\def\csname c@sens:delta6.0:all:GA_time-GA_artic\endcsname{[$-$0.001, $+$0.034]}
\expandafter\def\csname r@sens:delta6.0:all:H1_hope-H1_hope_nopix\endcsname{$+$0.097}
\expandafter\def\csname c@sens:delta6.0:all:H1_hope-H1_hope_nopix\endcsname{[$+$0.079, $+$0.115]}
\expandafter\def\csname r@sens:delta6.0:all:H1_hope-TA_full\endcsname{$-$0.051}
\expandafter\def\csname c@sens:delta6.0:all:H1_hope-TA_full\endcsname{[$-$0.066, $-$0.037]}
\expandafter\def\csname r@sens:delta6.0:all:H1_hope_nopix-nopix_T1\endcsname{$+$0.048}
\expandafter\def\csname c@sens:delta6.0:all:H1_hope_nopix-nopix_T1\endcsname{[$+$0.032, $+$0.063]}
\expandafter\def\csname r@sens:delta6.0:all:H1_hope_nopix-nopix_noRt\endcsname{$+$0.023}
\expandafter\def\csname c@sens:delta6.0:all:H1_hope_nopix-nopix_noRt\endcsname{[$+$0.007, $+$0.039]}
\expandafter\def\csname r@sens:delta6.0:all:TA_full-GA_artic\endcsname{$+$0.224}
\expandafter\def\csname c@sens:delta6.0:all:TA_full-GA_artic\endcsname{[$+$0.203, $+$0.244]}
\expandafter\def\csname r@sens:delta6.0:all:TA_full-GC_cam\endcsname{$+$0.211}
\expandafter\def\csname c@sens:delta6.0:all:TA_full-GC_cam\endcsname{[$+$0.188, $+$0.232]}
\expandafter\def\csname r@sens:delta6.0:all:TA_full-TA_nopix\endcsname{$+$0.197}
\expandafter\def\csname c@sens:delta6.0:all:TA_full-TA_nopix\endcsname{[$+$0.178, $+$0.215]}
\expandafter\def\csname r@sens:delta6.0:all:TA_nopix-GC_cam\endcsname{$+$0.014}
\expandafter\def\csname c@sens:delta6.0:all:TA_nopix-GC_cam\endcsname{[$-$0.008, $+$0.034]}
\expandafter\def\csname r@sens:delta6.0:all:V_vis-GA_artic\endcsname{$+$0.074}
\expandafter\def\csname c@sens:delta6.0:all:V_vis-GA_artic\endcsname{[$+$0.051, $+$0.096]}
\expandafter\def\csname r@sens:delta6.0:all:V_vis-GA_artic:n\endcsname{118}
\expandafter\def\csname r@sens:delta6.0:all:V_vis-GC_cam\endcsname{$+$0.061}
\expandafter\def\csname c@sens:delta6.0:all:V_vis-GC_cam\endcsname{[$+$0.039, $+$0.082]}
\expandafter\def\csname r@sens:eps0.20:all:GA_time-GA_artic\endcsname{$+$0.020}
\expandafter\def\csname c@sens:eps0.20:all:GA_time-GA_artic\endcsname{[$+$0.008, $+$0.032]}
\expandafter\def\csname r@sens:eps0.20:all:H1_hope-H1_hope_nopix\endcsname{$+$0.082}
\expandafter\def\csname c@sens:eps0.20:all:H1_hope-H1_hope_nopix\endcsname{[$+$0.069, $+$0.095]}
\expandafter\def\csname r@sens:eps0.20:all:H1_hope-TA_full\endcsname{$-$0.038}
\expandafter\def\csname c@sens:eps0.20:all:H1_hope-TA_full\endcsname{[$-$0.049, $-$0.027]}
\expandafter\def\csname r@sens:eps0.20:all:H1_hope_nopix-nopix_T1\endcsname{$+$0.042}
\expandafter\def\csname c@sens:eps0.20:all:H1_hope_nopix-nopix_T1\endcsname{[$+$0.032, $+$0.053]}
\expandafter\def\csname r@sens:eps0.20:all:H1_hope_nopix-nopix_noRt\endcsname{$+$0.024}
\expandafter\def\csname c@sens:eps0.20:all:H1_hope_nopix-nopix_noRt\endcsname{[$+$0.013, $+$0.035]}
\expandafter\def\csname r@sens:eps0.20:all:TA_full-GA_artic\endcsname{$+$0.191}
\expandafter\def\csname c@sens:eps0.20:all:TA_full-GA_artic\endcsname{[$+$0.176, $+$0.206]}
\expandafter\def\csname r@sens:eps0.20:all:TA_full-GC_cam\endcsname{$+$0.175}
\expandafter\def\csname c@sens:eps0.20:all:TA_full-GC_cam\endcsname{[$+$0.160, $+$0.190]}
\expandafter\def\csname r@sens:eps0.20:all:TA_full-TA_nopix\endcsname{$+$0.169}
\expandafter\def\csname c@sens:eps0.20:all:TA_full-TA_nopix\endcsname{[$+$0.155, $+$0.183]}
\expandafter\def\csname r@sens:eps0.20:all:TA_nopix-GC_cam\endcsname{$+$0.006}
\expandafter\def\csname c@sens:eps0.20:all:TA_nopix-GC_cam\endcsname{[$-$0.009, $+$0.020]}
\expandafter\def\csname r@sens:eps0.20:all:V_vis-GA_artic\endcsname{$+$0.066}
\expandafter\def\csname c@sens:eps0.20:all:V_vis-GA_artic\endcsname{[$+$0.051, $+$0.080]}
\expandafter\def\csname r@sens:eps0.20:all:V_vis-GA_artic:n\endcsname{145}
\expandafter\def\csname r@sens:eps0.20:all:V_vis-GC_cam\endcsname{$+$0.049}
\expandafter\def\csname c@sens:eps0.20:all:V_vis-GC_cam\endcsname{[$+$0.036, $+$0.063]}
\expandafter\def\csname r@sens:matched:all:GA_time-GA_artic\endcsname{$+$0.015}
\expandafter\def\csname c@sens:matched:all:GA_time-GA_artic\endcsname{[$+$0.001, $+$0.029]}
\expandafter\def\csname r@sens:matched:all:H1_hope-H1_hope_nopix\endcsname{$+$0.082}
\expandafter\def\csname c@sens:matched:all:H1_hope-H1_hope_nopix\endcsname{[$+$0.066, $+$0.097]}
\expandafter\def\csname r@sens:matched:all:H1_hope-TA_full\endcsname{$-$0.046}
\expandafter\def\csname c@sens:matched:all:H1_hope-TA_full\endcsname{[$-$0.058, $-$0.033]}
\expandafter\def\csname r@sens:matched:all:H1_hope_nopix-nopix_T1\endcsname{$+$0.042}
\expandafter\def\csname c@sens:matched:all:H1_hope_nopix-nopix_T1\endcsname{[$+$0.029, $+$0.055]}
\expandafter\def\csname r@sens:matched:all:H1_hope_nopix-nopix_noRt\endcsname{$+$0.018}
\expandafter\def\csname c@sens:matched:all:H1_hope_nopix-nopix_noRt\endcsname{[$+$0.005, $+$0.031]}
\expandafter\def\csname r@sens:matched:all:TA_full-GA_artic\endcsname{$+$0.195}
\expandafter\def\csname c@sens:matched:all:TA_full-GA_artic\endcsname{[$+$0.178, $+$0.212]}
\expandafter\def\csname r@sens:matched:all:TA_full-GC_cam\endcsname{$+$0.184}
\expandafter\def\csname c@sens:matched:all:TA_full-GC_cam\endcsname{[$+$0.167, $+$0.201]}
\expandafter\def\csname r@sens:matched:all:TA_full-TA_nopix\endcsname{$+$0.168}
\expandafter\def\csname c@sens:matched:all:TA_full-TA_nopix\endcsname{[$+$0.153, $+$0.184]}
\expandafter\def\csname r@sens:matched:all:TA_nopix-GC_cam\endcsname{$+$0.015}
\expandafter\def\csname c@sens:matched:all:TA_nopix-GC_cam\endcsname{[$-$0.002, $+$0.033]}
\expandafter\def\csname r@sens:matched:all:V_vis-GA_artic\endcsname{$+$0.064}
\expandafter\def\csname c@sens:matched:all:V_vis-GA_artic\endcsname{[$+$0.048, $+$0.081]}
\expandafter\def\csname r@sens:matched:all:V_vis-GA_artic:n\endcsname{128}
\expandafter\def\csname r@sens:matched:all:V_vis-GC_cam\endcsname{$+$0.053}
\expandafter\def\csname c@sens:matched:all:V_vis-GC_cam\endcsname{[$+$0.036, $+$0.070]}
\expandafter\def\csname r@sens:matched:seen:GA_time-GA_artic\endcsname{$+$0.021}
\expandafter\def\csname c@sens:matched:seen:GA_time-GA_artic\endcsname{[$+$0.005, $+$0.036]}
\expandafter\def\csname r@sens:matched:seen:H1_hope-H1_hope_nopix\endcsname{$+$0.083}
\expandafter\def\csname c@sens:matched:seen:H1_hope-H1_hope_nopix\endcsname{[$+$0.063, $+$0.102]}
\expandafter\def\csname r@sens:matched:seen:H1_hope-TA_full\endcsname{$-$0.055}
\expandafter\def\csname c@sens:matched:seen:H1_hope-TA_full\endcsname{[$-$0.069, $-$0.041]}
\expandafter\def\csname r@sens:matched:seen:H1_hope_nopix-nopix_T1\endcsname{$+$0.041}
\expandafter\def\csname c@sens:matched:seen:H1_hope_nopix-nopix_T1\endcsname{[$+$0.026, $+$0.056]}
\expandafter\def\csname r@sens:matched:seen:H1_hope_nopix-nopix_noRt\endcsname{$+$0.027}
\expandafter\def\csname c@sens:matched:seen:H1_hope_nopix-nopix_noRt\endcsname{[$+$0.011, $+$0.042]}
\expandafter\def\csname r@sens:matched:seen:TA_full-GA_artic\endcsname{$+$0.220}
\expandafter\def\csname c@sens:matched:seen:TA_full-GA_artic\endcsname{[$+$0.200, $+$0.239]}
\expandafter\def\csname r@sens:matched:seen:TA_full-GC_cam\endcsname{$+$0.205}
\expandafter\def\csname c@sens:matched:seen:TA_full-GC_cam\endcsname{[$+$0.183, $+$0.225]}
\expandafter\def\csname r@sens:matched:seen:TA_full-TA_nopix\endcsname{$+$0.167}
\expandafter\def\csname c@sens:matched:seen:TA_full-TA_nopix\endcsname{[$+$0.148, $+$0.186]}
\expandafter\def\csname r@sens:matched:seen:TA_nopix-GC_cam\endcsname{$+$0.038}
\expandafter\def\csname c@sens:matched:seen:TA_nopix-GC_cam\endcsname{[$+$0.016, $+$0.059]}
\expandafter\def\csname r@sens:matched:seen:V_vis-GA_artic\endcsname{$+$0.077}
\expandafter\def\csname c@sens:matched:seen:V_vis-GA_artic\endcsname{[$+$0.057, $+$0.096]}
\expandafter\def\csname r@sens:matched:seen:V_vis-GA_artic:n\endcsname{82}
\expandafter\def\csname r@sens:matched:seen:V_vis-GC_cam\endcsname{$+$0.062}
\expandafter\def\csname c@sens:matched:seen:V_vis-GC_cam\endcsname{[$+$0.039, $+$0.084]}
\expandafter\def\csname r@sens:matched:unseen:GA_time-GA_artic\endcsname{$+$0.004}
\expandafter\def\csname c@sens:matched:unseen:GA_time-GA_artic\endcsname{[$-$0.021, $+$0.031]}
\expandafter\def\csname r@sens:matched:unseen:H1_hope-H1_hope_nopix\endcsname{$+$0.080}
\expandafter\def\csname c@sens:matched:unseen:H1_hope-H1_hope_nopix\endcsname{[$+$0.054, $+$0.105]}
\expandafter\def\csname r@sens:matched:unseen:H1_hope-H1_hope_nopix:b\endcsname{\textbf{\boldmath$+$0.080}}
\expandafter\def\csname r@sens:matched:unseen:H1_hope-TA_full\endcsname{$-$0.029}
\expandafter\def\csname c@sens:matched:unseen:H1_hope-TA_full\endcsname{[$-$0.054, $-$0.004]}
\expandafter\def\csname r@sens:matched:unseen:H1_hope_nopix-nopix_T1\endcsname{$+$0.044}
\expandafter\def\csname c@sens:matched:unseen:H1_hope_nopix-nopix_T1\endcsname{[$+$0.020, $+$0.067]}
\expandafter\def\csname r@sens:matched:unseen:H1_hope_nopix-nopix_T1:b\endcsname{\textbf{\boldmath$+$0.044}}
\expandafter\def\csname r@sens:matched:unseen:H1_hope_nopix-nopix_noRt\endcsname{$+$0.002}
\expandafter\def\csname c@sens:matched:unseen:H1_hope_nopix-nopix_noRt\endcsname{[$-$0.023, $+$0.025]}
\expandafter\def\csname r@sens:matched:unseen:H1_hope_nopix-nopix_noRt:b\endcsname{$+$0.002}
\expandafter\def\csname r@sens:matched:unseen:TA_full-GA_artic\endcsname{$+$0.151}
\expandafter\def\csname c@sens:matched:unseen:TA_full-GA_artic\endcsname{[$+$0.120, $+$0.180]}
\expandafter\def\csname r@sens:matched:unseen:TA_full-GA_artic:b\endcsname{\textbf{\boldmath$+$0.151}}
\expandafter\def\csname r@sens:matched:unseen:TA_full-GC_cam\endcsname{$+$0.146}
\expandafter\def\csname c@sens:matched:unseen:TA_full-GC_cam\endcsname{[$+$0.120, $+$0.173]}
\expandafter\def\csname r@sens:matched:unseen:TA_full-GC_cam:b\endcsname{\textbf{\boldmath$+$0.146}}
\expandafter\def\csname r@sens:matched:unseen:TA_full-TA_nopix\endcsname{$+$0.171}
\expandafter\def\csname c@sens:matched:unseen:TA_full-TA_nopix\endcsname{[$+$0.143, $+$0.196]}
\expandafter\def\csname r@sens:matched:unseen:TA_full-TA_nopix:b\endcsname{\textbf{\boldmath$+$0.171}}
\expandafter\def\csname r@sens:matched:unseen:TA_nopix-GC_cam\endcsname{$-$0.024}
\expandafter\def\csname c@sens:matched:unseen:TA_nopix-GC_cam\endcsname{[$-$0.050, $+$0.001]}
\expandafter\def\csname r@sens:matched:unseen:V_vis-GA_artic\endcsname{$+$0.043}
\expandafter\def\csname c@sens:matched:unseen:V_vis-GA_artic\endcsname{[$+$0.013, $+$0.072]}
\expandafter\def\csname r@sens:matched:unseen:V_vis-GA_artic:b\endcsname{\textbf{\boldmath$+$0.043}}
\expandafter\def\csname r@sens:matched:unseen:V_vis-GA_artic:n\endcsname{46}
\expandafter\def\csname r@sens:matched:unseen:V_vis-GC_cam\endcsname{$+$0.038}
\expandafter\def\csname c@sens:matched:unseen:V_vis-GC_cam\endcsname{[$+$0.015, $+$0.060]}
\expandafter\def\csname r@sens:matched:unseen:V_vis-GC_cam:b\endcsname{\textbf{\boldmath$+$0.038}}
\expandafter\def\csname r@sens:matched_mesh:all:GA_time-GA_artic\endcsname{$+$0.021}
\expandafter\def\csname c@sens:matched_mesh:all:GA_time-GA_artic\endcsname{[$+$0.009, $+$0.034]}
\expandafter\def\csname r@sens:matched_mesh:all:H1_hope-H1_hope_nopix\endcsname{$+$0.093}
\expandafter\def\csname c@sens:matched_mesh:all:H1_hope-H1_hope_nopix\endcsname{[$+$0.077, $+$0.108]}
\expandafter\def\csname r@sens:matched_mesh:all:H1_hope-TA_full\endcsname{$-$0.037}
\expandafter\def\csname c@sens:matched_mesh:all:H1_hope-TA_full\endcsname{[$-$0.051, $-$0.022]}
\expandafter\def\csname r@sens:matched_mesh:all:H1_hope_nopix-nopix_T1\endcsname{$+$0.048}
\expandafter\def\csname c@sens:matched_mesh:all:H1_hope_nopix-nopix_T1\endcsname{[$+$0.035, $+$0.060]}
\expandafter\def\csname r@sens:matched_mesh:all:H1_hope_nopix-nopix_noRt\endcsname{$+$0.022}
\expandafter\def\csname c@sens:matched_mesh:all:H1_hope_nopix-nopix_noRt\endcsname{[$+$0.007, $+$0.037]}
\expandafter\def\csname r@sens:matched_mesh:all:TA_full-GA_artic\endcsname{$+$0.188}
\expandafter\def\csname c@sens:matched_mesh:all:TA_full-GA_artic\endcsname{[$+$0.167, $+$0.209]}
\expandafter\def\csname r@sens:matched_mesh:all:TA_full-GC_cam\endcsname{$+$0.175}
\expandafter\def\csname c@sens:matched_mesh:all:TA_full-GC_cam\endcsname{[$+$0.156, $+$0.195]}
\expandafter\def\csname r@sens:matched_mesh:all:TA_full-TA_nopix\endcsname{$+$0.165}
\expandafter\def\csname c@sens:matched_mesh:all:TA_full-TA_nopix\endcsname{[$+$0.148, $+$0.181]}
\expandafter\def\csname r@sens:matched_mesh:all:TA_nopix-GC_cam\endcsname{$+$0.011}
\expandafter\def\csname c@sens:matched_mesh:all:TA_nopix-GC_cam\endcsname{[$-$0.006, $+$0.028]}
\expandafter\def\csname r@sens:matched_mesh:all:V_vis-GA_artic\endcsname{$+$0.059}
\expandafter\def\csname c@sens:matched_mesh:all:V_vis-GA_artic\endcsname{[$+$0.040, $+$0.077]}
\expandafter\def\csname r@sens:matched_mesh:all:V_vis-GA_artic:n\endcsname{127}
\expandafter\def\csname r@sens:matched_mesh:all:V_vis-GC_cam\endcsname{$+$0.046}
\expandafter\def\csname c@sens:matched_mesh:all:V_vis-GC_cam\endcsname{[$+$0.028, $+$0.065]}
\expandafter\def\csname r@sens:strict_cam:all:GA_time-GA_artic\endcsname{$+$0.002}
\expandafter\def\csname c@sens:strict_cam:all:GA_time-GA_artic\endcsname{[$-$0.022, $+$0.026]}
\expandafter\def\csname r@sens:strict_cam:all:H1_hope-H1_hope_nopix\endcsname{$+$0.063}
\expandafter\def\csname c@sens:strict_cam:all:H1_hope-H1_hope_nopix\endcsname{[$+$0.033, $+$0.091]}
\expandafter\def\csname r@sens:strict_cam:all:H1_hope-H1_hope_nopix:b\endcsname{\textbf{\boldmath$+$0.063}}
\expandafter\def\csname r@sens:strict_cam:all:H1_hope-TA_full\endcsname{$-$0.051}
\expandafter\def\csname c@sens:strict_cam:all:H1_hope-TA_full\endcsname{[$-$0.079, $-$0.023]}
\expandafter\def\csname r@sens:strict_cam:all:H1_hope_nopix-nopix_T1\endcsname{$+$0.052}
\expandafter\def\csname c@sens:strict_cam:all:H1_hope_nopix-nopix_T1\endcsname{[$+$0.021, $+$0.085]}
\expandafter\def\csname r@sens:strict_cam:all:H1_hope_nopix-nopix_T1:b\endcsname{\textbf{\boldmath$+$0.052}}
\expandafter\def\csname r@sens:strict_cam:all:H1_hope_nopix-nopix_noRt\endcsname{$+$0.026}
\expandafter\def\csname c@sens:strict_cam:all:H1_hope_nopix-nopix_noRt\endcsname{[$+$0.001, $+$0.052]}
\expandafter\def\csname r@sens:strict_cam:all:H1_hope_nopix-nopix_noRt:b\endcsname{\textbf{\boldmath$+$0.026}}
\expandafter\def\csname r@sens:strict_cam:all:TA_full-GA_artic\endcsname{$+$0.181}
\expandafter\def\csname c@sens:strict_cam:all:TA_full-GA_artic\endcsname{[$+$0.141, $+$0.219]}
\expandafter\def\csname r@sens:strict_cam:all:TA_full-GA_artic:b\endcsname{\textbf{\boldmath$+$0.181}}
\expandafter\def\csname r@sens:strict_cam:all:TA_full-GC_cam\endcsname{$+$0.155}
\expandafter\def\csname c@sens:strict_cam:all:TA_full-GC_cam\endcsname{[$+$0.119, $+$0.189]}
\expandafter\def\csname r@sens:strict_cam:all:TA_full-GC_cam:b\endcsname{\textbf{\boldmath$+$0.155}}
\expandafter\def\csname r@sens:strict_cam:all:TA_full-TA_nopix\endcsname{$+$0.174}
\expandafter\def\csname c@sens:strict_cam:all:TA_full-TA_nopix\endcsname{[$+$0.145, $+$0.203]}
\expandafter\def\csname r@sens:strict_cam:all:TA_full-TA_nopix:b\endcsname{\textbf{\boldmath$+$0.174}}
\expandafter\def\csname r@sens:strict_cam:all:TA_nopix-GC_cam\endcsname{$-$0.019}
\expandafter\def\csname c@sens:strict_cam:all:TA_nopix-GC_cam\endcsname{[$-$0.048, $+$0.010]}
\expandafter\def\csname r@sens:strict_cam:all:V_vis-GA_artic\endcsname{$+$0.045}
\expandafter\def\csname c@sens:strict_cam:all:V_vis-GA_artic\endcsname{[$+$0.017, $+$0.072]}
\expandafter\def\csname r@sens:strict_cam:all:V_vis-GA_artic:b\endcsname{\textbf{\boldmath$+$0.045}}
\expandafter\def\csname r@sens:strict_cam:all:V_vis-GA_artic:n\endcsname{50}
\expandafter\def\csname r@sens:strict_cam:all:V_vis-GC_cam\endcsname{$+$0.019}
\expandafter\def\csname c@sens:strict_cam:all:V_vis-GC_cam\endcsname{[$-$0.009, $+$0.047]}
\expandafter\def\csname r@sens:strict_cam:all:V_vis-GC_cam:b\endcsname{$+$0.019}
\expandafter\def\csname r@sens_eps0.10:GA_artic\endcsname{0.521}
\expandafter\def\csname c@sens_eps0.10:GA_artic\endcsname{[0.497, 0.543]}
\expandafter\def\csname r@sens_eps0.10:GC_cam\endcsname{0.566}
\expandafter\def\csname c@sens_eps0.10:GC_cam\endcsname{[0.536, 0.595]}
\expandafter\def\csname r@sens_eps0.10:H1_hope\endcsname{0.680}
\expandafter\def\csname c@sens_eps0.10:H1_hope\endcsname{[0.648, 0.711]}
\expandafter\def\csname r@sens_eps0.10:H1_hope_nopix\endcsname{0.623}
\expandafter\def\csname c@sens_eps0.10:H1_hope_nopix\endcsname{[0.600, 0.646]}
\expandafter\def\csname r@sens_eps0.10:TA_full\endcsname{0.725}
\expandafter\def\csname c@sens_eps0.10:TA_full\endcsname{[0.696, 0.753]}
\expandafter\def\csname r@sens_eps0.10:TA_nopix\endcsname{0.562}
\expandafter\def\csname c@sens_eps0.10:TA_nopix\endcsname{[0.535, 0.589]}
\expandafter\def\csname r@sens_eps0.10:V_vis\endcsname{0.592}
\expandafter\def\csname c@sens_eps0.10:V_vis\endcsname{[0.567, 0.615]}
\expandafter\def\csname r@sp:matched:GA_artic\endcsname{0.496}
\expandafter\def\csname c@sp:matched:GA_artic\endcsname{[0.480, 0.513]}
\expandafter\def\csname r@sp:matched:GC_cam\endcsname{0.505}
\expandafter\def\csname c@sp:matched:GC_cam\endcsname{[0.487, 0.523]}
\expandafter\def\csname r@sp:matched:H1_hope\endcsname{0.632}
\expandafter\def\csname c@sp:matched:H1_hope\endcsname{[0.611, 0.653]}
\expandafter\def\csname r@sp:matched:H1_hope-H1_hope_nopix\endcsname{$+$0.057}
\expandafter\def\csname c@sp:matched:H1_hope-H1_hope_nopix\endcsname{[$+$0.035, $+$0.079]}
\expandafter\def\csname r@sp:matched:H1_hope_nopix\endcsname{0.575}
\expandafter\def\csname c@sp:matched:H1_hope_nopix\endcsname{[0.550, 0.599]}
\expandafter\def\csname r@sp:matched:H1_hope_nopix-nopix_T1\endcsname{$+$0.011}
\expandafter\def\csname c@sp:matched:H1_hope_nopix-nopix_T1\endcsname{[$-$0.009, $+$0.031]}
\expandafter\def\csname r@sp:matched:H1_hope_nopix-nopix_noRt\endcsname{$+$0.039}
\expandafter\def\csname c@sp:matched:H1_hope_nopix-nopix_noRt\endcsname{[$+$0.014, $+$0.066]}
\expandafter\def\csname r@sp:matched:VG_vis_geo\endcsname{0.539}
\expandafter\def\csname c@sp:matched:VG_vis_geo\endcsname{[0.520, 0.557]}
\expandafter\def\csname r@sp:matched:V_vis\endcsname{0.538}
\expandafter\def\csname c@sp:matched:V_vis\endcsname{[0.520, 0.556]}
\expandafter\def\csname r@sp:matched:V_vis-GA_artic\endcsname{$+$0.042}
\expandafter\def\csname c@sp:matched:V_vis-GA_artic\endcsname{[$+$0.019, $+$0.063]}
\expandafter\def\csname r@sp:matched:V_vis-GC_cam\endcsname{$+$0.033}
\expandafter\def\csname c@sp:matched:V_vis-GC_cam\endcsname{[$+$0.007, $+$0.059]}
\expandafter\def\csname r@sp:matched:n_pairs\endcsname{48{,}372}
\expandafter\def\csname r@sp:matched:nopix_T1\endcsname{0.564}
\expandafter\def\csname c@sp:matched:nopix_T1\endcsname{[0.543, 0.584]}
\expandafter\def\csname r@sp:matched:nopix_T1_noRt\endcsname{0.523}
\expandafter\def\csname c@sp:matched:nopix_T1_noRt\endcsname{[0.504, 0.542]}
\expandafter\def\csname r@sp:matched:nopix_noRt\endcsname{0.536}
\expandafter\def\csname c@sp:matched:nopix_noRt\endcsname{[0.509, 0.561]}
\expandafter\def\csname r@sp:matched_forcebal:GA_artic\endcsname{0.508}
\expandafter\def\csname c@sp:matched_forcebal:GA_artic\endcsname{[0.475, 0.539]}
\expandafter\def\csname r@sp:matched_forcebal:GC_cam\endcsname{0.509}
\expandafter\def\csname c@sp:matched_forcebal:GC_cam\endcsname{[0.472, 0.547]}
\expandafter\def\csname r@sp:matched_forcebal:H1_hope\endcsname{0.632}
\expandafter\def\csname c@sp:matched_forcebal:H1_hope\endcsname{[0.591, 0.670]}
\expandafter\def\csname r@sp:matched_forcebal:H1_hope-H1_hope_nopix\endcsname{$+$0.053}
\expandafter\def\csname c@sp:matched_forcebal:H1_hope-H1_hope_nopix\endcsname{[$+$0.022, $+$0.084]}
\expandafter\def\csname r@sp:matched_forcebal:H1_hope_nopix\endcsname{0.578}
\expandafter\def\csname c@sp:matched_forcebal:H1_hope_nopix\endcsname{[0.550, 0.607]}
\expandafter\def\csname r@sp:matched_forcebal:H1_hope_nopix-nopix_T1\endcsname{$+$0.007}
\expandafter\def\csname c@sp:matched_forcebal:H1_hope_nopix-nopix_T1\endcsname{[$-$0.021, $+$0.036]}
\expandafter\def\csname r@sp:matched_forcebal:H1_hope_nopix-nopix_noRt\endcsname{$+$0.009}
\expandafter\def\csname c@sp:matched_forcebal:H1_hope_nopix-nopix_noRt\endcsname{[$-$0.027, $+$0.045]}
\expandafter\def\csname r@sp:matched_forcebal:VG_vis_geo\endcsname{0.521}
\expandafter\def\csname c@sp:matched_forcebal:VG_vis_geo\endcsname{[0.497, 0.544]}
\expandafter\def\csname r@sp:matched_forcebal:V_vis\endcsname{0.533}
\expandafter\def\csname c@sp:matched_forcebal:V_vis\endcsname{[0.498, 0.568]}
\expandafter\def\csname r@sp:matched_forcebal:V_vis-GA_artic\endcsname{$+$0.025}
\expandafter\def\csname c@sp:matched_forcebal:V_vis-GA_artic\endcsname{[$-$0.030, $+$0.081]}
\expandafter\def\csname r@sp:matched_forcebal:V_vis-GC_cam\endcsname{$+$0.024}
\expandafter\def\csname c@sp:matched_forcebal:V_vis-GC_cam\endcsname{[$-$0.029, $+$0.076]}
\expandafter\def\csname r@sp:matched_forcebal:nopix_T1\endcsname{0.572}
\expandafter\def\csname c@sp:matched_forcebal:nopix_T1\endcsname{[0.531, 0.610]}
\expandafter\def\csname r@sp:matched_forcebal:nopix_T1_noRt\endcsname{0.547}
\expandafter\def\csname c@sp:matched_forcebal:nopix_T1_noRt\endcsname{[0.513, 0.579]}
\expandafter\def\csname r@sp:matched_forcebal:nopix_noRt\endcsname{0.569}
\expandafter\def\csname c@sp:matched_forcebal:nopix_noRt\endcsname{[0.528, 0.609]}
\expandafter\def\csname r@sp:max_tie_pct\endcsname{0.01}
\expandafter\def\csname r@sp:positive_control:GA_artic\endcsname{0.563}
\expandafter\def\csname c@sp:positive_control:GA_artic\endcsname{[0.545, 0.581]}
\expandafter\def\csname r@sp:positive_control:GC_cam\endcsname{0.539}
\expandafter\def\csname c@sp:positive_control:GC_cam\endcsname{[0.520, 0.558]}
\expandafter\def\csname r@sp:positive_control:H1_hope\endcsname{0.699}
\expandafter\def\csname c@sp:positive_control:H1_hope\endcsname{[0.680, 0.717]}
\expandafter\def\csname r@sp:positive_control:H1_hope-H1_hope_nopix\endcsname{$+$0.071}
\expandafter\def\csname c@sp:positive_control:H1_hope-H1_hope_nopix\endcsname{[$+$0.049, $+$0.093]}
\expandafter\def\csname r@sp:positive_control:H1_hope_nopix\endcsname{0.627}
\expandafter\def\csname c@sp:positive_control:H1_hope_nopix\endcsname{[0.607, 0.648]}
\expandafter\def\csname r@sp:positive_control:H1_hope_nopix-nopix_T1\endcsname{$+$0.026}
\expandafter\def\csname c@sp:positive_control:H1_hope_nopix-nopix_T1\endcsname{[$+$0.012, $+$0.039]}
\expandafter\def\csname r@sp:positive_control:H1_hope_nopix-nopix_noRt\endcsname{$+$0.044}
\expandafter\def\csname c@sp:positive_control:H1_hope_nopix-nopix_noRt\endcsname{[$+$0.028, $+$0.060]}
\expandafter\def\csname r@sp:positive_control:VG_vis_geo\endcsname{0.553}
\expandafter\def\csname c@sp:positive_control:VG_vis_geo\endcsname{[0.533, 0.572]}
\expandafter\def\csname r@sp:positive_control:V_vis\endcsname{0.561}
\expandafter\def\csname c@sp:positive_control:V_vis\endcsname{[0.541, 0.580]}
\expandafter\def\csname r@sp:positive_control:V_vis-GA_artic\endcsname{$-$0.002}
\expandafter\def\csname c@sp:positive_control:V_vis-GA_artic\endcsname{[$-$0.024, $+$0.018]}
\expandafter\def\csname r@sp:positive_control:V_vis-GC_cam\endcsname{$+$0.022}
\expandafter\def\csname c@sp:positive_control:V_vis-GC_cam\endcsname{[$-$0.002, $+$0.042]}
\expandafter\def\csname r@sp:positive_control:nopix_T1\endcsname{0.602}
\expandafter\def\csname c@sp:positive_control:nopix_T1\endcsname{[0.583, 0.620]}
\expandafter\def\csname r@sp:positive_control:nopix_T1_noRt\endcsname{0.561}
\expandafter\def\csname c@sp:positive_control:nopix_T1_noRt\endcsname{[0.540, 0.582]}
\expandafter\def\csname r@sp:positive_control:nopix_noRt\endcsname{0.584}
\expandafter\def\csname c@sp:positive_control:nopix_noRt\endcsname{[0.561, 0.606]}
\expandafter\def\csname r@sppe:matched:H1_hope-H1_hope_nopix\endcsname{$+$0.059}
\expandafter\def\csname c@sppe:matched:H1_hope-H1_hope_nopix\endcsname{[$+$0.037, $+$0.080]}
\expandafter\def\csname r@sppe:matched_forcebal:H1_hope-H1_hope_nopix\endcsname{$+$0.059}
\expandafter\def\csname c@sppe:matched_forcebal:H1_hope-H1_hope_nopix\endcsname{[$+$0.026, $+$0.092]}
\expandafter\def\csname r@sppe:positive_control:H1_hope-H1_hope_nopix\endcsname{$+$0.061}
\expandafter\def\csname c@sppe:positive_control:H1_hope-H1_hope_nopix\endcsname{[$+$0.041, $+$0.080]}
\expandafter\def\csname r@spta:matched:H1_hope-TA_full\endcsname{$-$0.073}
\expandafter\def\csname c@spta:matched:H1_hope-TA_full\endcsname{[$-$0.098, $-$0.048]}
\expandafter\def\csname r@spta:matched:TA_full\endcsname{0.705}
\expandafter\def\csname c@spta:matched:TA_full\endcsname{[0.683, 0.726]}
\expandafter\def\csname r@spta:matched:TA_full-TA_nopix\endcsname{$+$0.151}
\expandafter\def\csname c@spta:matched:TA_full-TA_nopix\endcsname{[$+$0.127, $+$0.175]}
\expandafter\def\csname r@spta:matched:TA_nopix\endcsname{0.554}
\expandafter\def\csname c@spta:matched:TA_nopix\endcsname{[0.535, 0.573]}
\expandafter\def\csname r@spta:matched_forcebal:H1_hope-TA_full\endcsname{$-$0.078}
\expandafter\def\csname c@spta:matched_forcebal:H1_hope-TA_full\endcsname{[$-$0.119, $-$0.038]}
\expandafter\def\csname r@spta:matched_forcebal:TA_full\endcsname{0.710}
\expandafter\def\csname c@spta:matched_forcebal:TA_full\endcsname{[0.679, 0.740]}
\expandafter\def\csname r@spta:matched_forcebal:TA_full-TA_nopix\endcsname{$+$0.134}
\expandafter\def\csname c@spta:matched_forcebal:TA_full-TA_nopix\endcsname{[$+$0.092, $+$0.173]}
\expandafter\def\csname r@spta:matched_forcebal:TA_nopix\endcsname{0.576}
\expandafter\def\csname c@spta:matched_forcebal:TA_nopix\endcsname{[0.549, 0.604]}
\expandafter\def\csname r@tam:handarm_pct\endcsname{10}
\expandafter\def\csname r@tam:matched:delta[TA_full]/background-clean\endcsname{$-$0.003}
\expandafter\def\csname c@tam:matched:delta[TA_full]/background-clean\endcsname{[$-$0.006, 0.000]}
\expandafter\def\csname r@tam:matched:delta[TA_full]/contact-clean\endcsname{$-$0.047}
\expandafter\def\csname c@tam:matched:delta[TA_full]/contact-clean\endcsname{[$-$0.054, $-$0.040]}
\expandafter\def\csname r@tam:matched:delta[TA_full]/dorsal-clean\endcsname{$-$0.039}
\expandafter\def\csname c@tam:matched:delta[TA_full]/dorsal-clean\endcsname{[$-$0.046, $-$0.032]}
\expandafter\def\csname r@tam:matched:delta[TA_full]/handarm-clean\endcsname{$-$0.106}
\expandafter\def\csname c@tam:matched:delta[TA_full]/handarm-clean\endcsname{[$-$0.118, $-$0.094]}
\expandafter\def\csname r@tam:matched:delta[TA_full]/handarm-nearhand\endcsname{$-$0.074}
\expandafter\def\csname c@tam:matched:delta[TA_full]/handarm-nearhand\endcsname{[$-$0.089, $-$0.059]}
\expandafter\def\csname r@tam:matched:delta[TA_full]/nearhand-clean\endcsname{$-$0.032}
\expandafter\def\csname c@tam:matched:delta[TA_full]/nearhand-clean\endcsname{[$-$0.040, $-$0.023]}
\expandafter\def\csname r@tam:matched:gain[TA_full-TA_nopix]/clean\endcsname{$+$0.168}
\expandafter\def\csname c@tam:matched:gain[TA_full-TA_nopix]/clean\endcsname{[$+$0.153, $+$0.184]}
\expandafter\def\csname r@tam:matched:gain[TA_full-TA_nopix]/handarm\endcsname{$+$0.063}
\expandafter\def\csname c@tam:matched:gain[TA_full-TA_nopix]/handarm\endcsname{[$+$0.047, $+$0.078]}
\expandafter\def\csname r@tam:matched:share/handarm\endcsname{63}
\expandafter\def\csname r@tam:matched:share/nearhand\endcsname{19}
\expandafter\def\csname r@tam:matched_mesh:delta[TA_full]/background-clean\endcsname{$+$0.001}
\expandafter\def\csname c@tam:matched_mesh:delta[TA_full]/background-clean\endcsname{[$-$0.001, $+$0.004]}
\expandafter\def\csname r@tam:matched_mesh:delta[TA_full]/contact-clean\endcsname{$-$0.044}
\expandafter\def\csname c@tam:matched_mesh:delta[TA_full]/contact-clean\endcsname{[$-$0.053, $-$0.036]}
\expandafter\def\csname r@tam:matched_mesh:delta[TA_full]/dorsal-clean\endcsname{$-$0.035}
\expandafter\def\csname c@tam:matched_mesh:delta[TA_full]/dorsal-clean\endcsname{[$-$0.043, $-$0.028]}
\expandafter\def\csname r@tam:matched_mesh:delta[TA_full]/handarm-clean\endcsname{$-$0.100}
\expandafter\def\csname c@tam:matched_mesh:delta[TA_full]/handarm-clean\endcsname{[$-$0.114, $-$0.086]}
\expandafter\def\csname r@tam:matched_mesh:delta[TA_full]/handarm-nearhand\endcsname{$-$0.066}
\expandafter\def\csname c@tam:matched_mesh:delta[TA_full]/handarm-nearhand\endcsname{[$-$0.080, $-$0.052]}
\expandafter\def\csname r@tam:matched_mesh:delta[TA_full]/nearhand-clean\endcsname{$-$0.034}
\expandafter\def\csname c@tam:matched_mesh:delta[TA_full]/nearhand-clean\endcsname{[$-$0.042, $-$0.026]}
\expandafter\def\csname r@tam:matched_mesh:gain[TA_full-TA_nopix]/clean\endcsname{$+$0.165}
\expandafter\def\csname c@tam:matched_mesh:gain[TA_full-TA_nopix]/clean\endcsname{[$+$0.148, $+$0.181]}
\expandafter\def\csname r@tam:matched_mesh:gain[TA_full-TA_nopix]/handarm\endcsname{$+$0.065}
\expandafter\def\csname c@tam:matched_mesh:gain[TA_full-TA_nopix]/handarm\endcsname{[$+$0.048, $+$0.082]}
\expandafter\def\csname r@tap:area_pct/forearm\endcsname{4.1}
\expandafter\def\csname r@tap:area_pct/handarm\endcsname{10}
\expandafter\def\csname r@tap:area_pct/hands\endcsname{6.0}
\expandafter\def\csname r@tap:matched:delta/forearm-clean\endcsname{$-$0.016}
\expandafter\def\csname c@tap:matched:delta/forearm-clean\endcsname{[$-$0.022, $-$0.010]}
\expandafter\def\csname r@tap:matched:delta/frozen_pix-clean\endcsname{$-$0.067}
\expandafter\def\csname c@tap:matched:delta/frozen_pix-clean\endcsname{[$-$0.076, $-$0.058]}
\expandafter\def\csname r@tap:matched:delta/frozen_pix-shuffled_pix\endcsname{$-$0.036}
\expandafter\def\csname c@tap:matched:delta/frozen_pix-shuffled_pix\endcsname{[$-$0.043, $-$0.029]}
\expandafter\def\csname r@tap:matched:delta/frozen_pose-clean\endcsname{0.000}
\expandafter\def\csname c@tap:matched:delta/frozen_pose-clean\endcsname{[$-$0.001, $+$0.001]}
\expandafter\def\csname r@tap:matched:delta/handarm-clean\endcsname{$-$0.106}
\expandafter\def\csname c@tap:matched:delta/handarm-clean\endcsname{[$-$0.118, $-$0.094]}
\expandafter\def\csname r@tap:matched:delta/hands-clean\endcsname{$-$0.087}
\expandafter\def\csname c@tap:matched:delta/hands-clean\endcsname{[$-$0.098, $-$0.076]}
\expandafter\def\csname r@tap:matched:delta/hands-forearm\endcsname{$-$0.071}
\expandafter\def\csname c@tap:matched:delta/hands-forearm\endcsname{[$-$0.083, $-$0.060]}
\expandafter\def\csname r@tap:matched:delta/keep_handarm-clean\endcsname{$-$0.129}
\expandafter\def\csname c@tap:matched:delta/keep_handarm-clean\endcsname{[$-$0.144, $-$0.114]}
\expandafter\def\csname r@tap:matched:delta/keep_handarm-handarm\endcsname{$-$0.023}
\expandafter\def\csname c@tap:matched:delta/keep_handarm-handarm\endcsname{[$-$0.040, $-$0.006]}
\expandafter\def\csname r@tap:matched:delta/keep_hands-clean\endcsname{$-$0.124}
\expandafter\def\csname c@tap:matched:delta/keep_hands-clean\endcsname{[$-$0.139, $-$0.109]}
\expandafter\def\csname r@tap:matched:delta/shuffled_pix-clean\endcsname{$-$0.031}
\expandafter\def\csname c@tap:matched:delta/shuffled_pix-clean\endcsname{[$-$0.039, $-$0.023]}
\expandafter\def\csname r@tap:matched:gain[TA_full-TA_nopix]/clean\endcsname{$+$0.168}
\expandafter\def\csname c@tap:matched:gain[TA_full-TA_nopix]/clean\endcsname{[$+$0.153, $+$0.184]}
\expandafter\def\csname r@tap:matched:gain[TA_full-TA_nopix]/forearm\endcsname{$+$0.152}
\expandafter\def\csname c@tap:matched:gain[TA_full-TA_nopix]/forearm\endcsname{[$+$0.137, $+$0.168]}
\expandafter\def\csname r@tap:matched:gain[TA_full-TA_nopix]/frozen_pix\endcsname{$+$0.102}
\expandafter\def\csname c@tap:matched:gain[TA_full-TA_nopix]/frozen_pix\endcsname{[$+$0.086, $+$0.118]}
\expandafter\def\csname r@tap:matched:gain[TA_full-TA_nopix]/frozen_pose\endcsname{$+$0.168}
\expandafter\def\csname c@tap:matched:gain[TA_full-TA_nopix]/frozen_pose\endcsname{[$+$0.153, $+$0.184]}
\expandafter\def\csname r@tap:matched:gain[TA_full-TA_nopix]/handarm\endcsname{$+$0.063}
\expandafter\def\csname c@tap:matched:gain[TA_full-TA_nopix]/handarm\endcsname{[$+$0.047, $+$0.078]}
\expandafter\def\csname r@tap:matched:gain[TA_full-TA_nopix]/hands\endcsname{$+$0.082}
\expandafter\def\csname c@tap:matched:gain[TA_full-TA_nopix]/hands\endcsname{[$+$0.066, $+$0.097]}
\expandafter\def\csname r@tap:matched:gain[TA_full-TA_nopix]/keep_handarm\endcsname{$+$0.040}
\expandafter\def\csname c@tap:matched:gain[TA_full-TA_nopix]/keep_handarm\endcsname{[$+$0.023, $+$0.056]}
\expandafter\def\csname r@tap:matched:gain[TA_full-TA_nopix]/keep_hands\endcsname{$+$0.044}
\expandafter\def\csname c@tap:matched:gain[TA_full-TA_nopix]/keep_hands\endcsname{[$+$0.028, $+$0.060]}
\expandafter\def\csname r@tap:matched:gain[TA_full-TA_nopix]/shuffled_pix\endcsname{$+$0.137}
\expandafter\def\csname c@tap:matched:gain[TA_full-TA_nopix]/shuffled_pix\endcsname{[$+$0.121, $+$0.153]}
\expandafter\def\csname r@tap:matched_mesh:delta/frozen_pix-clean\endcsname{$-$0.073}
\expandafter\def\csname c@tap:matched_mesh:delta/frozen_pix-clean\endcsname{[$-$0.082, $-$0.063]}
\expandafter\def\csname r@tap:matched_mesh:delta/frozen_pose-clean\endcsname{0.000}
\expandafter\def\csname c@tap:matched_mesh:delta/frozen_pose-clean\endcsname{[$-$0.001, 0.000]}
\expandafter\def\csname r@tap:matched_mesh:delta/hands-clean\endcsname{$-$0.085}
\expandafter\def\csname c@tap:matched_mesh:delta/hands-clean\endcsname{[$-$0.098, $-$0.072]}
\expandafter\def\csname r@tap:matched_mesh:delta/keep_handarm-clean\endcsname{$-$0.131}
\expandafter\def\csname c@tap:matched_mesh:delta/keep_handarm-clean\endcsname{[$-$0.147, $-$0.116]}
\expandafter\def\csname r@tm:GA_artic:tot_r\endcsname{0.367}
\expandafter\def\csname r@tm:GA_artic:viou_pooled\endcsname{0.289}
\expandafter\def\csname r@tm:GC_cam:tot_r\endcsname{0.371}
\expandafter\def\csname r@tm:GC_cam:viou_pooled\endcsname{0.286}
\expandafter\def\csname r@tm:H1_hope:hold_tot_r\endcsname{0.754}
\expandafter\def\csname r@tm:H1_hope:hold_viou_pooled\endcsname{0.366}
\expandafter\def\csname r@tm:H1_hope:tot_r\endcsname{0.687}
\expandafter\def\csname r@tm:H1_hope:viou_pooled\endcsname{0.343}
\expandafter\def\csname r@tm:H1_hope_nopix:hold_tot_r\endcsname{0.588}
\expandafter\def\csname r@tm:H1_hope_nopix:hold_viou_pooled\endcsname{0.310}
\expandafter\def\csname r@tm:H1_hope_nopix:tot_r\endcsname{0.531}
\expandafter\def\csname r@tm:H1_hope_nopix:viou_pooled\endcsname{0.290}
\expandafter\def\csname r@tm:TA_full:tot_r\endcsname{0.785}
\expandafter\def\csname r@tm:TA_full:viou_pooled\endcsname{0.423}
\expandafter\def\csname r@tm:TA_nopix:tot_r\endcsname{0.476}
\expandafter\def\csname r@tm:TA_nopix:viou_pooled\endcsname{0.310}
\expandafter\def\csname r@tm:VG_vis_geo:tot_r\endcsname{0.612}
\expandafter\def\csname r@tm:VG_vis_geo:viou_pooled\endcsname{0.330}
\expandafter\def\csname r@tm:V_vis:tot_r\endcsname{0.635}
\expandafter\def\csname r@tm:V_vis:viou_pooled\endcsname{0.327}
\expandafter\def\csname r@tm:nopix_T1:hold_tot_r\endcsname{0.467}
\expandafter\def\csname r@tm:nopix_T1:hold_viou_pooled\endcsname{0.291}
\expandafter\def\csname r@tm:nopix_T1:tot_r\endcsname{0.410}
\expandafter\def\csname r@tm:nopix_T1:viou_pooled\endcsname{0.272}
\expandafter\def\csname r@tm:nopix_T1_noRt:hold_tot_r\endcsname{0.400}
\expandafter\def\csname r@tm:nopix_T1_noRt:hold_viou_pooled\endcsname{0.282}
\expandafter\def\csname r@tm:nopix_T1_noRt:tot_r\endcsname{0.343}
\expandafter\def\csname r@tm:nopix_T1_noRt:viou_pooled\endcsname{0.263}
\expandafter\def\csname r@tm:nopix_noRt:hold_tot_r\endcsname{0.502}
\expandafter\def\csname r@tm:nopix_noRt:hold_viou_pooled\endcsname{0.297}
\expandafter\def\csname r@tm:nopix_noRt:tot_r\endcsname{0.445}
\expandafter\def\csname r@tm:nopix_noRt:viou_pooled\endcsname{0.278}
\expandafter\def\csname r@xs:holm_max_p\endcsname{0.0070}
\expandafter\def\csname r@xs:matched:H1_hope-nopix_T1\endcsname{$+$0.124}
\expandafter\def\csname c@xs:matched:H1_hope-nopix_T1\endcsname{[$+$0.108, $+$0.139]}
\expandafter\def\csname r@xs:matched:V_vis-nopix_T1\endcsname{$+$0.039}
\expandafter\def\csname c@xs:matched:V_vis-nopix_T1\endcsname{[$+$0.022, $+$0.056]}
\expandafter\def\csname r@xs:seed:H1_hope-H1_hope_nopix\endcsname{$+$0.078 to $+$0.088}
\expandafter\def\csname r@xs:seed:H1_hope_nopix-nopix_T1\endcsname{$+$0.042 to $+$0.043}
\expandafter\def\csname r@xs:seed:V_vis-GA_artic\endcsname{$+$0.058 to $+$0.076}
\expandafter\def\csname r@xs:tau11:matched\endcsname{0.53}
\expandafter\def\csname r@xs:tau11:matched_mesh\endcsname{0.71}
\expandafter\def\csname r@xs:taun11:matched\endcsname{11}
\expandafter\def\csname r@xs:taup11:matched\endcsname{0.026}
\expandafter\def\csname r@xs:taup11:matched_mesh\endcsname{0.002}

\expandafter\def\csname r@tax:matched:TA_full-TA_nopix:episode\endcsname{$+$0.168}
\expandafter\def\csname c@tax:matched:TA_full-TA_nopix:episode\endcsname{[$+$0.153, $+$0.184]}
\expandafter\def\csname r@tax:matched:TA_full-TA_nopix:task\endcsname{$+$0.168}
\expandafter\def\csname c@tax:matched:TA_full-TA_nopix:task\endcsname{[$+$0.150, $+$0.185]}
\expandafter\def\csname r@tax:matched:tasks\endcsname{63}
\expandafter\def\csname r@tax:matched:TA_full-GA_artic:episode\endcsname{$+$0.195}
\expandafter\def\csname c@tax:matched:TA_full-GA_artic:episode\endcsname{[$+$0.178, $+$0.212]}
\expandafter\def\csname r@tax:matched:TA_full-GA_artic:task\endcsname{$+$0.195}
\expandafter\def\csname c@tax:matched:TA_full-GA_artic:task\endcsname{[$+$0.172, $+$0.219]}
\expandafter\def\csname r@tax:matched:tasks\endcsname{63}
\expandafter\def\csname r@tax:matched:tasks\endcsname{63}
\expandafter\def\csname r@tax:matched:TA_nopix-GC_cam:episode\endcsname{$+$0.015}
\expandafter\def\csname c@tax:matched:TA_nopix-GC_cam:episode\endcsname{[$-$0.002, $+$0.033]}
\expandafter\def\csname r@tax:matched:TA_nopix-GC_cam:task\endcsname{$+$0.015}
\expandafter\def\csname c@tax:matched:TA_nopix-GC_cam:task\endcsname{[$-$0.005, $+$0.040]}
\expandafter\def\csname r@tax:matched:tasks\endcsname{63}
\expandafter\def\csname r@tax:matched:TA_full-H1_hope:episode\endcsname{$+$0.046}
\expandafter\def\csname c@tax:matched:TA_full-H1_hope:episode\endcsname{[$+$0.032, $+$0.058]}
\expandafter\def\csname r@tax:matched:TA_full-H1_hope:task\endcsname{$+$0.046}
\expandafter\def\csname c@tax:matched:TA_full-H1_hope:task\endcsname{[$+$0.029, $+$0.061]}
\expandafter\def\csname r@tax:matched:tasks\endcsname{63}
\expandafter\def\csname r@tax:matched:tasks\endcsname{63}
\expandafter\def\csname r@tax:matched:tasks\endcsname{63}
\expandafter\def\csname r@tax:matched:tasks\endcsname{63}
\expandafter\def\csname r@tax:env:Home:TA_full-TA_nopix\endcsname{$+$0.168}
\expandafter\def\csname c@tax:env:Home:TA_full-TA_nopix\endcsname{[$+$0.146, $+$0.190]}
\expandafter\def\csname r@tax:env:Office:TA_full-TA_nopix\endcsname{$+$0.158}
\expandafter\def\csname c@tax:env:Office:TA_full-TA_nopix\endcsname{[$+$0.102, $+$0.209]}
\expandafter\def\csname r@tax:env:Outdoor:TA_full-TA_nopix\endcsname{$+$0.150}
\expandafter\def\csname c@tax:env:Outdoor:TA_full-TA_nopix\endcsname{[$+$0.084, $+$0.209]}
\expandafter\def\csname r@tax:env:Retail:TA_full-TA_nopix\endcsname{$+$0.187}
\expandafter\def\csname c@tax:env:Retail:TA_full-TA_nopix\endcsname{[$+$0.163, $+$0.209]}
\expandafter\def\csname r@tax:env:Workbench:TA_full-TA_nopix\endcsname{$+$0.163}
\expandafter\def\csname c@tax:env:Workbench:TA_full-TA_nopix\endcsname{[$+$0.120, $+$0.210]}
\expandafter\def\csname r@tax:seed:TA_full-TA_nopix\endcsname{$+$0.160 to $+$0.176}
\expandafter\def\csname r@tax:holm_max_p\endcsname{0.0005}
\expandafter\def\csname r@hid:frames_pct\endcsname{4.3}
\expandafter\def\csname r@hid:pairs_pct\endcsname{6.6}
\expandafter\def\csname r@hid:all:GA_artic\endcsname{0.553}
\expandafter\def\csname r@hid:clean:GA_artic\endcsname{0.556}
\expandafter\def\csname r@hid:all:H1_hope\endcsname{0.709}
\expandafter\def\csname r@hid:clean:H1_hope\endcsname{0.710}
\expandafter\def\csname r@hid:all:TA_full\endcsname{0.767}
\expandafter\def\csname r@hid:clean:TA_full\endcsname{0.765}
\expandafter\def\csname r@exc:checked\endcsname{85}
\expandafter\def\csname r@exc:matched:H1_hope-GA_artic\endcsname{$+$0.149}
\expandafter\def\csname c@exc:matched:H1_hope-GA_artic\endcsname{[$+$0.121, $+$0.178]}
\expandafter\def\csname r@exc:matched:H1_hope-GA_artic:b\endcsname{\textbf{\boldmath$+$0.149}}
\expandafter\def\csname r@exc:matched:H1_hope-GC_cam\endcsname{$+$0.138}
\expandafter\def\csname c@exc:matched:H1_hope-GC_cam\endcsname{[$+$0.108, $+$0.167]}
\expandafter\def\csname r@exc:matched:H1_hope-GC_cam:b\endcsname{\textbf{\boldmath$+$0.138}}
\expandafter\def\csname r@exc:matched_mesh:H1_hope-GA_artic\endcsname{$+$0.151}
\expandafter\def\csname c@exc:matched_mesh:H1_hope-GA_artic\endcsname{[$+$0.119, $+$0.183]}
\expandafter\def\csname r@exc:matched_mesh:H1_hope-GA_artic:b\endcsname{\textbf{\boldmath$+$0.151}}
\expandafter\def\csname r@exc:matched_mesh:H1_hope-GC_cam\endcsname{$+$0.138}
\expandafter\def\csname c@exc:matched_mesh:H1_hope-GC_cam\endcsname{[$+$0.107, $+$0.169]}
\expandafter\def\csname r@exc:matched_mesh:H1_hope-GC_cam:b\endcsname{\textbf{\boldmath$+$0.138}}
\expandafter\def\csname r@exc:matched_both:H1_hope-GA_artic\endcsname{$+$0.130}
\expandafter\def\csname c@exc:matched_both:H1_hope-GA_artic\endcsname{[$+$0.075, $+$0.184]}
\expandafter\def\csname r@exc:matched_both:H1_hope-GA_artic:b\endcsname{\textbf{\boldmath$+$0.130}}
\expandafter\def\csname r@exc:matched_both:H1_hope-GC_cam\endcsname{$+$0.101}
\expandafter\def\csname c@exc:matched_both:H1_hope-GC_cam\endcsname{[$+$0.041, $+$0.160]}
\expandafter\def\csname r@exc:matched_both:H1_hope-GC_cam:b\endcsname{\textbf{\boldmath$+$0.101}}
\expandafter\def\csname r@exc:sens_eps0.10:H1_hope-GA_artic\endcsname{$+$0.159}
\expandafter\def\csname c@exc:sens_eps0.10:H1_hope-GA_artic\endcsname{[$+$0.105, $+$0.214]}
\expandafter\def\csname r@exc:sens_eps0.10:H1_hope-GA_artic:b\endcsname{\textbf{\boldmath$+$0.159}}
\expandafter\def\csname r@exc:sens_eps0.10:H1_hope-GC_cam\endcsname{$+$0.114}
\expandafter\def\csname c@exc:sens_eps0.10:H1_hope-GC_cam\endcsname{[$+$0.053, $+$0.175]}
\expandafter\def\csname r@exc:sens_eps0.10:H1_hope-GC_cam:b\endcsname{\textbf{\boldmath$+$0.114}}
\expandafter\def\csname r@exc:sens_eps0.20:H1_hope-GA_artic\endcsname{$+$0.153}
\expandafter\def\csname c@exc:sens_eps0.20:H1_hope-GA_artic\endcsname{[$+$0.127, $+$0.178]}
\expandafter\def\csname r@exc:sens_eps0.20:H1_hope-GC_cam\endcsname{$+$0.137}
\expandafter\def\csname c@exc:sens_eps0.20:H1_hope-GC_cam\endcsname{[$+$0.110, $+$0.163]}
\expandafter\def\csname r@exc:strict_matched:H1_hope-GA_artic\endcsname{$+$0.130}
\expandafter\def\csname c@exc:strict_matched:H1_hope-GA_artic\endcsname{[$+$0.077, $+$0.183]}
\expandafter\def\csname r@exc:strict_matched:H1_hope-GA_artic:b\endcsname{\textbf{\boldmath$+$0.130}}
\expandafter\def\csname r@exc:strict_matched:H1_hope-GC_cam\endcsname{$+$0.104}
\expandafter\def\csname c@exc:strict_matched:H1_hope-GC_cam\endcsname{[$+$0.053, $+$0.154]}
\expandafter\def\csname r@exc:strict_matched:H1_hope-GC_cam:b\endcsname{\textbf{\boldmath$+$0.104}}
\expandafter\def\csname r@exc:sens_delta1.5:H1_hope-GA_artic\endcsname{$+$0.126}
\expandafter\def\csname c@exc:sens_delta1.5:H1_hope-GA_artic\endcsname{[$+$0.101, $+$0.152]}
\expandafter\def\csname r@exc:sens_delta1.5:H1_hope-GC_cam\endcsname{$+$0.117}
\expandafter\def\csname c@exc:sens_delta1.5:H1_hope-GC_cam\endcsname{[$+$0.089, $+$0.144]}
\expandafter\def\csname r@exc:sens_delta6.0:H1_hope-GA_artic\endcsname{$+$0.172}
\expandafter\def\csname c@exc:sens_delta6.0:H1_hope-GA_artic\endcsname{[$+$0.136, $+$0.208]}
\expandafter\def\csname r@exc:sens_delta6.0:H1_hope-GC_cam\endcsname{$+$0.159}
\expandafter\def\csname c@exc:sens_delta6.0:H1_hope-GC_cam\endcsname{[$+$0.122, $+$0.195]}
\expandafter\def\csname r@exc:seen:H1_hope-GA_artic\endcsname{$+$0.165}
\expandafter\def\csname c@exc:seen:H1_hope-GA_artic\endcsname{[$+$0.130, $+$0.199]}
\expandafter\def\csname r@exc:seen:H1_hope-GC_cam\endcsname{$+$0.150}
\expandafter\def\csname c@exc:seen:H1_hope-GC_cam\endcsname{[$+$0.114, $+$0.186]}
\expandafter\def\csname r@exc:unseen:H1_hope-GA_artic\endcsname{$+$0.122}
\expandafter\def\csname c@exc:unseen:H1_hope-GA_artic\endcsname{[$+$0.071, $+$0.171]}
\expandafter\def\csname r@exc:unseen:H1_hope-GA_artic:b\endcsname{\textbf{\boldmath$+$0.122}}
\expandafter\def\csname r@exc:unseen:H1_hope-GC_cam\endcsname{$+$0.117}
\expandafter\def\csname c@exc:unseen:H1_hope-GC_cam\endcsname{[$+$0.066, $+$0.166]}
\expandafter\def\csname r@exc:unseen:H1_hope-GC_cam:b\endcsname{\textbf{\boldmath$+$0.117}}
\expandafter\def\csname r@exc:matched:TA_full-H1_hope_nopix\endcsname{$+$0.127}
\expandafter\def\csname c@exc:matched:TA_full-H1_hope_nopix\endcsname{[$+$0.095, $+$0.159]}
\expandafter\def\csname r@tap:area_pct/keep_handarm\endcsname{90}
\expandafter\def\csname r@tap:area_pct/keep_hands\endcsname{94}
\expandafter\def\csname r@etx:fallback_pct\endcsname{64}
\expandafter\def\csname r@xs:tau11held:matched\endcsname{0.71}
\expandafter\def\csname r@xs:tau11held:matched_mesh\endcsname{0.82}
\expandafter\def\csname r@i1:matched:gain[V_vis-GA_artic]/clean\endcsname{$+$0.061}
\expandafter\def\csname c@i1:matched:gain[V_vis-GA_artic]/clean\endcsname{[$+$0.045, $+$0.077]}
\expandafter\def\csname r@i1:matched:delta[V_vis]/contact-clean\endcsname{$-$0.022}
\expandafter\def\csname c@i1:matched:delta[V_vis]/contact-clean\endcsname{[$-$0.031, $-$0.013]}
\expandafter\def\csname r@i1:matched:delta[V_vis]/dorsal-clean\endcsname{$-$0.024}
\expandafter\def\csname c@i1:matched:delta[V_vis]/dorsal-clean\endcsname{[$-$0.032, $-$0.017]}
\expandafter\def\csname r@i1:matched:delta[V_vis]/background-clean\endcsname{$-$0.005}
\expandafter\def\csname c@i1:matched:delta[V_vis]/background-clean\endcsname{[$-$0.010, $+$0.001]}
\expandafter\def\csname r@i1:matched:delta[V_vis]/crop_bg-clean\endcsname{$-$0.008}
\expandafter\def\csname c@i1:matched:delta[V_vis]/crop_bg-clean\endcsname{[$-$0.013, $-$0.003]}
\expandafter\def\csname r@i1:matched:delta[V_vis]/handarm-clean\endcsname{$-$0.058}
\expandafter\def\csname c@i1:matched:delta[V_vis]/handarm-clean\endcsname{[$-$0.070, $-$0.046]}
\expandafter\def\csname r@i1:matched:gain[V_vis-GA_artic]/handarm\endcsname{$+$0.003}
\expandafter\def\csname c@i1:matched:gain[V_vis-GA_artic]/handarm\endcsname{[$-$0.012, $+$0.018]}
\expandafter\def\csname r@i1:matched:delta[V_vis]/nearhand-clean\endcsname{$-$0.039}
\expandafter\def\csname c@i1:matched:delta[V_vis]/nearhand-clean\endcsname{[$-$0.049, $-$0.030]}
\expandafter\def\csname r@i1:matched:delta[V_vis]/keep_handarm-clean\endcsname{$-$0.109}
\expandafter\def\csname c@i1:matched:delta[V_vis]/keep_handarm-clean\endcsname{[$-$0.125, $-$0.093]}
\expandafter\def\csname r@i1:matched:gain[V_vis-GA_artic]/keep_handarm\endcsname{$-$0.049}
\expandafter\def\csname c@i1:matched:gain[V_vis-GA_artic]/keep_handarm\endcsname{[$-$0.064, $-$0.033]}
\expandafter\def\csname r@i1:matched:delta[V_vis]/handarm-nearhand\endcsname{$-$0.018}
\expandafter\def\csname c@i1:matched:delta[V_vis]/handarm-nearhand\endcsname{[$-$0.030, $-$0.007]}
\expandafter\def\csname r@i1:matched:delta[V_vis]/handarm-contact\endcsname{$-$0.036}
\expandafter\def\csname c@i1:matched:delta[V_vis]/handarm-contact\endcsname{[$-$0.046, $-$0.026]}
\expandafter\def\csname r@i1:matched:gain[H1_hope-H1_hope_nopix]/clean\endcsname{$+$0.082}
\expandafter\def\csname c@i1:matched:gain[H1_hope-H1_hope_nopix]/clean\endcsname{[$+$0.065, $+$0.097]}
\expandafter\def\csname r@i1:matched:delta[H1_hope]/contact-clean\endcsname{$-$0.038}
\expandafter\def\csname c@i1:matched:delta[H1_hope]/contact-clean\endcsname{[$-$0.048, $-$0.029]}
\expandafter\def\csname r@i1:matched:delta[H1_hope]/dorsal-clean\endcsname{$-$0.038}
\expandafter\def\csname c@i1:matched:delta[H1_hope]/dorsal-clean\endcsname{[$-$0.048, $-$0.029]}
\expandafter\def\csname r@i1:matched:delta[H1_hope]/background-clean\endcsname{$-$0.001}
\expandafter\def\csname c@i1:matched:delta[H1_hope]/background-clean\endcsname{[$-$0.004, $+$0.002]}
\expandafter\def\csname r@i1:matched:delta[H1_hope]/crop_bg-clean\endcsname{$-$0.001}
\expandafter\def\csname c@i1:matched:delta[H1_hope]/crop_bg-clean\endcsname{[$-$0.005, $+$0.003]}
\expandafter\def\csname r@i1:matched:delta[H1_hope]/handarm-clean\endcsname{$-$0.072}
\expandafter\def\csname c@i1:matched:delta[H1_hope]/handarm-clean\endcsname{[$-$0.084, $-$0.060]}
\expandafter\def\csname r@i1:matched:gain[H1_hope-H1_hope_nopix]/handarm\endcsname{$+$0.009}
\expandafter\def\csname c@i1:matched:gain[H1_hope-H1_hope_nopix]/handarm\endcsname{[$-$0.007, $+$0.026]}
\expandafter\def\csname r@i1:matched:delta[H1_hope]/nearhand-clean\endcsname{$-$0.009}
\expandafter\def\csname c@i1:matched:delta[H1_hope]/nearhand-clean\endcsname{[$-$0.017, 0.000]}
\expandafter\def\csname r@i1:matched:delta[H1_hope]/keep_handarm-clean\endcsname{$-$0.094}
\expandafter\def\csname c@i1:matched:delta[H1_hope]/keep_handarm-clean\endcsname{[$-$0.111, $-$0.077]}
\expandafter\def\csname r@i1:matched:check[H1_hope]/clean-main\endcsname{0.000}
\expandafter\def\csname c@i1:matched:check[H1_hope]/clean-main\endcsname{[$-$0.002, $+$0.002]}
\expandafter\def\csname r@i1:matched:delta[H1_hope]/keep_handarm-handarm\endcsname{$-$0.022}
\expandafter\def\csname c@i1:matched:delta[H1_hope]/keep_handarm-handarm\endcsname{[$-$0.041, $-$0.003]}
\expandafter\def\csname r@i1:matched:delta[H1_hope]/handarm-nearhand\endcsname{$-$0.064}
\expandafter\def\csname c@i1:matched:delta[H1_hope]/handarm-nearhand\endcsname{[$-$0.076, $-$0.051]}
\expandafter\def\csname r@i1:matched:delta[H1_hope]/handarm-contact\endcsname{$-$0.034}
\expandafter\def\csname c@i1:matched:delta[H1_hope]/handarm-contact\endcsname{[$-$0.043, $-$0.023]}
\expandafter\def\csname r@i1:matched:delta[H1_hope]/own_pix-window\endcsname{$-$0.055}
\expandafter\def\csname c@i1:matched:delta[H1_hope]/own_pix-window\endcsname{[$-$0.063, $-$0.046]}
\expandafter\def\csname r@i1:matched:delta[H1_hope]/mix_pix-window\endcsname{$-$0.046}
\expandafter\def\csname c@i1:matched:delta[H1_hope]/mix_pix-window\endcsname{[$-$0.053, $-$0.038]}
\expandafter\def\csname r@i1:matched:delta[H1_hope]/own_pose-window\endcsname{$-$0.012}
\expandafter\def\csname c@i1:matched:delta[H1_hope]/own_pose-window\endcsname{[$-$0.017, $-$0.007]}
\expandafter\def\csname r@i1:matched:delta[TA_full]/own_pix-window\endcsname{$-$0.067}
\expandafter\def\csname c@i1:matched:delta[TA_full]/own_pix-window\endcsname{[$-$0.075, $-$0.058]}
\expandafter\def\csname r@i1:matched:delta[TA_full]/mix_pix-window\endcsname{$-$0.023}
\expandafter\def\csname c@i1:matched:delta[TA_full]/mix_pix-window\endcsname{[$-$0.029, $-$0.017]}
\expandafter\def\csname r@i1:matched:delta[TA_full]/g6_frozen_pix-window\endcsname{$-$0.066}
\expandafter\def\csname c@i1:matched:delta[TA_full]/g6_frozen_pix-window\endcsname{[$-$0.075, $-$0.057]}
\expandafter\def\csname r@i1:matched_mesh:gain[V_vis-GA_artic]/clean\endcsname{$+$0.060}
\expandafter\def\csname c@i1:matched_mesh:gain[V_vis-GA_artic]/clean\endcsname{[$+$0.041, $+$0.080]}
\expandafter\def\csname r@i1:matched_mesh:delta[V_vis]/contact-clean\endcsname{$-$0.027}
\expandafter\def\csname c@i1:matched_mesh:delta[V_vis]/contact-clean\endcsname{[$-$0.036, $-$0.018]}
\expandafter\def\csname r@i1:matched_mesh:delta[V_vis]/dorsal-clean\endcsname{$-$0.027}
\expandafter\def\csname c@i1:matched_mesh:delta[V_vis]/dorsal-clean\endcsname{[$-$0.035, $-$0.019]}
\expandafter\def\csname r@i1:matched_mesh:delta[V_vis]/background-clean\endcsname{$-$0.006}
\expandafter\def\csname c@i1:matched_mesh:delta[V_vis]/background-clean\endcsname{[$-$0.012, 0.000]}
\expandafter\def\csname r@i1:matched_mesh:delta[V_vis]/crop_bg-clean\endcsname{$-$0.013}
\expandafter\def\csname c@i1:matched_mesh:delta[V_vis]/crop_bg-clean\endcsname{[$-$0.020, $-$0.007]}
\expandafter\def\csname r@i1:matched_mesh:delta[V_vis]/handarm-clean\endcsname{$-$0.061}
\expandafter\def\csname c@i1:matched_mesh:delta[V_vis]/handarm-clean\endcsname{[$-$0.071, $-$0.050]}
\expandafter\def\csname r@i1:matched_mesh:gain[V_vis-GA_artic]/handarm\endcsname{0.000}
\expandafter\def\csname c@i1:matched_mesh:gain[V_vis-GA_artic]/handarm\endcsname{[$-$0.018, $+$0.018]}
\expandafter\def\csname r@i1:matched_mesh:delta[V_vis]/nearhand-clean\endcsname{$-$0.033}
\expandafter\def\csname c@i1:matched_mesh:delta[V_vis]/nearhand-clean\endcsname{[$-$0.045, $-$0.021]}
\expandafter\def\csname r@i1:matched_mesh:delta[V_vis]/keep_handarm-clean\endcsname{$-$0.111}
\expandafter\def\csname c@i1:matched_mesh:delta[V_vis]/keep_handarm-clean\endcsname{[$-$0.130, $-$0.094]}
\expandafter\def\csname r@i1:matched_mesh:delta[V_vis]/handarm-nearhand\endcsname{$-$0.028}
\expandafter\def\csname c@i1:matched_mesh:delta[V_vis]/handarm-nearhand\endcsname{[$-$0.040, $-$0.016]}
\expandafter\def\csname r@i1:matched_mesh:gain[H1_hope-H1_hope_nopix]/clean\endcsname{$+$0.093}
\expandafter\def\csname c@i1:matched_mesh:gain[H1_hope-H1_hope_nopix]/clean\endcsname{[$+$0.077, $+$0.109]}
\expandafter\def\csname r@i1:matched_mesh:delta[H1_hope]/contact-clean\endcsname{$-$0.051}
\expandafter\def\csname c@i1:matched_mesh:delta[H1_hope]/contact-clean\endcsname{[$-$0.062, $-$0.040]}
\expandafter\def\csname r@i1:matched_mesh:delta[H1_hope]/dorsal-clean\endcsname{$-$0.044}
\expandafter\def\csname c@i1:matched_mesh:delta[H1_hope]/dorsal-clean\endcsname{[$-$0.053, $-$0.035]}
\expandafter\def\csname r@i1:matched_mesh:delta[H1_hope]/background-clean\endcsname{$-$0.001}
\expandafter\def\csname c@i1:matched_mesh:delta[H1_hope]/background-clean\endcsname{[$-$0.005, $+$0.002]}
\expandafter\def\csname r@i1:matched_mesh:delta[H1_hope]/crop_bg-clean\endcsname{$-$0.002}
\expandafter\def\csname c@i1:matched_mesh:delta[H1_hope]/crop_bg-clean\endcsname{[$-$0.007, $+$0.004]}
\expandafter\def\csname r@i1:matched_mesh:delta[H1_hope]/handarm-clean\endcsname{$-$0.087}
\expandafter\def\csname c@i1:matched_mesh:delta[H1_hope]/handarm-clean\endcsname{[$-$0.100, $-$0.074]}
\expandafter\def\csname r@i1:matched_mesh:gain[H1_hope-H1_hope_nopix]/handarm\endcsname{$+$0.006}
\expandafter\def\csname c@i1:matched_mesh:gain[H1_hope-H1_hope_nopix]/handarm\endcsname{[$-$0.011, $+$0.023]}
\expandafter\def\csname r@i1:matched_mesh:delta[H1_hope]/nearhand-clean\endcsname{$-$0.019}
\expandafter\def\csname c@i1:matched_mesh:delta[H1_hope]/nearhand-clean\endcsname{[$-$0.029, $-$0.009]}
\expandafter\def\csname r@i1:matched_mesh:delta[H1_hope]/keep_handarm-clean\endcsname{$-$0.107}
\expandafter\def\csname c@i1:matched_mesh:delta[H1_hope]/keep_handarm-clean\endcsname{[$-$0.123, $-$0.091]}
\expandafter\def\csname r@i1:matched_mesh:delta[H1_hope]/handarm-nearhand\endcsname{$-$0.069}
\expandafter\def\csname c@i1:matched_mesh:delta[H1_hope]/handarm-nearhand\endcsname{[$-$0.083, $-$0.053]}
\expandafter\def\csname r@i1:matched_mesh:delta[H1_hope]/own_pix-window\endcsname{$-$0.054}
\expandafter\def\csname c@i1:matched_mesh:delta[H1_hope]/own_pix-window\endcsname{[$-$0.063, $-$0.046]}
\expandafter\def\csname r@i1:matched_mesh:delta[H1_hope]/mix_pix-window\endcsname{$-$0.053}
\expandafter\def\csname c@i1:matched_mesh:delta[H1_hope]/mix_pix-window\endcsname{[$-$0.061, $-$0.046]}
\expandafter\def\csname r@i1:matched_mesh:delta[H1_hope]/own_pose-window\endcsname{$-$0.012}
\expandafter\def\csname c@i1:matched_mesh:delta[H1_hope]/own_pose-window\endcsname{[$-$0.017, $-$0.007]}
\expandafter\def\csname r@i1:matched_mesh:delta[TA_full]/own_pix-window\endcsname{$-$0.065}
\expandafter\def\csname c@i1:matched_mesh:delta[TA_full]/own_pix-window\endcsname{[$-$0.073, $-$0.057]}
\expandafter\def\csname r@i1:matched_mesh:delta[TA_full]/mix_pix-window\endcsname{$-$0.030}
\expandafter\def\csname c@i1:matched_mesh:delta[TA_full]/mix_pix-window\endcsname{[$-$0.037, $-$0.024]}
\expandafter\def\csname r@i1:matched:share[H1_hope]/handarm\endcsname{88}
\expandafter\def\csname r@i1:matched:share[H1_hope]/nearhand\endcsname{11}
\expandafter\def\csname r@i1:matched:share[H1_hope]/own_pix\endcsname{67}
\expandafter\def\csname r@i1:matched:share[TA_full]/own_pix\endcsname{40}
\expandafter\def\csname r@i1:g6_middle_pct\endcsname{12}
\expandafter\def\csname r@i1:episodes_320x240\endcsname{50}
\expandafter\def\csname r@i1:no320_max_change\endcsname{0.002}
\expandafter\def\csname r@i1:crop_share/handarm\endcsname{18}
\expandafter\def\csname r@i1:crop_share/nearhand\endcsname{18}
\expandafter\def\csname r@i1:crop_share/keep_handarm\endcsname{82}
\expandafter\def\csname r@j:moc_ref:n_pairs\endcsname{10{,}713}
\expandafter\def\csname r@j:moc_ref:knn_wil\endcsname{0.550}
\expandafter\def\csname c@j:moc_ref:knn_wil\endcsname{[0.533, 0.568]}
\expandafter\def\csname r@j:moc_ref:knn_moc\endcsname{0.726}
\expandafter\def\csname c@j:moc_ref:knn_moc\endcsname{[0.698, 0.752]}
\expandafter\def\csname r@j:moc_ref:knn_both\endcsname{0.716}
\expandafter\def\csname c@j:moc_ref:knn_both\endcsname{[0.687, 0.742]}
\expandafter\def\csname r@j:moc_ref:GA_artic\endcsname{0.545}
\expandafter\def\csname c@j:moc_ref:GA_artic\endcsname{[0.526, 0.563]}
\expandafter\def\csname r@j:moc_ref:GC_cam\endcsname{0.553}
\expandafter\def\csname c@j:moc_ref:GC_cam\endcsname{[0.534, 0.571]}
\expandafter\def\csname r@j:moc_ref:H1_hope_nopix\endcsname{0.599}
\expandafter\def\csname c@j:moc_ref:H1_hope_nopix\endcsname{[0.575, 0.623]}
\expandafter\def\csname r@j:moc_ref:H1_hope\endcsname{0.691}
\expandafter\def\csname c@j:moc_ref:H1_hope\endcsname{[0.668, 0.714]}
\expandafter\def\csname r@j:moc_ref:V_vis\endcsname{0.627}
\expandafter\def\csname c@j:moc_ref:V_vis\endcsname{[0.607, 0.647]}
\expandafter\def\csname r@j:moc_ref:TA_full\endcsname{0.741}
\expandafter\def\csname c@j:moc_ref:TA_full\endcsname{[0.720, 0.763]}
\expandafter\def\csname r@j:moc_ref:TA_full:n\endcsname{77}
\expandafter\def\csname r@j:moc_ref:TA_nopix\endcsname{0.577}
\expandafter\def\csname c@j:moc_ref:TA_nopix\endcsname{[0.557, 0.597]}
\expandafter\def\csname r@j:moc_ref:V_vis-GA_artic\endcsname{$+$0.082}
\expandafter\def\csname c@j:moc_ref:V_vis-GA_artic\endcsname{[$+$0.059, $+$0.105]}
\expandafter\def\csname r@j:moc_ref:V_vis-GC_cam\endcsname{$+$0.074}
\expandafter\def\csname c@j:moc_ref:V_vis-GC_cam\endcsname{[$+$0.053, $+$0.097]}
\expandafter\def\csname r@j:moc_ref:H1_hope-H1_hope_nopix\endcsname{$+$0.092}
\expandafter\def\csname c@j:moc_ref:H1_hope-H1_hope_nopix\endcsname{[$+$0.072, $+$0.114]}
\expandafter\def\csname r@j:moc_ref:H1_hope-GA_artic\endcsname{$+$0.146}
\expandafter\def\csname c@j:moc_ref:H1_hope-GA_artic\endcsname{[$+$0.122, $+$0.169]}
\expandafter\def\csname r@j:moc_ref:H1_hope-GC_cam\endcsname{$+$0.138}
\expandafter\def\csname c@j:moc_ref:H1_hope-GC_cam\endcsname{[$+$0.114, $+$0.164]}
\expandafter\def\csname r@j:moc_ref:TA_full-TA_nopix\endcsname{$+$0.164}
\expandafter\def\csname c@j:moc_ref:TA_full-TA_nopix\endcsname{[$+$0.142, $+$0.186]}
\expandafter\def\csname r@j:moc_ref:TA_full-GA_artic\endcsname{$+$0.196}
\expandafter\def\csname c@j:moc_ref:TA_full-GA_artic\endcsname{[$+$0.171, $+$0.220]}
\expandafter\def\csname r@j:moc_ref:TA_full-GC_cam\endcsname{$+$0.188}
\expandafter\def\csname c@j:moc_ref:TA_full-GC_cam\endcsname{[$+$0.166, $+$0.212]}
\expandafter\def\csname r@j:moc_ref:H1_hope-TA_full\endcsname{$-$0.050}
\expandafter\def\csname c@j:moc_ref:H1_hope-TA_full\endcsname{[$-$0.067, $-$0.031]}
\expandafter\def\csname r@j:moc_ref:GA_artic-knn_wil\endcsname{$-$0.005}
\expandafter\def\csname c@j:moc_ref:GA_artic-knn_wil\endcsname{[$-$0.026, $+$0.016]}
\expandafter\def\csname r@j:moc_ref:GA_artic-knn_moc\endcsname{$-$0.181}
\expandafter\def\csname c@j:moc_ref:GA_artic-knn_moc\endcsname{[$-$0.211, $-$0.148]}
\expandafter\def\csname r@j:moc_ref:GA_artic-knn_both\endcsname{$-$0.171}
\expandafter\def\csname c@j:moc_ref:GA_artic-knn_both\endcsname{[$-$0.198, $-$0.142]}
\expandafter\def\csname r@j:moc_ref:V_vis-knn_wil\endcsname{$+$0.077}
\expandafter\def\csname c@j:moc_ref:V_vis-knn_wil\endcsname{[$+$0.057, $+$0.098]}
\expandafter\def\csname r@j:moc_ref:V_vis-knn_moc\endcsname{$-$0.099}
\expandafter\def\csname c@j:moc_ref:V_vis-knn_moc\endcsname{[$-$0.126, $-$0.071]}
\expandafter\def\csname r@j:moc_ref:V_vis-knn_both\endcsname{$-$0.089}
\expandafter\def\csname c@j:moc_ref:V_vis-knn_both\endcsname{[$-$0.115, $-$0.063]}
\expandafter\def\csname r@j:moc_ref:H1_hope-knn_wil\endcsname{$+$0.141}
\expandafter\def\csname c@j:moc_ref:H1_hope-knn_wil\endcsname{[$+$0.119, $+$0.163]}
\expandafter\def\csname r@j:moc_ref:H1_hope-knn_moc\endcsname{$-$0.035}
\expandafter\def\csname c@j:moc_ref:H1_hope-knn_moc\endcsname{[$-$0.065, $-$0.003]}
\expandafter\def\csname r@j:moc_ref:H1_hope-knn_both\endcsname{$-$0.025}
\expandafter\def\csname c@j:moc_ref:H1_hope-knn_both\endcsname{[$-$0.051, $+$0.003]}
\expandafter\def\csname r@j:moc_ref:TA_full-knn_wil\endcsname{$+$0.191}
\expandafter\def\csname c@j:moc_ref:TA_full-knn_wil\endcsname{[$+$0.169, $+$0.214]}
\expandafter\def\csname r@j:moc_ref:TA_full-knn_moc\endcsname{$+$0.015}
\expandafter\def\csname c@j:moc_ref:TA_full-knn_moc\endcsname{[$-$0.015, $+$0.047]}
\expandafter\def\csname r@j:moc_ref:TA_full-knn_both\endcsname{$+$0.026}
\expandafter\def\csname c@j:moc_ref:TA_full-knn_both\endcsname{[$-$0.002, $+$0.055]}
\expandafter\def\csname r@j:moc_ref:knn_moc-knn_wil\endcsname{$+$0.176}
\expandafter\def\csname c@j:moc_ref:knn_moc-knn_wil\endcsname{[$+$0.143, $+$0.206]}
\expandafter\def\csname r@j:moc_ref:knn_both-knn_wil\endcsname{$+$0.165}
\expandafter\def\csname c@j:moc_ref:knn_both-knn_wil\endcsname{[$+$0.138, $+$0.192]}
\expandafter\def\csname r@j:moc:n_pairs\endcsname{22{,}883}
\expandafter\def\csname r@j:moc:knn_wil\endcsname{0.526}
\expandafter\def\csname c@j:moc:knn_wil\endcsname{[0.495, 0.559]}
\expandafter\def\csname r@j:moc:knn_moc\endcsname{0.605}
\expandafter\def\csname c@j:moc:knn_moc\endcsname{[0.574, 0.638]}
\expandafter\def\csname r@j:moc:knn_both\endcsname{0.625}
\expandafter\def\csname c@j:moc:knn_both\endcsname{[0.600, 0.650]}
\expandafter\def\csname r@j:moc:GA_artic\endcsname{0.528}
\expandafter\def\csname c@j:moc:GA_artic\endcsname{[0.499, 0.560]}
\expandafter\def\csname r@j:moc:GC_cam\endcsname{0.541}
\expandafter\def\csname c@j:moc:GC_cam\endcsname{[0.514, 0.570]}
\expandafter\def\csname r@j:moc:H1_hope_nopix\endcsname{0.586}
\expandafter\def\csname c@j:moc:H1_hope_nopix\endcsname{[0.555, 0.618]}
\expandafter\def\csname r@j:moc:H1_hope\endcsname{0.656}
\expandafter\def\csname c@j:moc:H1_hope\endcsname{[0.624, 0.690]}
\expandafter\def\csname r@j:moc:V_vis\endcsname{0.591}
\expandafter\def\csname c@j:moc:V_vis\endcsname{[0.559, 0.626]}
\expandafter\def\csname r@j:moc:TA_full\endcsname{0.671}
\expandafter\def\csname c@j:moc:TA_full\endcsname{[0.638, 0.704]}
\expandafter\def\csname r@j:moc:TA_full:n\endcsname{73}
\expandafter\def\csname r@j:moc:TA_nopix\endcsname{0.553}
\expandafter\def\csname c@j:moc:TA_nopix\endcsname{[0.523, 0.584]}
\expandafter\def\csname r@j:moc:V_vis-GA_artic\endcsname{$+$0.062}
\expandafter\def\csname c@j:moc:V_vis-GA_artic\endcsname{[$+$0.026, $+$0.096]}
\expandafter\def\csname r@j:moc:V_vis-GC_cam\endcsname{$+$0.049}
\expandafter\def\csname c@j:moc:V_vis-GC_cam\endcsname{[$+$0.014, $+$0.083]}
\expandafter\def\csname r@j:moc:H1_hope-H1_hope_nopix\endcsname{$+$0.070}
\expandafter\def\csname c@j:moc:H1_hope-H1_hope_nopix\endcsname{[$+$0.040, $+$0.100]}
\expandafter\def\csname r@j:moc:H1_hope-GA_artic\endcsname{$+$0.127}
\expandafter\def\csname c@j:moc:H1_hope-GA_artic\endcsname{[$+$0.092, $+$0.163]}
\expandafter\def\csname r@j:moc:H1_hope-GC_cam\endcsname{$+$0.114}
\expandafter\def\csname c@j:moc:H1_hope-GC_cam\endcsname{[$+$0.084, $+$0.145]}
\expandafter\def\csname r@j:moc:TA_full-TA_nopix\endcsname{$+$0.118}
\expandafter\def\csname c@j:moc:TA_full-TA_nopix\endcsname{[$+$0.084, $+$0.151]}
\expandafter\def\csname r@j:moc:TA_full-GA_artic\endcsname{$+$0.143}
\expandafter\def\csname c@j:moc:TA_full-GA_artic\endcsname{[$+$0.105, $+$0.181]}
\expandafter\def\csname r@j:moc:TA_full-GC_cam\endcsname{$+$0.130}
\expandafter\def\csname c@j:moc:TA_full-GC_cam\endcsname{[$+$0.097, $+$0.162]}
\expandafter\def\csname r@j:moc:H1_hope-TA_full\endcsname{$-$0.016}
\expandafter\def\csname c@j:moc:H1_hope-TA_full\endcsname{[$-$0.047, $+$0.017]}
\expandafter\def\csname r@j:moc:GA_artic-knn_wil\endcsname{$+$0.002}
\expandafter\def\csname c@j:moc:GA_artic-knn_wil\endcsname{[$-$0.026, $+$0.029]}
\expandafter\def\csname r@j:moc:GA_artic-knn_moc\endcsname{$-$0.077}
\expandafter\def\csname c@j:moc:GA_artic-knn_moc\endcsname{[$-$0.125, $-$0.027]}
\expandafter\def\csname r@j:moc:GA_artic-knn_both\endcsname{$-$0.096}
\expandafter\def\csname c@j:moc:GA_artic-knn_both\endcsname{[$-$0.128, $-$0.064]}
\expandafter\def\csname r@j:moc:V_vis-knn_wil\endcsname{$+$0.065}
\expandafter\def\csname c@j:moc:V_vis-knn_wil\endcsname{[$+$0.027, $+$0.100]}
\expandafter\def\csname r@j:moc:V_vis-knn_moc\endcsname{$-$0.014}
\expandafter\def\csname c@j:moc:V_vis-knn_moc\endcsname{[$-$0.062, $+$0.036]}
\expandafter\def\csname r@j:moc:V_vis-knn_both\endcsname{$-$0.034}
\expandafter\def\csname c@j:moc:V_vis-knn_both\endcsname{[$-$0.065, $-$0.003]}
\expandafter\def\csname r@j:moc:H1_hope-knn_wil\endcsname{$+$0.129}
\expandafter\def\csname c@j:moc:H1_hope-knn_wil\endcsname{[$+$0.097, $+$0.161]}
\expandafter\def\csname r@j:moc:H1_hope-knn_moc\endcsname{$+$0.050}
\expandafter\def\csname c@j:moc:H1_hope-knn_moc\endcsname{[$-$0.001, $+$0.105]}
\expandafter\def\csname r@j:moc:H1_hope-knn_both\endcsname{$+$0.031}
\expandafter\def\csname c@j:moc:H1_hope-knn_both\endcsname{[$-$0.004, $+$0.065]}
\expandafter\def\csname r@j:moc:TA_full-knn_wil\endcsname{$+$0.145}
\expandafter\def\csname c@j:moc:TA_full-knn_wil\endcsname{[$+$0.110, $+$0.183]}
\expandafter\def\csname r@j:moc:TA_full-knn_moc\endcsname{$+$0.066}
\expandafter\def\csname c@j:moc:TA_full-knn_moc\endcsname{[$+$0.017, $+$0.116]}
\expandafter\def\csname r@j:moc:TA_full-knn_both\endcsname{$+$0.047}
\expandafter\def\csname c@j:moc:TA_full-knn_both\endcsname{[$+$0.012, $+$0.080]}
\expandafter\def\csname r@j:moc:knn_moc-knn_wil\endcsname{$+$0.079}
\expandafter\def\csname c@j:moc:knn_moc-knn_wil\endcsname{[$+$0.028, $+$0.128]}
\expandafter\def\csname r@j:moc:knn_both-knn_wil\endcsname{$+$0.099}
\expandafter\def\csname c@j:moc:knn_both-knn_wil\endcsname{[$+$0.068, $+$0.131]}
\expandafter\def\csname r@j:moc_q:n_pairs\endcsname{10{,}544}
\expandafter\def\csname r@j:moc_q:knn_wil\endcsname{0.595}
\expandafter\def\csname c@j:moc_q:knn_wil\endcsname{[0.513, 0.678]}
\expandafter\def\csname r@j:moc_q:knn_moc\endcsname{0.528}
\expandafter\def\csname c@j:moc_q:knn_moc\endcsname{[0.461, 0.602]}
\expandafter\def\csname r@j:moc_q:knn_both\endcsname{0.660}
\expandafter\def\csname c@j:moc_q:knn_both\endcsname{[0.590, 0.729]}
\expandafter\def\csname r@j:moc_q:GA_artic\endcsname{0.558}
\expandafter\def\csname c@j:moc_q:GA_artic\endcsname{[0.464, 0.652]}
\expandafter\def\csname r@j:moc_q:GC_cam\endcsname{0.624}
\expandafter\def\csname c@j:moc_q:GC_cam\endcsname{[0.544, 0.693]}
\expandafter\def\csname r@j:moc_q:H1_hope_nopix\endcsname{0.691}
\expandafter\def\csname c@j:moc_q:H1_hope_nopix\endcsname{[0.604, 0.772]}
\expandafter\def\csname r@j:moc_q:H1_hope\endcsname{0.762}
\expandafter\def\csname c@j:moc_q:H1_hope\endcsname{[0.663, 0.851]}
\expandafter\def\csname r@j:moc_q:V_vis\endcsname{0.727}
\expandafter\def\csname c@j:moc_q:V_vis\endcsname{[0.632, 0.821]}
\expandafter\def\csname r@j:moc_q:TA_full\endcsname{0.788}
\expandafter\def\csname c@j:moc_q:TA_full\endcsname{[0.690, 0.878]}
\expandafter\def\csname r@j:moc_q:TA_full:n\endcsname{16}
\expandafter\def\csname r@j:moc_q:TA_nopix\endcsname{0.646}
\expandafter\def\csname c@j:moc_q:TA_nopix\endcsname{[0.568, 0.723]}
\expandafter\def\csname r@j:moc_q:V_vis-GA_artic\endcsname{$+$0.169}
\expandafter\def\csname c@j:moc_q:V_vis-GA_artic\endcsname{[$+$0.107, $+$0.241]}
\expandafter\def\csname r@j:moc_q:V_vis-GC_cam\endcsname{$+$0.104}
\expandafter\def\csname c@j:moc_q:V_vis-GC_cam\endcsname{[$+$0.039, $+$0.162]}
\expandafter\def\csname r@j:moc_q:H1_hope-H1_hope_nopix\endcsname{$+$0.071}
\expandafter\def\csname c@j:moc_q:H1_hope-H1_hope_nopix\endcsname{[$-$0.014, $+$0.161]}
\expandafter\def\csname r@j:moc_q:H1_hope-GA_artic\endcsname{$+$0.204}
\expandafter\def\csname c@j:moc_q:H1_hope-GA_artic\endcsname{[$+$0.119, $+$0.282]}
\expandafter\def\csname r@j:moc_q:H1_hope-GC_cam\endcsname{$+$0.138}
\expandafter\def\csname c@j:moc_q:H1_hope-GC_cam\endcsname{[$+$0.040, $+$0.222]}
\expandafter\def\csname r@j:moc_q:TA_full-TA_nopix\endcsname{$+$0.142}
\expandafter\def\csname c@j:moc_q:TA_full-TA_nopix\endcsname{[$+$0.077, $+$0.211]}
\expandafter\def\csname r@j:moc_q:TA_full-GA_artic\endcsname{$+$0.230}
\expandafter\def\csname c@j:moc_q:TA_full-GA_artic\endcsname{[$+$0.140, $+$0.323]}
\expandafter\def\csname r@j:moc_q:TA_full-GC_cam\endcsname{$+$0.165}
\expandafter\def\csname c@j:moc_q:TA_full-GC_cam\endcsname{[$+$0.073, $+$0.255]}
\expandafter\def\csname r@j:moc_q:H1_hope-TA_full\endcsname{$-$0.026}
\expandafter\def\csname c@j:moc_q:H1_hope-TA_full\endcsname{[$-$0.091, $+$0.050]}
\expandafter\def\csname r@j:moc_q:GA_artic-knn_wil\endcsname{$-$0.037}
\expandafter\def\csname c@j:moc_q:GA_artic-knn_wil\endcsname{[$-$0.100, $+$0.024]}
\expandafter\def\csname r@j:moc_q:GA_artic-knn_moc\endcsname{$+$0.030}
\expandafter\def\csname c@j:moc_q:GA_artic-knn_moc\endcsname{[$-$0.091, $+$0.143]}
\expandafter\def\csname r@j:moc_q:GA_artic-knn_both\endcsname{$-$0.102}
\expandafter\def\csname c@j:moc_q:GA_artic-knn_both\endcsname{[$-$0.187, $-$0.019]}
\expandafter\def\csname r@j:moc_q:V_vis-knn_wil\endcsname{$+$0.132}
\expandafter\def\csname c@j:moc_q:V_vis-knn_wil\endcsname{[$+$0.094, $+$0.171]}
\expandafter\def\csname r@j:moc_q:V_vis-knn_moc\endcsname{$+$0.199}
\expandafter\def\csname c@j:moc_q:V_vis-knn_moc\endcsname{[$+$0.069, $+$0.319]}
\expandafter\def\csname r@j:moc_q:V_vis-knn_both\endcsname{$+$0.067}
\expandafter\def\csname c@j:moc_q:V_vis-knn_both\endcsname{[$-$0.003, $+$0.128]}
\expandafter\def\csname r@j:moc_q:H1_hope-knn_wil\endcsname{$+$0.167}
\expandafter\def\csname c@j:moc_q:H1_hope-knn_wil\endcsname{[$+$0.089, $+$0.232]}
\expandafter\def\csname r@j:moc_q:H1_hope-knn_moc\endcsname{$+$0.234}
\expandafter\def\csname c@j:moc_q:H1_hope-knn_moc\endcsname{[$+$0.085, $+$0.361]}
\expandafter\def\csname r@j:moc_q:H1_hope-knn_both\endcsname{$+$0.102}
\expandafter\def\csname c@j:moc_q:H1_hope-knn_both\endcsname{[$+$0.008, $+$0.182]}
\expandafter\def\csname r@j:moc_q:TA_full-knn_wil\endcsname{$+$0.193}
\expandafter\def\csname c@j:moc_q:TA_full-knn_wil\endcsname{[$+$0.098, $+$0.281]}
\expandafter\def\csname r@j:moc_q:TA_full-knn_moc\endcsname{$+$0.260}
\expandafter\def\csname c@j:moc_q:TA_full-knn_moc\endcsname{[$+$0.123, $+$0.381]}
\expandafter\def\csname r@j:moc_q:TA_full-knn_both\endcsname{$+$0.128}
\expandafter\def\csname c@j:moc_q:TA_full-knn_both\endcsname{[$+$0.056, $+$0.189]}
\expandafter\def\csname r@j:moc_q:knn_moc-knn_wil\endcsname{$-$0.067}
\expandafter\def\csname c@j:moc_q:knn_moc-knn_wil\endcsname{[$-$0.173, $+$0.044]}
\expandafter\def\csname r@j:moc_q:knn_both-knn_wil\endcsname{$+$0.065}
\expandafter\def\csname c@j:moc_q:knn_both-knn_wil\endcsname{[0.000, $+$0.138]}
\expandafter\def\csname r@j:moc_both:n_pairs\endcsname{2{,}113}
\expandafter\def\csname r@j:moc_both:knn_wil\endcsname{0.513}
\expandafter\def\csname c@j:moc_both:knn_wil\endcsname{[0.471, 0.555]}
\expandafter\def\csname r@j:moc_both:knn_moc\endcsname{0.593}
\expandafter\def\csname c@j:moc_both:knn_moc\endcsname{[0.531, 0.650]}
\expandafter\def\csname r@j:moc_both:knn_both\endcsname{0.589}
\expandafter\def\csname c@j:moc_both:knn_both\endcsname{[0.541, 0.637]}
\expandafter\def\csname r@j:moc_both:GA_artic\endcsname{0.453}
\expandafter\def\csname c@j:moc_both:GA_artic\endcsname{[0.418, 0.487]}
\expandafter\def\csname r@j:moc_both:GC_cam\endcsname{0.536}
\expandafter\def\csname c@j:moc_both:GC_cam\endcsname{[0.486, 0.589]}
\expandafter\def\csname r@j:moc_both:H1_hope_nopix\endcsname{0.546}
\expandafter\def\csname c@j:moc_both:H1_hope_nopix\endcsname{[0.493, 0.597]}
\expandafter\def\csname r@j:moc_both:H1_hope\endcsname{0.631}
\expandafter\def\csname c@j:moc_both:H1_hope\endcsname{[0.583, 0.680]}
\expandafter\def\csname r@j:moc_both:V_vis\endcsname{0.529}
\expandafter\def\csname c@j:moc_both:V_vis\endcsname{[0.492, 0.569]}
\expandafter\def\csname r@j:moc_both:TA_full\endcsname{0.640}
\expandafter\def\csname c@j:moc_both:TA_full\endcsname{[0.601, 0.679]}
\expandafter\def\csname r@j:moc_both:TA_full:n\endcsname{25}
\expandafter\def\csname r@j:moc_both:TA_nopix\endcsname{0.514}
\expandafter\def\csname c@j:moc_both:TA_nopix\endcsname{[0.477, 0.548]}
\expandafter\def\csname r@j:moc_both:V_vis-GA_artic\endcsname{$+$0.076}
\expandafter\def\csname c@j:moc_both:V_vis-GA_artic\endcsname{[$+$0.035, $+$0.122]}
\expandafter\def\csname r@j:moc_both:V_vis-GC_cam\endcsname{$-$0.007}
\expandafter\def\csname c@j:moc_both:V_vis-GC_cam\endcsname{[$-$0.062, $+$0.049]}
\expandafter\def\csname r@j:moc_both:H1_hope-H1_hope_nopix\endcsname{$+$0.085}
\expandafter\def\csname c@j:moc_both:H1_hope-H1_hope_nopix\endcsname{[$+$0.033, $+$0.138]}
\expandafter\def\csname r@j:moc_both:H1_hope-GA_artic\endcsname{$+$0.178}
\expandafter\def\csname c@j:moc_both:H1_hope-GA_artic\endcsname{[$+$0.113, $+$0.244]}
\expandafter\def\csname r@j:moc_both:H1_hope-GC_cam\endcsname{$+$0.095}
\expandafter\def\csname c@j:moc_both:H1_hope-GC_cam\endcsname{[$+$0.026, $+$0.157]}
\expandafter\def\csname r@j:moc_both:TA_full-TA_nopix\endcsname{$+$0.126}
\expandafter\def\csname c@j:moc_both:TA_full-TA_nopix\endcsname{[$+$0.070, $+$0.184]}
\expandafter\def\csname r@j:moc_both:TA_full-GA_artic\endcsname{$+$0.187}
\expandafter\def\csname c@j:moc_both:TA_full-GA_artic\endcsname{[$+$0.133, $+$0.235]}
\expandafter\def\csname r@j:moc_both:TA_full-GC_cam\endcsname{$+$0.104}
\expandafter\def\csname c@j:moc_both:TA_full-GC_cam\endcsname{[$+$0.036, $+$0.166]}
\expandafter\def\csname r@j:moc_both:H1_hope-TA_full\endcsname{$-$0.009}
\expandafter\def\csname c@j:moc_both:H1_hope-TA_full\endcsname{[$-$0.064, $+$0.054]}
\expandafter\def\csname r@j:moc_both:GA_artic-knn_wil\endcsname{$-$0.060}
\expandafter\def\csname c@j:moc_both:GA_artic-knn_wil\endcsname{[$-$0.108, $-$0.011]}
\expandafter\def\csname r@j:moc_both:GA_artic-knn_moc\endcsname{$-$0.140}
\expandafter\def\csname c@j:moc_both:GA_artic-knn_moc\endcsname{[$-$0.207, $-$0.074]}
\expandafter\def\csname r@j:moc_both:GA_artic-knn_both\endcsname{$-$0.136}
\expandafter\def\csname c@j:moc_both:GA_artic-knn_both\endcsname{[$-$0.193, $-$0.082]}
\expandafter\def\csname r@j:moc_both:V_vis-knn_wil\endcsname{$+$0.017}
\expandafter\def\csname c@j:moc_both:V_vis-knn_wil\endcsname{[$-$0.027, $+$0.060]}
\expandafter\def\csname r@j:moc_both:V_vis-knn_moc\endcsname{$-$0.064}
\expandafter\def\csname c@j:moc_both:V_vis-knn_moc\endcsname{[$-$0.128, $+$0.004]}
\expandafter\def\csname r@j:moc_both:V_vis-knn_both\endcsname{$-$0.060}
\expandafter\def\csname c@j:moc_both:V_vis-knn_both\endcsname{[$-$0.110, $-$0.005]}
\expandafter\def\csname r@j:moc_both:H1_hope-knn_wil\endcsname{$+$0.118}
\expandafter\def\csname c@j:moc_both:H1_hope-knn_wil\endcsname{[$+$0.065, $+$0.169]}
\expandafter\def\csname r@j:moc_both:H1_hope-knn_moc\endcsname{$+$0.038}
\expandafter\def\csname c@j:moc_both:H1_hope-knn_moc\endcsname{[$-$0.050, $+$0.129]}
\expandafter\def\csname r@j:moc_both:H1_hope-knn_both\endcsname{$+$0.041}
\expandafter\def\csname c@j:moc_both:H1_hope-knn_both\endcsname{[$-$0.030, $+$0.114]}
\expandafter\def\csname r@j:moc_both:TA_full-knn_wil\endcsname{$+$0.128}
\expandafter\def\csname c@j:moc_both:TA_full-knn_wil\endcsname{[$+$0.069, $+$0.182]}
\expandafter\def\csname r@j:moc_both:TA_full-knn_moc\endcsname{$+$0.047}
\expandafter\def\csname c@j:moc_both:TA_full-knn_moc\endcsname{[$-$0.022, $+$0.119]}
\expandafter\def\csname r@j:moc_both:TA_full-knn_both\endcsname{$+$0.051}
\expandafter\def\csname c@j:moc_both:TA_full-knn_both\endcsname{[$-$0.018, $+$0.116]}
\expandafter\def\csname r@j:moc_both:knn_moc-knn_wil\endcsname{$+$0.080}
\expandafter\def\csname c@j:moc_both:knn_moc-knn_wil\endcsname{[$+$0.011, $+$0.155]}
\expandafter\def\csname r@j:moc_both:knn_both-knn_wil\endcsname{$+$0.077}
\expandafter\def\csname c@j:moc_both:knn_both-knn_wil\endcsname{[$+$0.026, $+$0.129]}
\expandafter\def\csname r@j:gap_le1s:n_pairs\endcsname{4{,}371}
\expandafter\def\csname r@j:gap_le1s:GA_artic\endcsname{0.517}
\expandafter\def\csname c@j:gap_le1s:GA_artic\endcsname{[0.496, 0.539]}
\expandafter\def\csname r@j:gap_le1s:GC_cam\endcsname{0.570}
\expandafter\def\csname c@j:gap_le1s:GC_cam\endcsname{[0.547, 0.591]}
\expandafter\def\csname r@j:gap_le1s:H1_hope_nopix\endcsname{0.608}
\expandafter\def\csname c@j:gap_le1s:H1_hope_nopix\endcsname{[0.587, 0.629]}
\expandafter\def\csname r@j:gap_le1s:H1_hope\endcsname{0.671}
\expandafter\def\csname c@j:gap_le1s:H1_hope\endcsname{[0.645, 0.697]}
\expandafter\def\csname r@j:gap_le1s:V_vis\endcsname{0.559}
\expandafter\def\csname c@j:gap_le1s:V_vis\endcsname{[0.538, 0.579]}
\expandafter\def\csname r@j:gap_le1s:TA_full\endcsname{0.706}
\expandafter\def\csname c@j:gap_le1s:TA_full\endcsname{[0.681, 0.732]}
\expandafter\def\csname r@j:gap_le1s:TA_full:n\endcsname{44}
\expandafter\def\csname r@j:gap_le1s:TA_nopix\endcsname{0.549}
\expandafter\def\csname c@j:gap_le1s:TA_nopix\endcsname{[0.531, 0.567]}
\expandafter\def\csname r@j:gap_le1s:V_vis-GA_artic\endcsname{$+$0.042}
\expandafter\def\csname c@j:gap_le1s:V_vis-GA_artic\endcsname{[$+$0.015, $+$0.069]}
\expandafter\def\csname r@j:gap_le1s:V_vis-GC_cam\endcsname{$-$0.010}
\expandafter\def\csname c@j:gap_le1s:V_vis-GC_cam\endcsname{[$-$0.038, $+$0.018]}
\expandafter\def\csname r@j:gap_le1s:H1_hope-H1_hope_nopix\endcsname{$+$0.063}
\expandafter\def\csname c@j:gap_le1s:H1_hope-H1_hope_nopix\endcsname{[$+$0.036, $+$0.090]}
\expandafter\def\csname r@j:gap_le1s:H1_hope-GA_artic\endcsname{$+$0.154}
\expandafter\def\csname c@j:gap_le1s:H1_hope-GA_artic\endcsname{[$+$0.121, $+$0.184]}
\expandafter\def\csname r@j:gap_le1s:H1_hope-GC_cam\endcsname{$+$0.102}
\expandafter\def\csname c@j:gap_le1s:H1_hope-GC_cam\endcsname{[$+$0.074, $+$0.130]}
\expandafter\def\csname r@j:gap_le1s:TA_full-TA_nopix\endcsname{$+$0.157}
\expandafter\def\csname c@j:gap_le1s:TA_full-TA_nopix\endcsname{[$+$0.129, $+$0.187]}
\expandafter\def\csname r@j:gap_le1s:TA_full-GA_artic\endcsname{$+$0.188}
\expandafter\def\csname c@j:gap_le1s:TA_full-GA_artic\endcsname{[$+$0.160, $+$0.218]}
\expandafter\def\csname r@j:gap_le1s:TA_full-GC_cam\endcsname{$+$0.136}
\expandafter\def\csname c@j:gap_le1s:TA_full-GC_cam\endcsname{[$+$0.107, $+$0.167]}
\expandafter\def\csname r@j:gap_le1s:H1_hope-TA_full\endcsname{$-$0.035}
\expandafter\def\csname c@j:gap_le1s:H1_hope-TA_full\endcsname{[$-$0.061, $-$0.009]}
\expandafter\def\csname r@j:gap_1to3.3s:n_pairs\endcsname{4{,}999}
\expandafter\def\csname r@j:gap_1to3.3s:GA_artic\endcsname{0.511}
\expandafter\def\csname c@j:gap_1to3.3s:GA_artic\endcsname{[0.484, 0.538]}
\expandafter\def\csname r@j:gap_1to3.3s:GC_cam\endcsname{0.587}
\expandafter\def\csname c@j:gap_1to3.3s:GC_cam\endcsname{[0.554, 0.622]}
\expandafter\def\csname r@j:gap_1to3.3s:H1_hope_nopix\endcsname{0.583}
\expandafter\def\csname c@j:gap_1to3.3s:H1_hope_nopix\endcsname{[0.549, 0.616]}
\expandafter\def\csname r@j:gap_1to3.3s:H1_hope\endcsname{0.663}
\expandafter\def\csname c@j:gap_1to3.3s:H1_hope\endcsname{[0.633, 0.693]}
\expandafter\def\csname r@j:gap_1to3.3s:V_vis\endcsname{0.584}
\expandafter\def\csname c@j:gap_1to3.3s:V_vis\endcsname{[0.561, 0.609]}
\expandafter\def\csname r@j:gap_1to3.3s:TA_full\endcsname{0.710}
\expandafter\def\csname c@j:gap_1to3.3s:TA_full\endcsname{[0.680, 0.738]}
\expandafter\def\csname r@j:gap_1to3.3s:TA_full:n\endcsname{46}
\expandafter\def\csname r@j:gap_1to3.3s:TA_nopix\endcsname{0.556}
\expandafter\def\csname c@j:gap_1to3.3s:TA_nopix\endcsname{[0.530, 0.582]}
\expandafter\def\csname r@j:gap_1to3.3s:V_vis-GA_artic\endcsname{$+$0.073}
\expandafter\def\csname c@j:gap_1to3.3s:V_vis-GA_artic\endcsname{[$+$0.045, $+$0.101]}
\expandafter\def\csname r@j:gap_1to3.3s:V_vis-GC_cam\endcsname{$-$0.003}
\expandafter\def\csname c@j:gap_1to3.3s:V_vis-GC_cam\endcsname{[$-$0.035, $+$0.028]}
\expandafter\def\csname r@j:gap_1to3.3s:H1_hope-H1_hope_nopix\endcsname{$+$0.080}
\expandafter\def\csname c@j:gap_1to3.3s:H1_hope-H1_hope_nopix\endcsname{[$+$0.054, $+$0.105]}
\expandafter\def\csname r@j:gap_1to3.3s:H1_hope-GA_artic\endcsname{$+$0.151}
\expandafter\def\csname c@j:gap_1to3.3s:H1_hope-GA_artic\endcsname{[$+$0.121, $+$0.184]}
\expandafter\def\csname r@j:gap_1to3.3s:H1_hope-GC_cam\endcsname{$+$0.076}
\expandafter\def\csname c@j:gap_1to3.3s:H1_hope-GC_cam\endcsname{[$+$0.040, $+$0.110]}
\expandafter\def\csname r@j:gap_1to3.3s:TA_full-TA_nopix\endcsname{$+$0.154}
\expandafter\def\csname c@j:gap_1to3.3s:TA_full-TA_nopix\endcsname{[$+$0.130, $+$0.177]}
\expandafter\def\csname r@j:gap_1to3.3s:TA_full-GA_artic\endcsname{$+$0.198}
\expandafter\def\csname c@j:gap_1to3.3s:TA_full-GA_artic\endcsname{[$+$0.168, $+$0.227]}
\expandafter\def\csname r@j:gap_1to3.3s:TA_full-GC_cam\endcsname{$+$0.123}
\expandafter\def\csname c@j:gap_1to3.3s:TA_full-GC_cam\endcsname{[$+$0.087, $+$0.157]}
\expandafter\def\csname r@j:gap_1to3.3s:H1_hope-TA_full\endcsname{$-$0.047}
\expandafter\def\csname c@j:gap_1to3.3s:H1_hope-TA_full\endcsname{[$-$0.075, $-$0.018]}
\expandafter\def\csname r@j:gap_ge3.3s:n_pairs\endcsname{90{,}004}
\expandafter\def\csname r@j:gap_ge3.3s:GA_artic\endcsname{0.565}
\expandafter\def\csname c@j:gap_ge3.3s:GA_artic\endcsname{[0.548, 0.582]}
\expandafter\def\csname r@j:gap_ge3.3s:GC_cam\endcsname{0.565}
\expandafter\def\csname c@j:gap_ge3.3s:GC_cam\endcsname{[0.549, 0.582]}
\expandafter\def\csname r@j:gap_ge3.3s:H1_hope_nopix\endcsname{0.624}
\expandafter\def\csname c@j:gap_ge3.3s:H1_hope_nopix\endcsname{[0.604, 0.644]}
\expandafter\def\csname r@j:gap_ge3.3s:H1_hope\endcsname{0.707}
\expandafter\def\csname c@j:gap_ge3.3s:H1_hope\endcsname{[0.687, 0.726]}
\expandafter\def\csname r@j:gap_ge3.3s:V_vis\endcsname{0.632}
\expandafter\def\csname c@j:gap_ge3.3s:V_vis\endcsname{[0.615, 0.649]}
\expandafter\def\csname r@j:gap_ge3.3s:TA_full\endcsname{0.758}
\expandafter\def\csname c@j:gap_ge3.3s:TA_full\endcsname{[0.740, 0.776]}
\expandafter\def\csname r@j:gap_ge3.3s:TA_full:n\endcsname{112}
\expandafter\def\csname r@j:gap_ge3.3s:TA_nopix\endcsname{0.581}
\expandafter\def\csname c@j:gap_ge3.3s:TA_nopix\endcsname{[0.565, 0.597]}
\expandafter\def\csname r@j:gap_ge3.3s:V_vis-GA_artic\endcsname{$+$0.067}
\expandafter\def\csname c@j:gap_ge3.3s:V_vis-GA_artic\endcsname{[$+$0.047, $+$0.088]}
\expandafter\def\csname r@j:gap_ge3.3s:V_vis-GC_cam\endcsname{$+$0.067}
\expandafter\def\csname c@j:gap_ge3.3s:V_vis-GC_cam\endcsname{[$+$0.048, $+$0.087]}
\expandafter\def\csname r@j:gap_ge3.3s:H1_hope-H1_hope_nopix\endcsname{$+$0.082}
\expandafter\def\csname c@j:gap_ge3.3s:H1_hope-H1_hope_nopix\endcsname{[$+$0.062, $+$0.102]}
\expandafter\def\csname r@j:gap_ge3.3s:H1_hope-GA_artic\endcsname{$+$0.142}
\expandafter\def\csname c@j:gap_ge3.3s:H1_hope-GA_artic\endcsname{[$+$0.120, $+$0.163]}
\expandafter\def\csname r@j:gap_ge3.3s:H1_hope-GC_cam\endcsname{$+$0.142}
\expandafter\def\csname c@j:gap_ge3.3s:H1_hope-GC_cam\endcsname{[$+$0.119, $+$0.163]}
\expandafter\def\csname r@j:gap_ge3.3s:TA_full-TA_nopix\endcsname{$+$0.177}
\expandafter\def\csname c@j:gap_ge3.3s:TA_full-TA_nopix\endcsname{[$+$0.158, $+$0.195]}
\expandafter\def\csname r@j:gap_ge3.3s:TA_full-GA_artic\endcsname{$+$0.193}
\expandafter\def\csname c@j:gap_ge3.3s:TA_full-GA_artic\endcsname{[$+$0.172, $+$0.214]}
\expandafter\def\csname r@j:gap_ge3.3s:TA_full-GC_cam\endcsname{$+$0.193}
\expandafter\def\csname c@j:gap_ge3.3s:TA_full-GC_cam\endcsname{[$+$0.172, $+$0.212]}
\expandafter\def\csname r@j:gap_ge3.3s:H1_hope-TA_full\endcsname{$-$0.051}
\expandafter\def\csname c@j:gap_ge3.3s:H1_hope-TA_full\endcsname{[$-$0.067, $-$0.037]}
\expandafter\def\csname r@j:load3:n_pairs\endcsname{62{,}996}
\expandafter\def\csname r@j:load3:GA_artic\endcsname{0.537}
\expandafter\def\csname c@j:load3:GA_artic\endcsname{[0.522, 0.550]}
\expandafter\def\csname r@j:load3:GC_cam\endcsname{0.538}
\expandafter\def\csname c@j:load3:GC_cam\endcsname{[0.523, 0.553]}
\expandafter\def\csname r@j:load3:H1_hope_nopix\endcsname{0.588}
\expandafter\def\csname c@j:load3:H1_hope_nopix\endcsname{[0.571, 0.605]}
\expandafter\def\csname r@j:load3:H1_hope\endcsname{0.665}
\expandafter\def\csname c@j:load3:H1_hope\endcsname{[0.647, 0.680]}
\expandafter\def\csname r@j:load3:V_vis\endcsname{0.592}
\expandafter\def\csname c@j:load3:V_vis\endcsname{[0.577, 0.608]}
\expandafter\def\csname r@j:load3:TA_full\endcsname{0.717}
\expandafter\def\csname c@j:load3:TA_full\endcsname{[0.701, 0.732]}
\expandafter\def\csname r@j:load3:TA_full:n\endcsname{117}
\expandafter\def\csname r@j:load3:TA_nopix\endcsname{0.554}
\expandafter\def\csname c@j:load3:TA_nopix\endcsname{[0.539, 0.569]}
\expandafter\def\csname r@j:load3:V_vis-GA_artic\endcsname{$+$0.056}
\expandafter\def\csname c@j:load3:V_vis-GA_artic\endcsname{[$+$0.036, $+$0.076]}
\expandafter\def\csname r@j:load3:V_vis-GC_cam\endcsname{$+$0.054}
\expandafter\def\csname c@j:load3:V_vis-GC_cam\endcsname{[$+$0.036, $+$0.075]}
\expandafter\def\csname r@j:load3:H1_hope-H1_hope_nopix\endcsname{$+$0.076}
\expandafter\def\csname c@j:load3:H1_hope-H1_hope_nopix\endcsname{[$+$0.058, $+$0.095]}
\expandafter\def\csname r@j:load3:H1_hope-GA_artic\endcsname{$+$0.128}
\expandafter\def\csname c@j:load3:H1_hope-GA_artic\endcsname{[$+$0.110, $+$0.145]}
\expandafter\def\csname r@j:load3:H1_hope-GC_cam\endcsname{$+$0.126}
\expandafter\def\csname c@j:load3:H1_hope-GC_cam\endcsname{[$+$0.107, $+$0.145]}
\expandafter\def\csname r@j:load3:TA_full-TA_nopix\endcsname{$+$0.163}
\expandafter\def\csname c@j:load3:TA_full-TA_nopix\endcsname{[$+$0.145, $+$0.180]}
\expandafter\def\csname r@j:load3:TA_full-GA_artic\endcsname{$+$0.180}
\expandafter\def\csname c@j:load3:TA_full-GA_artic\endcsname{[$+$0.161, $+$0.199]}
\expandafter\def\csname r@j:load3:TA_full-GC_cam\endcsname{$+$0.179}
\expandafter\def\csname c@j:load3:TA_full-GC_cam\endcsname{[$+$0.160, $+$0.199]}
\expandafter\def\csname r@j:load3:H1_hope-TA_full\endcsname{$-$0.052}
\expandafter\def\csname c@j:load3:H1_hope-TA_full\endcsname{[$-$0.067, $-$0.038]}
\expandafter\def\csname r@j:load6:n_pairs\endcsname{31{,}462}
\expandafter\def\csname r@j:load6:GA_artic\endcsname{0.520}
\expandafter\def\csname c@j:load6:GA_artic\endcsname{[0.504, 0.535]}
\expandafter\def\csname r@j:load6:GC_cam\endcsname{0.529}
\expandafter\def\csname c@j:load6:GC_cam\endcsname{[0.512, 0.547]}
\expandafter\def\csname r@j:load6:H1_hope_nopix\endcsname{0.578}
\expandafter\def\csname c@j:load6:H1_hope_nopix\endcsname{[0.559, 0.596]}
\expandafter\def\csname r@j:load6:H1_hope\endcsname{0.638}
\expandafter\def\csname c@j:load6:H1_hope\endcsname{[0.621, 0.656]}
\expandafter\def\csname r@j:load6:V_vis\endcsname{0.577}
\expandafter\def\csname c@j:load6:V_vis\endcsname{[0.561, 0.594]}
\expandafter\def\csname r@j:load6:TA_full\endcsname{0.690}
\expandafter\def\csname c@j:load6:TA_full\endcsname{[0.673, 0.708]}
\expandafter\def\csname r@j:load6:TA_full:n\endcsname{108}
\expandafter\def\csname r@j:load6:TA_nopix\endcsname{0.543}
\expandafter\def\csname c@j:load6:TA_nopix\endcsname{[0.526, 0.559]}
\expandafter\def\csname r@j:load6:V_vis-GA_artic\endcsname{$+$0.057}
\expandafter\def\csname c@j:load6:V_vis-GA_artic\endcsname{[$+$0.036, $+$0.079]}
\expandafter\def\csname r@j:load6:V_vis-GC_cam\endcsname{$+$0.048}
\expandafter\def\csname c@j:load6:V_vis-GC_cam\endcsname{[$+$0.027, $+$0.069]}
\expandafter\def\csname r@j:load6:H1_hope-H1_hope_nopix\endcsname{$+$0.061}
\expandafter\def\csname c@j:load6:H1_hope-H1_hope_nopix\endcsname{[$+$0.042, $+$0.080]}
\expandafter\def\csname r@j:load6:H1_hope-GA_artic\endcsname{$+$0.118}
\expandafter\def\csname c@j:load6:H1_hope-GA_artic\endcsname{[$+$0.099, $+$0.139]}
\expandafter\def\csname r@j:load6:H1_hope-GC_cam\endcsname{$+$0.109}
\expandafter\def\csname c@j:load6:H1_hope-GC_cam\endcsname{[$+$0.087, $+$0.130]}
\expandafter\def\csname r@j:load6:TA_full-TA_nopix\endcsname{$+$0.148}
\expandafter\def\csname c@j:load6:TA_full-TA_nopix\endcsname{[$+$0.128, $+$0.167]}
\expandafter\def\csname r@j:load6:TA_full-GA_artic\endcsname{$+$0.171}
\expandafter\def\csname c@j:load6:TA_full-GA_artic\endcsname{[$+$0.149, $+$0.192]}
\expandafter\def\csname r@j:load6:TA_full-GC_cam\endcsname{$+$0.161}
\expandafter\def\csname c@j:load6:TA_full-GC_cam\endcsname{[$+$0.138, $+$0.183]}
\expandafter\def\csname r@j:load6:H1_hope-TA_full\endcsname{$-$0.052}
\expandafter\def\csname c@j:load6:H1_hope-TA_full\endcsname{[$-$0.069, $-$0.034]}
\expandafter\def\csname r@j:floor\endcsname{0.277}
\expandafter\def\csname r@j:floor_factor\endcsname{1.55}
\expandafter\def\csname r@j:floor_unscaled\endcsname{0.262}
\expandafter\def\csname r@j:floor_share_TA\endcsname{66}
\expandafter\def\csname r@j:mocap_eps\endcsname{190}
\expandafter\def\csname r@j:eps_q\endcsname{0.038}
\expandafter\def\csname r@j:spearman\endcsname{0.26}
\expandafter\def\csname r@j:dmoc_median\endcsname{0.40}
\expandafter\def\csname r@j:dmoc_q25\endcsname{0.18}
\expandafter\def\csname r@j:gap_median\endcsname{71}
\expandafter\def\csname r@j:knn_frames\endcsname{87{,}175}
\makeatletter
\renewcommand{\R}[1]{\ifcsname r@#1\endcsname\csname r@#1\endcsname\else\@latex@error{No number for key '#1'}\@ehc\fi}
\renewcommand{\CI}[1]{\ifcsname c@#1\endcsname\csname c@#1\endcsname\else\@latex@error{No interval for key '#1'}\@ehc\fi}
\def\absR@strip$#1$#2\@nil{#2}
\newcommand{\absR}[1]{\ifcsname r@#1\endcsname\expandafter\expandafter\expandafter\absR@strip\csname r@#1\endcsname\@nil\else\@latex@error{No number for key '#1'}\@ehc\fi}
\def\absCI@strip[$#1$#2, $#3$#4]#5\@nil{\ifx#1+\ifx#3+[#2, #4]\else\absCI@bad\fi\else\absCI@bad\fi}
\def\absCI@bad{\@latex@error{absCI needs an interval with two positive ends}\@ehc}
\newcommand{\absCI}[1]{\ifcsname c@#1\endcsname\expandafter\expandafter\expandafter\absCI@strip\csname c@#1\endcsname\@nil\else\@latex@error{No interval for key '#1'}\@ehc\fi}
\makeatother

\begin{document}
{\setlength{\parskip}{0pt}%
{\noindent %
 \raisebox{-.5\height}{\includegraphics[height=8.5mm]{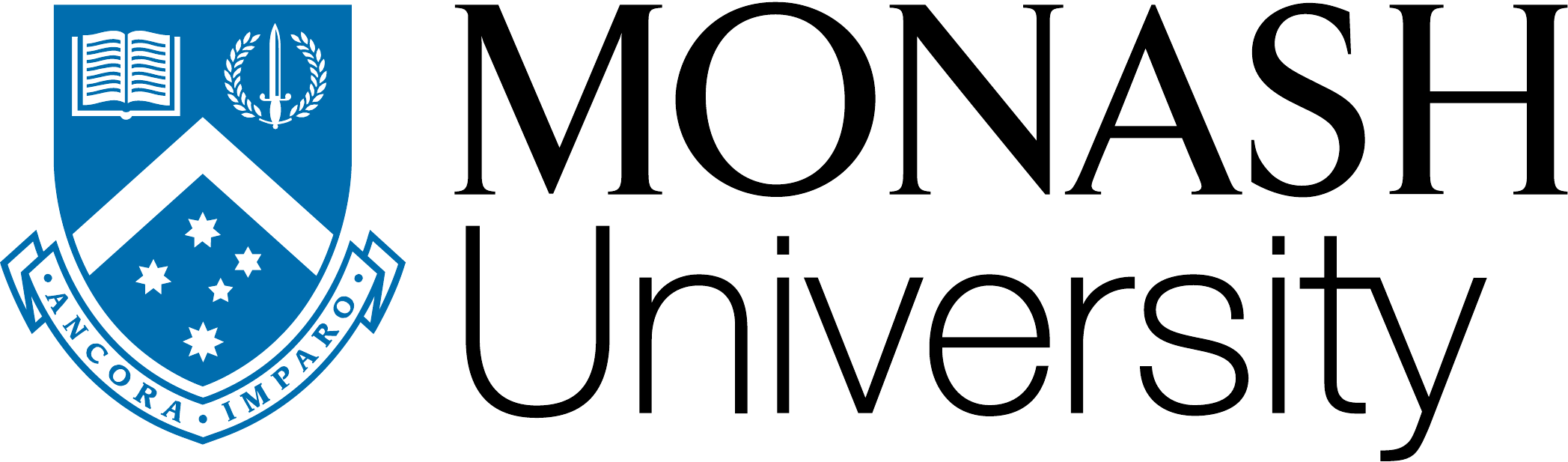}}\hfill
 \raisebox{-.5\height}{\includegraphics[height=9.5mm]{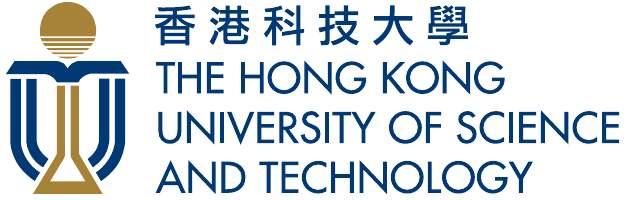}}\hfill
 \raisebox{-.5\height}{\includegraphics[height=10mm]{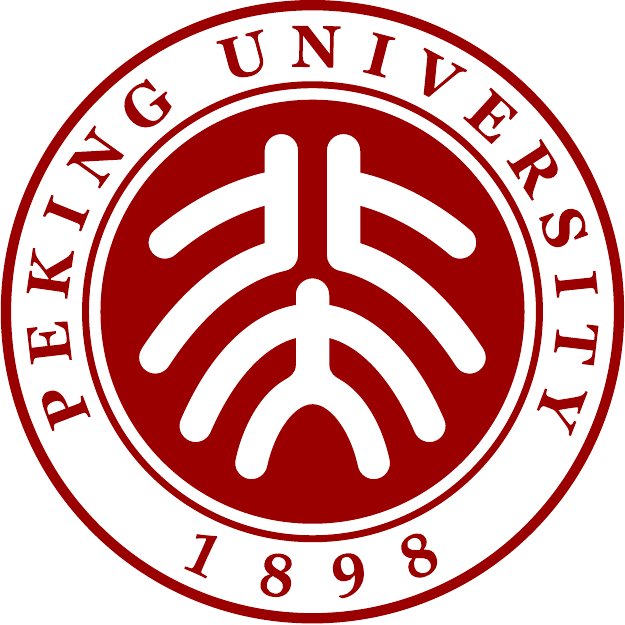}}\hfill
 \raisebox{-.5\height}{\includegraphics[height=10mm]{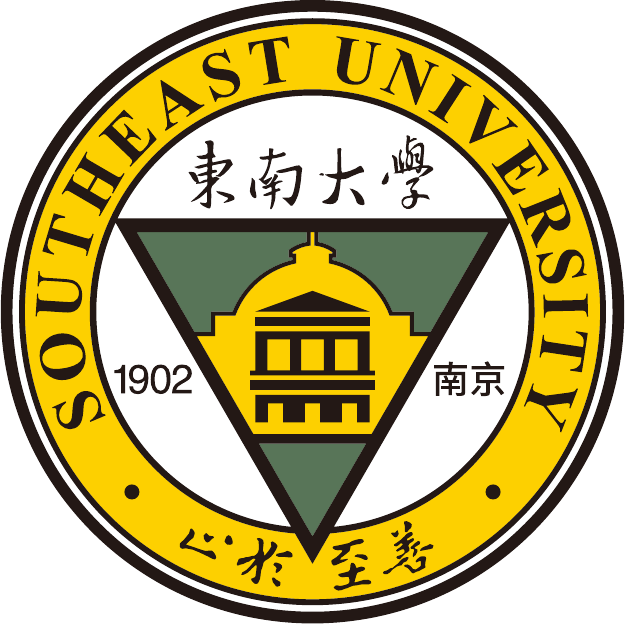}}\hfill
 \raisebox{-.5\height}{\includegraphics[height=10mm]{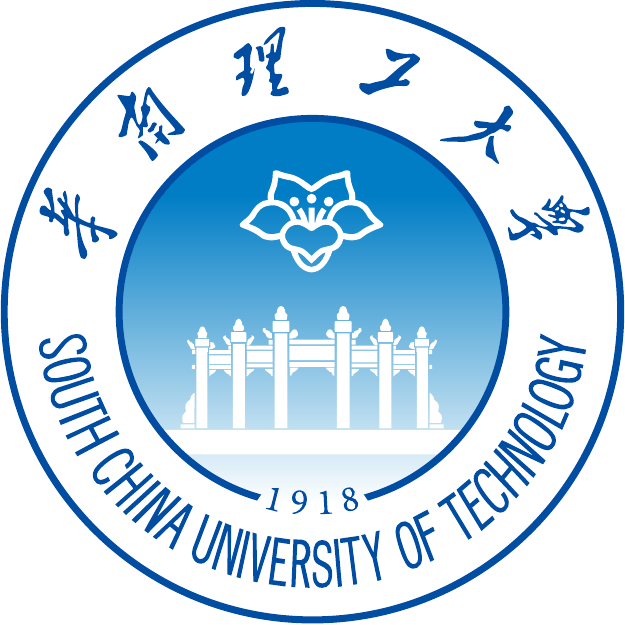}}\hfill
 \raisebox{-.5\height}{\includegraphics[height=7mm]{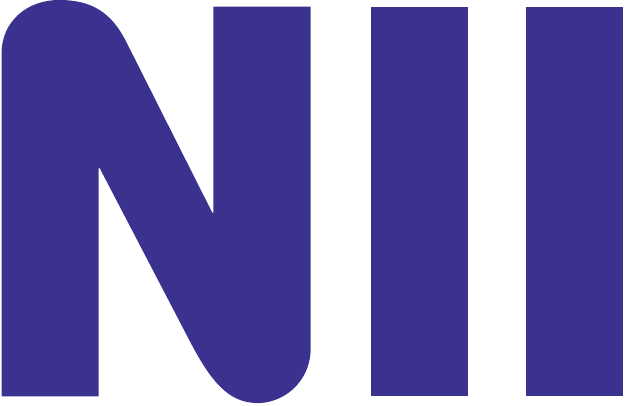}}\hfill
 \raisebox{-.5\height}{\includegraphics[height=10mm]{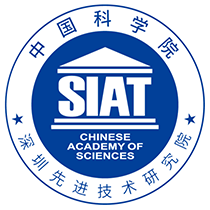}}\hfill
 \raisebox{-.5\height}{\includegraphics[height=5.6mm]{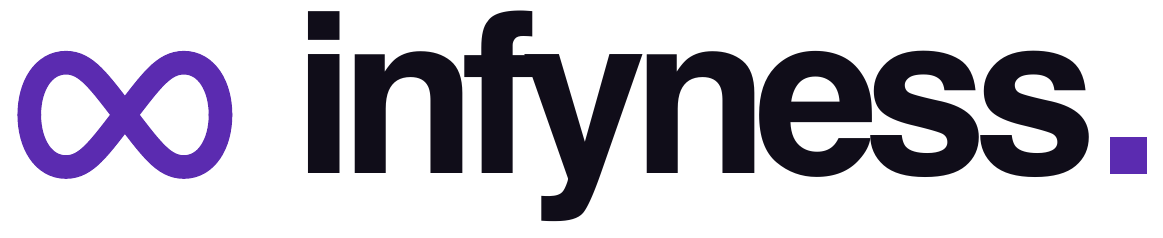}}\par}
\vspace{3mm}
{\color{theme}\hrule height 2.5pt}\par
\vspace{6mm}
{\centering\sffamily\bfseries\fontsize{15.3}{19}\selectfont\reporttitle\par}
\vspace{6mm}
{\color{theme}\hrule height 0.5pt}\par
\vspace{6mm}
{\centering
 {\sffamily\bfseries\fontsize{12}{15}\selectfont\reportauthors\par}
 \vspace{2.8mm}
 {\fontsize{10}{12}\selectfont\mediumfont\reportaffiliations\par}
 \ifdefempty{\reportnotes}{}{\vspace{2.5mm}{\normalfont\fontsize{10}{12}\selectfont\reportnotes\par}}}
\vspace{6mm}
\begin{tcolorbox}[enhanced,colback=theme!6,colframe=theme!60,boxrule=.4pt,arc=2mm,left=6mm,right=6mm,top=4mm,bottom=4mm,before skip=0pt]
 {\centering\fontsize{12}{12}\selectfont\sffamily\bfseries\color{theme}Abstract\par}
 \vspace{3mm}
 {\fontsize{10}{12}\selectfont\setlength{\parskip}{0pt}Robots increasingly learn from human video, which shows how hands move but not how hard they press. Vision-to-touch models promise to supply this missing signal by predicting pressure from egocentric video. Yet it is unclear whether what they predict is touch at all. Pressure is correlated with hand pose, since a closed hand usually presses, so a model can score well by reading pose alone. Current metrics cannot tell the difference: on EgoTouch, one constant map per hand earns \R{j:floor_share_TA}\% of the best model's overlap score.
We present \sys, a diagnostic benchmark that tests whether predicted touch goes beyond hand pose. It consists of (1) \R{npairs:matched} pairs of moments in which a hand has nearly the same estimated pose but presses differently, and asks which one presses harder; (2) two references, a pose-only model and each model retrained without images, to measure what the images add; and (3) a motion-capture check that exposes gains that are only pose missed by the video-based estimator.
The benchmark revises what two recent models appear to do. HOPE and TouchAnything rank 70\% and 75\% of pairs correctly, against 55\% for pose alone, and both lose accuracy without images. But where motion capture exists, averaging the pressure of the most similar recorded poses, without images, beats HOPE and is on par with TouchAnything. When captured poses match, images still help both models, but only TouchAnything clearly beats this search.
We argue that a vision-to-touch model should be credited only for what it predicts better than hand pose alone. We release our toolkit so that this can be checked before predicted touch is used to train robots.
\par}
 \vspace{3mm}
 {\fontsize{9}{11}\selectfont\setlength{\parskip}{3pt}%
 \ifdefempty{\projectpage}{}{\linkline{\raisebox{-0.2em}{\includegraphics[width=.025\linewidth]{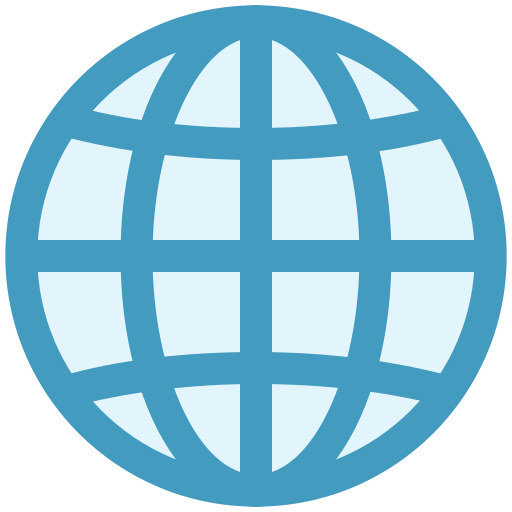}}}{Project Page:}{\projectpage}\par}
 \ifdefempty{\githubrepo}{}{\linkline{\raisebox{-0.2em}{\includegraphics[width=.025\linewidth]{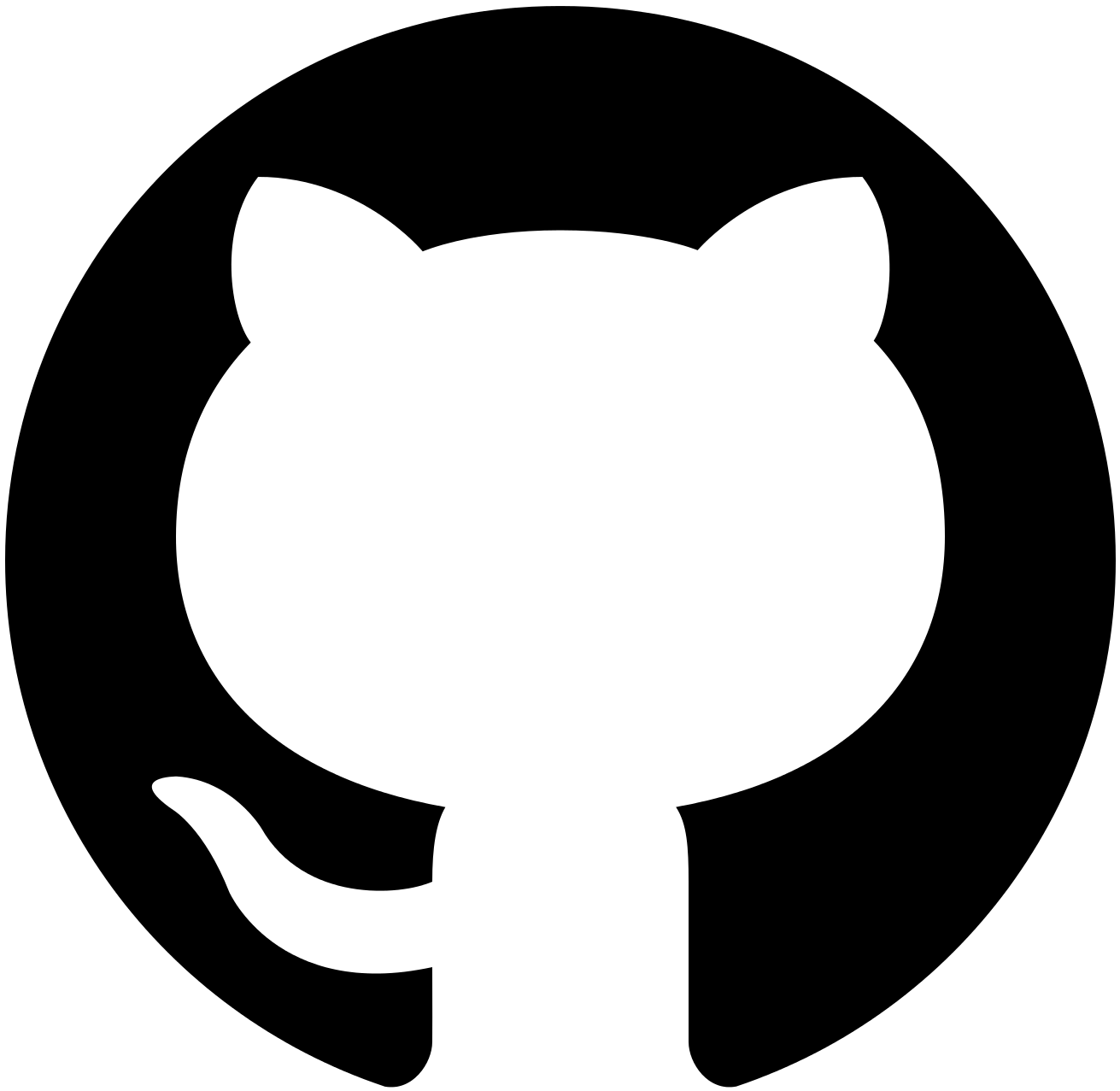}}}{GitHub Repo:}{\githubrepo}\par}
  \ifdefempty{\viewerpage}{}{\linkline{\raisebox{-0.2em}{\includegraphics[width=.025\linewidth]{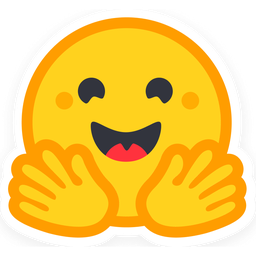}}}{Live Demo:}{\viewerpage}\par}
 \faEnvelope[regular]\enspace{\fontsize{7.92}{10}\selectfont\sffamily\bfseries Corresponding Author:}\enspace{\fontsize{9}{11}\selectfont\correspondingauthor}\hfill\textit{\reportversion}\par}
\end{tcolorbox}
}

\suppressfloats[t]   %
\begin{figure}[t!]
\centering
\includegraphics[width=\linewidth]{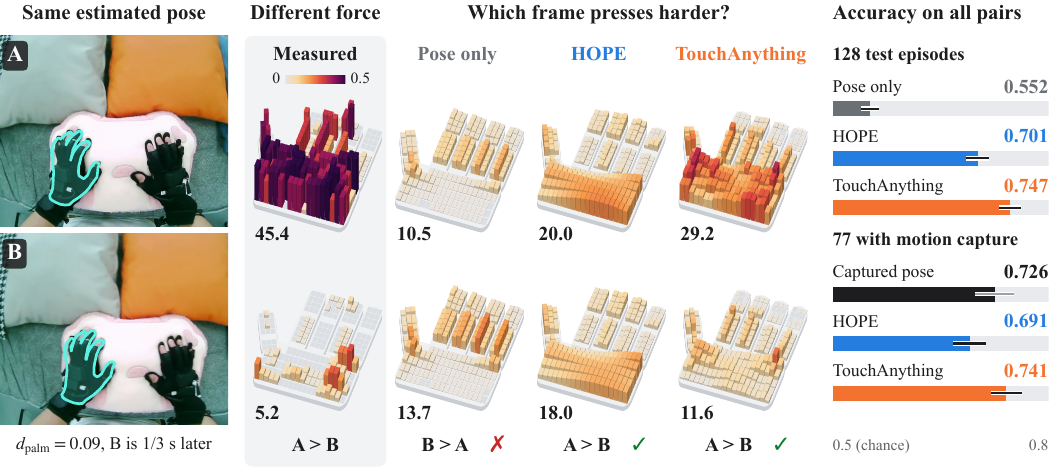}
\captionsetup{font=small,skip=4pt}
\caption{\textbf{Same estimated pose, different force.} Left: one hand in two nearly identical frames (cyan: estimated hand). Middle: each bar is one of the 217 glove cells, its height and colour show pressure, and numbers are totals. The pair is selected. Right: accuracy on all pairs matched by estimated pose, with 95\% CI. Both models clearly beat the estimated pose, but a look-up of motion-captured poses, without any image, beats HOPE and is on par with TouchAnything.}
\label{fig:teaser}
\end{figure}

\section{Introduction}
\label{sec:intro}
The same grasp can hold a paper cup or crush it, and only the force differs. Human video, from which robots increasingly learn, shows the grasp but not the force, and tactile gloves are too costly and cumbersome to wear at that scale~\cite{touchanything2026}. Recent models therefore learn to predict touch from egocentric video~\cite{egopressure2025,touchanything2026,jeon2026hope,egotac2026}. Their output is already used to teach robots: Ego2Contact feeds predicted touch to manipulation policies and reports higher success rates~\cite{ego2contact2026}. The more predicted touch replaces measured touch, the more it matters whether it is touch at all. Whether these models work is judged by overlap: how well the predicted pressure map covers the measured one.

An overlap score does not show what a model reads. On EgoTouch~\cite{touchanything2026}, we measure a volumetric IoU (V-IoU, the summed cell-wise minimum of both maps over the summed maximum) of \R{tm:TA_full:viou_pooled} for TouchAnything, the best model we test. A small network that sees only the hand joints reaches \R{tm:GA_artic:viou_pooled}. One constant map per hand, which sees neither image nor pose, reaches \R{j:floor}. Most of the score can be earned without looking at the image.

Hand pose is the most likely shortcut~\cite{geirhos2020shortcut}. It is easy to read from an image of a hand, and pressure follows it: a power grasp loads the palm, a pinch loads two fingertips, and grasp contact can be predicted from pose and object~\cite{contactdb,contactpose}. A model that only takes this shortcut adds little to hand-pose estimation, and its errors appear exactly where a sense of force is needed, when the same grasp is held lightly or firmly.

\sys therefore matches the pose and asks about force (Figure~\ref{fig:teaser}). It rests on three ideas. First, \emph{pose-matched pairs}: two frames of one hand with nearly the same estimated articulation but different measured pressure. Second, \emph{references}: a pose-only baseline and the same model retrained \emph{without pixels}, that is, on hand pose alone without the images, because no match is exact and the remaining pose difference must be paid for. Third, \emph{an independent pose}: joints from motion-capture gloves, which reveal force that a model appears to see but that is really hand shape the pose estimator missed.

The third idea changed our own conclusions. With the estimated pose alone, HOPE and TouchAnything look like models that read force. With captured poses, a look-up without any image ranks the same pairs better than HOPE and about as well as TouchAnything. When captured poses match, the gain from pixels shrinks but stays. Our contributions are:
\begin{itemize}[leftmargin=1.4em]
\item \leadin{A diagnostic benchmark.} Pose-matched pairs, two references and paired statistics measure how much better a model ranks force than hand pose allows. The pose-only reference is built once per dataset and shared by all models, so a new model needs no pose input of its own (Section~\ref{sec:audit}).
\item \leadin{A new reading of two recent models.} On EgoTouch with three seeds, HOPE and TouchAnything exceed the pose-only baseline by \absR{exc:matched:H1_hope-GA_artic} and \absR{diff:matched:TA_full-GA_artic}, and pixels contribute to this in both. Hiding hands and forearms costs far more than hiding an equal area around them, and both models use image change over time (Sections~\ref{sec:main} and~\ref{sec:mask}).
\item \leadin{A motion-capture check.} It separates force from pose that the estimator misses, and it narrows what the first two results can claim (Section~\ref{sec:mocap}).
\item \leadin{Limits and lessons.} We report how the answer depends on training-set size, what happens on a second dataset, how high the floor of overlap metrics is, and what we learned from predictions that failed (Sections~\ref{sec:scale} and~\ref{sec:metrics}, Appendix~\ref{app:lessons}).
\end{itemize}

\section{Related Work}
\label{sec:related}
\paragraph{Pressure from images.} Tactile gloves record how a hand grasps an object~\cite{sundaram2019stag}. Without one, contact forces have been estimated from tracked hands and objects~\cite{pham2018force} or learned by simulating their effect on the object~\cite{ehsani2020force}. PressureVision~\cite{pressurevision,pressurevisionpp} estimates hand pressure on a sensorised surface from RGB images. EgoPressure~\cite{egopressure2025} and EgoTactile~\cite{egotactile} move to egocentric views, and TouchAnything~\cite{touchanything2026} and OpenTouch~\cite{opentouch} to everyday scenes recorded with full-hand gloves. HOPE~\cite{jeon2026hope} predicts pressure on a MANO~\cite{mano} hand mesh from monocular video. Concurrent work extends the task to in-the-wild video~\cite{egotac2026}, bare hands~\cite{touchsight2026}, joint contact and force~\cite{egophi2026} and geometry-based interaction fields~\cite{tactohand2026}. These papers ask how accurate a map is. We ask what the map is based on.

\paragraph{Hands, contact and robots.} Networks reconstruct hands from images and video~\cite{pavlakos2024hamer,wilor,zhang2025hawor}, find hands in contact~\cite{shan2020hands} and use contact to refine a grasp~\cite{grady2021contactopt}. Hand-object datasets~\cite{taheri2020grab,fan2023arctic} record pose but not pressure. Vision-language-action models let robots act from images and instructions~\cite{kim2024openvla}, and low-bit versions reduce the memory they need on board~\cite{qiu2026agq,qiu2026twobits}. Their input does not show how hard to press. Pressure read from human video could supply this signal, if the prediction holds more than pose.

\paragraph{Pose as an input.} Pose-only inputs have been tested before. HOPE's own ablation~\cite{jeon2026hope} compares pose, pose sequences and images, and a single pose already gives most of its vertex F1 (0.616 of 0.680). Such tests average over all frames, where pose and force vary together. Two concurrent papers share our motivation. EgoMyo~\cite{egomyo2026} notes that hands with nearly identical appearance can exert different forces, and adds wrist electromyography as an input. Touch-JEPA~\cite{touchjepa2026} retrains its model without video and finds that hand geometry alone reaches a contact AUROC of 0.81, against 0.89 for the full model. To our knowledge, no earlier work evaluates force on frames with matched poses.

\paragraph{Testing for shortcuts.} Models can score well for the wrong reason, through dataset bias~\cite{torralba2011bias}, familiar backgrounds~\cite{beery2018terra} or cues that have little to do with the task~\cite{lapuschkin2019cleverhans}. In video, many actions can be recognised without motion~\cite{huang2018video,li2018resound}. Shortcut analyses~\cite{geirhos2020shortcut} test where a baseline with only the simpler information fails, as in single-view 3D~\cite{tatarchenko2019what}, language inference~\cite{gururangan2018annotation,poliak2018hypothesis,mccoy2019right} and texture bias~\cite{geirhos2019texture}. Others hold the shortcut fixed and change the answer~\cite{goyal2017vqa,gardner2020contrast,kaushik2020counterfactual}. We bring both ideas to hand pressure, where the simpler explanation is pose. We also hide parts of the image~\cite{zeiler2014visualizing}, and we retrain without pixels because a model tested on inputs it never saw in training can fail for that reason alone~\cite{hooker2019roar}. Our motion-capture check adds a warning to this line of work: a shortcut that is held fixed only as an \emph{estimate} is not held fixed.

\section{The \sys Audit}
\label{sec:audit}
\begin{figure}[t]
\includegraphics[width=\linewidth]{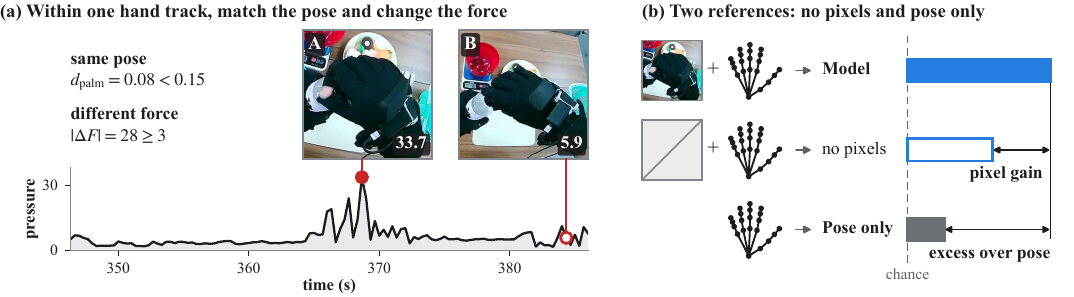}
\caption{\textbf{The audit.} (a) Two frames of one hand track form a matched pair if their poses nearly coincide and their measured pressures differ. The curve is the measured total pressure of a real test track. The pose-only baseline, HOPE and TouchAnything all rank this pair wrongly. (b) Each model is compared with itself retrained without pixels and with a pose-only baseline.}
\label{fig:audit}
\end{figure}

The audit combines pairs that pose can hardly rank with references that show how much the remaining pose difference still explains (Figure~\ref{fig:audit}). The pair test itself needs only the predicted pressure, the measured pressure and the hand joints. The version without pixels needs one more training run.

\subsection{Pose-Matched Pairs}
For a hand track with valid frames $t$, let $P_t \in \mathbb{R}^{21\times 3}$ be the 3D joints in a palm frame (origin at the wrist, axes from wrist to middle-finger base and from index to little-finger base), divided by the distance from the wrist to the middle-finger base, the palm length. This removes the global position and orientation of the hand and keeps its articulation. The pose difference between two frames is the largest joint displacement, in palm lengths:
\begin{equation}
\dpalm(t,t') = \max_{k} \lVert P_{t,k} - P_{t',k} \rVert_2 .
\end{equation}
Let $F_t$ be the measured total pressure over the 217 glove cells, in dataset units (each cell lies in $[0,1]$), and $\Delta F = F_t - F_{t'}$. Two frames of the same track are \emph{matched} if
\begin{equation}
\dpalm(t,t') < \epsilon = 0.15 \quad\text{and}\quad |\Delta F| \ge \delta = 3 .
\label{eq:match}
\end{equation}
The threshold $\delta$ is about a quarter of the mean total pressure on detected hands (\R{occ:force_det}). Both frames come from one track of one episode, so they share the hand, the glove and the scene, and usually the object.

As a second pose measure we use the largest vertex displacement between the MANO meshes~\cite{mano} fitted by WiLoR~\cite{wilor}, with global rotation removed. Its threshold of \R{eps_mesh_mm}\,mm keeps the same share of all pairs (\R{pair_fraction_pct}\%). Pairs that satisfy both thresholds are \emph{both-matched}. This measure comes from the same estimator as the joints and is not independent of them.

\subsection{Score, Excess over Pose and Pixel Gain}
\label{sec:score}
The force score $s_t$ of a frame is the predicted total pressure, weighted per cell by the contact probability if the model predicts one. A pair is ranked correctly if $s_t - s_{t'}$ and $\Delta F$ have the same sign. A tie counts one half. \emph{Pair accuracy} is the share of correctly ranked pairs. We compute it for every test episode with at least 30 pairs, average over three training seeds, and give 95\% confidence intervals (CIs) from 4{,}000 bootstrap resamples of the episodes. Comparisons between models are paired over the same episodes. Ranking needs no calibration, so models with different output scales can be compared.

Pose differences below $\epsilon$ still correlate with force, so a pose-only model scores above 0.5 on matched pairs. We therefore report two paired differences:
\begin{itemize}[leftmargin=1.4em]
\item The \emph{excess over pose} of a model is its gain over the pose-only baseline.
\item The \emph{pixel gain} of a model is its gain over the same model retrained without pixels, which still sees how the hand is posed.
\end{itemize}
The frame-wise model sees only pixels, so it has an excess over pose but no pixel gain.

\subsection{Models}
\label{sec:models}
All models use the same training episodes, and their checkpoints are selected on the same validation episodes. The joints come from the dataset release, which provides WiLoR estimates from the same video. Table~\ref{tab:models} gives an overview, and Appendices~\ref{app:S0} and~\ref{app:train} list losses, schedules and deviations from the official recipes.

\begin{table}[t]
\caption{\textbf{Audited models and their references.} All are trained on the same 1{,}422 episodes with three seeds.}
\label{tab:models}
\small
\begin{tabularx}{\linewidth}{@{}l>{\raggedright\arraybackslash}p{0.33\linewidth}>{\raggedright\arraybackslash}p{0.14\linewidth}>{\raggedright\arraybackslash}X@{}}
\toprule
Model & Input & Time window & Role \\
\midrule
Pose only & 21 joints, palm frame & one frame & reference for the excess over pose \\
Pose only, camera & 21 joints, camera frame & one frame & also sees hand orientation \\
Frame-wise & MoGe-2 features of the full frame & one frame & pixels without joints or time \\
HOPE & DINOv3 features of the hand crop, hand mesh, global pose & 10 frames, 3.3\,s & audited model \\
\quad no pixels & hand mesh, global pose & 10 frames, 3.3\,s & reference for the pixel gain \\
\quad no pixels, one frame & hand mesh, global pose & one frame & isolates pose over time \\
TouchAnything & DINOv2 tokens of the full frame, joints of both hands & 8 frames, 0.5\,s & audited model \\
\quad no pixels & joints of both hands & one frame & reference for the pixel gain \\
\bottomrule
\end{tabularx}
\end{table}

\paragraph{HOPE}\cite{jeon2026hope} is fine-tuned from its released checkpoint, which was trained on OpenTouch, PressureVision and two hand-object datasets but not on EgoTouch. The hand mesh comes from WiLoR, not from HOPE's default estimator, and a fixed matrix maps its vertices to the glove cells. The versions without pixels are fine-tuned in the same way with image features set to zero.

\paragraph{TouchAnything}\cite{touchanything2026} has no released weights, so we train it with the official code, on the main egocentric view only and for 12 epochs (25 in their paper). It reaches a V-IoU of \R{tm:TA_full:viou_pooled} on our test frames. Its authors report 0.431 on seen and 0.374 on unseen objects. It combines time in its image tokens only and reads the joints of each frame separately, so its version without pixels sees no motion.

\paragraph{Frame-wise} uses the output head of the pose-only baseline on frozen MoGe-2~\cite{moge2} features. HOPE uses DINOv3~\cite{dinov3} features and TouchAnything DINOv2~\cite{dinov2} features.

\subsection{Motion Capture as an Independent Pose}
\label{sec:mocapmethod}
The joints that match the pairs come from the same video as the models' input. If WiLoR misses a small change in hand shape, the pair counts as matched, and a model that sees the change in the image gets credit for reading force. EgoTouch also holds joints from motion-capture gloves in \R{j:mocap_eps} of our \R{n_test_eps} test episodes. We use them in two ways, without training a model:
\begin{itemize}[leftmargin=1.4em]
\item \leadin{Matching.} We apply Equation~\ref{eq:match} to the captured joints instead of the estimated ones, or to both.
\item \leadin{Look-up.} For a test frame we take the 50 training frames of the same hand with the closest captured pose and return their mean measured pressure. This is a pose-only predictor that does not depend on the estimator.
\end{itemize}

\subsection{Protocol and a Failed Validity Check}
\label{sec:protocol}
We fixed thresholds and decision rules on a 59-episode pilot and committed the protocol before training on the official split. One rule was a validity check: on matched pairs, the pose-only baseline had to stay near chance (lower CI bound at most 0.52). It did not (\R{matched:GA_artic} \CI{matched:GA_artic}), because poses within $\epsilon$ still differ a little and these differences carry some information about force. By our own rule this voids the confirmatory analysis. \textbf{All tests in this report are therefore post hoc, and we draw conclusions only from paired differences.} At $\epsilon=0.10$ the pose-only baseline falls to \R{sens_eps0.10:GA_artic} \CI{sens_eps0.10:GA_artic}, but this set has only \R{dose:GA_artic:0:n} episodes and a wide CI, so we do not count the check as passed.

The studies of TouchAnything, masking, pressure direction, training size, EgoTactile and motion capture were added after we had seen earlier results. We added each of them to the protocol before its run, with our predictions, if any. Appendix~\ref{app:ledger} lists every prediction with its outcome, and Appendix~\ref{app:lessons} discusses the most important ones that failed.

\section{Experiments}
\label{sec:exp}
\paragraph{Data.} We use EgoTouch~\cite{touchanything2026} and its official split file (2{,}228 episodes), restricted to the episodes we could download and process: 1{,}422 for training, 172 for validation and \R{n_test_eps} for testing, sampled at 3\,Hz (Appendix~\ref{app:data}). The test episodes contain \R{npairs:matched} matched pairs, and \R{matched:GA_artic:n} episodes have at least 30. The subset with unseen objects is the least complete (78 of 147 episodes), so we report it separately and read it with caution.

\begin{figure}[t]
\includegraphics[width=\linewidth]{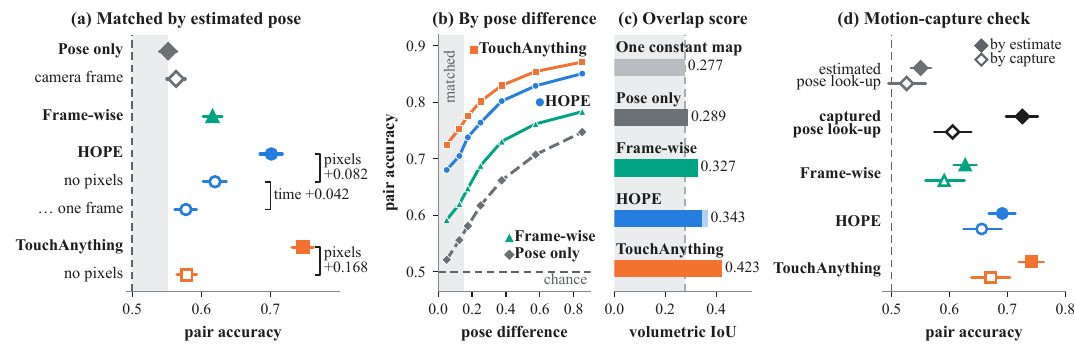}
\caption{\textbf{Accuracy on EgoTouch.} (a) Pairs matched by estimated pose, mean of three seeds with 95\% CI. The band is what articulation alone explains. (b) All pairs with $|\Delta F|\ge 3$, by pose difference in palm lengths. (c) V-IoU over all test frames. The band is the score of one constant map per hand. The light end of HOPE's bar is added when frames without a detected hand take the map of the nearest detected frame. (d) Test frames with motion capture, on pairs matched by estimated (filled) or captured (open) pose.}
\label{fig:results}
\end{figure}

\subsection{Do Models Rank Force Better than the Estimated Pose Allows?}
\label{sec:main}
\paragraph{Pose explains little on matched pairs, but not nothing.} The pose-only baseline reaches \R{matched:GA_artic} (Figure~\ref{fig:results}a). Its accuracy falls from \R{dose:GA_artic:6} for the most different poses to \R{dose:GA_artic:0} for $\dpalm<0.10$ (Figure~\ref{fig:results}b). HOPE and TouchAnything fall too, but stay far above.

\paragraph{HOPE gains from pixels and, without them, from hand motion.} It exceeds the pose-only baseline by \absR{exc:matched:H1_hope-GA_artic} (Table~\ref{tab:gains}). Without pixels its accuracy drops by \absR{diff:matched:H1_hope-H1_hope_nopix} \absCI{diff:matched:H1_hope-H1_hope_nopix}, and every seed shows this drop. Cutting the pixel-free model to a single frame costs another \absR{diff:matched:H1_hope_nopix-nopix_T1}. This model sees no image, so the second loss reflects how the estimated pose changes over the 3.3\,s window. The phase of the task may explain part of it: telling the pose-only baseline where in the episode a frame lies adds \absR{sens:matched:all:GA_time-GA_artic}. The global pose of the hand adds \absR{diff:matched:H1_hope_nopix-nopix_noRt}.

\paragraph{TouchAnything gains most from pixels.} It is the most accurate model, \absR{diff:matched:H1_hope-TA_full} above HOPE, with an excess over pose of \absR{diff:matched:TA_full-GA_artic}. It also leads the strongest model without pixels, HOPE's (\R{matched:H1_hope_nopix}), by \absR{exc:matched:TA_full-H1_hope_nopix}. Removing its pixels costs \absR{diff:matched:TA_full-TA_nopix} \absCI{diff:matched:TA_full-TA_nopix}. This is twice the loss of HOPE, but the two losses are not directly comparable: HOPE without pixels still sees motion and TouchAnything does not. Over its own single-frame version without pixels, HOPE gains \absR{xs:matched:H1_hope-nopix_T1}.

\paragraph{The frame-wise model adds less.} Its excess over pose is \absR{diff:matched:V_vis-GA_artic} \absCI{diff:matched:V_vis-GA_artic}, less than half that of HOPE. Against the baseline that also sees hand orientation, it is not significant under the three strictest matching rules (Table~\ref{tab:gains}), so part of it may be viewpoint.

\begin{table}[t]
\caption{\textbf{The gains of HOPE and TouchAnything hold under stricter matching and on unseen objects.} Gain in pair accuracy over the reference named in each row. Bold: 95\% CI excludes 0 (CIs are in Appendix~\ref{app:S2}, conservative ones for HOPE over pose). Both: palm- and mesh-matched. Strict: camera-frame joints also within 0.30 palm lengths. Unseen: test objects not seen in training.}
\label{tab:gains}
\centering\small\setlength{\tabcolsep}{8pt}
\begin{tabular}{@{}lcccccc@{}}
\toprule
Gain over & Matched & Mesh & Both & $\epsilon{=}0.10$ & Strict & Unseen \\
\midrule
\multicolumn{7}{@{}l}{\emph{HOPE}}\\
\,pose only, palm & \R{exc:matched:H1_hope-GA_artic:b} & \R{exc:matched_mesh:H1_hope-GA_artic:b} & \R{exc:matched_both:H1_hope-GA_artic:b} & \R{exc:sens_eps0.10:H1_hope-GA_artic:b} & \R{exc:strict_matched:H1_hope-GA_artic:b} & \R{exc:unseen:H1_hope-GA_artic:b} \\
\,pose only, camera & \R{exc:matched:H1_hope-GC_cam:b} & \R{exc:matched_mesh:H1_hope-GC_cam:b} & \R{exc:matched_both:H1_hope-GC_cam:b} & \R{exc:sens_eps0.10:H1_hope-GC_cam:b} & \R{exc:strict_matched:H1_hope-GC_cam:b} & \R{exc:unseen:H1_hope-GC_cam:b} \\
\,no pixels & \R{diff:matched:H1_hope-H1_hope_nopix:b} & \R{diff:matched_mesh:H1_hope-H1_hope_nopix:b} & \R{diff:matched_both:H1_hope-H1_hope_nopix:b} & \R{diff:sens_eps0.10:H1_hope-H1_hope_nopix:b} & \R{sens:strict_cam:all:H1_hope-H1_hope_nopix:b} & \R{sens:matched:unseen:H1_hope-H1_hope_nopix:b} \\
\addlinespace[2pt]
\multicolumn{7}{@{}l}{\emph{HOPE without pixels}}\\
\,one frame & \R{diff:matched:H1_hope_nopix-nopix_T1:b} & \R{diff:matched_mesh:H1_hope_nopix-nopix_T1:b} & \R{diff:matched_both:H1_hope_nopix-nopix_T1:b} & \R{diff:sens_eps0.10:H1_hope_nopix-nopix_T1:b} & \R{sens:strict_cam:all:H1_hope_nopix-nopix_T1:b} & \R{sens:matched:unseen:H1_hope_nopix-nopix_T1:b} \\
\,no global pose & \R{diff:matched:H1_hope_nopix-nopix_noRt:b} & \R{diff:matched_mesh:H1_hope_nopix-nopix_noRt:b} & \R{diff:matched_both:H1_hope_nopix-nopix_noRt:b} & \R{diff:sens_eps0.10:H1_hope_nopix-nopix_noRt:b} & \R{sens:strict_cam:all:H1_hope_nopix-nopix_noRt:b} & \R{sens:matched:unseen:H1_hope_nopix-nopix_noRt:b} \\
\addlinespace[2pt]
\multicolumn{7}{@{}l}{\emph{TouchAnything}}\\
\,pose only, palm & \R{diff:matched:TA_full-GA_artic:b} & \R{diff:matched_mesh:TA_full-GA_artic:b} & \R{diff:matched_both:TA_full-GA_artic:b} & \R{diff:sens_eps0.10:TA_full-GA_artic:b} & \R{sens:strict_cam:all:TA_full-GA_artic:b} & \R{sens:matched:unseen:TA_full-GA_artic:b} \\
\,pose only, camera & \R{diff:matched:TA_full-GC_cam:b} & \R{diff:matched_mesh:TA_full-GC_cam:b} & \R{diff:matched_both:TA_full-GC_cam:b} & \R{diff:sens_eps0.10:TA_full-GC_cam:b} & \R{sens:strict_cam:all:TA_full-GC_cam:b} & \R{sens:matched:unseen:TA_full-GC_cam:b} \\
\,no pixels & \R{diff:matched:TA_full-TA_nopix:b} & \R{diff:matched_mesh:TA_full-TA_nopix:b} & \R{diff:matched_both:TA_full-TA_nopix:b} & \R{diff:sens_eps0.10:TA_full-TA_nopix:b} & \R{sens:strict_cam:all:TA_full-TA_nopix:b} & \R{sens:matched:unseen:TA_full-TA_nopix:b} \\
\addlinespace[2pt]
\multicolumn{7}{@{}l}{\emph{Frame-wise}}\\
\,pose only, palm & \R{diff:matched:V_vis-GA_artic:b} & \R{diff:matched_mesh:V_vis-GA_artic:b} & \R{diff:matched_both:V_vis-GA_artic:b} & \R{diff:sens_eps0.10:V_vis-GA_artic:b} & \R{sens:strict_cam:all:V_vis-GA_artic:b} & \R{sens:matched:unseen:V_vis-GA_artic:b} \\
\,pose only, camera & \R{diff:matched:V_vis-GC_cam:b} & \R{diff:matched_mesh:V_vis-GC_cam:b} & \R{diff:matched_both:V_vis-GC_cam:b} & \R{diff:sens_eps0.10:V_vis-GC_cam:b} & \R{sens:strict_cam:all:V_vis-GC_cam:b} & \R{sens:matched:unseen:V_vis-GC_cam:b} \\
\midrule
episodes & \R{diff:matched:V_vis-GA_artic:n} & \R{diff:matched_mesh:V_vis-GA_artic:n} & \R{diff:matched_both:V_vis-GA_artic:n} & \R{diff:sens_eps0.10:V_vis-GA_artic:n} & \R{sens:strict_cam:all:V_vis-GA_artic:n} & \R{sens:matched:unseen:V_vis-GA_artic:n} \\
\bottomrule
\end{tabular}

\end{table}

\paragraph{The gains do not come from nearby frames or from contact alone.} HOPE and TouchAnything exceed both pose-only baselines and their own versions without pixels in every column of Table~\ref{tab:gains}. The pixel gains also hold for other values of $\epsilon$ and $\delta$ and under a bootstrap over tasks (Appendices~\ref{app:S2} and~\ref{app:S8}). They remain for frames at least 3.3\,s apart, which never share a window (\absR{j:gap_ge3.3s:H1_hope-H1_hope_nopix} and \absR{j:gap_ge3.3s:TA_full-TA_nopix}), and when both totals reach 3, so that the hand is loaded in both frames (\absR{j:load3:H1_hope-H1_hope_nopix} and \absR{j:load3:TA_full-TA_nopix}). TouchAnything's excess over pose is smaller on unseen objects (\absR{sens:matched:unseen:TA_full-GA_artic}) than on seen ones (\absR{sens:matched:seen:TA_full-GA_artic}).

\begin{figure}[t]
\includegraphics[width=\linewidth]{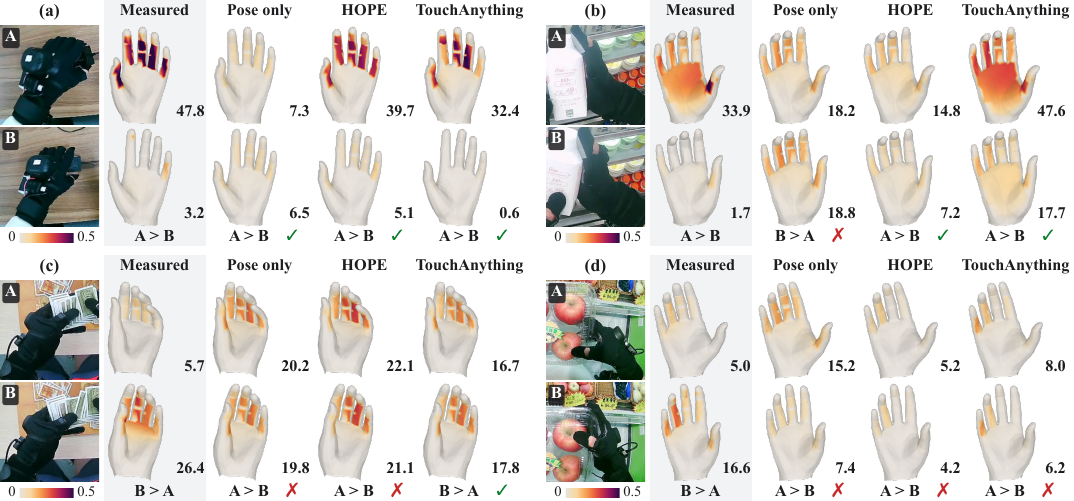}
\caption{\textbf{Matched pairs with every outcome.} Crops of frames A and B, the measured map and the maps of three models, averaged over three seeds. Numbers are total pressure. All maps share the colour scale of Figure~\ref{fig:teaser}. (a) All models are right. (b) Only the pose-only baseline is wrong. (c) Only TouchAnything is right. (d) All three models are wrong. The pairs are selected and do not reflect average accuracy. Appendix~\ref{app:pairs} shows nine more.}
\label{fig:examples}
\end{figure}

\subsection{Is It Force, or Pose that the Estimator Misses?}
\label{sec:mocap}
Table~\ref{tab:mocap} repeats the audit on the test frames that have motion capture.

\begin{table}[t]
\caption{\textbf{Motion-capture check.} Pair accuracy and paired differences with 95\% CI. All pairs have $|\Delta F|\ge 3$. The strict threshold of \R{j:eps_q} on captured joints keeps the same share of pairs as $\epsilon=0.15$ does on estimated joints.}
\label{tab:mocap}
\centering\begin{adjustbox}{max width=\linewidth}\footnotesize
\begin{tabular}{@{}lllll@{}}\toprule
Pairs matched by & estimated pose & captured pose & both & captured pose, strict\\\midrule
\multicolumn{5}{@{}l}{\emph{Accuracy}}\\
\quad look-up, estimated pose & \R{j:moc_ref:knn_wil} \CI{j:moc_ref:knn_wil} & \R{j:moc:knn_wil} \CI{j:moc:knn_wil} & \R{j:moc_both:knn_wil} \CI{j:moc_both:knn_wil} & \R{j:moc_q:knn_wil} \CI{j:moc_q:knn_wil}\\
\quad look-up, captured pose & \R{j:moc_ref:knn_moc} \CI{j:moc_ref:knn_moc} & \R{j:moc:knn_moc} \CI{j:moc:knn_moc} & \R{j:moc_both:knn_moc} \CI{j:moc_both:knn_moc} & \R{j:moc_q:knn_moc} \CI{j:moc_q:knn_moc}\\
\quad Frame-wise & \R{j:moc_ref:V_vis} \CI{j:moc_ref:V_vis} & \R{j:moc:V_vis} \CI{j:moc:V_vis} & \R{j:moc_both:V_vis} \CI{j:moc_both:V_vis} & \R{j:moc_q:V_vis} \CI{j:moc_q:V_vis}\\
\quad HOPE & \R{j:moc_ref:H1_hope} \CI{j:moc_ref:H1_hope} & \R{j:moc:H1_hope} \CI{j:moc:H1_hope} & \R{j:moc_both:H1_hope} \CI{j:moc_both:H1_hope} & \R{j:moc_q:H1_hope} \CI{j:moc_q:H1_hope}\\
\quad TouchAnything & \R{j:moc_ref:TA_full} \CI{j:moc_ref:TA_full} & \R{j:moc:TA_full} \CI{j:moc:TA_full} & \R{j:moc_both:TA_full} \CI{j:moc_both:TA_full} & \R{j:moc_q:TA_full} \CI{j:moc_q:TA_full}\\
\multicolumn{5}{@{}l}{\emph{Pixel gain}}\\
\quad HOPE & \R{j:moc_ref:H1_hope-H1_hope_nopix} \CI{j:moc_ref:H1_hope-H1_hope_nopix} & \R{j:moc:H1_hope-H1_hope_nopix} \CI{j:moc:H1_hope-H1_hope_nopix} & \R{j:moc_both:H1_hope-H1_hope_nopix} \CI{j:moc_both:H1_hope-H1_hope_nopix} & \R{j:moc_q:H1_hope-H1_hope_nopix} \CI{j:moc_q:H1_hope-H1_hope_nopix}\\
\quad TouchAnything & \R{j:moc_ref:TA_full-TA_nopix} \CI{j:moc_ref:TA_full-TA_nopix} & \R{j:moc:TA_full-TA_nopix} \CI{j:moc:TA_full-TA_nopix} & \R{j:moc_both:TA_full-TA_nopix} \CI{j:moc_both:TA_full-TA_nopix} & \R{j:moc_q:TA_full-TA_nopix} \CI{j:moc_q:TA_full-TA_nopix}\\
\multicolumn{5}{@{}l}{\emph{Gain over the captured look-up}}\\
\quad Frame-wise & \R{j:moc_ref:V_vis-knn_moc} \CI{j:moc_ref:V_vis-knn_moc} & \R{j:moc:V_vis-knn_moc} \CI{j:moc:V_vis-knn_moc} & \R{j:moc_both:V_vis-knn_moc} \CI{j:moc_both:V_vis-knn_moc} & \R{j:moc_q:V_vis-knn_moc} \CI{j:moc_q:V_vis-knn_moc}\\
\quad HOPE & \R{j:moc_ref:H1_hope-knn_moc} \CI{j:moc_ref:H1_hope-knn_moc} & \R{j:moc:H1_hope-knn_moc} \CI{j:moc:H1_hope-knn_moc} & \R{j:moc_both:H1_hope-knn_moc} \CI{j:moc_both:H1_hope-knn_moc} & \R{j:moc_q:H1_hope-knn_moc} \CI{j:moc_q:H1_hope-knn_moc}\\
\quad TouchAnything & \R{j:moc_ref:TA_full-knn_moc} \CI{j:moc_ref:TA_full-knn_moc} & \R{j:moc:TA_full-knn_moc} \CI{j:moc:TA_full-knn_moc} & \R{j:moc_both:TA_full-knn_moc} \CI{j:moc_both:TA_full-knn_moc} & \R{j:moc_q:TA_full-knn_moc} \CI{j:moc_q:TA_full-knn_moc}\\
\midrule
pairs & \R{j:moc_ref:n_pairs} & \R{j:moc:n_pairs} & \R{j:moc_both:n_pairs} & \R{j:moc_q:n_pairs}\\
episodes & \R{j:moc_ref:TA_full:n} & \R{j:moc:TA_full:n} & \R{j:moc_both:TA_full:n} & \R{j:moc_q:TA_full:n}\\
\bottomrule\end{tabular}

\end{adjustbox}
\end{table}

\paragraph{Matching the estimated pose leaves real pose differences.} On pairs matched by estimated pose, the median difference of the captured poses is \R{j:dmoc_median} palm lengths, far above $\epsilon$. This difference predicts force. The look-up with estimated joints scores \R{j:moc_ref:knn_wil}, like the pose-only baseline. With captured joints it reaches \R{j:moc_ref:knn_moc}, more than HOPE on the same pairs (\R{j:moc_ref:H1_hope}) and not significantly less than TouchAnything (\R{j:moc_ref:TA_full}). Much of what the models add to the estimated pose may thus be better pose.

\paragraph{Pixels still help when captured poses match.} On pairs matched by captured pose, the pixel gain is \absR{j:moc:H1_hope-H1_hope_nopix} \absCI{j:moc:H1_hope-H1_hope_nopix} for HOPE and \absR{j:moc:TA_full-TA_nopix} \absCI{j:moc:TA_full-TA_nopix} for TouchAnything. TouchAnything also beats the look-up of captured poses, by \absR{j:moc:TA_full-knn_moc} \absCI{j:moc:TA_full-knn_moc}. For HOPE and the frame-wise model this is not significant.

\paragraph{The evidence for HOPE is weaker.} When estimated and captured poses both match (\R{j:moc_both:TA_full:n} episodes), both pixel gains remain, but neither model significantly beats the look-up. The strict threshold leaves \R{j:moc_q:TA_full:n} episodes. There the look-up is near chance (\R{j:moc_q:knn_moc}) and both models beat it. The pixel gain of TouchAnything holds, but that of HOPE is not significant (\R{j:moc_q:H1_hope-H1_hope_nopix} \CI{j:moc_q:H1_hope-H1_hope_nopix}), against our prediction. The pixel gain, above all HOPE's, may partly reflect errors of the estimated pose.

\subsection{Where Does the Signal Come From?}
\label{sec:mask}
\begin{figure}[t]
\includegraphics[width=\linewidth]{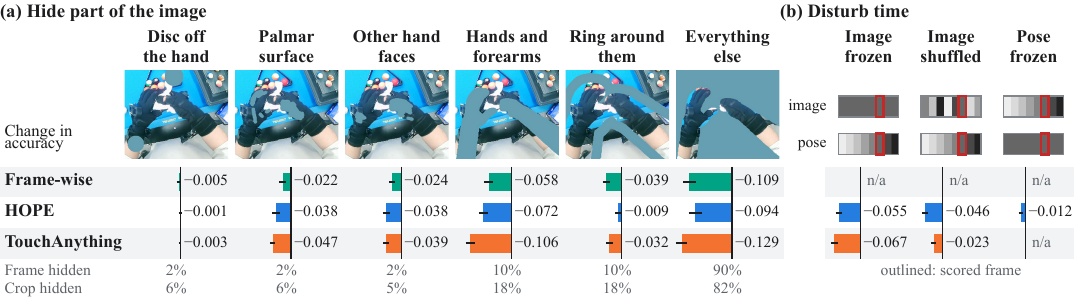}
\caption{\textbf{Hiding the hand costs more than hiding an equal area around it, and both video models use image change.} Change in matched accuracy, with 95\% CI, when part of the input is hidden or disturbed at test time. (a) Masks on a real frame, with the typical hidden share of the frame and of HOPE's hand crop. HOPE sees only this crop, and its disc lies inside it. The two partial hand masks overlap. Hiding everything else takes the image far from the training data. (b) All other frames of the window take the image of the scored frame, swap their images, or take its pose. Strips run from light to dark in time. n/a: the frame-wise model sees neither time nor pose, and TouchAnything reads the joints of each frame separately.}
\label{fig:masks}
\end{figure}

At test time we fill parts of the image with the mean colour of the frame (Figure~\ref{fig:masks}a). No model was trained on such images, so part of each loss may come from the unusual input. The shares below are upper bounds for what a region contributes, and we rely on the contrast between equal areas.

\paragraph{The hand matters more than an equal area around it.} Hiding the palmar surface costs HOPE \absR{i1:matched:delta[H1_hope]/contact-clean} and TouchAnything \absR{tam:matched:delta[TA_full]/contact-clean}. Hiding both hands and forearms removes \R{i1:matched:share[H1_hope]/handarm}\% of the pixel gain of HOPE and \R{tam:matched:share/handarm}\% of that of TouchAnything. Only TouchAnything keeps a significant gain (\absR{tam:matched:gain[TA_full-TA_nopix]/handarm}), which may come from the scene, from fingers that the mask misses, or from its moving outline. A ring of the same area, 25 pixels outside this mask, leaves the contact visible and costs every model significantly less: \R{i1:matched:share[H1_hope]/nearhand}\% of the pixel gain of HOPE (paired difference \absR{i1:matched:delta[H1_hope]/handarm-nearhand}) and \R{tam:matched:share/nearhand}\% of that of TouchAnything (\absR{tam:matched:delta[TA_full]/handarm-nearhand}). Discs with the area of the palmar mask cost at most \absR{i1:matched:delta[V_vis]/crop_bg-clean}.

\paragraph{Hiding everything else is not a clean test of the scene.} It costs every model more than hiding the hand, but it covers \R{tap:area_pct/keep_handarm}\% of the frame, and the frame-wise model falls below the pose-only baseline although it still sees both hands. Such images are too unlike the training data~\cite{hooker2019roar} to tell us about the scene.

\paragraph{Both video models use image change.} Giving all other frames of the window the image of the scored frame costs HOPE \absR{i1:matched:delta[H1_hope]/own_pix-window}, or \R{i1:matched:share[H1_hope]/own_pix}\% of its pixel gain, over a 3.3\,s window, and TouchAnything \absR{i1:matched:delta[TA_full]/own_pix-window}, or \R{i1:matched:share[TA_full]/own_pix}\%, over 0.5\,s (Figure~\ref{fig:masks}b). Shuffling the other images costs \absR{i1:matched:delta[H1_hope]/mix_pix-window} and \absR{i1:matched:delta[TA_full]/mix_pix-window}, so their order matters too. For HOPE both tests also break the match of image and pose, but so does freezing the pose, which costs only \absR{i1:matched:delta[H1_hope]/own_pose-window}.

\subsection{Do Models Follow Where the Pressure Moves?}
\label{sec:spatial}
\begin{figure}[t]
\begin{minipage}[c]{0.56\linewidth}
\includegraphics[width=\linewidth]{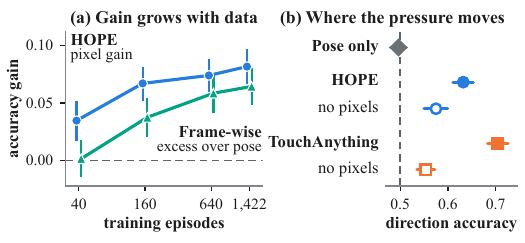}
\end{minipage}\hfill
\begin{minipage}[c]{0.41\linewidth}
\caption{(a) \textbf{Gain against training-set size}: pixel gain for HOPE, excess over pose for the frame-wise model. (b) \textbf{Direction accuracy}: share of pairs whose predicted centre of pressure shifts the way the measured one does. Bars are 95\% CIs. Dashed lines mark no gain and chance.}
\label{fig:extra}
\end{minipage}
\end{figure}

Total pressure says how hard a hand presses, not where. We take pairs with $\dpalm<\epsilon$ whose totals both reach 3 and whose measured centre of pressure moves by at least two glove cells (\R{sp:matched:n_pairs} pairs), and ask whether the predicted centre shifts in the same direction (positive dot product, Figure~\ref{fig:extra}b). The pose-only baseline is at chance (\R{sp:matched:GA_artic}). HOPE reaches \R{sp:matched:H1_hope} and loses \absR{sp:matched:H1_hope-H1_hope_nopix} without pixels. TouchAnything reaches \R{spta:matched:TA_full} and loses \absR{spta:matched:TA_full-TA_nopix}. Both stay above chance without pixels, so their richer pose input also carries some direction. Both losses remain when the two totals differ by less than 3 (\absR{sp:matched_forcebal:H1_hope-H1_hope_nopix} and \absR{spta:matched_forcebal:TA_full-TA_nopix}), where the total cannot give the direction away. The frame-wise model gains \absR{sp:matched:V_vis-GA_artic} over pose on all these pairs, but nothing significant when the totals are similar. We did not repeat this test with captured poses.

\subsection{When Does the Answer Change?}
\label{sec:scale}
\paragraph{Training data.} We retrained on nested subsets of 40, 160 and 640 episodes with the same number of gradient steps (Figure~\ref{fig:extra}a). With 40 episodes the frame-wise model gains nothing over pose (\R{scale40:matched:V_vis-GA_artic} \CI{scale40:matched:V_vis-GA_artic}), so an audit on a small training set can miss visual force reading. HOPE, pretrained on other pressure data, already gains \absR{scale40:matched:H1_hope-H1_hope_nopix} from pixels.

\paragraph{Second dataset.} We repeated the frame-wise comparison on EgoTactile~\cite{egotactile}, which has a different glove, sensor layout, subjects and scene. We had used our split of it in earlier experiments, and its pressure is log-scaled here. On gloved test subjects the pose-only baseline scores \R{et:gloved:matched:GA_artic}, which again fails our validity check. The excess over it is \absR{et:gloved:matched:V_vis-GA_artic} \absCI{et:gloved:matched:V_vis-GA_artic}, with the sign we predicted. The hand detector fails on the black glove in \R{etx:fallback_pct}\% of these pairs, which use fallback boxes. Pairs with detected hands only give \absR{ets:log_det1:V_vis-GA_artic} \absCI{ets:log_det1:V_vis-GA_artic}. There are only four gloved test subjects, and for one the gain is not significant. The bare-hand test subject (Appendix~\ref{app:S5}) is a weak test, because its labels come from the other, gloved hand.

\subsection{What Do Overlap Metrics Miss?}
\label{sec:metrics}
\paragraph{Their floor is high.} V-IoU ranks the four main models in the same order as the audit, and it also falls without pixels, from \R{tm:H1_hope:viou_pooled} to \R{tm:H1_hope_nopix:viou_pooled} for HOPE and from \R{tm:TA_full:viou_pooled} to \R{tm:TA_nopix:viou_pooled} for TouchAnything. But one constant map per hand, the scaled mean of the training maps, reaches \R{j:floor}, which is \R{j:floor_share_TA}\% of the best score, and the pose-only baseline adds only 0.012 to it (Figure~\ref{fig:results}c). A V-IoU that is reported without this floor looks better than it is.

\paragraph{Other measures separate pose from vision more clearly.} The correlation of predicted and measured total pressure is \R{tm:GA_artic:tot_r} for the pose-only baseline and \R{tm:TA_full:tot_r} for TouchAnything. Matching by estimated pose sharpens the test: the pixel gain is larger there than on pairs with clearly different poses, \absR{diff:matched:H1_hope-H1_hope_nopix} against \absR{diff:positive_control:H1_hope-H1_hope_nopix} for HOPE and \absR{diff:matched:TA_full-TA_nopix} against \absR{diff:positive_control:TA_full-TA_nopix} for TouchAnything.

\paragraph{They mix force with detection.} HOPE returns an empty map on the \R{occ:share}\% of frames without a detected hand. Copying the map of the nearest detected frame raises its V-IoU from \R{tm:H1_hope:viou_pooled} to \R{tm:H1_hope:hold_viou_pooled}. Over \R{xs:taun11:matched} models, the rankings by V-IoU and by pair accuracy agree in part (Kendall's $\tau=\R{xs:tau11:matched}$, \R{xs:tau11held:matched} with copied maps).

\section{Using the Audit}
\label{sec:release}
\subsection{A Minimal Audit for a New Model or Benchmark}
We suggest four additions to overlap metrics, in order of cost:
\begin{enumerate}[leftmargin=1.6em]
\item \leadin{Report the floor.} Score one constant map per hand with the same metric. This needs no training.
\item \leadin{Build a pose-only reference once per dataset}, with a time window if the audited models have one. All models share it, and they need no pose input themselves. It can be a small network or, without training, a look-up of similar poses: on estimated joints they score \R{j:moc_ref:GA_artic} and \R{j:moc_ref:knn_wil} on the same pairs.
\item \leadin{Report the paired excess over it on pose-matched pairs}, for total pressure and for the direction in which the centre of pressure shifts, with CIs over episodes or tasks.
\item \leadin{Measure hand pose independently of the video}, match and rank pairs with it too, and count as force only what remains.
\end{enumerate}

\subsection{Release}
The project page, the repository and the live demo offer:
\begin{itemize}[leftmargin=1.4em]
\item \leadin{The audit package}: matching, pair accuracy, intervals, paired differences and the pose look-up, in Python with NumPy as its only dependency.
\item \leadin{The benchmark on EgoTouch}: the list of all \R{npairs:matched} matched pairs and the scores of the pose-only reference for three seeds.
\item \leadin{The main results} of this report with their intervals, and an interactive website, where readers can watch two test videos next to the measured pressure of both gloves in 3D, rank pairs against the models and hide parts of the image.
\item \leadin{A live demo} with six one-minute test recordings: measured pressure and three models on four 3D gloves.
\end{itemize}
The repository does not include the training and masking code, the full predictions of the other models or the protocol. Datasets, third-party weights and hand-model files must come from their owners.

\paragraph{Scoring another model.} On EgoTouch, a model needs no hand pose: \texttt{egotouch.score(pred)} takes its predicted total pressure at every tenth video frame and returns its pair accuracy and its excess over pose. On other data, the package needs three arrays per hand track: 3D joints, the measured total pressure, and the score of each model. The call \texttt{audit(tracks, "mine", pose\_only="pose")} returns the pair accuracies, the excess over pose and, if a version without pixels is given, the pixel gain.

\paragraph{Cost.} Recomputing all results from stored predictions needs no GPU. Training everything from scratch takes 126 runs (Table~\ref{tab:jobs}) and an estimated 2\,TB of disk.

\paragraph{Third-party terms.} HOPE's code and checkpoints and the EgoTactile dataset are released under CC BY-NC 4.0, and the MoGe-2 weights we use under CC BY-NC-SA 4.0. MANO and DINOv3 have their own licenses. The TouchAnything project, which releases EgoTouch, is under the MIT License; the dataset page itself stated no license when we checked it. Weights fine-tuned from HOPE inherit its non-commercial terms.

\section{Limitations}
\label{sec:limits}
\paragraph{What the excess shows.} A positive excess means that a model ranks force better than the estimated pose allows. It does not name the cue, which may be skin, glove or object deformation, motion, or, as motion capture shows, finer hand shape.
\paragraph{The motion-capture check.} Captured joints have errors too, the look-up is a simple reader of pose, and no model was retrained with captured joints. A trained baseline on captured joints could be stronger than the look-up, which would narrow our conclusions further.
\paragraph{Scope.} We audit two recent models on one dataset, and only the frame-wise model on a second. Most hands are gloved, which changes how skin looks. We trained TouchAnything ourselves, with one camera and fewer epochs than its authors. Only test episodes with at least 30 matched pairs count, which favours long recordings with repeated grasps. We test total pressure and the direction in which its centre shifts, not the full map.

\section{Conclusion}
Do vision-to-touch models see force or only hand pose? On EgoTouch, HOPE and TouchAnything see more than the estimated pose, and their pixels carry this gain. A large part of it can still be pose, because captured poses alone rank the same pairs about as well. When captured poses match, pixels still help both models, and TouchAnything beats a look-up of captured poses. Overlap scores show none of this, since a constant map already reaches two thirds of the best one. We therefore argue that a vision-to-touch model should be credited only for what it predicts better than hand pose alone, with a pose that is measured independently of the video where possible. This takes one pose-only reference per dataset, and our toolkit computes the comparison for any model, before its predictions are used to train robots.

\setlength{\bibsep}{1.6pt plus 1pt}
\bibliographystyle{plainnat}
\bibliography{references}

@inproceedings{jeon2026hope,
  title     = {{HOPE}: Hand-Object Pressure Estimation from Monocular Videos},
  author    = {Jeon, Subin and Kim, Byungjun and Joo, Hanbyul},
  booktitle = {NeurIPS},
  year      = {2026}
}

@article{touchanything2026,
  title   = {{TouchAnything}: A Dataset and Framework for Bimanual Tactile Estimation from Egocentric Video},
  author  = {Zhou, Jianyi and Gao, Ziteng and Hong, Feiyang and Liu, Zirui and Zhang, Guannan and Dai, Weisheng and Zhen, Ruichen and Lyu, Chuqiao and Wu, Haotian and Mao, Yinian and Wang, Xushi and Jiang, Yuxiang and Ding, Wenbo and Yang, Shuo},
  journal = {arXiv preprint arXiv:2605.13083},
  year    = {2026}
}

@inproceedings{egopressure2025,
  title     = {{EgoPressure}: A Dataset for Hand Pressure and Pose Estimation in Egocentric Vision},
  author    = {Zhao, Yiming and Kwon, Taein and Streli, Paul and Pollefeys, Marc and Holz, Christian},
  booktitle = {CVPR},
  pages     = {27727--27738},
  year      = {2025}
}

@inproceedings{pressurevision,
  title     = {{PressureVision}: Estimating Hand Pressure from a Single {RGB} Image},
  author    = {Grady, Patrick and Tang, Chengcheng and Brahmbhatt, Samarth and Twigg, Christopher D. and Wan, Chengde and Hays, James and Kemp, Charles C.},
  booktitle = {ECCV},
  pages     = {328--345},
  year      = {2022},
  doi       = {10.1007/978-3-031-20068-7_19}
}

@inproceedings{pressurevisionpp,
  title     = {{PressureVision++}: Estimating Fingertip Pressure from Diverse {RGB} Images},
  author    = {Grady, Patrick and Collins, Jeremy A. and Tang, Chengcheng and Twigg, Christopher D. and Aneja, Kunal and Hays, James and Kemp, Charles C.},
  booktitle = {WACV},
  pages     = {8698--8708},
  year      = {2024}
}

@article{opentouch,
  title   = {{OpenTouch}: Bringing Full-Hand Touch to Real-World Interaction},
  author  = {Song, Yuxin Ray and Li, Jinzhou and Fu, Rao and Murphy, Devin and Zhou, Kaichen and Shiv, Rishi and Li, Yaqi and Xiong, Haoyu and Owens, Crystal Elaine and Du, Yilun and Luo, Yiyue and Cheng, Xianyi and Torralba, Antonio and Matusik, Wojciech and Liang, Paul Pu},
  journal = {arXiv preprint arXiv:2512.16842},
  year    = {2025}
}

@inproceedings{egotactile,
  title     = {{EgoTactile}: Learning Grasp Pressure for Everyday Objects from Egocentric Video},
  author    = {Zeng, Yuan and Shi, Yujia and Tan, Tiao and Li, Xingting and Qin, Yaqi and Lu, Zongqing and Yang, Wenming and Xue, Jing-Hao and Liao, Qingmin},
  booktitle = {ICML},
  pages     = {153588--153613},
  year      = {2026}
}

@inproceedings{moge2,
  title     = {{MoGe-2}: Accurate Monocular Geometry with Metric Scale and Sharp Details},
  author    = {Wang, Ruicheng and Xu, Sicheng and Dong, Yue and Deng, Yu and Xiang, Jianfeng and Lv, Zelong and Sun, Guangzhong and Tong, Xin and Yang, Jiaolong},
  booktitle = {NeurIPS},
  year      = {2025}
}

@article{dinov3,
  title   = {{DINOv3}},
  author  = {Sim{\'e}oni, Oriane and Vo, Huy V. and Seitzer, Maximilian and Baldassarre, Federico and Oquab, Maxime and Jose, Cijo and Khalidov, Vasil and Szafraniec, Marc and Yi, Seungeun and Ramamonjisoa, Micha{\"e}l and Massa, Francisco and Haziza, Daniel and Wehrstedt, Luca and Wang, Jianyuan and Darcet, Timoth{\'e}e and others},
  journal = {TMLR},
  year    = {2026}
}

@inproceedings{wilor,
  title     = {{WiLoR}: End-to-end {3D} Hand Localization and Reconstruction in-the-wild},
  author    = {Potamias, Rolandos Alexandros and Zhang, Jinglei and Deng, Jiankang and Zafeiriou, Stefanos},
  booktitle = {CVPR},
  pages     = {12242--12254},
  year      = {2025}
}

@article{mano,
  title   = {Embodied Hands: Modeling and Capturing Hands and Bodies Together},
  author  = {Romero, Javier and Tzionas, Dimitrios and Black, Michael J.},
  journal = {ACM Trans. Graph.},
  volume  = {36},
  number  = {6},
  pages   = {245:1--245:17},
  year    = {2017},
  doi     = {10.1145/3130800.3130883}
}

@article{geirhos2020shortcut,
  title   = {Shortcut Learning in Deep Neural Networks},
  author  = {Geirhos, Robert and Jacobsen, J{\"o}rn-Henrik and Michaelis, Claudio and Zemel, Richard and Brendel, Wieland and Bethge, Matthias and Wichmann, Felix A.},
  journal = {Nature Machine Intelligence},
  volume  = {2},
  number  = {11},
  pages   = {665--673},
  year    = {2020},
  doi     = {10.1038/s42256-020-00257-z}
}

@inproceedings{contactdb,
  title     = {{ContactDB}: Analyzing and Predicting Grasp Contact via Thermal Imaging},
  author    = {Brahmbhatt, Samarth and Ham, Cusuh and Kemp, Charles C. and Hays, James},
  booktitle = {CVPR},
  year      = {2019}
}

@inproceedings{contactpose,
  title     = {{ContactPose}: A Dataset of Grasps with Object Contact and Hand Pose},
  author    = {Brahmbhatt, Samarth and Tang, Chengcheng and Twigg, Christopher D. and Kemp, Charles C. and Hays, James},
  booktitle = {ECCV},
  year      = {2020}
}

@inproceedings{mccoy2019right,
  title     = {Right for the Wrong Reasons: Diagnosing Syntactic Heuristics in Natural Language Inference},
  author    = {McCoy, R. Thomas and Pavlick, Ellie and Linzen, Tal},
  booktitle = {ACL},
  year      = {2019}
}

@inproceedings{gardner2020contrast,
  title     = {Evaluating Models' Local Decision Boundaries via Contrast Sets},
  author    = {Gardner, Matt and others},
  booktitle = {Findings of EMNLP},
  pages     = {1307--1323},
  year      = {2020},
  doi       = {10.18653/v1/2020.findings-emnlp.117}
}

@inproceedings{kaushik2020counterfactual,
  title     = {Learning the Difference that Makes a Difference with Counterfactually-Augmented Data},
  author    = {Kaushik, Divyansh and Hovy, Eduard H. and Lipton, Zachary C.},
  booktitle = {ICLR},
  year      = {2020}
}

@inproceedings{beery2018terra,
  title     = {Recognition in Terra Incognita},
  author    = {Beery, Sara and Van Horn, Grant and Perona, Pietro},
  booktitle = {ECCV},
  pages     = {456--473},
  year      = {2018}
}

@inproceedings{tatarchenko2019what,
  author    = {Tatarchenko, Maxim and Richter, Stephan R. and Ranftl, Ren{\'e} and Li, Zhuwen and Koltun, Vladlen and Brox, Thomas},
  title     = {What Do Single-view {3D} Reconstruction Networks Learn?},
  booktitle = {CVPR},
  year      = {2019}
}

@inproceedings{goyal2017vqa,
  author    = {Goyal, Yash and Khot, Tejas and Summers-Stay, Douglas and Batra, Dhruv and Parikh, Devi},
  title     = {Making the {V} in {VQA} Matter: Elevating the Role of Image Understanding in Visual Question Answering},
  booktitle = {CVPR},
  year      = {2017}
}

@inproceedings{poliak2018hypothesis,
  author    = {Poliak, Adam and Naradowsky, Jason and Haldar, Aparajita and Rudinger, Rachel and Van Durme, Benjamin},
  title     = {Hypothesis Only Baselines in Natural Language Inference},
  booktitle = {*SEM},
  year      = {2018}
}

@inproceedings{gururangan2018annotation,
  author    = {Gururangan, Suchin and Swayamdipta, Swabha and Levy, Omer and Schwartz, Roy and Bowman, Samuel R. and Smith, Noah A.},
  title     = {Annotation Artifacts in Natural Language Inference Data},
  booktitle = {NAACL},
  year      = {2018}
}

@inproceedings{geirhos2019texture,
  author    = {Geirhos, Robert and Rubisch, Patricia and Michaelis, Claudio and Bethge, Matthias and Wichmann, Felix A. and Brendel, Wieland},
  title     = {{ImageNet}-trained {CNNs} are Biased towards Texture; Increasing Shape Bias Improves Accuracy and Robustness},
  booktitle = {ICLR},
  year      = {2019}
}

@article{dinov2,
  author  = {Oquab, Maxime and Darcet, Timoth{\'e}e and Moutakanni, Th{\'e}o and Vo, Huy V. and Szafraniec, Marc and Khalidov, Vasil and Fernandez, Pierre and Haziza, Daniel and Massa, Francisco and El-Nouby, Alaaeldin and others},
  title   = {{DINOv2}: Learning Robust Visual Features without Supervision},
  journal = {TMLR},
  year    = {2024}
}

@inproceedings{egotac2026,
  title     = {{EgoTac}: In-the-wild Tactile Prediction from Egocentric Vision},
  author    = {Zhang, Wenkang and Yuan, Chengbo and Zhang, Zicheng and Cheng, Zhengxue and Gao, Yang},
  booktitle = {NeurIPS},
  year      = {2026}
}

@inproceedings{egophi2026,
  title     = {{EgoPHI}: Estimating {3D} Hand-Object Contact and Force from Egocentric Vision},
  author    = {Ilic, Andela and Schuchert, Rachel and Jiang, Yijing and Holz, Christian},
  booktitle = {ECCV},
  year      = {2026}
}

@article{touchsight2026,
  title   = {{TouchSight}: Bare-Handed Tactile Prediction from Egocentric Video via Generative Visual Augmentation},
  author  = {Zhou, Danyan and Lu, Jinxuan and Lin, Jiawei and Chen, Tianxing and Lyu, Chuqiao and Ding, Wenbo},
  journal = {arXiv preprint arXiv:2609.20414},
  year    = {2026}
}

@article{tactohand2026,
  title   = {{TactoHand}: Learning Geometry-Based Dense Hand-Surface Interaction Fields from Video},
  author  = {Xi, Ziheng and Li, Weibo and Yu, Jiayi and Zheng, Sipeng and Zhang, Wanpeng and Xu, Haiweng and Luo, Hao and Mao, Chuan and Lu, Zongqing},
  journal = {arXiv preprint arXiv:2610.39585},
  year    = {2026}
}

@article{egomyo2026,
  title   = {{EgoMyo}: Physical Hand State Estimation from Egocentric Video and Wrist Electromyography},
  author  = {Sun, Guanglong and Zhou, Kanglei and Wang, Ziteng and Wang, Nana and Tan, Hengkai and Liu, Xiaolong and Su, Hang and Zhong, Yi and Zhu, Jun},
  journal = {arXiv preprint arXiv:2611.34224},
  year    = {2026}
}

@article{touchjepa2026,
  title   = {{Touch-JEPA}: Tactile Representation Learning from Hand-Object Video with Limited Tactile Supervision},
  author  = {Kweon, Minseong and Feng, Qiao and Huang, Yiming and Liu, Lingjie},
  journal = {arXiv preprint arXiv:2610.28519},
  year    = {2026}
}

@article{sundaram2019stag,
  title     = {Learning the signatures of the human grasp using a scalable tactile glove},
  author    = {Sundaram, Subramanian and Kellnhofer, Petr and Li, Yunzhu and Zhu, Jun-Yan and Torralba, Antonio and Matusik, Wojciech},
  journal   = {Nature},
  volume    = {569},
  number    = {7758},
  pages     = {698--702},
  year      = {2019}
}

@inproceedings{fan2023arctic,
  title     = {{ARCTIC}: A Dataset for Dexterous Bimanual Hand-Object Manipulation},
  author    = {Fan, Zicong and Taheri, Omid and Tzionas, Dimitrios and Kocabas, Muhammed and Kaufmann, Manuel and Black, Michael J. and Hilliges, Otmar},
  booktitle = {CVPR},
  pages     = {12943--12954},
  year      = {2023}
}

@inproceedings{taheri2020grab,
  title     = {{GRAB}: A Dataset of Whole-Body Human Grasping of Objects},
  author    = {Taheri, Omid and Ghorbani, Nima and Black, Michael J. and Tzionas, Dimitrios},
  booktitle = {ECCV},
  pages     = {581--600},
  year      = {2020}
}

@inproceedings{pavlakos2024hamer,
  title     = {Reconstructing Hands in {3D} with Transformers},
  author    = {Pavlakos, Georgios and Shan, Dandan and Radosavovic, Ilija and Kanazawa, Angjoo and Fouhey, David and Malik, Jitendra},
  booktitle = {CVPR},
  pages     = {9826--9836},
  year      = {2024}
}

@inproceedings{zhang2025hawor,
  title     = {{HaWoR}: World-Space Hand Motion Reconstruction from Egocentric Videos},
  author    = {Zhang, Jinglei and Deng, Jiankang and Ma, Chao and Potamias, Rolandos Alexandros},
  booktitle = {CVPR},
  pages     = {1805--1815},
  year      = {2025}
}

@inproceedings{shan2020hands,
  title     = {Understanding Human Hands in Contact at Internet Scale},
  author    = {Shan, Dandan and Geng, Jiaqi and Shu, Michelle and Fouhey, David F.},
  booktitle = {CVPR},
  pages     = {9866--9875},
  year      = {2020}
}

@inproceedings{grady2021contactopt,
  title     = {{ContactOpt}: Optimizing Contact to Improve Grasps},
  author    = {Grady, Patrick and Tang, Chengcheng and Twigg, Christopher D. and Vo, Minh and Brahmbhatt, Samarth and Kemp, Charles C.},
  booktitle = {CVPR},
  pages     = {1471--1481},
  year      = {2021}
}

@article{pham2018force,
  title     = {Hand-Object Contact Force Estimation from Markerless Visual Tracking},
  author    = {Pham, Tu-Hoa and Kyriazis, Nikolaos and Argyros, Antonis A. and Kheddar, Abderrahmane},
  journal   = {IEEE TPAMI},
  volume    = {40},
  number    = {12},
  pages     = {2883--2896},
  year      = {2018}
}

@inproceedings{ehsani2020force,
  title     = {Use the Force, {Luke}! Learning to Predict Physical Forces by Simulating Effects},
  author    = {Ehsani, Kiana and Tulsiani, Shubham and Gupta, Saurabh and Farhadi, Ali and Gupta, Abhinav},
  booktitle = {CVPR},
  pages     = {221--230},
  year      = {2020}
}

@inproceedings{torralba2011bias,
  title     = {Unbiased look at dataset bias},
  author    = {Torralba, Antonio and Efros, Alexei A.},
  booktitle = {CVPR},
  pages     = {1521--1528},
  year      = {2011}
}

@article{lapuschkin2019cleverhans,
  title     = {Unmasking {Clever Hans} predictors and assessing what machines really learn},
  author    = {Lapuschkin, Sebastian and Wäldchen, Stephan and Binder, Alexander and Montavon, Grégoire and Samek, Wojciech and Müller, Klaus-Robert},
  journal   = {Nature Communications},
  volume    = {10},
  number    = {1},
  year      = {2019}
}

@inproceedings{huang2018video,
  title     = {What Makes a Video a Video: Analyzing Temporal Information in Video Understanding Models and Datasets},
  author    = {Huang, De-An and Ramanathan, Vignesh and Mahajan, Dhruv and Torresani, Lorenzo and Paluri, Manohar and Fei-Fei, Li and Niebles, Juan Carlos},
  booktitle = {CVPR},
  pages     = {7366--7375},
  year      = {2018}
}

@inproceedings{li2018resound,
  title     = {{RESOUND}: Towards Action Recognition Without Representation Bias},
  author    = {Li, Yingwei and Li, Yi and Vasconcelos, Nuno},
  booktitle = {ECCV},
  pages     = {520--535},
  year      = {2018}
}

@inproceedings{zeiler2014visualizing,
  title     = {Visualizing and Understanding Convolutional Networks},
  author    = {Zeiler, Matthew D. and Fergus, Rob},
  booktitle = {ECCV},
  pages     = {818--833},
  year      = {2014}
}

@inproceedings{adamw2019,
  title     = {Decoupled Weight Decay Regularization},
  author    = {Loshchilov, Ilya and Hutter, Frank},
  booktitle = {ICLR},
  year      = {2019}
}

@inproceedings{hooker2019roar,
  title     = {A Benchmark for Interpretability Methods in Deep Neural Networks},
  author    = {Hooker, Sara and Erhan, Dumitru and Kindermans, Pieter-Jan and Kim, Been},
  booktitle = {NeurIPS},
  year      = {2019}
}

@article{kim2024openvla,
  title     = {{OpenVLA}: An Open-Source Vision-Language-Action Model},
  author    = {Kim, Moo Jin and Pertsch, Karl and Karamcheti, Siddharth and Xiao, Ted and Balakrishna, Ashwin and Nair, Suraj and Rafailov, Rafael and Foster, Ethan and Lam, Grace and Sanketi, Pannag and Vuong, Quan and Kollar, Thomas and Burchfiel, Benjamin and Tedrake, Russ and Sadigh, Dorsa and Levine, Sergey and Liang, Percy and Finn, Chelsea},
  journal   = {arXiv preprint arXiv:2406.09246},
  year      = {2024}
}

@article{qiu2026agq,
  title     = {{AGQ}: Action-Guided Ultra-Low-Bit Quantization for Vision-Language-Action Models},
  author    = {Qiu, Xuhong and Wu, Zhuoyu and Zheng, Qiawei and Ou, Wenhui and Fang, Wenqi and Phan, Raphaël C.-W.},
  journal   = {arXiv preprint arXiv:2610.33074},
  year      = {2026}
}

@article{qiu2026twobits,
  title     = {Two Bits per Weight, One Demo per Task: Data-Efficient {W2A4} Quantization of {VLA} Models},
  author    = {Qiu, Xuhong and Wu, Zhuoyu and Zheng, Qiawei and Ou, Wenhui},
  journal   = {arXiv preprint arXiv:2611.41603},
  year      = {2026}
}

@article{ego2contact2026,
  title     = {{Ego2Contact}: Predicting Touch from Egocentric Human Video for Contact-Rich Robot Manipulation},
  author    = {Yang, Qianqian and Li, Dayou and Liu, Bangya and Zhu, Zihao and Chen, Nuo and Xu, Siyuan and Hu, Hezhen and Yu, Chen and Friesen, Rebecca and Zheng, Minghui and Hipwell, Cynthia and Qian, Xiaoning and Shimada, Kenji and Fan, Zhiwen},
  journal   = {arXiv preprint arXiv:2610.22932},
  year      = {2026}
}

\clearpage
\appendix
\pretocmd{\section}{\FloatBarrier}{}{}
{\fontsize{14.4}{17}\sffamily\bfseries\color{theme}Contents of the Appendix\par}
\vspace{4mm}
{\setlength{\parskip}{1.5pt}
\vspace{1.5mm}\leadin{Record and reading guide}\par
\hspace*{1em}\makebox[1.6em][l]{\ref{app:lessons}}\nameref{app:lessons}\,\dotfill\,\pageref{app:lessons}\par
\hspace*{1em}\makebox[1.6em][l]{\ref{app:ledger}}\nameref{app:ledger}\,\dotfill\,\pageref{app:ledger}\par
\hspace*{1em}\makebox[1.6em][l]{\ref{app:claims}}\nameref{app:claims}\,\dotfill\,\pageref{app:claims}\par
\vspace{1.5mm}\leadin{Setup}\par
\hspace*{1em}\makebox[1.6em][l]{\ref{app:data}}\nameref{app:data}\,\dotfill\,\pageref{app:data}\par
\hspace*{1em}\makebox[1.6em][l]{\ref{app:defs}}\nameref{app:defs}\,\dotfill\,\pageref{app:defs}\par
\hspace*{1em}\makebox[1.6em][l]{\ref{app:S0}}\nameref{app:S0}\,\dotfill\,\pageref{app:S0}\par
\hspace*{1em}\makebox[1.6em][l]{\ref{app:train}}\nameref{app:train}\,\dotfill\,\pageref{app:train}\par
\hspace*{1em}\makebox[1.6em][l]{\ref{app:masks}}\nameref{app:masks}\,\dotfill\,\pageref{app:masks}\par
\vspace{1.5mm}\leadin{Results}\par
\hspace*{1em}\makebox[1.6em][l]{\ref{app:glance}}\nameref{app:glance}\,\dotfill\,\pageref{app:glance}\par
\hspace*{1em}\makebox[1.6em][l]{\ref{app:S1}}\nameref{app:S1}\,\dotfill\,\pageref{app:S1}\par
\hspace*{1em}\makebox[1.6em][l]{\ref{app:S2}}\nameref{app:S2}\,\dotfill\,\pageref{app:S2}\par
\hspace*{1em}\makebox[1.6em][l]{\ref{app:S3}}\nameref{app:S3}\,\dotfill\,\pageref{app:S3}\par
\hspace*{1em}\makebox[1.6em][l]{\ref{app:S4}}\nameref{app:S4}\,\dotfill\,\pageref{app:S4}\par
\hspace*{1em}\makebox[1.6em][l]{\ref{app:S4b}}\nameref{app:S4b}\,\dotfill\,\pageref{app:S4b}\par
\hspace*{1em}\makebox[1.6em][l]{\ref{app:S4c}}\nameref{app:S4c}\,\dotfill\,\pageref{app:S4c}\par
\hspace*{1em}\makebox[1.6em][l]{\ref{app:S5}}\nameref{app:S5}\,\dotfill\,\pageref{app:S5}\par
\hspace*{1em}\makebox[1.6em][l]{\ref{app:S6}}\nameref{app:S6}\,\dotfill\,\pageref{app:S6}\par
\hspace*{1em}\makebox[1.6em][l]{\ref{app:S7}}\nameref{app:S7}\,\dotfill\,\pageref{app:S7}\par
\hspace*{1em}\makebox[1.6em][l]{\ref{app:S8}}\nameref{app:S8}\,\dotfill\,\pageref{app:S8}\par
\hspace*{1em}\makebox[1.6em][l]{\ref{app:S9}}\nameref{app:S9}\,\dotfill\,\pageref{app:S9}\par
\hspace*{1em}\makebox[1.6em][l]{\ref{app:S11}}\nameref{app:S11}\,\dotfill\,\pageref{app:S11}\par
\hspace*{1em}\makebox[1.6em][l]{\ref{app:metrics}}\nameref{app:metrics}\,\dotfill\,\pageref{app:metrics}\par
\hspace*{1em}\makebox[1.6em][l]{\ref{app:dose}}\nameref{app:dose}\,\dotfill\,\pageref{app:dose}\par
\hspace*{1em}\makebox[1.6em][l]{\ref{app:stab}}\nameref{app:stab}\,\dotfill\,\pageref{app:stab}\par
\hspace*{1em}\makebox[1.6em][l]{\ref{app:pairs}}\nameref{app:pairs}\,\dotfill\,\pageref{app:pairs}\par
\vspace{1.5mm}\leadin{Use}\par
\hspace*{1em}\makebox[1.6em][l]{\ref{app:use}}\nameref{app:use}\,\dotfill\,\pageref{app:use}\par
}

\section{Lessons and Failed Predictions}
\label{app:lessons}
We list what did not go as planned, because it shaped the conclusions as much as the positive results did. Appendix~\ref{app:ledger} has the full record.

\paragraph{The validity check failed.} We expected the pose-only baseline to stay near chance on matched pairs. It reached \R{matched:GA_artic} \CI{matched:GA_artic}. A fixed bar for absolute accuracy is therefore the wrong tool. Paired differences to a pose-only baseline remain meaningful, because both models in a comparison see the same remaining pose difference.

\paragraph{A matched estimate is not a matched pose.} This is the most important lesson. We matched pairs by WiLoR joints and checked them with WiLoR meshes. Both come from the same estimator, so the second check could not reveal errors that they share. Motion capture did, and it narrowed our claims (Section~\ref{sec:mocap}). An audit that holds a variable fixed should measure that variable with an independent instrument.

\paragraph{HOPE's pixel gain is not established at the strictest matching.} We predicted a pixel gain for both models on all three motion-capture sets. It failed for HOPE at the strict threshold (\R{j:moc_q:H1_hope-H1_hope_nopix} \CI{j:moc_q:H1_hope-H1_hope_nopix}, \R{j:moc_q:TA_full:n} episodes).

\paragraph{Hiding the scene does not isolate the hand.} We predicted that HOPE would lose less when everything except the hands is hidden than when the hands are hidden. The opposite happened. The frame-wise model fell below the pose-only baseline under the same mask although both hands stayed visible, so the mask removes more than scene information. We draw no conclusion about the scene from it.

\paragraph{Overlapping masks cannot be compared.} We first contrasted the palmar surface with the other visible faces of the hand. The two masks overlap, so we withdrew this comparison. We now compare regions of equal area that do not overlap.

\paragraph{Training-size sweeps need equal gradient steps.} Our first sweep capped the number of epochs, so models trained on small subsets also took fewer steps. We repeated the sweep with equal steps. Appendix~\ref{app:S6} shows both versions.

\paragraph{Overlap scores need a floor.} The pose-only baseline reaches two thirds of the best V-IoU, which looks as if pose explained most of the score. But a constant map reaches almost the same value, so the number says little about pose. The floor should be computed before any overlap score is interpreted.

\section{Record of All Predictions}
\label{app:ledger}
We wrote predictions and decision rules into a protocol before each run. Table~\ref{tab:ledger} lists all of them with their outcome, including those that failed. Three things matter for reading it.
\begin{itemize}[leftmargin=1.4em]
\item The main protocol was fixed before any model was trained on the official split, but its validity check failed. All later statements are therefore post hoc, even where the table says ``as predicted''.
\item The entries below the first block were written after we had seen earlier results. Each was written before its own run.
\item ``As predicted'' means that the recorded criterion was met. It does not mean that no other explanation exists.
\end{itemize}

\begin{table}[p]
\caption{\textbf{Every recorded prediction and rule.} CI: 95\% confidence interval. Entries are numbered in the order in which we recorded them. Values are changes in matched accuracy unless stated otherwise.}
\label{tab:ledger}
\footnotesize\setlength{\tabcolsep}{4pt}\renewcommand{\arraystretch}{1.12}
\begin{tabularx}{\linewidth}{@{}r>{\raggedright\arraybackslash}p{0.44\linewidth}>{\raggedright\arraybackslash}X@{}}
\toprule
No. & Prediction or rule & Outcome \\
\midrule
1 & Validity: lower CI bound of the pose-only baseline on matched pairs at most 0.52 & \leadin{Failed.} \R{matched:GA_artic} \CI{matched:GA_artic}. The confirmatory analysis is void. \\
2 & The frame-wise model reads pose and not force: its upper CI bound is below 0.55 & \leadin{Rejected}, \R{matched:V_vis} \CI{matched:V_vis}, then dropped, because it relies on a fixed bar. \\
3 & HOPE gains from pixels & \leadin{As predicted.} \R{diff:matched:H1_hope-H1_hope_nopix} \CI{diff:matched:H1_hope-H1_hope_nopix} \\
4 & HOPE without pixels gains from its time window & \leadin{As predicted.} \R{diff:matched:H1_hope_nopix-nopix_T1} \CI{diff:matched:H1_hope_nopix-nopix_T1} \\
5 & HOPE without pixels gains from global hand pose & \leadin{As predicted} over episodes, \R{diff:matched:H1_hope_nopix-nopix_noRt} \CI{diff:matched:H1_hope_nopix-nopix_noRt}. Over tasks the interval includes 0: \CI{cl:matched:H1_hope_nopix-nopix_noRt:task}. \\
\midrule
6 & With 40 training episodes the frame-wise model gains nothing over pose, and the gain grows with data & \leadin{As predicted}, also when all runs take equal gradient steps: \R{scale40:matched:V_vis-GA_artic} at 40 and \R{scale160:matched:V_vis-GA_artic} at 160 episodes. \\
7 & Hiding the palmar surface costs accuracy, a disc off the hand does not & \leadin{As predicted} for the frame-wise model and HOPE. \\
8 & The palmar surface costs more than the other hand faces & \leadin{Not supported.} HOPE: 0.000 [$-$0.008, $+$0.007]. Withdrawn, because the two masks overlap. \\
9 & On EgoTactile the frame-wise model exceeds pose & \leadin{As predicted.} \R{et:gloved:matched:V_vis-GA_artic} \CI{et:gloved:matched:V_vis-GA_artic}. The validity check fails there too. \\
10 & A disc inside HOPE's crop costs less than the palmar mask & \leadin{As predicted.} $-$0.001 [$-$0.005, $+$0.003] \\
11 & Time in the episode adds nothing to pose, or clearly less than the time window & \leadin{As predicted} in the second form: \R{sens:matched:all:GA_time-GA_artic} \CI{sens:matched:all:GA_time-GA_artic}. \\
12 & Direction: pose-only is near chance and HOPE gains from pixels & \leadin{As predicted.} \R{sp:matched:GA_artic} \CI{sp:matched:GA_artic} and \R{sp:matched:H1_hope-H1_hope_nopix} \CI{sp:matched:H1_hope-H1_hope_nopix} \\
\midrule
13 & TouchAnything counts only if its V-IoU reaches 0.286 and its positive control 0.706 & \leadin{Passed}, \R{tm:TA_full:viou_pooled} and \R{positive_control:TA_full}. \\
14 & TouchAnything gains from pixels and exceeds pose & \leadin{As predicted.} \R{diff:matched:TA_full-TA_nopix} and \R{diff:matched:TA_full-GA_artic} \\
15 & Hand masks cost TouchAnything accuracy, a disc off the hand does not & \leadin{As predicted.} \\
16 & Hiding hands and forearms costs more than hiding the palmar surface & \leadin{As predicted.} \\
17 & Hands matter more than forearms, and a gain remains when only hands and forearms are visible & \leadin{As predicted.} \\
18 & Freezing the images of a window costs TouchAnything accuracy & \leadin{As predicted.} \\
\midrule
19 & Hiding everything else costs HOPE less than hiding hands and forearms & \leadin{Failed.} The difference is $-$0.022 [$-$0.041, $-$0.003]. \\
20 & Hiding hands and forearms costs HOPE and the frame-wise model more than hiding the palmar surface & \leadin{As predicted.} $-$0.034 [$-$0.043, $-$0.023] and $-$0.036 [$-$0.046, $-$0.026] \\
21 & Freezing all other images costs TouchAnything accuracy, freezing all other poses costs HOPE accuracy & \leadin{Both as predicted.} \R{i1:matched:delta[TA_full]/own_pix-window} and \R{i1:matched:delta[H1_hope]/own_pose-window} \\
\midrule
22 & Both pixel gains stay above 0 on all three sets matched by captured pose & \leadin{Failed for HOPE} on the strict set, \R{j:moc_q:H1_hope-H1_hope_nopix} \CI{j:moc_q:H1_hope-H1_hope_nopix}. As predicted elsewhere. \\
23 & Both pixel gains stay above 0 for frames at least 3.3\,s apart & \leadin{As predicted.} \\
24 & Both pixel gains stay above 0 for loaded pairs and are smaller there & \leadin{As predicted.} \\
\bottomrule
\end{tabularx}
\end{table}

\paragraph{Corrections that changed the analysis.} A code review led to several changes. We repeated the training-size sweep with equal gradient steps, added HOPE's own pressure output as a second score, withdrew the comparison of the two overlapping hand masks, and added the bootstrap over tasks and the raw pressure scale for EgoTactile. We also made the bootstrap independent of the order in which episodes are read. Point estimates did not change, and interval bounds moved by at most 0.004.

\section{What We Claim, and What We Do Not}
\label{app:claims}
Table~\ref{tab:claims} links each conclusion to the evidence for it and to the strongest result against it.

\begin{table}[!htb]
\caption{\textbf{Conclusions, evidence and the strongest counter-evidence.}}
\label{tab:claims}
\footnotesize\setlength{\tabcolsep}{5pt}\renewcommand{\arraystretch}{1.15}
\begin{tabularx}{\linewidth}{@{}>{\raggedright\arraybackslash}p{0.27\linewidth}>{\raggedright\arraybackslash}X>{\raggedright\arraybackslash}X@{}}
\toprule
Conclusion & Evidence & Strongest counter-evidence \\
\midrule
HOPE and TouchAnything rank force better than the estimated pose allows & Excess of \absR{exc:matched:H1_hope-GA_artic} and \absR{diff:matched:TA_full-GA_artic}. It holds under every matching rule in Appendix~\ref{app:S2} & A look-up of captured poses reaches \R{j:moc_ref:knn_moc} on pairs matched by estimated pose \\
Pixels carry part of this signal & Retraining without pixels costs \absR{diff:matched:H1_hope-H1_hope_nopix} and \absR{diff:matched:TA_full-TA_nopix}. Both losses remain when captured poses match & HOPE's gain is not significant at the strict captured threshold \\
The hands matter more than an equal area around them & Hiding hands and forearms costs HOPE \absR{i1:matched:delta[H1_hope]/handarm-nearhand} and TouchAnything \absR{tam:matched:delta[TA_full]/handarm-nearhand} more than hiding the ring & No model was trained on such images, and part of the loss may come from the unusual input \\
Both video models use image change & Freezing the other images costs \absR{i1:matched:delta[H1_hope]/own_pix-window} and \absR{i1:matched:delta[TA_full]/own_pix-window} & For HOPE the test also breaks the match of image and pose \\
Pixels help to tell where the pressure moves & Direction accuracy drops by \absR{sp:matched:H1_hope-H1_hope_nopix} and \absR{spta:matched:TA_full-TA_nopix} without pixels & Not repeated with captured poses \\
V-IoU has a high floor & One constant map per hand reaches \R{j:floor}, or \R{j:floor_share_TA}\% of the best score & The order of the four main models by V-IoU agrees with the audit \\
\bottomrule
\end{tabularx}
\end{table}

We do \emph{not} claim any of the following.
\begin{itemize}[leftmargin=1.4em]
\item \leadin{That the excess over pose is force.} It is what the estimated pose does not explain. Finer hand shape is one explanation, and motion capture shows that it matters.
\item \leadin{That the scene plays no role, or a large one.} The mask that hides the scene also makes the image unlike anything in training.
\item \leadin{That TouchAnything uses pixels twice as well as HOPE.} The two versions without pixels keep different inputs.
\item \leadin{That the results hold for bare hands or other gloves.} The hands in EgoTouch wear the sensor glove, and the check on EgoTactile covers the frame-wise model only.
\end{itemize}

\section{Data and Preprocessing}
\label{app:data}
\begin{figure}[!htb]
\includegraphics[width=\linewidth]{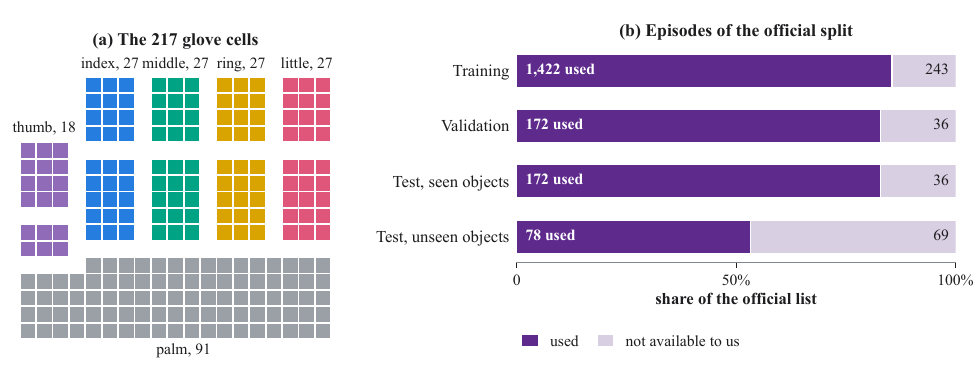}
\caption{\textbf{Glove and split.} (a) The cells of the glove on the $21\times21$ grid of the release, shown for one hand. Left hands are mirrored to the same layout. Numbers are cells per part. (b) Episodes of the official split that we use, and those that were not available to us.}
\label{fig:appdata}
\end{figure}

\paragraph{Episodes.} EgoTouch lists 2{,}228 episodes in its official split file. We use 1{,}844 of them (Figure~\ref{fig:appdata}b). The others were not available to us or lack complete features. We did not select episodes by content or result. The test episodes cover \R{tax:matched:tasks} tasks among the 128 episodes that have at least 30 matched pairs.

\paragraph{Frames.} Models are scored at 3\,Hz, on every tenth frame of the 30\,fps video. TouchAnything is trained and run at 15\,Hz, as its official configuration asks, and read out at the same 3\,Hz frames. The training set has 164{,}993 frames at 3\,Hz. A test frame enters a pair only if the release gives a hand pose and our detector finds the hand. Both conditions use the image and never a prediction.

\paragraph{Pressure.} Each of the 217 wired cells holds a value in $[0,1]$. A cell counts as in contact above 0.05. Totals are sums over the cells and have no physical unit. We never convert them to newtons.

\paragraph{Pose.} The joints that define the pairs are the WiLoR estimates in the release. The hand meshes come from our own WiLoR run on the same frames, because HOPE needs them. The two sources agree only in part: just 9\% of the pairs matched by joints are also matched by mesh. This is why we report both rules, and it is one more sign that estimated poses carry errors of the size of our threshold.

\paragraph{Motion capture.} In \R{j:mocap_eps} of the \R{n_test_eps} test episodes at least one frame has valid captured joints, in the joint order of WiLoR and at the video rate. We put them into the palm frame in the same way and divide them by their own palm length. Over all frame pairs, the rank correlation of the two pose differences is only 0.26. On matched pairs, the captured pose difference has quartiles of 0.18, 0.40 and 0.78 palm lengths.

\paragraph{Video size and hand mix-ups.} Fifty of the 250 test videos have $320\times240$ pixels, although our preprocessing assumes the camera intrinsics of $640\times480$. They hold 0.2\% of the matched pairs, and leaving out the one scored episode among them changes no mask or time result by more than \R{i1:no320_max_change}. In \R{hid:frames_pct}\% of the frames with two detected hands, both estimates lie on the same hand (Appendix~\ref{app:S1}).

\section{Formal Definitions}
\label{app:defs}
\paragraph{Palm frame.} Let $J_{t,k}$ be the 3D position of joint $k$ in frame $t$, with $k=0$ the wrist, 5 the index base, 9 the middle base and 17 the little-finger base. With $u_{t,k}=(J_{t,k}-J_{t,0})/\lVert J_{t,9}-J_{t,0}\rVert$ the axes are
\begin{equation}
a_t = \frac{u_{t,9}}{\lVert u_{t,9}\rVert},\qquad b_t = \frac{v_t-(v_t^\top a_t)\,a_t}{\lVert v_t-(v_t^\top a_t)\,a_t\rVert}\ \text{ with }\ v_t=u_{t,17}-u_{t,5},\qquad c_t = a_t\times b_t ,
\end{equation}
and $P_{t,k}=(a_t^\top u_{t,k},\,b_t^\top u_{t,k},\,c_t^\top u_{t,k})$. Hand size, position and orientation are gone. Articulation remains.

\paragraph{Score.} For contact probabilities $q_{t,i}$ and pressures $p_{t,i}\ge0$ of the cells $i$, the score is $s_t=\sum_i q_{t,i}\,p_{t,i}$. TouchAnything predicts no contact, so $q=1$. HOPE is trained to regress the product of the two before it is mapped to the glove, and Appendix~\ref{app:S8} repeats the comparisons with that quantity.

\paragraph{Pair accuracy.} For the set $\mathcal{M}_e$ of matched pairs of episode $e$, with the pairs of both hands pooled, and a model $m$ trained with seed $r$,
\begin{equation}
A_e^{m,r}=\frac{1}{|\mathcal{M}_e|}\sum_{(t,t')\in\mathcal{M}_e}\Big(\mathbf{1}\big[(s_t-s_{t'})\,\Delta F>0\big]+\tfrac12\,\mathbf{1}\big[s_t=s_{t'}\big]\Big),\qquad
A^m=\frac{1}{|\mathcal{E}|}\sum_{e\in\mathcal{E}}\frac13\sum_{r}A_e^{m,r},
\end{equation}
where $\mathcal{E}$ holds the episodes with $|\mathcal{M}_e|\ge30$. Every episode has the same weight, so long recordings do not dominate the mean.

\paragraph{Intervals.} We resample $\mathcal{E}$ with replacement 4{,}000 times and take the 2.5th and 97.5th percentiles of the mean. For a difference between two models we first subtract the accuracies within each episode. The bootstrap over tasks resamples tasks and keeps all their episodes together. For HOPE against the pose-only baselines we have no paired interval. There we give a conservative one, from the lower bound of one model minus the upper bound of the other, and mark it with a star.

\paragraph{Positive control.} The pairs with $\dpalm>0.49$ have larger force differences than matched pairs. We split $|\Delta F|$ at the terciles of the matched pairs and weight the three bins of each episode to the shares that they have among its matched pairs.

\paragraph{Pose look-up.} For a test frame with pose $P$, let $\mathcal{N}(P)$ be the 50 training frames of the same hand with the smallest Euclidean distance over all joints. The look-up predicts $\frac{1}{50}\sum_{n\in\mathcal{N}(P)}F_n$. We fixed 50 in advance and did not tune it. It uses 43{,}579 left-hand and 43{,}596 right-hand training frames that have both pose sources.

\paragraph{Direction accuracy.} With cell positions $x_i$ on the glove grid, the centre of pressure is $g_t=\sum_i F_{t,i}x_i/\sum_i F_{t,i}$ for the measured map and $\hat g_t$ for the predicted one. For pairs with both totals at least 3 and $\lVert g_t-g_{t'}\rVert\ge2$ cells, the prediction is right if $(\hat g_t-\hat g_{t'})^\top(g_t-g_{t'})>0$. Pairs in which a predicted total is below 1\% of the model's median count one half.

\paragraph{Overlap.} $\text{V-IoU}=\sum\min(p,F)/\sum\max(p,F)$ over all cells and frames, after setting $p$ to zero where the contact probability is below the threshold chosen on the validation episodes. The constant map is the mean training map of each hand times one factor (\R{j:floor_factor}), which is chosen on the training frames.

\paragraph{How many pairs each rule leaves.} Table~\ref{tab:sets} lists every pair set of this report. Half of the matched pairs are more than 71\,s apart (Table~\ref{tab:dist}), so most compare two separate grasps and not two neighbouring frames.

\begin{table}[!htb]
\caption{\textbf{All pair sets.} Episodes are those with at least 30 pairs. Only they enter the means.}
\label{tab:sets}
\centering {\small\setlength{\tabcolsep}{6pt}\begin{adjustbox}{max width=\linewidth}\begin{tabular}{@{}llrr@{}}\toprule
Set & Rule & Pairs & Episodes\\\midrule
Matched & $\dpalm<0.15$, $|\Delta F|\ge3$ (main text) & 99{,}374 & 128\\
Mesh-matched & $d_\mathrm{mesh}<\R{eps_mesh_mm}$\,mm, $|\Delta F|\ge3$ & 94{,}886 & 127\\
Both-matched & both of the above & 9{,}182 & 41\\
Tighter pose & $\dpalm<0.10$, $|\Delta F|\ge3$ & 11{,}993 & 43\\
Looser pose & $\dpalm<0.20$, $|\Delta F|\ge3$ & 331{,}265 & 145\\
Smaller force step & $\dpalm<0.15$, $|\Delta F|\ge1.5$ & 139{,}412 & 134\\
Larger force step & $\dpalm<0.15$, $|\Delta F|\ge6$ & 48{,}397 & 118\\
Strict camera & matched, and camera-frame joints within 0.30 & 10{,}264 & 50\\
Positive control & $\dpalm>0.49$, $|\Delta F|\ge3$ & 2{,}438{,}853 & 186\\
\midrule
Estimated & matched, frames with motion capture & 10{,}713 & 77\\
Captured & captured joints within 0.15 & 22{,}883 & 73\\
Captured, strict & captured joints within \R{j:eps_q} & 10{,}544 & 16\\
Both & estimated and captured joints within 0.15 & 2{,}113 & 25\\
\midrule
Close in time & matched, at most 1\,s apart & 4{,}371 & 44\\
Medium gap & matched, 1 to 3.3\,s apart & 4{,}999 & 46\\
Far in time & matched, at least 3.3\,s apart & 90{,}004 & 112\\
Loaded & matched, both totals at least 3 & 62{,}996 & 117\\
Heavily loaded & matched, both totals at least 6 & 31{,}462 & 108\\
\bottomrule\end{tabular}\end{adjustbox}}
\end{table}

\begin{table}[!htb]
\caption{\textbf{Time gap and load of the matched pairs.}}
\label{tab:dist}
\centering {\small\setlength{\tabcolsep}{6pt}\begin{adjustbox}{max width=\linewidth}\begin{tabular}{@{}lrrrrr@{}}\toprule
Percentile of the matched pairs & 10 & 25 & 50 & 75 & 90\\\midrule
Time between the frames (s) & 3.3 & 16.7 & 70.7 & 185.0 & 328.3\\
Smaller of the two measured totals & 1.0 & 2.0 & 4.0 & 7.1 & 13.8\\
\bottomrule\end{tabular}\end{adjustbox}}
\end{table}

\begin{tcolorbox}[enhanced,colback=theme!4,colframe=theme!60,boxrule=.4pt,arc=2mm,left=4mm,right=4mm,top=3mm,bottom=3mm,title={\sffamily\bfseries The audit, step by step},coltitle=white,colbacktitle=theme,toptitle=1.2mm,bottomtitle=1mm]
\setlength{\parskip}{0pt}\begin{enumerate}[leftmargin=1.5em,itemsep=2pt,topsep=0pt]
\item For each hand track of the test episodes, compute the palm-frame joints $P_t$ and the measured totals $F_t$.
\item List all pairs of valid frames of the same track. Keep those with $\dpalm(t,t')<\epsilon$ and $|\Delta F|\ge\delta$.
\item Drop episodes with fewer than 30 pairs left.
\item Score every frame with the audited model, with a pose-only baseline trained on the same data, and with the audited model retrained without pixels.
\item Compute the pair accuracy per episode, average over seeds, and then over episodes.
\item Report the paired differences with bootstrap intervals over episodes, and over tasks if tasks repeat.
\item Repeat steps 1 to 6 with a pose that was measured independently of the video, and add a pose look-up as a reader of that pose.
\item Report the score of a constant map next to every overlap score.
\end{enumerate}
\end{tcolorbox}

\section{Model Names and Settings}
\label{app:S0}
The tables use short codes. \textbf{GA}: pose only, palm-frame joints. \textbf{GC}: pose only, camera-frame joints. \textbf{V}: frame-wise. \textbf{VG}: V plus camera-frame joints. \textbf{H}: HOPE. \textbf{H$-$pix}: HOPE without pixels. \textbf{T1}: single-frame window. \textbf{noRt}: global rotation and translation replaced by the identity. \textbf{TA}: TouchAnything. \textbf{TA$-$pix}: TouchAnything without pixels.

V and VG use frozen MoGe-2 ViT-S features. The pose-only and frame-wise models share one output head: a learned query for each of the 217 glove cells attends to the input tokens, and a small MLP returns a contact logit and a pressure. The input is one token for GA and GC (a two-layer MLP on the joints) and the $9\times16$ feature map for V. They are trained with binary cross-entropy on contact, smooth L1 on pressure and on the total, and a soft V-IoU loss, for 8 epochs with AdamW. H is trained with binary cross-entropy on contact and mean squared error on pressure, for 4 epochs.

H is the official HOPE architecture with frozen DINOv3 ViT-B/16 features of the hand crop. Its mesh input comes from WiLoR for every model variant, whereas HOPE uses HaWoR by default and reports a slightly lower F1 with WiLoR (0.661 against 0.680). A fixed matrix with rows that sum to 1 maps the pressure on 205 palmar mesh vertices to the 217 glove cells: each cell averages the vertices of its own finger part or of the palm, with Gaussian weights on normalised 2D coordinates. HOPE's released checkpoint was trained on OpenTouch, PressureVision, DexYCB and ARCTIC. Every ablation starts from this checkpoint and is fine-tuned in the same way. TA uses frozen DINOv2 ViT-B/14 tokens and has no contact head, so its score is the predicted total. Its temporal layers mix image tokens only, and the joints of a frame query the image tokens of the same frame (cross-attention fusion of the official configuration). TA$-$pix thus sees the pose of one frame, while H$-$pix sees 3.3\,s of pose. We trained TA on the main egocentric view only, with batch size 32, without the glove re-colouring augmentation of the official recipe, and for 12 epochs (about 37,000 steps). Its paper reports 25 epochs. The released configuration sets 100 epochs at an effective batch size of 288 (about 46,000 steps). The positive control uses pairs with clearly different poses ($d_\mathrm{palm}>0.49$), reweighted to the $|\Delta F|$ distribution of the matched pairs. In the tables, a difference to GA or GC is the \emph{excess over pose}, and a difference to the same model without pixels is the \emph{pixel gain}. V has no input besides pixels, so it has only an excess over pose. Pose differences are in palm lengths (wrist to middle-finger base).

\section{Training Details}
\label{app:train}
Table~\ref{tab:hyper} lists the settings of all trained models. We did not tune them on the official split. The settings of the pose-only, frame-wise and HOPE models come from our pilot, except for the number of epochs, and those of TouchAnything follow its official configuration except where Appendix~\ref{app:S0} says otherwise.

\begin{table}[!htb]
\caption{\textbf{Training settings.} All image encoders are frozen, and their features are computed once.}
\label{tab:hyper}
\footnotesize\setlength{\tabcolsep}{5pt}\renewcommand{\arraystretch}{1.12}
\begin{tabularx}{\linewidth}{@{}l>{\raggedright\arraybackslash}X>{\raggedright\arraybackslash}X>{\raggedright\arraybackslash}X@{}}
\toprule
 & Pose only and frame-wise & HOPE and its ablations & TouchAnything \\
\midrule
Image features & MoGe-2 ViT-S, $9\times16$ tokens of size 384, full frame & DINOv3 ViT-B/16, $14\times14$ tokens of size 768, hand crop & DINOv2 ViT-B/14, frame resized to $224\times224$ \\
Pose input & 21 joints: palm frame, or camera frame plus 15 finger distances and curls & MANO mesh, global rotation and translation & 21 joints of each hand \\
Training unit & up to 96 consecutive frames of one hand & 4 windows of 10 frames at 3\,Hz & 32 clips of 8 frames at 15\,Hz \\
Optimiser & AdamW~\cite{adamw2019}, learning rate $4\cdot10^{-4}$, weight decay 0.02 & AdamW, $8\cdot10^{-4}$, 0.01 & AdamW, $5\cdot10^{-5}$, 0.05 \\
Schedule & cosine, 8 epochs, update every 4 tracks & cosine, 4 epochs & one epoch of warm-up, then cosine to $10^{-6}$, 12 epochs \\
Gradient clipping & 2.0 & 1.0 & 1.0 \\
Checkpoint chosen by & validation V-IoU $+\,0.5\,\times$ contact IoU & the same & validation loss \\
Validation & every 2 epochs & every epoch & every 2 epochs \\
Start & random & released HOPE checkpoint & random \\
\bottomrule
\end{tabularx}
\end{table}

\paragraph{Loss of the pose-only and frame-wise models.} For contact logits, pressures $p$, contact labels $c=\mathbf{1}[F>0.05]$ and the gated pressure $\tilde p=q\,p$, the loss is
\begin{equation}
\mathcal{L}=\mathcal{L}_\mathrm{BCE}(q,c)+4\,\ell_{0.05}(\tilde p,F)+2\,\ell_{0.05}(p,F)\big|_{c=1}+1.5\Big(1-\frac{\sum\min(\tilde p,F)}{\sum\max(\tilde p,F)}\Big)+0.05\,\ell_{1}(\hat F,\textstyle\sum_i F_i),
\end{equation}
where $\ell_\beta$ is the smooth L1 loss with transition point $\beta$ and $\hat F$ is an extra output for the total. The contact term weights positive cells by the inverse of their frequency, at most 8. The output head has one learned query of size 192 per glove cell and one attention layer with four heads. We do not use the extra output $\hat F$ as a score, so that all models are scored by the same rule.

\paragraph{Loss of HOPE.} Binary cross-entropy on contact plus mean squared error on pressure, both after the fixed map from mesh vertices to glove cells and on frames with a detected hand only. A window needs at least four such frames. At test time the windows do not overlap, except the last one of a track, and frames without a detected hand get an empty map.

\paragraph{Why the same head for pose and pixels.} The pose-only and frame-wise models differ only in their input. Their difference thus reflects what the input holds and not the capacity of the output layer. HOPE and TouchAnything have larger heads of their own. For them the version without pixels plays this role.

\paragraph{Subsets for the size study.} The subsets with 40, 160 and 640 episodes are nested and drawn by one fixed shuffle. All seeds share them. The number of epochs grows as the subset shrinks, so that every run takes about as many gradient steps as the full one.

\section{How the Masks Are Made}
\label{app:masks}
\begin{figure}[!htb]
\includegraphics[width=\linewidth]{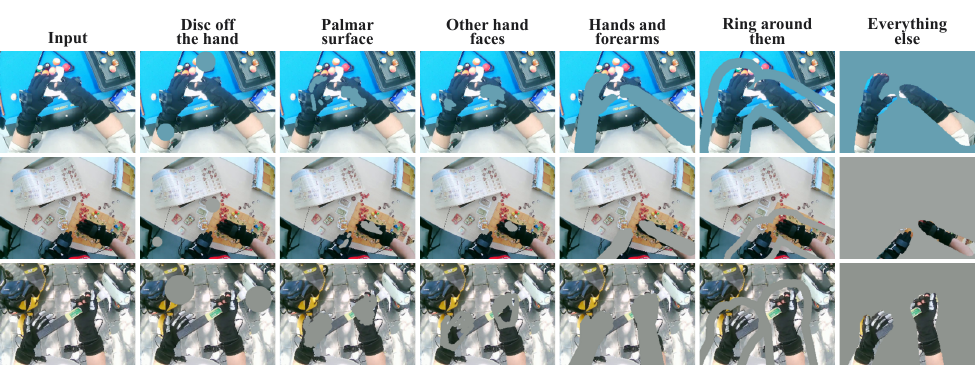}
\caption{\textbf{Masks on three frames.} The first frame is the one of Figure~\ref{fig:masks}. The masks follow the estimated hand, so they miss parts of it when the estimate is off, such as the fingertips in the second and third row. The ring leaves the contact itself visible.}
\label{fig:appmasks}
\end{figure}

All masks come from the WiLoR hand mesh, which we project into the frame with the camera intrinsics of the release. We fill the hidden pixels with the mean colour of the frame and then recompute the image features. Weights do not change. Table~\ref{tab:areas} gives the definition and size of each mask, and Figure~\ref{fig:appmasks} shows them on three frames.

\begin{table}[!htb]
\caption{\textbf{Masks and their size.} Typical share of the frame that is hidden (median for the first three rows, mean for the others), and mean share of HOPE's hand crop. Dilation is by 8 pixels.}
\label{tab:areas}
\centering {\small\setlength{\tabcolsep}{6pt}\begin{adjustbox}{max width=\linewidth}\begin{tabular}{@{}llrr@{}}\toprule
Mask & What is hidden & Frame & HOPE's crop\\\midrule
Palmar surface & visible palmar faces of the hand mesh, dilated & 2.3\% & 5.6\%\\
Other hand faces & visible other faces, same area as the palmar mask, dilated & 2.0\% & 5.0\%\\
Disc off the hand & disc of the same area, outside both hands & 2.4\% & 2.7\%\\
Disc in the crop & disc of the same area, inside HOPE's crop, off both hands & -- & 5.5\%\\
Hands and forearms & full outlines of all detected hands plus forearm cones, dilated & 10.8\% & 18.3\%\\
Ring around them & nearest pixels outside a 25-pixel margin, same area as hands and forearms & 10.7\% & 17.7\%\\
Everything else & all pixels except hands and forearms & 89.2\% & 81.7\%\\
\bottomrule\end{tabular}\end{adjustbox}}
\end{table}

\paragraph{Forearm.} The mesh ends at the wrist. We add a cone along the axis from the middle-finger base through the wrist. It is 2.5 times as long as the palm and widens from 0.35 to 0.45 palm lengths in radius.

\paragraph{Coverage.} 95\% of the test frames have a hand mesh. The others stay unmasked. The disc fits outside the hands in 99.9\% of the cases, and the disc inside HOPE's crop in 97.6\%. The ring matches the area of hands and forearms in 99.9\% of the frames, and inside HOPE's crop the two areas are also close (Table~\ref{tab:areas}).

\paragraph{Overlap of the two partial hand masks.} After dilation, the palmar mask and the mask of the other hand faces share many pixels. Their median IoU is 0.41, and in the median frame 54\% of the palmar mask also lies in the other one. A difference between them therefore says little, and we draw no conclusion from it.

\paragraph{Time tests.} We keep the image and the pose of the scored frame and change only the other frames of its window. \emph{Image frozen} gives them the image features of the scored frame. \emph{Image shuffled} permutes their features among themselves so that none keeps its place. \emph{Pose frozen} gives them the pose of the scored frame. A simpler test gives every frame the features of the middle frame of the window. For TouchAnything the scored frame is the middle one in only \R{i1:g6_middle_pct}\% of the cases, so this test also changes the image of the scored frame. Both tests give almost the same loss (Appendices~\ref{app:S4b} and~\ref{app:S4c}).

\section{All Gains at a Glance}
\label{app:glance}
\begin{figure}[!htb]
\includegraphics[width=\linewidth]{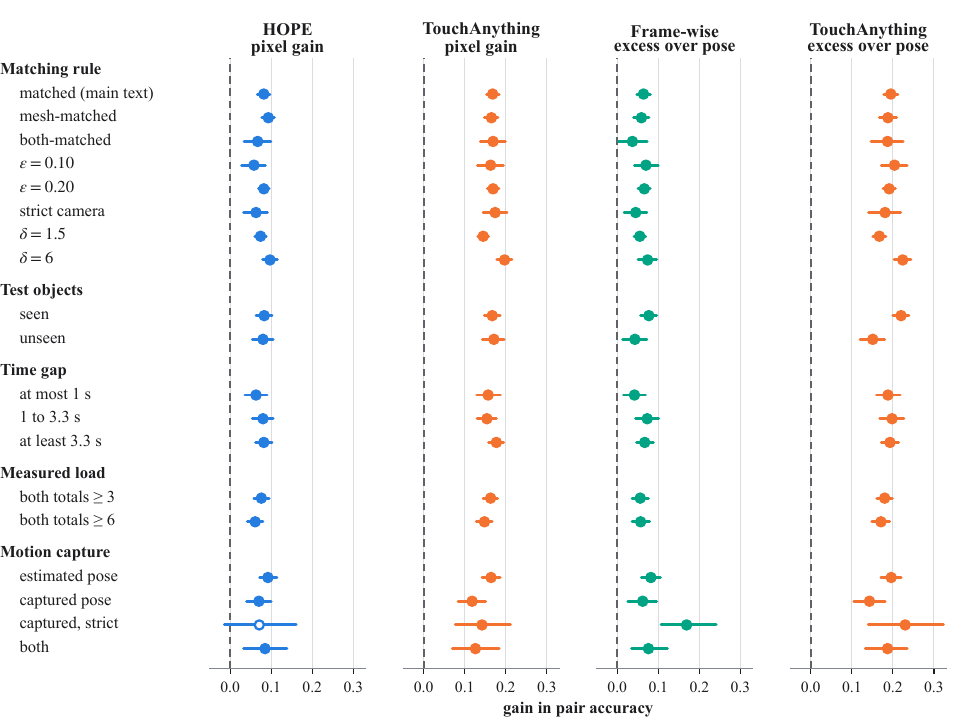}
\caption{\textbf{Four gains under 19 definitions of a pair.} Points are means over episodes with 95\% CI. Open points have an interval that includes 0. The sets overlap and are not independent tests. No correction for multiple comparisons is applied here.}
\label{fig:forest}
\end{figure}

Figure~\ref{fig:forest} collects four comparisons over 19 pair sets. The tables in the following sections hold the values. Three patterns stand out.
\begin{itemize}[leftmargin=1.4em]
\item \leadin{TouchAnything's gains exclude 0 everywhere.} Its pixel gain is smallest when captured poses match (\absR{j:moc:TA_full-TA_nopix}).
\item \leadin{HOPE's pixel gain excludes 0 in 18 of 19 sets.} The exception is the strict captured threshold, which has only \R{j:moc_q:TA_full:n} episodes.
\item \leadin{The frame-wise model's excess is small but steady.} It is weakest when both estimated poses match (\absR{diff:matched_both:V_vis-GA_artic} \absCI{diff:matched_both:V_vis-GA_artic}).
\end{itemize}

\section{EgoTouch Accuracies with Intervals}
\label{app:S1}
\begin{adjustbox}{max width=\linewidth}\begin{tabular}{lllll}\toprule Model & Matched & Mesh-matched & Both-matched & Positive control\\\midrule
GA (pose, palm) & \R{matched:GA_artic} \CI{matched:GA_artic} & \R{matched_mesh:GA_artic} \CI{matched_mesh:GA_artic} & \R{matched_both:GA_artic} \CI{matched_both:GA_artic} & \R{positive_control:GA_artic} \CI{positive_control:GA_artic}\\
GC (pose, camera) & \R{matched:GC_cam} \CI{matched:GC_cam} & \R{matched_mesh:GC_cam} \CI{matched_mesh:GC_cam} & \R{matched_both:GC_cam} \CI{matched_both:GC_cam} & \R{positive_control:GC_cam} \CI{positive_control:GC_cam}\\
V (MoGe, frame) & \R{matched:V_vis} \CI{matched:V_vis} & \R{matched_mesh:V_vis} \CI{matched_mesh:V_vis} & \R{matched_both:V_vis} \CI{matched_both:V_vis} & \R{positive_control:V_vis} \CI{positive_control:V_vis}\\
VG (V + joints) & \R{matched:VG_vis_geo} \CI{matched:VG_vis_geo} & \R{matched_mesh:VG_vis_geo} \CI{matched_mesh:VG_vis_geo} & \R{matched_both:VG_vis_geo} \CI{matched_both:VG_vis_geo} & \R{positive_control:VG_vis_geo} \CI{positive_control:VG_vis_geo}\\
H$-$pix$-$T1$-$noRt & \R{matched:nopix_T1_noRt} \CI{matched:nopix_T1_noRt} & \R{matched_mesh:nopix_T1_noRt} \CI{matched_mesh:nopix_T1_noRt} & \R{matched_both:nopix_T1_noRt} \CI{matched_both:nopix_T1_noRt} & \R{positive_control:nopix_T1_noRt} \CI{positive_control:nopix_T1_noRt}\\
H$-$pix$-$T1 & \R{matched:nopix_T1} \CI{matched:nopix_T1} & \R{matched_mesh:nopix_T1} \CI{matched_mesh:nopix_T1} & \R{matched_both:nopix_T1} \CI{matched_both:nopix_T1} & \R{positive_control:nopix_T1} \CI{positive_control:nopix_T1}\\
H$-$pix$-$noRt & \R{matched:nopix_noRt} \CI{matched:nopix_noRt} & \R{matched_mesh:nopix_noRt} \CI{matched_mesh:nopix_noRt} & \R{matched_both:nopix_noRt} \CI{matched_both:nopix_noRt} & \R{positive_control:nopix_noRt} \CI{positive_control:nopix_noRt}\\
H$-$pix & \R{matched:H1_hope_nopix} \CI{matched:H1_hope_nopix} & \R{matched_mesh:H1_hope_nopix} \CI{matched_mesh:H1_hope_nopix} & \R{matched_both:H1_hope_nopix} \CI{matched_both:H1_hope_nopix} & \R{positive_control:H1_hope_nopix} \CI{positive_control:H1_hope_nopix}\\
H (HOPE) & \R{matched:H1_hope} \CI{matched:H1_hope} & \R{matched_mesh:H1_hope} \CI{matched_mesh:H1_hope} & \R{matched_both:H1_hope} \CI{matched_both:H1_hope} & \R{positive_control:H1_hope} \CI{positive_control:H1_hope}\\
TA$-$pix & \R{matched:TA_nopix} \CI{matched:TA_nopix} & \R{matched_mesh:TA_nopix} \CI{matched_mesh:TA_nopix} & \R{matched_both:TA_nopix} \CI{matched_both:TA_nopix} & \R{positive_control:TA_nopix} \CI{positive_control:TA_nopix}\\
TA (TouchAnything) & \R{matched:TA_full} \CI{matched:TA_full} & \R{matched_mesh:TA_full} \CI{matched_mesh:TA_full} & \R{matched_both:TA_full} \CI{matched_both:TA_full} & \R{positive_control:TA_full} \CI{positive_control:TA_full}\\
\bottomrule\end{tabular}\end{adjustbox}
\par\medskip\noindent
\begin{adjustbox}{max width=\linewidth}\begin{tabular}{lllll}\toprule Overlap metrics & V-IoU & V-IoU, copied & $r$ & $r$, copied\\\midrule
GA (pose, palm) & \R{tm:GA_artic:viou_pooled} & -- & \R{tm:GA_artic:tot_r} & --\\
GC (pose, camera) & \R{tm:GC_cam:viou_pooled} & -- & \R{tm:GC_cam:tot_r} & --\\
V (MoGe, frame) & \R{tm:V_vis:viou_pooled} & -- & \R{tm:V_vis:tot_r} & --\\
VG (V + joints) & \R{tm:VG_vis_geo:viou_pooled} & -- & \R{tm:VG_vis_geo:tot_r} & --\\
H$-$pix$-$T1$-$noRt & \R{tm:nopix_T1_noRt:viou_pooled} & \R{tm:nopix_T1_noRt:hold_viou_pooled} & \R{tm:nopix_T1_noRt:tot_r} & \R{tm:nopix_T1_noRt:hold_tot_r}\\
H$-$pix$-$T1 & \R{tm:nopix_T1:viou_pooled} & \R{tm:nopix_T1:hold_viou_pooled} & \R{tm:nopix_T1:tot_r} & \R{tm:nopix_T1:hold_tot_r}\\
H$-$pix$-$noRt & \R{tm:nopix_noRt:viou_pooled} & \R{tm:nopix_noRt:hold_viou_pooled} & \R{tm:nopix_noRt:tot_r} & \R{tm:nopix_noRt:hold_tot_r}\\
H$-$pix & \R{tm:H1_hope_nopix:viou_pooled} & \R{tm:H1_hope_nopix:hold_viou_pooled} & \R{tm:H1_hope_nopix:tot_r} & \R{tm:H1_hope_nopix:hold_tot_r}\\
H (HOPE) & \R{tm:H1_hope:viou_pooled} & \R{tm:H1_hope:hold_viou_pooled} & \R{tm:H1_hope:tot_r} & \R{tm:H1_hope:hold_tot_r}\\
TA$-$pix & \R{tm:TA_nopix:viou_pooled} & -- & \R{tm:TA_nopix:tot_r} & --\\
TA (TouchAnything) & \R{tm:TA_full:viou_pooled} & -- & \R{tm:TA_full:tot_r} & --\\
\bottomrule\end{tabular}\end{adjustbox}\\[4pt]
V-IoU: $\sum\min(p,g)/\sum\max(p,g)$ over cells and all test frames. $r$: correlation of predicted and measured total pressure. H and its ablations return an empty map when no hand is detected (\R{occ:share}\% of test frames, with a mean measured total of \R{occ:force_undet} against \R{occ:force_det} on detected frames). ``Copied'' fills these frames with the map of the nearest detected frame. Kendall's $\tau$ between V-IoU and pair accuracy over the \R{xs:taun11:matched} models is \R{xs:tau11:matched} ($p=\R{xs:taup11:matched}$) on matched and \R{xs:tau11:matched_mesh} ($p=\R{xs:taup11:matched_mesh}$) on mesh-matched pairs. With the copied maps it is \R{xs:tau11held:matched} and \R{xs:tau11held:matched_mesh}, so part of the disagreement comes from frames without a detected hand.

\textbf{Stricter threshold.} At $\epsilon=0.10$ (\R{dose:GA_artic:0:n} episodes) the accuracies are: GA \R{sens_eps0.10:GA_artic} \CI{sens_eps0.10:GA_artic}, GC \R{sens_eps0.10:GC_cam} \CI{sens_eps0.10:GC_cam}, V \R{sens_eps0.10:V_vis} \CI{sens_eps0.10:V_vis}, H \R{sens_eps0.10:H1_hope} \CI{sens_eps0.10:H1_hope}, H$-$pix \R{sens_eps0.10:H1_hope_nopix} \CI{sens_eps0.10:H1_hope_nopix}, TA \R{sens_eps0.10:TA_full} \CI{sens_eps0.10:TA_full}, TA$-$pix \R{sens_eps0.10:TA_nopix} \CI{sens_eps0.10:TA_nopix}. The lower CI bound of GA is then at most 0.52, as the validity criterion asks, but its mean stays above 0.52 and the CI is wide, because few episodes are left. We therefore do not count the criterion as met. GC does not meet it either.

\textbf{Seeds and tests.} The episode bootstrap does not include variation between seeds. Per seed, H $-$ H$-$pix ranges from \R{xs:seed:H1_hope-H1_hope_nopix}, H$-$pix $-$ T1 from \R{xs:seed:H1_hope_nopix-nopix_T1}, V $-$ GA from \R{xs:seed:V_vis-GA_artic} and TA $-$ TA$-$pix from \R{tax:seed:TA_full-TA_nopix}. Holm-adjusted $p$-values are at most \R{xs:holm_max_p} for the three HOPE tests of the protocol and at most \R{tax:holm_max_p} for the TA tests. V also exceeds the strongest single-frame model without pixels, T1, by \R{xs:matched:V_vis-nopix_T1} \CI{xs:matched:V_vis-nopix_T1}. The comparison V $-$ GC has \R{power:matched_both:V_vis-GC_cam}\% power on both-matched pairs.

\textbf{Left and right hand.} In \R{hid:frames_pct}\% of the frames with two detected hands, the left and right meshes lie on the same hand (mesh centres closer than 0.35 hand sizes). This affects \R{hid:pairs_pct}\% of the matched pairs. Here we score the average prediction of the three seeds, which is more accurate than the mean accuracy of single seeds used elsewhere. Without these pairs, this accuracy changes from \R{hid:all:GA_artic} to \R{hid:clean:GA_artic} (GA), from \R{hid:all:H1_hope} to \R{hid:clean:H1_hope} (H) and from \R{hid:all:TA_full} to \R{hid:clean:TA_full} (TA).
\section{Paired Differences under All Matching Rules}
\label{app:S2}
Matched: $d_\mathrm{palm}<0.15$, $|\Delta F|\ge 3$. Both: palm- and mesh-matched. Strict cam.: camera-frame joints also within 0.30 palm lengths. Rows marked GA+time are the time-in-episode control, which was not run for two of the settings. $^*$We have no paired interval for H against the pose-only heads. We give a conservative one, from the lower end of H minus the upper end of the head to the upper end of H minus the lower end of the head. It contains the paired interval in all \R{exc:checked} comparisons where we have both.\\[4pt]
\small
\begin{adjustbox}{max width=\linewidth}\begin{tabular}{llll}\toprule & Matched & Mesh & Both\\\midrule
V $-$ GA & \R{sens:matched:all:V_vis-GA_artic} \CI{sens:matched:all:V_vis-GA_artic} & \R{sens:matched_mesh:all:V_vis-GA_artic} \CI{sens:matched_mesh:all:V_vis-GA_artic} & \R{diff:matched_both:V_vis-GA_artic} \CI{diff:matched_both:V_vis-GA_artic}\\
V $-$ GC & \R{sens:matched:all:V_vis-GC_cam} \CI{sens:matched:all:V_vis-GC_cam} & \R{sens:matched_mesh:all:V_vis-GC_cam} \CI{sens:matched_mesh:all:V_vis-GC_cam} & \R{diff:matched_both:V_vis-GC_cam} \CI{diff:matched_both:V_vis-GC_cam}\\
H $-$ GA$^*$ & \R{exc:matched:H1_hope-GA_artic} \CI{exc:matched:H1_hope-GA_artic} & \R{exc:matched_mesh:H1_hope-GA_artic} \CI{exc:matched_mesh:H1_hope-GA_artic} & \R{exc:matched_both:H1_hope-GA_artic} \CI{exc:matched_both:H1_hope-GA_artic}\\
H $-$ GC$^*$ & \R{exc:matched:H1_hope-GC_cam} \CI{exc:matched:H1_hope-GC_cam} & \R{exc:matched_mesh:H1_hope-GC_cam} \CI{exc:matched_mesh:H1_hope-GC_cam} & \R{exc:matched_both:H1_hope-GC_cam} \CI{exc:matched_both:H1_hope-GC_cam}\\
H $-$ H$-$pix & \R{sens:matched:all:H1_hope-H1_hope_nopix} \CI{sens:matched:all:H1_hope-H1_hope_nopix} & \R{sens:matched_mesh:all:H1_hope-H1_hope_nopix} \CI{sens:matched_mesh:all:H1_hope-H1_hope_nopix} & \R{diff:matched_both:H1_hope-H1_hope_nopix} \CI{diff:matched_both:H1_hope-H1_hope_nopix}\\
H$-$pix $-$ T1 & \R{sens:matched:all:H1_hope_nopix-nopix_T1} \CI{sens:matched:all:H1_hope_nopix-nopix_T1} & \R{sens:matched_mesh:all:H1_hope_nopix-nopix_T1} \CI{sens:matched_mesh:all:H1_hope_nopix-nopix_T1} & \R{diff:matched_both:H1_hope_nopix-nopix_T1} \CI{diff:matched_both:H1_hope_nopix-nopix_T1}\\
H$-$pix $-$ noRt & \R{sens:matched:all:H1_hope_nopix-nopix_noRt} \CI{sens:matched:all:H1_hope_nopix-nopix_noRt} & \R{sens:matched_mesh:all:H1_hope_nopix-nopix_noRt} \CI{sens:matched_mesh:all:H1_hope_nopix-nopix_noRt} & \R{diff:matched_both:H1_hope_nopix-nopix_noRt} \CI{diff:matched_both:H1_hope_nopix-nopix_noRt}\\
GA+time $-$ GA & \R{sens:matched:all:GA_time-GA_artic} \CI{sens:matched:all:GA_time-GA_artic} & \R{sens:matched_mesh:all:GA_time-GA_artic} \CI{sens:matched_mesh:all:GA_time-GA_artic} & --\\
TA $-$ GA & \R{sens:matched:all:TA_full-GA_artic} \CI{sens:matched:all:TA_full-GA_artic} & \R{sens:matched_mesh:all:TA_full-GA_artic} \CI{sens:matched_mesh:all:TA_full-GA_artic} & \R{diff:matched_both:TA_full-GA_artic} \CI{diff:matched_both:TA_full-GA_artic}\\
TA $-$ GC & \R{sens:matched:all:TA_full-GC_cam} \CI{sens:matched:all:TA_full-GC_cam} & \R{sens:matched_mesh:all:TA_full-GC_cam} \CI{sens:matched_mesh:all:TA_full-GC_cam} & \R{diff:matched_both:TA_full-GC_cam} \CI{diff:matched_both:TA_full-GC_cam}\\
TA $-$ TA$-$pix & \R{sens:matched:all:TA_full-TA_nopix} \CI{sens:matched:all:TA_full-TA_nopix} & \R{sens:matched_mesh:all:TA_full-TA_nopix} \CI{sens:matched_mesh:all:TA_full-TA_nopix} & \R{diff:matched_both:TA_full-TA_nopix} \CI{diff:matched_both:TA_full-TA_nopix}\\
TA$-$pix $-$ GC & \R{sens:matched:all:TA_nopix-GC_cam} \CI{sens:matched:all:TA_nopix-GC_cam} & \R{sens:matched_mesh:all:TA_nopix-GC_cam} \CI{sens:matched_mesh:all:TA_nopix-GC_cam} & \R{diff:matched_both:TA_nopix-GC_cam} \CI{diff:matched_both:TA_nopix-GC_cam}\\
H $-$ TA & \R{sens:matched:all:H1_hope-TA_full} \CI{sens:matched:all:H1_hope-TA_full} & \R{sens:matched_mesh:all:H1_hope-TA_full} \CI{sens:matched_mesh:all:H1_hope-TA_full} & \R{diff:matched_both:H1_hope-TA_full} \CI{diff:matched_both:H1_hope-TA_full}\\
\midrule
episodes & \R{sens:matched:all:V_vis-GA_artic:n} & \R{sens:matched_mesh:all:V_vis-GA_artic:n} & \R{diff:matched_both:V_vis-GA_artic:n}\\
\bottomrule\end{tabular}\end{adjustbox}\\[6pt]
\begin{adjustbox}{max width=\linewidth}\begin{tabular}{llll}\toprule & $\epsilon{=}0.10$ & $\epsilon{=}0.20$ & Strict cam.\\\midrule
V $-$ GA & \R{diff:sens_eps0.10:V_vis-GA_artic} \CI{diff:sens_eps0.10:V_vis-GA_artic} & \R{sens:eps0.20:all:V_vis-GA_artic} \CI{sens:eps0.20:all:V_vis-GA_artic} & \R{sens:strict_cam:all:V_vis-GA_artic} \CI{sens:strict_cam:all:V_vis-GA_artic}\\
V $-$ GC & \R{diff:sens_eps0.10:V_vis-GC_cam} \CI{diff:sens_eps0.10:V_vis-GC_cam} & \R{sens:eps0.20:all:V_vis-GC_cam} \CI{sens:eps0.20:all:V_vis-GC_cam} & \R{sens:strict_cam:all:V_vis-GC_cam} \CI{sens:strict_cam:all:V_vis-GC_cam}\\
H $-$ GA$^*$ & \R{exc:sens_eps0.10:H1_hope-GA_artic} \CI{exc:sens_eps0.10:H1_hope-GA_artic} & \R{exc:sens_eps0.20:H1_hope-GA_artic} \CI{exc:sens_eps0.20:H1_hope-GA_artic} & \R{exc:strict_matched:H1_hope-GA_artic} \CI{exc:strict_matched:H1_hope-GA_artic}\\
H $-$ GC$^*$ & \R{exc:sens_eps0.10:H1_hope-GC_cam} \CI{exc:sens_eps0.10:H1_hope-GC_cam} & \R{exc:sens_eps0.20:H1_hope-GC_cam} \CI{exc:sens_eps0.20:H1_hope-GC_cam} & \R{exc:strict_matched:H1_hope-GC_cam} \CI{exc:strict_matched:H1_hope-GC_cam}\\
H $-$ H$-$pix & \R{diff:sens_eps0.10:H1_hope-H1_hope_nopix} \CI{diff:sens_eps0.10:H1_hope-H1_hope_nopix} & \R{sens:eps0.20:all:H1_hope-H1_hope_nopix} \CI{sens:eps0.20:all:H1_hope-H1_hope_nopix} & \R{sens:strict_cam:all:H1_hope-H1_hope_nopix} \CI{sens:strict_cam:all:H1_hope-H1_hope_nopix}\\
H$-$pix $-$ T1 & \R{diff:sens_eps0.10:H1_hope_nopix-nopix_T1} \CI{diff:sens_eps0.10:H1_hope_nopix-nopix_T1} & \R{sens:eps0.20:all:H1_hope_nopix-nopix_T1} \CI{sens:eps0.20:all:H1_hope_nopix-nopix_T1} & \R{sens:strict_cam:all:H1_hope_nopix-nopix_T1} \CI{sens:strict_cam:all:H1_hope_nopix-nopix_T1}\\
H$-$pix $-$ noRt & \R{diff:sens_eps0.10:H1_hope_nopix-nopix_noRt} \CI{diff:sens_eps0.10:H1_hope_nopix-nopix_noRt} & \R{sens:eps0.20:all:H1_hope_nopix-nopix_noRt} \CI{sens:eps0.20:all:H1_hope_nopix-nopix_noRt} & \R{sens:strict_cam:all:H1_hope_nopix-nopix_noRt} \CI{sens:strict_cam:all:H1_hope_nopix-nopix_noRt}\\
GA+time $-$ GA & -- & \R{sens:eps0.20:all:GA_time-GA_artic} \CI{sens:eps0.20:all:GA_time-GA_artic} & \R{sens:strict_cam:all:GA_time-GA_artic} \CI{sens:strict_cam:all:GA_time-GA_artic}\\
TA $-$ GA & \R{diff:sens_eps0.10:TA_full-GA_artic} \CI{diff:sens_eps0.10:TA_full-GA_artic} & \R{sens:eps0.20:all:TA_full-GA_artic} \CI{sens:eps0.20:all:TA_full-GA_artic} & \R{sens:strict_cam:all:TA_full-GA_artic} \CI{sens:strict_cam:all:TA_full-GA_artic}\\
TA $-$ GC & \R{diff:sens_eps0.10:TA_full-GC_cam} \CI{diff:sens_eps0.10:TA_full-GC_cam} & \R{sens:eps0.20:all:TA_full-GC_cam} \CI{sens:eps0.20:all:TA_full-GC_cam} & \R{sens:strict_cam:all:TA_full-GC_cam} \CI{sens:strict_cam:all:TA_full-GC_cam}\\
TA $-$ TA$-$pix & \R{diff:sens_eps0.10:TA_full-TA_nopix} \CI{diff:sens_eps0.10:TA_full-TA_nopix} & \R{sens:eps0.20:all:TA_full-TA_nopix} \CI{sens:eps0.20:all:TA_full-TA_nopix} & \R{sens:strict_cam:all:TA_full-TA_nopix} \CI{sens:strict_cam:all:TA_full-TA_nopix}\\
TA$-$pix $-$ GC & \R{diff:sens_eps0.10:TA_nopix-GC_cam} \CI{diff:sens_eps0.10:TA_nopix-GC_cam} & \R{sens:eps0.20:all:TA_nopix-GC_cam} \CI{sens:eps0.20:all:TA_nopix-GC_cam} & \R{sens:strict_cam:all:TA_nopix-GC_cam} \CI{sens:strict_cam:all:TA_nopix-GC_cam}\\
H $-$ TA & \R{diff:sens_eps0.10:H1_hope-TA_full} \CI{diff:sens_eps0.10:H1_hope-TA_full} & \R{sens:eps0.20:all:H1_hope-TA_full} \CI{sens:eps0.20:all:H1_hope-TA_full} & \R{sens:strict_cam:all:H1_hope-TA_full} \CI{sens:strict_cam:all:H1_hope-TA_full}\\
\midrule
episodes & \R{diff:sens_eps0.10:V_vis-GA_artic:n} & \R{sens:eps0.20:all:V_vis-GA_artic:n} & \R{sens:strict_cam:all:V_vis-GA_artic:n}\\
\bottomrule\end{tabular}\end{adjustbox}\\[6pt]
\begin{adjustbox}{max width=\linewidth}\begin{tabular}{lll}\toprule & $\delta{=}1.5$ & $\delta{=}6$\\\midrule
V $-$ GA & \R{sens:delta1.5:all:V_vis-GA_artic} \CI{sens:delta1.5:all:V_vis-GA_artic} & \R{sens:delta6.0:all:V_vis-GA_artic} \CI{sens:delta6.0:all:V_vis-GA_artic}\\
V $-$ GC & \R{sens:delta1.5:all:V_vis-GC_cam} \CI{sens:delta1.5:all:V_vis-GC_cam} & \R{sens:delta6.0:all:V_vis-GC_cam} \CI{sens:delta6.0:all:V_vis-GC_cam}\\
H $-$ GA$^*$ & \R{exc:sens_delta1.5:H1_hope-GA_artic} \CI{exc:sens_delta1.5:H1_hope-GA_artic} & \R{exc:sens_delta6.0:H1_hope-GA_artic} \CI{exc:sens_delta6.0:H1_hope-GA_artic}\\
H $-$ GC$^*$ & \R{exc:sens_delta1.5:H1_hope-GC_cam} \CI{exc:sens_delta1.5:H1_hope-GC_cam} & \R{exc:sens_delta6.0:H1_hope-GC_cam} \CI{exc:sens_delta6.0:H1_hope-GC_cam}\\
H $-$ H$-$pix & \R{sens:delta1.5:all:H1_hope-H1_hope_nopix} \CI{sens:delta1.5:all:H1_hope-H1_hope_nopix} & \R{sens:delta6.0:all:H1_hope-H1_hope_nopix} \CI{sens:delta6.0:all:H1_hope-H1_hope_nopix}\\
H$-$pix $-$ T1 & \R{sens:delta1.5:all:H1_hope_nopix-nopix_T1} \CI{sens:delta1.5:all:H1_hope_nopix-nopix_T1} & \R{sens:delta6.0:all:H1_hope_nopix-nopix_T1} \CI{sens:delta6.0:all:H1_hope_nopix-nopix_T1}\\
H$-$pix $-$ noRt & \R{sens:delta1.5:all:H1_hope_nopix-nopix_noRt} \CI{sens:delta1.5:all:H1_hope_nopix-nopix_noRt} & \R{sens:delta6.0:all:H1_hope_nopix-nopix_noRt} \CI{sens:delta6.0:all:H1_hope_nopix-nopix_noRt}\\
GA+time $-$ GA & \R{sens:delta1.5:all:GA_time-GA_artic} \CI{sens:delta1.5:all:GA_time-GA_artic} & \R{sens:delta6.0:all:GA_time-GA_artic} \CI{sens:delta6.0:all:GA_time-GA_artic}\\
TA $-$ GA & \R{sens:delta1.5:all:TA_full-GA_artic} \CI{sens:delta1.5:all:TA_full-GA_artic} & \R{sens:delta6.0:all:TA_full-GA_artic} \CI{sens:delta6.0:all:TA_full-GA_artic}\\
TA $-$ GC & \R{sens:delta1.5:all:TA_full-GC_cam} \CI{sens:delta1.5:all:TA_full-GC_cam} & \R{sens:delta6.0:all:TA_full-GC_cam} \CI{sens:delta6.0:all:TA_full-GC_cam}\\
TA $-$ TA$-$pix & \R{sens:delta1.5:all:TA_full-TA_nopix} \CI{sens:delta1.5:all:TA_full-TA_nopix} & \R{sens:delta6.0:all:TA_full-TA_nopix} \CI{sens:delta6.0:all:TA_full-TA_nopix}\\
TA$-$pix $-$ GC & \R{sens:delta1.5:all:TA_nopix-GC_cam} \CI{sens:delta1.5:all:TA_nopix-GC_cam} & \R{sens:delta6.0:all:TA_nopix-GC_cam} \CI{sens:delta6.0:all:TA_nopix-GC_cam}\\
H $-$ TA & \R{sens:delta1.5:all:H1_hope-TA_full} \CI{sens:delta1.5:all:H1_hope-TA_full} & \R{sens:delta6.0:all:H1_hope-TA_full} \CI{sens:delta6.0:all:H1_hope-TA_full}\\
\midrule
episodes & \R{sens:delta1.5:all:V_vis-GA_artic:n} & \R{sens:delta6.0:all:V_vis-GA_artic:n}\\
\bottomrule\end{tabular}\end{adjustbox}
\normalsize
\section{Seen and Unseen Test Objects}
\label{app:S3}
The official lists \texttt{test\_seen} (172 of 208 episodes present) and \texttt{test\_unseen} (78 of 147 present). $^*$Conservative interval, as in Appendix~\ref{app:S2}.\\[4pt]
\small
\begin{adjustbox}{max width=\linewidth}\begin{tabular}{lll}\toprule & Seen & Unseen\\\midrule
V $-$ GA & \R{sens:matched:seen:V_vis-GA_artic} \CI{sens:matched:seen:V_vis-GA_artic} & \R{sens:matched:unseen:V_vis-GA_artic} \CI{sens:matched:unseen:V_vis-GA_artic}\\
V $-$ GC & \R{sens:matched:seen:V_vis-GC_cam} \CI{sens:matched:seen:V_vis-GC_cam} & \R{sens:matched:unseen:V_vis-GC_cam} \CI{sens:matched:unseen:V_vis-GC_cam}\\
H $-$ GA$^*$ & \R{exc:seen:H1_hope-GA_artic} \CI{exc:seen:H1_hope-GA_artic} & \R{exc:unseen:H1_hope-GA_artic} \CI{exc:unseen:H1_hope-GA_artic}\\
H $-$ GC$^*$ & \R{exc:seen:H1_hope-GC_cam} \CI{exc:seen:H1_hope-GC_cam} & \R{exc:unseen:H1_hope-GC_cam} \CI{exc:unseen:H1_hope-GC_cam}\\
H $-$ H$-$pix & \R{sens:matched:seen:H1_hope-H1_hope_nopix} \CI{sens:matched:seen:H1_hope-H1_hope_nopix} & \R{sens:matched:unseen:H1_hope-H1_hope_nopix} \CI{sens:matched:unseen:H1_hope-H1_hope_nopix}\\
H$-$pix $-$ T1 & \R{sens:matched:seen:H1_hope_nopix-nopix_T1} \CI{sens:matched:seen:H1_hope_nopix-nopix_T1} & \R{sens:matched:unseen:H1_hope_nopix-nopix_T1} \CI{sens:matched:unseen:H1_hope_nopix-nopix_T1}\\
H$-$pix $-$ noRt & \R{sens:matched:seen:H1_hope_nopix-nopix_noRt} \CI{sens:matched:seen:H1_hope_nopix-nopix_noRt} & \R{sens:matched:unseen:H1_hope_nopix-nopix_noRt} \CI{sens:matched:unseen:H1_hope_nopix-nopix_noRt}\\
GA+time $-$ GA & \R{sens:matched:seen:GA_time-GA_artic} \CI{sens:matched:seen:GA_time-GA_artic} & \R{sens:matched:unseen:GA_time-GA_artic} \CI{sens:matched:unseen:GA_time-GA_artic}\\
TA $-$ GA & \R{sens:matched:seen:TA_full-GA_artic} \CI{sens:matched:seen:TA_full-GA_artic} & \R{sens:matched:unseen:TA_full-GA_artic} \CI{sens:matched:unseen:TA_full-GA_artic}\\
TA $-$ GC & \R{sens:matched:seen:TA_full-GC_cam} \CI{sens:matched:seen:TA_full-GC_cam} & \R{sens:matched:unseen:TA_full-GC_cam} \CI{sens:matched:unseen:TA_full-GC_cam}\\
TA $-$ TA$-$pix & \R{sens:matched:seen:TA_full-TA_nopix} \CI{sens:matched:seen:TA_full-TA_nopix} & \R{sens:matched:unseen:TA_full-TA_nopix} \CI{sens:matched:unseen:TA_full-TA_nopix}\\
TA$-$pix $-$ GC & \R{sens:matched:seen:TA_nopix-GC_cam} \CI{sens:matched:seen:TA_nopix-GC_cam} & \R{sens:matched:unseen:TA_nopix-GC_cam} \CI{sens:matched:unseen:TA_nopix-GC_cam}\\
H $-$ TA & \R{sens:matched:seen:H1_hope-TA_full} \CI{sens:matched:seen:H1_hope-TA_full} & \R{sens:matched:unseen:H1_hope-TA_full} \CI{sens:matched:unseen:H1_hope-TA_full}\\
\midrule
episodes & \R{sens:matched:seen:V_vis-GA_artic:n} & \R{sens:matched:unseen:V_vis-GA_artic:n}\\
\bottomrule\end{tabular}\end{adjustbox}
\normalsize
\section{Hiding Parts of the Image: Masks on and near the Hand}
\label{app:S4}
The two partial hand masks overlap (median IoU \R{mo:iou}). Masks are located with the WiLoR mesh and filled with the mean colour of the frame. \R{mc:hand_pct}\% of the test frames have a hand mask. The palmar mask covers the visible palmar surface (median \R{maskstat:contact_pct}\% of the frame), the second mask the other visible faces of the hand (median \R{maskstat:dorsal_ratio} of the palmar area). Both are dilated by 8\,px and then overlap. The two discs have the area of the palmar mask and lie off the hand, one anywhere in the frame and one next to the hand inside the crop that H sees, where it may cover the object (placed in \R{mc:placed_pct}\% of the frames). The mask of both hands and forearms adds a forearm cone from the MANO wrist and covers \R{tam:handarm_pct}\% of the frame on average. The ring has the same area and starts 25\,px outside this region, so the contact itself stays visible. We did not measure how much of the touched object it hides. V and H were retrained with saved weights for this test. Their unmasked matched accuracy differs from the main run by \R{mask:matched:rerun-main/V_vis} and \R{mask:matched:rerun-main/H1_hope}.\\[4pt]
Matched pairs:\\*[2pt]\small
\begin{adjustbox}{max width=\linewidth}\begin{tabular}{llll}\toprule Change vs.\ unmasked & V & H & TA\\\midrule
gain, unmasked & \R{mask:matched:gain[V_vis-GA_artic]/clean} \CI{mask:matched:gain[V_vis-GA_artic]/clean} & \R{mask:matched:gain[H1_hope-H1_hope_nopix]/clean} \CI{mask:matched:gain[H1_hope-H1_hope_nopix]/clean} & \R{tam:matched:gain[TA_full-TA_nopix]/clean} \CI{tam:matched:gain[TA_full-TA_nopix]/clean}\\\midrule
background disc & \R{mask:matched:delta[V_vis]/background-clean} \CI{mask:matched:delta[V_vis]/background-clean} & \R{mask:matched:delta[H1_hope]/background-clean} \CI{mask:matched:delta[H1_hope]/background-clean} & \R{tam:matched:delta[TA_full]/background-clean} \CI{tam:matched:delta[TA_full]/background-clean}\\
disc in HOPE's crop & \R{mask:matched:delta[V_vis]/crop_bg-clean} \CI{mask:matched:delta[V_vis]/crop_bg-clean} & \R{mask:matched:delta[H1_hope]/crop_bg-clean} \CI{mask:matched:delta[H1_hope]/crop_bg-clean} & --\\
hand, palmar & \R{mask:matched:delta[V_vis]/contact-clean} \CI{mask:matched:delta[V_vis]/contact-clean} & \R{mask:matched:delta[H1_hope]/contact-clean} \CI{mask:matched:delta[H1_hope]/contact-clean} & \R{tam:matched:delta[TA_full]/contact-clean} \CI{tam:matched:delta[TA_full]/contact-clean}\\
hand, other faces & \R{mask:matched:delta[V_vis]/dorsal-clean} \CI{mask:matched:delta[V_vis]/dorsal-clean} & \R{mask:matched:delta[H1_hope]/dorsal-clean} \CI{mask:matched:delta[H1_hope]/dorsal-clean} & \R{tam:matched:delta[TA_full]/dorsal-clean} \CI{tam:matched:delta[TA_full]/dorsal-clean}\\
whole hands + forearms & Appendix~\ref{app:S4c} & Appendix~\ref{app:S4c} & \R{tam:matched:delta[TA_full]/handarm-clean} \CI{tam:matched:delta[TA_full]/handarm-clean}\\
ring around them & Appendix~\ref{app:S4c} & Appendix~\ref{app:S4c} & \R{tam:matched:delta[TA_full]/nearhand-clean} \CI{tam:matched:delta[TA_full]/nearhand-clean}\\
\bottomrule\end{tabular}\end{adjustbox}\normalsize\\[6pt]
Mesh-matched pairs:\\*[2pt]\small
\begin{adjustbox}{max width=\linewidth}\begin{tabular}{llll}\toprule Change vs.\ unmasked & V & H & TA\\\midrule
gain, unmasked & \R{mask:matched_mesh:gain[V_vis-GA_artic]/clean} \CI{mask:matched_mesh:gain[V_vis-GA_artic]/clean} & \R{mask:matched_mesh:gain[H1_hope-H1_hope_nopix]/clean} \CI{mask:matched_mesh:gain[H1_hope-H1_hope_nopix]/clean} & \R{tam:matched_mesh:gain[TA_full-TA_nopix]/clean} \CI{tam:matched_mesh:gain[TA_full-TA_nopix]/clean}\\\midrule
background disc & \R{mask:matched_mesh:delta[V_vis]/background-clean} \CI{mask:matched_mesh:delta[V_vis]/background-clean} & \R{mask:matched_mesh:delta[H1_hope]/background-clean} \CI{mask:matched_mesh:delta[H1_hope]/background-clean} & \R{tam:matched_mesh:delta[TA_full]/background-clean} \CI{tam:matched_mesh:delta[TA_full]/background-clean}\\
disc in HOPE's crop & \R{mask:matched_mesh:delta[V_vis]/crop_bg-clean} \CI{mask:matched_mesh:delta[V_vis]/crop_bg-clean} & \R{mask:matched_mesh:delta[H1_hope]/crop_bg-clean} \CI{mask:matched_mesh:delta[H1_hope]/crop_bg-clean} & --\\
hand, palmar & \R{mask:matched_mesh:delta[V_vis]/contact-clean} \CI{mask:matched_mesh:delta[V_vis]/contact-clean} & \R{mask:matched_mesh:delta[H1_hope]/contact-clean} \CI{mask:matched_mesh:delta[H1_hope]/contact-clean} & \R{tam:matched_mesh:delta[TA_full]/contact-clean} \CI{tam:matched_mesh:delta[TA_full]/contact-clean}\\
hand, other faces & \R{mask:matched_mesh:delta[V_vis]/dorsal-clean} \CI{mask:matched_mesh:delta[V_vis]/dorsal-clean} & \R{mask:matched_mesh:delta[H1_hope]/dorsal-clean} \CI{mask:matched_mesh:delta[H1_hope]/dorsal-clean} & \R{tam:matched_mesh:delta[TA_full]/dorsal-clean} \CI{tam:matched_mesh:delta[TA_full]/dorsal-clean}\\
whole hands + forearms & Appendix~\ref{app:S4c} & Appendix~\ref{app:S4c} & \R{tam:matched_mesh:delta[TA_full]/handarm-clean} \CI{tam:matched_mesh:delta[TA_full]/handarm-clean}\\
ring around them & Appendix~\ref{app:S4c} & Appendix~\ref{app:S4c} & \R{tam:matched_mesh:delta[TA_full]/nearhand-clean} \CI{tam:matched_mesh:delta[TA_full]/nearhand-clean}\\
\bottomrule\end{tabular}\end{adjustbox}\normalsize\\[6pt]
\section{TouchAnything: Image Regions and Time}
\label{app:S4b}
Predictions were recorded before the runs. The TA weights are the same, and every condition is recomputed with its own unmasked baseline. Remaining gain: TA under the condition minus TA$-$pix. The two masks that leave only the hands visible hide most of the frame and give images far from the training data, so their remaining gains may be too low. TA reads the joints of each frame separately, so the last row only gives the scored frame the pose of the middle frame, at most 0.27\,s away. Hiding all but hands and forearms costs more than hiding them (\R{tap:matched:delta/keep_handarm-handarm} \CI{tap:matched:delta/keep_handarm-handarm}).\\[2pt]\small
\begin{adjustbox}{max width=\linewidth}\begin{tabular}{llll}\toprule Condition & Frame share & Change vs.\ unmasked & Remaining gain\\\midrule
whole hands masked & \R{tap:area_pct/hands}\% & \R{tap:matched:delta/hands-clean} \CI{tap:matched:delta/hands-clean} & \R{tap:matched:gain[TA_full-TA_nopix]/hands} \CI{tap:matched:gain[TA_full-TA_nopix]/hands}\\
forearms masked & \R{tap:area_pct/forearm}\% & \R{tap:matched:delta/forearm-clean} \CI{tap:matched:delta/forearm-clean} & \R{tap:matched:gain[TA_full-TA_nopix]/forearm} \CI{tap:matched:gain[TA_full-TA_nopix]/forearm}\\
hands + forearms masked & \R{tap:area_pct/handarm}\% & \R{tap:matched:delta/handarm-clean} \CI{tap:matched:delta/handarm-clean} & \R{tap:matched:gain[TA_full-TA_nopix]/handarm} \CI{tap:matched:gain[TA_full-TA_nopix]/handarm}\\
all but hands + forearms masked & \R{tap:area_pct/keep_handarm}\% & \R{tap:matched:delta/keep_handarm-clean} \CI{tap:matched:delta/keep_handarm-clean} & \R{tap:matched:gain[TA_full-TA_nopix]/keep_handarm} \CI{tap:matched:gain[TA_full-TA_nopix]/keep_handarm}\\
all but hands masked & \R{tap:area_pct/keep_hands}\% & \R{tap:matched:delta/keep_hands-clean} \CI{tap:matched:delta/keep_hands-clean} & \R{tap:matched:gain[TA_full-TA_nopix]/keep_hands} \CI{tap:matched:gain[TA_full-TA_nopix]/keep_hands}\\
image frozen over the 8-frame clip & -- & \R{tap:matched:delta/frozen_pix-clean} \CI{tap:matched:delta/frozen_pix-clean} & \R{tap:matched:gain[TA_full-TA_nopix]/frozen_pix} \CI{tap:matched:gain[TA_full-TA_nopix]/frozen_pix}\\
image frames shuffled & -- & \R{tap:matched:delta/shuffled_pix-clean} \CI{tap:matched:delta/shuffled_pix-clean} & \R{tap:matched:gain[TA_full-TA_nopix]/shuffled_pix} \CI{tap:matched:gain[TA_full-TA_nopix]/shuffled_pix}\\
pose frozen over the clip & -- & \R{tap:matched:delta/frozen_pose-clean} \CI{tap:matched:delta/frozen_pose-clean} & \R{tap:matched:gain[TA_full-TA_nopix]/frozen_pose} \CI{tap:matched:gain[TA_full-TA_nopix]/frozen_pose}\\
\bottomrule\end{tabular}\end{adjustbox}\normalsize\\[4pt]
Unmasked gain \R{tap:matched:gain[TA_full-TA_nopix]/clean} \CI{tap:matched:gain[TA_full-TA_nopix]/clean}; hands $-$ forearms \R{tap:matched:delta/hands-forearm} \CI{tap:matched:delta/hands-forearm}; frozen $-$ shuffled \R{tap:matched:delta/frozen_pix-shuffled_pix} \CI{tap:matched:delta/frozen_pix-shuffled_pix}. Mesh-matched pairs: hands \R{tap:matched_mesh:delta/hands-clean}, frozen image \R{tap:matched_mesh:delta/frozen_pix-clean}, frozen pose \R{tap:matched_mesh:delta/frozen_pose-clean}.
\section{All Mask and Time Tests for All Models}
\label{app:S4c}
Predictions were recorded before the runs. This section runs the masks of Appendices~\ref{app:S4} and~\ref{app:S4b} for V and H as well, and the time tests for H and TA. V uses the weights of Appendix~\ref{app:S4}. H uses those of a later retraining with the same seeds, whose unmasked accuracy differs from the main run by \R{i1:matched:check[H1_hope]/clean-main} \CI{i1:matched:check[H1_hope]/clean-main}. All masks of V and H are recomputed in one run, so H's values differ slightly from Appendix~\ref{app:S4}. TA's masks are those of the two previous sections. H sees only the part of a mask that falls inside its hand crop: hands and forearms fill \R{i1:crop_share/handarm}\% of the crop on average, the ring \R{i1:crop_share/nearhand}\%, and everything else \R{i1:crop_share/keep_handarm}\%. For the disc, Figure~\ref{fig:masks} shows the one inside the crop for H and the one anywhere in the frame for V and TA. The gain is the excess over GA for V and the pixel gain for H and TA.\\[4pt]
Matched pairs:\\*[2pt]\small
\begin{adjustbox}{max width=\linewidth}\begin{tabular}{llll}\toprule Change vs.\ unmasked & V & H & TA\\\midrule
gain, unmasked & \R{i1:matched:gain[V_vis-GA_artic]/clean} \CI{i1:matched:gain[V_vis-GA_artic]/clean} & \R{i1:matched:gain[H1_hope-H1_hope_nopix]/clean} \CI{i1:matched:gain[H1_hope-H1_hope_nopix]/clean} & \R{tam:matched:gain[TA_full-TA_nopix]/clean} \CI{tam:matched:gain[TA_full-TA_nopix]/clean}\\\midrule
background disc & \R{i1:matched:delta[V_vis]/background-clean} \CI{i1:matched:delta[V_vis]/background-clean} & \R{i1:matched:delta[H1_hope]/background-clean} \CI{i1:matched:delta[H1_hope]/background-clean} & \R{tam:matched:delta[TA_full]/background-clean} \CI{tam:matched:delta[TA_full]/background-clean}\\
disc in HOPE's crop & \R{i1:matched:delta[V_vis]/crop_bg-clean} \CI{i1:matched:delta[V_vis]/crop_bg-clean} & \R{i1:matched:delta[H1_hope]/crop_bg-clean} \CI{i1:matched:delta[H1_hope]/crop_bg-clean} & --\\
hand, palmar & \R{i1:matched:delta[V_vis]/contact-clean} \CI{i1:matched:delta[V_vis]/contact-clean} & \R{i1:matched:delta[H1_hope]/contact-clean} \CI{i1:matched:delta[H1_hope]/contact-clean} & \R{tam:matched:delta[TA_full]/contact-clean} \CI{tam:matched:delta[TA_full]/contact-clean}\\
hand, other faces & \R{i1:matched:delta[V_vis]/dorsal-clean} \CI{i1:matched:delta[V_vis]/dorsal-clean} & \R{i1:matched:delta[H1_hope]/dorsal-clean} \CI{i1:matched:delta[H1_hope]/dorsal-clean} & \R{tam:matched:delta[TA_full]/dorsal-clean} \CI{tam:matched:delta[TA_full]/dorsal-clean}\\
hands + forearms & \R{i1:matched:delta[V_vis]/handarm-clean} \CI{i1:matched:delta[V_vis]/handarm-clean} & \R{i1:matched:delta[H1_hope]/handarm-clean} \CI{i1:matched:delta[H1_hope]/handarm-clean} & \R{tam:matched:delta[TA_full]/handarm-clean} \CI{tam:matched:delta[TA_full]/handarm-clean}\\
ring around them & \R{i1:matched:delta[V_vis]/nearhand-clean} \CI{i1:matched:delta[V_vis]/nearhand-clean} & \R{i1:matched:delta[H1_hope]/nearhand-clean} \CI{i1:matched:delta[H1_hope]/nearhand-clean} & \R{tam:matched:delta[TA_full]/nearhand-clean} \CI{tam:matched:delta[TA_full]/nearhand-clean}\\
all but hands + forearms & \R{i1:matched:delta[V_vis]/keep_handarm-clean} \CI{i1:matched:delta[V_vis]/keep_handarm-clean} & \R{i1:matched:delta[H1_hope]/keep_handarm-clean} \CI{i1:matched:delta[H1_hope]/keep_handarm-clean} & \R{tap:matched:delta/keep_handarm-clean} \CI{tap:matched:delta/keep_handarm-clean}\\
\midrule
(hands + forearms) $-$ ring & \R{i1:matched:delta[V_vis]/handarm-nearhand} \CI{i1:matched:delta[V_vis]/handarm-nearhand} & \R{i1:matched:delta[H1_hope]/handarm-nearhand} \CI{i1:matched:delta[H1_hope]/handarm-nearhand} & \R{tam:matched:delta[TA_full]/handarm-nearhand} \CI{tam:matched:delta[TA_full]/handarm-nearhand}\\
gain left, hands + forearms hidden & \R{i1:matched:gain[V_vis-GA_artic]/handarm} \CI{i1:matched:gain[V_vis-GA_artic]/handarm} & \R{i1:matched:gain[H1_hope-H1_hope_nopix]/handarm} \CI{i1:matched:gain[H1_hope-H1_hope_nopix]/handarm} & \R{tam:matched:gain[TA_full-TA_nopix]/handarm} \CI{tam:matched:gain[TA_full-TA_nopix]/handarm}\\
\bottomrule\end{tabular}\end{adjustbox}
\normalsize\\[6pt]
Mesh-matched pairs:\\*[2pt]\small
\begin{adjustbox}{max width=\linewidth}\begin{tabular}{llll}\toprule Change vs.\ unmasked & V & H & TA\\\midrule
gain, unmasked & \R{i1:matched_mesh:gain[V_vis-GA_artic]/clean} \CI{i1:matched_mesh:gain[V_vis-GA_artic]/clean} & \R{i1:matched_mesh:gain[H1_hope-H1_hope_nopix]/clean} \CI{i1:matched_mesh:gain[H1_hope-H1_hope_nopix]/clean} & \R{tam:matched_mesh:gain[TA_full-TA_nopix]/clean} \CI{tam:matched_mesh:gain[TA_full-TA_nopix]/clean}\\\midrule
background disc & \R{i1:matched_mesh:delta[V_vis]/background-clean} \CI{i1:matched_mesh:delta[V_vis]/background-clean} & \R{i1:matched_mesh:delta[H1_hope]/background-clean} \CI{i1:matched_mesh:delta[H1_hope]/background-clean} & \R{tam:matched_mesh:delta[TA_full]/background-clean} \CI{tam:matched_mesh:delta[TA_full]/background-clean}\\
disc in HOPE's crop & \R{i1:matched_mesh:delta[V_vis]/crop_bg-clean} \CI{i1:matched_mesh:delta[V_vis]/crop_bg-clean} & \R{i1:matched_mesh:delta[H1_hope]/crop_bg-clean} \CI{i1:matched_mesh:delta[H1_hope]/crop_bg-clean} & --\\
hand, palmar & \R{i1:matched_mesh:delta[V_vis]/contact-clean} \CI{i1:matched_mesh:delta[V_vis]/contact-clean} & \R{i1:matched_mesh:delta[H1_hope]/contact-clean} \CI{i1:matched_mesh:delta[H1_hope]/contact-clean} & \R{tam:matched_mesh:delta[TA_full]/contact-clean} \CI{tam:matched_mesh:delta[TA_full]/contact-clean}\\
hand, other faces & \R{i1:matched_mesh:delta[V_vis]/dorsal-clean} \CI{i1:matched_mesh:delta[V_vis]/dorsal-clean} & \R{i1:matched_mesh:delta[H1_hope]/dorsal-clean} \CI{i1:matched_mesh:delta[H1_hope]/dorsal-clean} & \R{tam:matched_mesh:delta[TA_full]/dorsal-clean} \CI{tam:matched_mesh:delta[TA_full]/dorsal-clean}\\
hands + forearms & \R{i1:matched_mesh:delta[V_vis]/handarm-clean} \CI{i1:matched_mesh:delta[V_vis]/handarm-clean} & \R{i1:matched_mesh:delta[H1_hope]/handarm-clean} \CI{i1:matched_mesh:delta[H1_hope]/handarm-clean} & \R{tam:matched_mesh:delta[TA_full]/handarm-clean} \CI{tam:matched_mesh:delta[TA_full]/handarm-clean}\\
ring around them & \R{i1:matched_mesh:delta[V_vis]/nearhand-clean} \CI{i1:matched_mesh:delta[V_vis]/nearhand-clean} & \R{i1:matched_mesh:delta[H1_hope]/nearhand-clean} \CI{i1:matched_mesh:delta[H1_hope]/nearhand-clean} & \R{tam:matched_mesh:delta[TA_full]/nearhand-clean} \CI{tam:matched_mesh:delta[TA_full]/nearhand-clean}\\
all but hands + forearms & \R{i1:matched_mesh:delta[V_vis]/keep_handarm-clean} \CI{i1:matched_mesh:delta[V_vis]/keep_handarm-clean} & \R{i1:matched_mesh:delta[H1_hope]/keep_handarm-clean} \CI{i1:matched_mesh:delta[H1_hope]/keep_handarm-clean} & \R{tap:matched_mesh:delta/keep_handarm-clean} \CI{tap:matched_mesh:delta/keep_handarm-clean}\\
\midrule
(hands + forearms) $-$ ring & \R{i1:matched_mesh:delta[V_vis]/handarm-nearhand} \CI{i1:matched_mesh:delta[V_vis]/handarm-nearhand} & \R{i1:matched_mesh:delta[H1_hope]/handarm-nearhand} \CI{i1:matched_mesh:delta[H1_hope]/handarm-nearhand} & \R{tam:matched_mesh:delta[TA_full]/handarm-nearhand} \CI{tam:matched_mesh:delta[TA_full]/handarm-nearhand}\\
gain left, hands + forearms hidden & \R{i1:matched_mesh:gain[V_vis-GA_artic]/handarm} \CI{i1:matched_mesh:gain[V_vis-GA_artic]/handarm} & \R{i1:matched_mesh:gain[H1_hope-H1_hope_nopix]/handarm} \CI{i1:matched_mesh:gain[H1_hope-H1_hope_nopix]/handarm} & \R{tam:matched_mesh:gain[TA_full-TA_nopix]/handarm} \CI{tam:matched_mesh:gain[TA_full-TA_nopix]/handarm}\\
\bottomrule\end{tabular}\end{adjustbox}
\normalsize\\[6pt]
Time tests, matched pairs:\\*[2pt]\small
\begin{adjustbox}{max width=\linewidth}\begin{tabular}{lll}\toprule Change vs.\ unmodified window & H (10 frames, 3\,Hz) & TA (8 frames, 15\,Hz)\\\midrule
image of the scored frame everywhere & \R{i1:matched:delta[H1_hope]/own_pix-window} \CI{i1:matched:delta[H1_hope]/own_pix-window} & \R{i1:matched:delta[TA_full]/own_pix-window} \CI{i1:matched:delta[TA_full]/own_pix-window}\\
images of the other frames shuffled & \R{i1:matched:delta[H1_hope]/mix_pix-window} \CI{i1:matched:delta[H1_hope]/mix_pix-window} & \R{i1:matched:delta[TA_full]/mix_pix-window} \CI{i1:matched:delta[TA_full]/mix_pix-window}\\
pose of the scored frame everywhere & \R{i1:matched:delta[H1_hope]/own_pose-window} \CI{i1:matched:delta[H1_hope]/own_pose-window} & no effect by design\\
\bottomrule\end{tabular}\end{adjustbox}
\normalsize\\[6pt]
Time tests, mesh-matched pairs:\\*[2pt]\small
\begin{adjustbox}{max width=\linewidth}\begin{tabular}{lll}\toprule Change vs.\ unmodified window & H (10 frames, 3\,Hz) & TA (8 frames, 15\,Hz)\\\midrule
image of the scored frame everywhere & \R{i1:matched_mesh:delta[H1_hope]/own_pix-window} \CI{i1:matched_mesh:delta[H1_hope]/own_pix-window} & \R{i1:matched_mesh:delta[TA_full]/own_pix-window} \CI{i1:matched_mesh:delta[TA_full]/own_pix-window}\\
images of the other frames shuffled & \R{i1:matched_mesh:delta[H1_hope]/mix_pix-window} \CI{i1:matched_mesh:delta[H1_hope]/mix_pix-window} & \R{i1:matched_mesh:delta[TA_full]/mix_pix-window} \CI{i1:matched_mesh:delta[TA_full]/mix_pix-window}\\
pose of the scored frame everywhere & \R{i1:matched_mesh:delta[H1_hope]/own_pose-window} \CI{i1:matched_mesh:delta[H1_hope]/own_pose-window} & no effect by design\\
\bottomrule\end{tabular}\end{adjustbox}
\normalsize\\[4pt]
\textbf{Time tests.} The scored frame keeps its own image and pose, and only the other frames of its window change. V sees one frame and no pose. TA's temporal layers mix image tokens only, and the joints of a frame query the image tokens of the same frame. The poses of other frames therefore cannot reach its output, and the pose test returns exactly the same predictions. Appendix~\ref{app:S4b} instead gave every frame the image of the window's middle frame, which is the scored frame in only \R{i1:g6_middle_pct}\% of the cases. The shuffle differs too: Appendix~\ref{app:S4b} also moves the image of the scored frame, which costs TA more (\R{tap:matched:delta/shuffled_pix-clean}) than shuffling only the others (\R{i1:matched:delta[TA_full]/mix_pix-window}). Repeating the frozen version of Appendix~\ref{app:S4b} here gives \R{i1:matched:delta[TA_full]/g6_frozen_pix-window} \CI{i1:matched:delta[TA_full]/g6_frozen_pix-window}, almost the same loss as the new test.

\textbf{Predictions.} The protocol made no directional prediction for the ring, for the two image tests of H and for the shuffled images of TA. Three predictions held. Hiding hands and forearms costs more than hiding the palmar surface alone, for H (\R{i1:matched:delta[H1_hope]/handarm-contact} \CI{i1:matched:delta[H1_hope]/handarm-contact}) and V (\R{i1:matched:delta[V_vis]/handarm-contact} \CI{i1:matched:delta[V_vis]/handarm-contact}). TA loses accuracy when its image is frozen, and H when its pose is frozen. One prediction failed: H loses more, not less, when everything else is hidden than when hands and forearms are hidden (\R{i1:matched:delta[H1_hope]/keep_handarm-handarm} \CI{i1:matched:delta[H1_hope]/keep_handarm-handarm}). As the protocol requires, the report therefore draws no contrast between H and TA on this point. Under this mask V falls below GA (\R{i1:matched:gain[V_vis-GA_artic]/keep_handarm} \CI{i1:matched:gain[V_vis-GA_artic]/keep_handarm}), so the mask removes more than scene information.

\textbf{Video size.} \R{i1:episodes_320x240} of the \R{n_test_eps} test videos are $320\times240$ and the others $640\times480$, but our preprocessing assumes the intrinsics of $640\times480$. In the small videos the mesh of H therefore has a wrong camera position, and the fallback box for frames without a detected hand is misplaced, which also affects the masks. V, TA and the pose-only heads do not use these intrinsics. The small videos hold 0.2\% of the matched pairs and one of the \R{matched:GA_artic:n} scored episodes. Without that episode no loss on matched pairs changes by more than \R{i1:no320_max_change}. In training and validation 276 of 1{,}594 videos are small, so H was trained with some wrong camera positions, with and without pixels alike.\\[4pt]
\section{EgoTactile}
\label{app:S5}
EgoTactile shows single objects in front of a green screen. Its paper describes a glove with 162 sensors. We use the version cleaned by its authors, which has 137 channels. We use the same MoGe-2 features, WiLoR joints, heads and three seeds, and our own split by participants, which is not the official one: six gloved subjects and one bare-hand subject for training, four other gloved subjects and one bare-hand subject for testing. $\delta$ is set so that the same share of training pairs passes it as on EgoTouch. The unit of the bootstrap is a (subject, object) group of clips. As the gloved groups come from four subjects only, their CIs are likely too narrow. In the bare-hand clips the pressure was measured by a glove on the other hand, outside the view, which moves in time with the visible hand. The labels are thus only loosely tied to the visible hand, and we give the bare-hand results for completeness. The prediction recorded before training was the sign of V $-$ GA only. We had used this split in earlier experiments. As on EgoTouch, the pose-only heads do not meet the validity criterion on matched pairs (lower CI bound at most 0.52). At $\epsilon=0.10$, GC meets it (\R{et:gloved:sens_eps0.10:GC_cam} \CI{et:gloved:sens_eps0.10:GC_cam}) and GA does not (\R{et:gloved:sens_eps0.10:GA_artic} \CI{et:gloved:sens_eps0.10:GA_artic}).\\[4pt]
\begin{adjustbox}{max width=\linewidth}\begin{tabular}{llll}\toprule & Gloved, matched & Gloved, $\epsilon{=}0.10$ & Bare (p012), matched\\\midrule
V & \R{et:gloved:matched:V_vis} \CI{et:gloved:matched:V_vis} & \R{et:gloved:sens_eps0.10:V_vis} \CI{et:gloved:sens_eps0.10:V_vis} & \R{et:bare:matched:V_vis} \CI{et:bare:matched:V_vis}\\
GA & \R{et:gloved:matched:GA_artic} \CI{et:gloved:matched:GA_artic} & \R{et:gloved:sens_eps0.10:GA_artic} \CI{et:gloved:sens_eps0.10:GA_artic} & \R{et:bare:matched:GA_artic} \CI{et:bare:matched:GA_artic}\\
GC & \R{et:gloved:matched:GC_cam} \CI{et:gloved:matched:GC_cam} & \R{et:gloved:sens_eps0.10:GC_cam} \CI{et:gloved:sens_eps0.10:GC_cam} & \R{et:bare:matched:GC_cam} \CI{et:bare:matched:GC_cam}\\
V $-$ GA & \R{et:gloved:matched:V_vis-GA_artic} \CI{et:gloved:matched:V_vis-GA_artic} & \R{et:gloved:sens_eps0.10:V_vis-GA_artic} \CI{et:gloved:sens_eps0.10:V_vis-GA_artic} & \R{et:bare:matched:V_vis-GA_artic} \CI{et:bare:matched:V_vis-GA_artic}\\
V $-$ GC & \R{et:gloved:matched:V_vis-GC_cam} \CI{et:gloved:matched:V_vis-GC_cam} & \R{et:gloved:sens_eps0.10:V_vis-GC_cam} \CI{et:gloved:sens_eps0.10:V_vis-GC_cam} & \R{et:bare:matched:V_vis-GC_cam} \CI{et:bare:matched:V_vis-GC_cam}\\
GC $-$ GA & \R{et:gloved:matched:GC_cam-GA_artic} \CI{et:gloved:matched:GC_cam-GA_artic} & \R{et:gloved:sens_eps0.10:GC_cam-GA_artic} \CI{et:gloved:sens_eps0.10:GC_cam-GA_artic} & \R{et:bare:matched:GC_cam-GA_artic} \CI{et:bare:matched:GC_cam-GA_artic}\\
\bottomrule\end{tabular}\end{adjustbox}
\subsection{EgoTactile Sensitivity}
\label{app:S10}
Gloved test subjects, matched pairs. Fallback (dark-glove) boxes are involved in \R{ets:blob_share_matched_pairs} of matched pairs; $\Delta F$ signs agree between the log and raw scales for \R{ets:sign_agreement_log_vs_raw_matched} of matched pairs.\\[4pt]
\footnotesize\begin{adjustbox}{max width=\linewidth}\begin{tabular}{lllll}\toprule & log, all boxes & raw, all boxes & log, detector & raw, detector\\\midrule
V $-$ GA & \R{ets:log_all:V_vis-GA_artic} \CI{ets:log_all:V_vis-GA_artic} & \R{ets:raw_all:V_vis-GA_artic} \CI{ets:raw_all:V_vis-GA_artic} & \R{ets:log_det1:V_vis-GA_artic} \CI{ets:log_det1:V_vis-GA_artic} & \R{ets:raw_det1:V_vis-GA_artic} \CI{ets:raw_det1:V_vis-GA_artic}\\
V $-$ GC & \R{ets:log_all:V_vis-GC_cam} \CI{ets:log_all:V_vis-GC_cam} & \R{ets:raw_all:V_vis-GC_cam} \CI{ets:raw_all:V_vis-GC_cam} & \R{ets:log_det1:V_vis-GC_cam} \CI{ets:log_det1:V_vis-GC_cam} & \R{ets:raw_det1:V_vis-GC_cam} \CI{ets:raw_det1:V_vis-GC_cam}\\
\bottomrule\end{tabular}\end{adjustbox}\normalsize\\[6pt]
Per gloved test subject (log scale, all boxes; descriptive, groups = objects):\\[2pt]
\begin{adjustbox}{max width=\linewidth}\begin{tabular}{lll}\toprule Subject & V $-$ GA & groups\\\midrule
S1 & \R{etsub:p008:V_vis-GA_artic} \CI{etsub:p008:V_vis-GA_artic} & \R{etsub:p008:V_vis-GA_artic:n}\\
S2 & \R{etsub:p009:V_vis-GA_artic} \CI{etsub:p009:V_vis-GA_artic} & \R{etsub:p009:V_vis-GA_artic:n}\\
S3 & \R{etsub:p010:V_vis-GA_artic} \CI{etsub:p010:V_vis-GA_artic} & \R{etsub:p010:V_vis-GA_artic:n}\\
S4 & \R{etsub:p011:V_vis-GA_artic} \CI{etsub:p011:V_vis-GA_artic} & \R{etsub:p011:V_vis-GA_artic:n}\\
\bottomrule\end{tabular}\end{adjustbox}
\section{Training-Set Size}
\label{app:S6}
The main text uses the runs with equal gradient steps. An earlier sweep capped the number of epochs instead. With 640 episodes (the epoch cap does not apply) V $-$ GA is \R{scale640:matched:V_vis-GA_artic} \CI{scale640:matched:V_vis-GA_artic} and H $-$ H$-$pix is \R{scale640:matched:H1_hope-H1_hope_nopix} \CI{scale640:matched:H1_hope-H1_hope_nopix}.\\[4pt]
\footnotesize\begin{adjustbox}{max width=\linewidth}\begin{tabular}{lllll}\toprule & \multicolumn{2}{c}{n = 40} & \multicolumn{2}{c}{n = 160}\\ & step-matched & capped & step-matched & capped\\\midrule
V $-$ GA & \R{scale40:matched:V_vis-GA_artic} \CI{scale40:matched:V_vis-GA_artic} & \R{scalecap40:matched:V_vis-GA_artic} \CI{scalecap40:matched:V_vis-GA_artic} & \R{scale160:matched:V_vis-GA_artic} \CI{scale160:matched:V_vis-GA_artic} & \R{scalecap160:matched:V_vis-GA_artic} \CI{scalecap160:matched:V_vis-GA_artic}\\
H $-$ H$-$pix & \R{scale40:matched:H1_hope-H1_hope_nopix} \CI{scale40:matched:H1_hope-H1_hope_nopix} & \R{scalecap40:matched:H1_hope-H1_hope_nopix} \CI{scalecap40:matched:H1_hope-H1_hope_nopix} & \R{scale160:matched:H1_hope-H1_hope_nopix} \CI{scale160:matched:H1_hope-H1_hope_nopix} & \R{scalecap160:matched:H1_hope-H1_hope_nopix} \CI{scalecap160:matched:H1_hope-H1_hope_nopix}\\
\bottomrule\end{tabular}\end{adjustbox}\normalsize
\section{Where the Pressure Moves}
\label{app:S7}
Pairs: $d_\mathrm{palm}<0.15$ (any $|\Delta F|$), both measured totals $\ge 3$, measured CoP shift $\ge 2$ cells. Force-balanced: additionally $|\Delta F|<3$. A pair counts 0.5 if either predicted total is below 1\% of the model's median predicted total or the predicted shift is zero; this applied to at most \R{sp:max_tie_pct}\% of pairs for any model and stratum. The row marked ``own output'' scores HOPE with its own pressure output (retrained models).\\[4pt]
\footnotesize\begin{adjustbox}{max width=\linewidth}\begin{tabular}{llll}\toprule & Matched & Force-balanced & Positive control\\\midrule
GA (pose, palm) & \R{sp:matched:GA_artic} \CI{sp:matched:GA_artic} & \R{sp:matched_forcebal:GA_artic} \CI{sp:matched_forcebal:GA_artic} & \R{sp:positive_control:GA_artic} \CI{sp:positive_control:GA_artic}\\
GC (pose, camera) & \R{sp:matched:GC_cam} \CI{sp:matched:GC_cam} & \R{sp:matched_forcebal:GC_cam} \CI{sp:matched_forcebal:GC_cam} & \R{sp:positive_control:GC_cam} \CI{sp:positive_control:GC_cam}\\
V (MoGe, frame) & \R{sp:matched:V_vis} \CI{sp:matched:V_vis} & \R{sp:matched_forcebal:V_vis} \CI{sp:matched_forcebal:V_vis} & \R{sp:positive_control:V_vis} \CI{sp:positive_control:V_vis}\\
VG (V + joints) & \R{sp:matched:VG_vis_geo} \CI{sp:matched:VG_vis_geo} & \R{sp:matched_forcebal:VG_vis_geo} \CI{sp:matched_forcebal:VG_vis_geo} & \R{sp:positive_control:VG_vis_geo} \CI{sp:positive_control:VG_vis_geo}\\
H$-$pix$-$T1$-$noRt & \R{sp:matched:nopix_T1_noRt} \CI{sp:matched:nopix_T1_noRt} & \R{sp:matched_forcebal:nopix_T1_noRt} \CI{sp:matched_forcebal:nopix_T1_noRt} & \R{sp:positive_control:nopix_T1_noRt} \CI{sp:positive_control:nopix_T1_noRt}\\
H$-$pix$-$T1 & \R{sp:matched:nopix_T1} \CI{sp:matched:nopix_T1} & \R{sp:matched_forcebal:nopix_T1} \CI{sp:matched_forcebal:nopix_T1} & \R{sp:positive_control:nopix_T1} \CI{sp:positive_control:nopix_T1}\\
H$-$pix$-$noRt & \R{sp:matched:nopix_noRt} \CI{sp:matched:nopix_noRt} & \R{sp:matched_forcebal:nopix_noRt} \CI{sp:matched_forcebal:nopix_noRt} & \R{sp:positive_control:nopix_noRt} \CI{sp:positive_control:nopix_noRt}\\
H$-$pix & \R{sp:matched:H1_hope_nopix} \CI{sp:matched:H1_hope_nopix} & \R{sp:matched_forcebal:H1_hope_nopix} \CI{sp:matched_forcebal:H1_hope_nopix} & \R{sp:positive_control:H1_hope_nopix} \CI{sp:positive_control:H1_hope_nopix}\\
H (HOPE) & \R{sp:matched:H1_hope} \CI{sp:matched:H1_hope} & \R{sp:matched_forcebal:H1_hope} \CI{sp:matched_forcebal:H1_hope} & \R{sp:positive_control:H1_hope} \CI{sp:positive_control:H1_hope}\\
\midrule
V $-$ GA & \R{sp:matched:V_vis-GA_artic} \CI{sp:matched:V_vis-GA_artic} & \R{sp:matched_forcebal:V_vis-GA_artic} \CI{sp:matched_forcebal:V_vis-GA_artic} & \R{sp:positive_control:V_vis-GA_artic} \CI{sp:positive_control:V_vis-GA_artic}\\
V $-$ GC & \R{sp:matched:V_vis-GC_cam} \CI{sp:matched:V_vis-GC_cam} & \R{sp:matched_forcebal:V_vis-GC_cam} \CI{sp:matched_forcebal:V_vis-GC_cam} & \R{sp:positive_control:V_vis-GC_cam} \CI{sp:positive_control:V_vis-GC_cam}\\
H $-$ H$-$pix & \R{sp:matched:H1_hope-H1_hope_nopix} \CI{sp:matched:H1_hope-H1_hope_nopix} & \R{sp:matched_forcebal:H1_hope-H1_hope_nopix} \CI{sp:matched_forcebal:H1_hope-H1_hope_nopix} & \R{sp:positive_control:H1_hope-H1_hope_nopix} \CI{sp:positive_control:H1_hope-H1_hope_nopix}\\
H$-$pix $-$ T1 & \R{sp:matched:H1_hope_nopix-nopix_T1} \CI{sp:matched:H1_hope_nopix-nopix_T1} & \R{sp:matched_forcebal:H1_hope_nopix-nopix_T1} \CI{sp:matched_forcebal:H1_hope_nopix-nopix_T1} & \R{sp:positive_control:H1_hope_nopix-nopix_T1} \CI{sp:positive_control:H1_hope_nopix-nopix_T1}\\
H$-$pix $-$ noRt & \R{sp:matched:H1_hope_nopix-nopix_noRt} \CI{sp:matched:H1_hope_nopix-nopix_noRt} & \R{sp:matched_forcebal:H1_hope_nopix-nopix_noRt} \CI{sp:matched_forcebal:H1_hope_nopix-nopix_noRt} & \R{sp:positive_control:H1_hope_nopix-nopix_noRt} \CI{sp:positive_control:H1_hope_nopix-nopix_noRt}\\
H $-$ H$-$pix (own output) & \R{sppe:matched:H1_hope-H1_hope_nopix} \CI{sppe:matched:H1_hope-H1_hope_nopix} & \R{sppe:matched_forcebal:H1_hope-H1_hope_nopix} \CI{sppe:matched_forcebal:H1_hope-H1_hope_nopix} & \R{sppe:positive_control:H1_hope-H1_hope_nopix} \CI{sppe:positive_control:H1_hope-H1_hope_nopix}\\
\midrule
TA & \R{spta:matched:TA_full} \CI{spta:matched:TA_full} & \R{spta:matched_forcebal:TA_full} \CI{spta:matched_forcebal:TA_full} & --\\
TA$-$pix & \R{spta:matched:TA_nopix} \CI{spta:matched:TA_nopix} & \R{spta:matched_forcebal:TA_nopix} \CI{spta:matched_forcebal:TA_nopix} & --\\
TA $-$ TA$-$pix & \R{spta:matched:TA_full-TA_nopix} \CI{spta:matched:TA_full-TA_nopix} & \R{spta:matched_forcebal:TA_full-TA_nopix} \CI{spta:matched_forcebal:TA_full-TA_nopix} & --\\
H $-$ TA & \R{spta:matched:H1_hope-TA_full} \CI{spta:matched:H1_hope-TA_full} & \R{spta:matched_forcebal:H1_hope-TA_full} \CI{spta:matched_forcebal:H1_hope-TA_full} & --\\
\bottomrule\end{tabular}\end{adjustbox}\normalsize
\section{Task-Level Bootstrap and HOPE's Own Output}
\label{app:S8}
\footnotesize\begin{adjustbox}{max width=\linewidth}\begin{tabular}{llll}\toprule & Episode bootstrap & Task bootstrap & HOPE own output\\\midrule
V $-$ GA & \R{cl:matched:V_vis-GA_artic:episode} \CI{cl:matched:V_vis-GA_artic:episode} & \R{cl:matched:V_vis-GA_artic:task} \CI{cl:matched:V_vis-GA_artic:task} & --\\
V $-$ GC & \R{cl:matched:V_vis-GC_cam:episode} \CI{cl:matched:V_vis-GC_cam:episode} & \R{cl:matched:V_vis-GC_cam:task} \CI{cl:matched:V_vis-GC_cam:task} & --\\
H $-$ H$-$pix & \R{cl:matched:H1_hope-H1_hope_nopix:episode} \CI{cl:matched:H1_hope-H1_hope_nopix:episode} & \R{cl:matched:H1_hope-H1_hope_nopix:task} \CI{cl:matched:H1_hope-H1_hope_nopix:task} & \R{clpe:matched:H1_hope-H1_hope_nopix:episode} \CI{clpe:matched:H1_hope-H1_hope_nopix:episode}\\
H$-$pix $-$ T1 & \R{cl:matched:H1_hope_nopix-nopix_T1:episode} \CI{cl:matched:H1_hope_nopix-nopix_T1:episode} & \R{cl:matched:H1_hope_nopix-nopix_T1:task} \CI{cl:matched:H1_hope_nopix-nopix_T1:task} & \R{clpe:matched:H1_hope_nopix-nopix_T1:episode} \CI{clpe:matched:H1_hope_nopix-nopix_T1:episode}\\
H$-$pix $-$ noRt & \R{cl:matched:H1_hope_nopix-nopix_noRt:episode} \CI{cl:matched:H1_hope_nopix-nopix_noRt:episode} & \R{cl:matched:H1_hope_nopix-nopix_noRt:task} \CI{cl:matched:H1_hope_nopix-nopix_noRt:task} & \R{clpe:matched:H1_hope_nopix-nopix_noRt:episode} \CI{clpe:matched:H1_hope_nopix-nopix_noRt:episode}\\
H $-$ V & \R{cl:matched:H1_hope-V_vis:episode} \CI{cl:matched:H1_hope-V_vis:episode} & \R{cl:matched:H1_hope-V_vis:task} \CI{cl:matched:H1_hope-V_vis:task} & \R{clpe:matched:H1_hope-V_vis:episode} \CI{clpe:matched:H1_hope-V_vis:episode}\\
TA $-$ TA$-$pix & \R{tax:matched:TA_full-TA_nopix:episode} \CI{tax:matched:TA_full-TA_nopix:episode} & \R{tax:matched:TA_full-TA_nopix:task} \CI{tax:matched:TA_full-TA_nopix:task} & --\\
TA $-$ GA & \R{tax:matched:TA_full-GA_artic:episode} \CI{tax:matched:TA_full-GA_artic:episode} & \R{tax:matched:TA_full-GA_artic:task} \CI{tax:matched:TA_full-GA_artic:task} & --\\
TA $-$ H & \R{tax:matched:TA_full-H1_hope:episode} \CI{tax:matched:TA_full-H1_hope:episode} & \R{tax:matched:TA_full-H1_hope:task} \CI{tax:matched:TA_full-H1_hope:task} & --\\
TA$-$pix $-$ GC & \R{tax:matched:TA_nopix-GC_cam:episode} \CI{tax:matched:TA_nopix-GC_cam:episode} & \R{tax:matched:TA_nopix-GC_cam:task} \CI{tax:matched:TA_nopix-GC_cam:task} & --\\
\bottomrule\end{tabular}\end{adjustbox}\normalsize
\section{Environments}
\label{app:S9}
Matched pairs, descriptive only. 

\begin{adjustbox}{max width=\linewidth}\begin{tabular}{llll}\toprule Environment & V $-$ GA & H $-$ H$-$pix & TA $-$ TA$-$pix\\\midrule
Home (n=\R{env:Home:V_vis-GA_artic:n}) & \R{env:Home:V_vis-GA_artic} \CI{env:Home:V_vis-GA_artic} & \R{env:Home:H1_hope-H1_hope_nopix} \CI{env:Home:H1_hope-H1_hope_nopix} & \R{tax:env:Home:TA_full-TA_nopix} \CI{tax:env:Home:TA_full-TA_nopix}\\
Office (n=\R{env:Office:V_vis-GA_artic:n}) & \R{env:Office:V_vis-GA_artic} \CI{env:Office:V_vis-GA_artic} & \R{env:Office:H1_hope-H1_hope_nopix} \CI{env:Office:H1_hope-H1_hope_nopix} & \R{tax:env:Office:TA_full-TA_nopix} \CI{tax:env:Office:TA_full-TA_nopix}\\
Outdoor (n=\R{env:Outdoor:V_vis-GA_artic:n}) & \R{env:Outdoor:V_vis-GA_artic} \CI{env:Outdoor:V_vis-GA_artic} & \R{env:Outdoor:H1_hope-H1_hope_nopix} \CI{env:Outdoor:H1_hope-H1_hope_nopix} & \R{tax:env:Outdoor:TA_full-TA_nopix} \CI{tax:env:Outdoor:TA_full-TA_nopix}\\
Retail (n=\R{env:Retail:V_vis-GA_artic:n}) & \R{env:Retail:V_vis-GA_artic} \CI{env:Retail:V_vis-GA_artic} & \R{env:Retail:H1_hope-H1_hope_nopix} \CI{env:Retail:H1_hope-H1_hope_nopix} & \R{tax:env:Retail:TA_full-TA_nopix} \CI{tax:env:Retail:TA_full-TA_nopix}\\
Workbench (n=\R{env:Workbench:V_vis-GA_artic:n}) & \R{env:Workbench:V_vis-GA_artic} \CI{env:Workbench:V_vis-GA_artic} & \R{env:Workbench:H1_hope-H1_hope_nopix} \CI{env:Workbench:H1_hope-H1_hope_nopix} & \R{tax:env:Workbench:TA_full-TA_nopix} \CI{tax:env:Workbench:TA_full-TA_nopix}\\
\bottomrule\end{tabular}\end{adjustbox}\\[4pt]
In the Workbench episodes the gains of V and H are not significant. All other gains in this table are.
\section{Motion Capture, Time Gaps, Loaded Pairs and the Floor}
\label{app:S11}
Predictions were recorded before the analysis. No model was trained for this section. The stored predictions of the main audit were scored on new pair sets.

\textbf{Motion capture.} The release holds joints from motion-capture gloves in the joint order of WiLoR. \R{j:mocap_eps} of the \R{n_test_eps} test episodes have valid ones. We use the frames that are valid in the main audit and have captured joints. All sets need $|\Delta F|\ge3$. \emph{Estimated}: $d_\mathrm{palm}<0.15$ on WiLoR joints, as in the main text. \emph{Captured}: the same rule on captured joints. \emph{Captured, strict}: a threshold of \R{j:eps_q}, which keeps the same share of pairs as the estimated rule. \emph{Both}: estimated and captured. The two pose differences correlate weakly over all pairs (Spearman \R{j:spearman}). On the estimated set, the captured difference has a lower quartile of \R{j:dmoc_q25} and a median of \R{j:dmoc_median}. A look-up returns the mean measured total of the 50 training frames of the same hand with the closest palm-frame joints (\R{j:knn_frames} training frames with both pose sources, 50 fixed in advance).\\[4pt]
\setlength{\tabcolsep}{4.5pt}\footnotesize\begin{adjustbox}{max width=\linewidth}\begin{tabular}{lllll}\toprule & Estimated & Captured & Captured, strict & Both\\\midrule
GA & \R{j:moc_ref:GA_artic} \CI{j:moc_ref:GA_artic} & \R{j:moc:GA_artic} \CI{j:moc:GA_artic} & \R{j:moc_q:GA_artic} \CI{j:moc_q:GA_artic} & \R{j:moc_both:GA_artic} \CI{j:moc_both:GA_artic}\\
GC & \R{j:moc_ref:GC_cam} \CI{j:moc_ref:GC_cam} & \R{j:moc:GC_cam} \CI{j:moc:GC_cam} & \R{j:moc_q:GC_cam} \CI{j:moc_q:GC_cam} & \R{j:moc_both:GC_cam} \CI{j:moc_both:GC_cam}\\
V & \R{j:moc_ref:V_vis} \CI{j:moc_ref:V_vis} & \R{j:moc:V_vis} \CI{j:moc:V_vis} & \R{j:moc_q:V_vis} \CI{j:moc_q:V_vis} & \R{j:moc_both:V_vis} \CI{j:moc_both:V_vis}\\
H$-$pix & \R{j:moc_ref:H1_hope_nopix} \CI{j:moc_ref:H1_hope_nopix} & \R{j:moc:H1_hope_nopix} \CI{j:moc:H1_hope_nopix} & \R{j:moc_q:H1_hope_nopix} \CI{j:moc_q:H1_hope_nopix} & \R{j:moc_both:H1_hope_nopix} \CI{j:moc_both:H1_hope_nopix}\\
H & \R{j:moc_ref:H1_hope} \CI{j:moc_ref:H1_hope} & \R{j:moc:H1_hope} \CI{j:moc:H1_hope} & \R{j:moc_q:H1_hope} \CI{j:moc_q:H1_hope} & \R{j:moc_both:H1_hope} \CI{j:moc_both:H1_hope}\\
TA$-$pix & \R{j:moc_ref:TA_nopix} \CI{j:moc_ref:TA_nopix} & \R{j:moc:TA_nopix} \CI{j:moc:TA_nopix} & \R{j:moc_q:TA_nopix} \CI{j:moc_q:TA_nopix} & \R{j:moc_both:TA_nopix} \CI{j:moc_both:TA_nopix}\\
TA & \R{j:moc_ref:TA_full} \CI{j:moc_ref:TA_full} & \R{j:moc:TA_full} \CI{j:moc:TA_full} & \R{j:moc_q:TA_full} \CI{j:moc_q:TA_full} & \R{j:moc_both:TA_full} \CI{j:moc_both:TA_full}\\
look-up, estimated (E) & \R{j:moc_ref:knn_wil} \CI{j:moc_ref:knn_wil} & \R{j:moc:knn_wil} \CI{j:moc:knn_wil} & \R{j:moc_q:knn_wil} \CI{j:moc_q:knn_wil} & \R{j:moc_both:knn_wil} \CI{j:moc_both:knn_wil}\\
look-up, captured (C) & \R{j:moc_ref:knn_moc} \CI{j:moc_ref:knn_moc} & \R{j:moc:knn_moc} \CI{j:moc:knn_moc} & \R{j:moc_q:knn_moc} \CI{j:moc_q:knn_moc} & \R{j:moc_both:knn_moc} \CI{j:moc_both:knn_moc}\\
look-up, both (B) & \R{j:moc_ref:knn_both} \CI{j:moc_ref:knn_both} & \R{j:moc:knn_both} \CI{j:moc:knn_both} & \R{j:moc_q:knn_both} \CI{j:moc_q:knn_both} & \R{j:moc_both:knn_both} \CI{j:moc_both:knn_both}\\
\midrule
V $-$ GA & \R{j:moc_ref:V_vis-GA_artic} \CI{j:moc_ref:V_vis-GA_artic} & \R{j:moc:V_vis-GA_artic} \CI{j:moc:V_vis-GA_artic} & \R{j:moc_q:V_vis-GA_artic} \CI{j:moc_q:V_vis-GA_artic} & \R{j:moc_both:V_vis-GA_artic} \CI{j:moc_both:V_vis-GA_artic}\\
V $-$ GC & \R{j:moc_ref:V_vis-GC_cam} \CI{j:moc_ref:V_vis-GC_cam} & \R{j:moc:V_vis-GC_cam} \CI{j:moc:V_vis-GC_cam} & \R{j:moc_q:V_vis-GC_cam} \CI{j:moc_q:V_vis-GC_cam} & \R{j:moc_both:V_vis-GC_cam} \CI{j:moc_both:V_vis-GC_cam}\\
H $-$ GA & \R{j:moc_ref:H1_hope-GA_artic} \CI{j:moc_ref:H1_hope-GA_artic} & \R{j:moc:H1_hope-GA_artic} \CI{j:moc:H1_hope-GA_artic} & \R{j:moc_q:H1_hope-GA_artic} \CI{j:moc_q:H1_hope-GA_artic} & \R{j:moc_both:H1_hope-GA_artic} \CI{j:moc_both:H1_hope-GA_artic}\\
H $-$ GC & \R{j:moc_ref:H1_hope-GC_cam} \CI{j:moc_ref:H1_hope-GC_cam} & \R{j:moc:H1_hope-GC_cam} \CI{j:moc:H1_hope-GC_cam} & \R{j:moc_q:H1_hope-GC_cam} \CI{j:moc_q:H1_hope-GC_cam} & \R{j:moc_both:H1_hope-GC_cam} \CI{j:moc_both:H1_hope-GC_cam}\\
H $-$ H$-$pix & \R{j:moc_ref:H1_hope-H1_hope_nopix} \CI{j:moc_ref:H1_hope-H1_hope_nopix} & \R{j:moc:H1_hope-H1_hope_nopix} \CI{j:moc:H1_hope-H1_hope_nopix} & \R{j:moc_q:H1_hope-H1_hope_nopix} \CI{j:moc_q:H1_hope-H1_hope_nopix} & \R{j:moc_both:H1_hope-H1_hope_nopix} \CI{j:moc_both:H1_hope-H1_hope_nopix}\\
TA $-$ GA & \R{j:moc_ref:TA_full-GA_artic} \CI{j:moc_ref:TA_full-GA_artic} & \R{j:moc:TA_full-GA_artic} \CI{j:moc:TA_full-GA_artic} & \R{j:moc_q:TA_full-GA_artic} \CI{j:moc_q:TA_full-GA_artic} & \R{j:moc_both:TA_full-GA_artic} \CI{j:moc_both:TA_full-GA_artic}\\
TA $-$ GC & \R{j:moc_ref:TA_full-GC_cam} \CI{j:moc_ref:TA_full-GC_cam} & \R{j:moc:TA_full-GC_cam} \CI{j:moc:TA_full-GC_cam} & \R{j:moc_q:TA_full-GC_cam} \CI{j:moc_q:TA_full-GC_cam} & \R{j:moc_both:TA_full-GC_cam} \CI{j:moc_both:TA_full-GC_cam}\\
TA $-$ TA$-$pix & \R{j:moc_ref:TA_full-TA_nopix} \CI{j:moc_ref:TA_full-TA_nopix} & \R{j:moc:TA_full-TA_nopix} \CI{j:moc:TA_full-TA_nopix} & \R{j:moc_q:TA_full-TA_nopix} \CI{j:moc_q:TA_full-TA_nopix} & \R{j:moc_both:TA_full-TA_nopix} \CI{j:moc_both:TA_full-TA_nopix}\\
H $-$ TA & \R{j:moc_ref:H1_hope-TA_full} \CI{j:moc_ref:H1_hope-TA_full} & \R{j:moc:H1_hope-TA_full} \CI{j:moc:H1_hope-TA_full} & \R{j:moc_q:H1_hope-TA_full} \CI{j:moc_q:H1_hope-TA_full} & \R{j:moc_both:H1_hope-TA_full} \CI{j:moc_both:H1_hope-TA_full}\\
\midrule
GA $-$ E & \R{j:moc_ref:GA_artic-knn_wil} \CI{j:moc_ref:GA_artic-knn_wil} & \R{j:moc:GA_artic-knn_wil} \CI{j:moc:GA_artic-knn_wil} & \R{j:moc_q:GA_artic-knn_wil} \CI{j:moc_q:GA_artic-knn_wil} & \R{j:moc_both:GA_artic-knn_wil} \CI{j:moc_both:GA_artic-knn_wil}\\
GA $-$ C & \R{j:moc_ref:GA_artic-knn_moc} \CI{j:moc_ref:GA_artic-knn_moc} & \R{j:moc:GA_artic-knn_moc} \CI{j:moc:GA_artic-knn_moc} & \R{j:moc_q:GA_artic-knn_moc} \CI{j:moc_q:GA_artic-knn_moc} & \R{j:moc_both:GA_artic-knn_moc} \CI{j:moc_both:GA_artic-knn_moc}\\
GA $-$ B & \R{j:moc_ref:GA_artic-knn_both} \CI{j:moc_ref:GA_artic-knn_both} & \R{j:moc:GA_artic-knn_both} \CI{j:moc:GA_artic-knn_both} & \R{j:moc_q:GA_artic-knn_both} \CI{j:moc_q:GA_artic-knn_both} & \R{j:moc_both:GA_artic-knn_both} \CI{j:moc_both:GA_artic-knn_both}\\
V $-$ E & \R{j:moc_ref:V_vis-knn_wil} \CI{j:moc_ref:V_vis-knn_wil} & \R{j:moc:V_vis-knn_wil} \CI{j:moc:V_vis-knn_wil} & \R{j:moc_q:V_vis-knn_wil} \CI{j:moc_q:V_vis-knn_wil} & \R{j:moc_both:V_vis-knn_wil} \CI{j:moc_both:V_vis-knn_wil}\\
V $-$ C & \R{j:moc_ref:V_vis-knn_moc} \CI{j:moc_ref:V_vis-knn_moc} & \R{j:moc:V_vis-knn_moc} \CI{j:moc:V_vis-knn_moc} & \R{j:moc_q:V_vis-knn_moc} \CI{j:moc_q:V_vis-knn_moc} & \R{j:moc_both:V_vis-knn_moc} \CI{j:moc_both:V_vis-knn_moc}\\
V $-$ B & \R{j:moc_ref:V_vis-knn_both} \CI{j:moc_ref:V_vis-knn_both} & \R{j:moc:V_vis-knn_both} \CI{j:moc:V_vis-knn_both} & \R{j:moc_q:V_vis-knn_both} \CI{j:moc_q:V_vis-knn_both} & \R{j:moc_both:V_vis-knn_both} \CI{j:moc_both:V_vis-knn_both}\\
H $-$ E & \R{j:moc_ref:H1_hope-knn_wil} \CI{j:moc_ref:H1_hope-knn_wil} & \R{j:moc:H1_hope-knn_wil} \CI{j:moc:H1_hope-knn_wil} & \R{j:moc_q:H1_hope-knn_wil} \CI{j:moc_q:H1_hope-knn_wil} & \R{j:moc_both:H1_hope-knn_wil} \CI{j:moc_both:H1_hope-knn_wil}\\
H $-$ C & \R{j:moc_ref:H1_hope-knn_moc} \CI{j:moc_ref:H1_hope-knn_moc} & \R{j:moc:H1_hope-knn_moc} \CI{j:moc:H1_hope-knn_moc} & \R{j:moc_q:H1_hope-knn_moc} \CI{j:moc_q:H1_hope-knn_moc} & \R{j:moc_both:H1_hope-knn_moc} \CI{j:moc_both:H1_hope-knn_moc}\\
H $-$ B & \R{j:moc_ref:H1_hope-knn_both} \CI{j:moc_ref:H1_hope-knn_both} & \R{j:moc:H1_hope-knn_both} \CI{j:moc:H1_hope-knn_both} & \R{j:moc_q:H1_hope-knn_both} \CI{j:moc_q:H1_hope-knn_both} & \R{j:moc_both:H1_hope-knn_both} \CI{j:moc_both:H1_hope-knn_both}\\
TA $-$ E & \R{j:moc_ref:TA_full-knn_wil} \CI{j:moc_ref:TA_full-knn_wil} & \R{j:moc:TA_full-knn_wil} \CI{j:moc:TA_full-knn_wil} & \R{j:moc_q:TA_full-knn_wil} \CI{j:moc_q:TA_full-knn_wil} & \R{j:moc_both:TA_full-knn_wil} \CI{j:moc_both:TA_full-knn_wil}\\
TA $-$ C & \R{j:moc_ref:TA_full-knn_moc} \CI{j:moc_ref:TA_full-knn_moc} & \R{j:moc:TA_full-knn_moc} \CI{j:moc:TA_full-knn_moc} & \R{j:moc_q:TA_full-knn_moc} \CI{j:moc_q:TA_full-knn_moc} & \R{j:moc_both:TA_full-knn_moc} \CI{j:moc_both:TA_full-knn_moc}\\
TA $-$ B & \R{j:moc_ref:TA_full-knn_both} \CI{j:moc_ref:TA_full-knn_both} & \R{j:moc:TA_full-knn_both} \CI{j:moc:TA_full-knn_both} & \R{j:moc_q:TA_full-knn_both} \CI{j:moc_q:TA_full-knn_both} & \R{j:moc_both:TA_full-knn_both} \CI{j:moc_both:TA_full-knn_both}\\
C $-$ E & \R{j:moc_ref:knn_moc-knn_wil} \CI{j:moc_ref:knn_moc-knn_wil} & \R{j:moc:knn_moc-knn_wil} \CI{j:moc:knn_moc-knn_wil} & \R{j:moc_q:knn_moc-knn_wil} \CI{j:moc_q:knn_moc-knn_wil} & \R{j:moc_both:knn_moc-knn_wil} \CI{j:moc_both:knn_moc-knn_wil}\\
B $-$ E & \R{j:moc_ref:knn_both-knn_wil} \CI{j:moc_ref:knn_both-knn_wil} & \R{j:moc:knn_both-knn_wil} \CI{j:moc:knn_both-knn_wil} & \R{j:moc_q:knn_both-knn_wil} \CI{j:moc_q:knn_both-knn_wil} & \R{j:moc_both:knn_both-knn_wil} \CI{j:moc_both:knn_both-knn_wil}\\
\midrule
pairs & \R{j:moc_ref:n_pairs} & \R{j:moc:n_pairs} & \R{j:moc_q:n_pairs} & \R{j:moc_both:n_pairs}\\
episodes & \R{j:moc_ref:TA_full:n} & \R{j:moc:TA_full:n} & \R{j:moc_q:TA_full:n} & \R{j:moc_both:TA_full:n}\\
\bottomrule\end{tabular}\end{adjustbox}\normalsize\\[6pt]
\setlength{\tabcolsep}{6pt}\textbf{Reading.} The estimated look-up equals GA on the estimated set, so the look-up is a fair reader of pose there. The captured look-up beats V and H on that set and does not differ significantly from TA. The prediction that both pixel gains have a lower CI bound above 0 held on the captured set and on both, and failed for H on the strict set, which has few episodes. The captured joints are a measurement with errors of its own, and the models never saw them.\\[4pt]
\footnotesize\begin{adjustbox}{max width=\linewidth}\begin{tabular}{llll}\toprule & at most 1\,s apart & 1 to 3.3\,s & at least 3.3\,s\\\midrule
GA & \R{j:gap_le1s:GA_artic} \CI{j:gap_le1s:GA_artic} & \R{j:gap_1to3.3s:GA_artic} \CI{j:gap_1to3.3s:GA_artic} & \R{j:gap_ge3.3s:GA_artic} \CI{j:gap_ge3.3s:GA_artic}\\
GC & \R{j:gap_le1s:GC_cam} \CI{j:gap_le1s:GC_cam} & \R{j:gap_1to3.3s:GC_cam} \CI{j:gap_1to3.3s:GC_cam} & \R{j:gap_ge3.3s:GC_cam} \CI{j:gap_ge3.3s:GC_cam}\\
V & \R{j:gap_le1s:V_vis} \CI{j:gap_le1s:V_vis} & \R{j:gap_1to3.3s:V_vis} \CI{j:gap_1to3.3s:V_vis} & \R{j:gap_ge3.3s:V_vis} \CI{j:gap_ge3.3s:V_vis}\\
H$-$pix & \R{j:gap_le1s:H1_hope_nopix} \CI{j:gap_le1s:H1_hope_nopix} & \R{j:gap_1to3.3s:H1_hope_nopix} \CI{j:gap_1to3.3s:H1_hope_nopix} & \R{j:gap_ge3.3s:H1_hope_nopix} \CI{j:gap_ge3.3s:H1_hope_nopix}\\
H & \R{j:gap_le1s:H1_hope} \CI{j:gap_le1s:H1_hope} & \R{j:gap_1to3.3s:H1_hope} \CI{j:gap_1to3.3s:H1_hope} & \R{j:gap_ge3.3s:H1_hope} \CI{j:gap_ge3.3s:H1_hope}\\
TA$-$pix & \R{j:gap_le1s:TA_nopix} \CI{j:gap_le1s:TA_nopix} & \R{j:gap_1to3.3s:TA_nopix} \CI{j:gap_1to3.3s:TA_nopix} & \R{j:gap_ge3.3s:TA_nopix} \CI{j:gap_ge3.3s:TA_nopix}\\
TA & \R{j:gap_le1s:TA_full} \CI{j:gap_le1s:TA_full} & \R{j:gap_1to3.3s:TA_full} \CI{j:gap_1to3.3s:TA_full} & \R{j:gap_ge3.3s:TA_full} \CI{j:gap_ge3.3s:TA_full}\\
\midrule
V $-$ GA & \R{j:gap_le1s:V_vis-GA_artic} \CI{j:gap_le1s:V_vis-GA_artic} & \R{j:gap_1to3.3s:V_vis-GA_artic} \CI{j:gap_1to3.3s:V_vis-GA_artic} & \R{j:gap_ge3.3s:V_vis-GA_artic} \CI{j:gap_ge3.3s:V_vis-GA_artic}\\
V $-$ GC & \R{j:gap_le1s:V_vis-GC_cam} \CI{j:gap_le1s:V_vis-GC_cam} & \R{j:gap_1to3.3s:V_vis-GC_cam} \CI{j:gap_1to3.3s:V_vis-GC_cam} & \R{j:gap_ge3.3s:V_vis-GC_cam} \CI{j:gap_ge3.3s:V_vis-GC_cam}\\
H $-$ GA & \R{j:gap_le1s:H1_hope-GA_artic} \CI{j:gap_le1s:H1_hope-GA_artic} & \R{j:gap_1to3.3s:H1_hope-GA_artic} \CI{j:gap_1to3.3s:H1_hope-GA_artic} & \R{j:gap_ge3.3s:H1_hope-GA_artic} \CI{j:gap_ge3.3s:H1_hope-GA_artic}\\
H $-$ GC & \R{j:gap_le1s:H1_hope-GC_cam} \CI{j:gap_le1s:H1_hope-GC_cam} & \R{j:gap_1to3.3s:H1_hope-GC_cam} \CI{j:gap_1to3.3s:H1_hope-GC_cam} & \R{j:gap_ge3.3s:H1_hope-GC_cam} \CI{j:gap_ge3.3s:H1_hope-GC_cam}\\
H $-$ H$-$pix & \R{j:gap_le1s:H1_hope-H1_hope_nopix} \CI{j:gap_le1s:H1_hope-H1_hope_nopix} & \R{j:gap_1to3.3s:H1_hope-H1_hope_nopix} \CI{j:gap_1to3.3s:H1_hope-H1_hope_nopix} & \R{j:gap_ge3.3s:H1_hope-H1_hope_nopix} \CI{j:gap_ge3.3s:H1_hope-H1_hope_nopix}\\
TA $-$ GA & \R{j:gap_le1s:TA_full-GA_artic} \CI{j:gap_le1s:TA_full-GA_artic} & \R{j:gap_1to3.3s:TA_full-GA_artic} \CI{j:gap_1to3.3s:TA_full-GA_artic} & \R{j:gap_ge3.3s:TA_full-GA_artic} \CI{j:gap_ge3.3s:TA_full-GA_artic}\\
TA $-$ GC & \R{j:gap_le1s:TA_full-GC_cam} \CI{j:gap_le1s:TA_full-GC_cam} & \R{j:gap_1to3.3s:TA_full-GC_cam} \CI{j:gap_1to3.3s:TA_full-GC_cam} & \R{j:gap_ge3.3s:TA_full-GC_cam} \CI{j:gap_ge3.3s:TA_full-GC_cam}\\
TA $-$ TA$-$pix & \R{j:gap_le1s:TA_full-TA_nopix} \CI{j:gap_le1s:TA_full-TA_nopix} & \R{j:gap_1to3.3s:TA_full-TA_nopix} \CI{j:gap_1to3.3s:TA_full-TA_nopix} & \R{j:gap_ge3.3s:TA_full-TA_nopix} \CI{j:gap_ge3.3s:TA_full-TA_nopix}\\
H $-$ TA & \R{j:gap_le1s:H1_hope-TA_full} \CI{j:gap_le1s:H1_hope-TA_full} & \R{j:gap_1to3.3s:H1_hope-TA_full} \CI{j:gap_1to3.3s:H1_hope-TA_full} & \R{j:gap_ge3.3s:H1_hope-TA_full} \CI{j:gap_ge3.3s:H1_hope-TA_full}\\
\midrule
pairs & \R{j:gap_le1s:n_pairs} & \R{j:gap_1to3.3s:n_pairs} & \R{j:gap_ge3.3s:n_pairs}\\
episodes & \R{j:gap_le1s:TA_full:n} & \R{j:gap_1to3.3s:TA_full:n} & \R{j:gap_ge3.3s:TA_full:n}\\
\bottomrule\end{tabular}\end{adjustbox}\normalsize\\[6pt]
\textbf{Time gap.} The median gap of the matched pairs is \R{j:gap_median}\,s. Frames at least 3.3\,s apart never share a window of H or TA. For shorter gaps V does not beat GC.\\[4pt]
\footnotesize\begin{adjustbox}{max width=\linewidth}\begin{tabular}{lll}\toprule & both totals at least 3 & both at least 6\\\midrule
GA & \R{j:load3:GA_artic} \CI{j:load3:GA_artic} & \R{j:load6:GA_artic} \CI{j:load6:GA_artic}\\
GC & \R{j:load3:GC_cam} \CI{j:load3:GC_cam} & \R{j:load6:GC_cam} \CI{j:load6:GC_cam}\\
V & \R{j:load3:V_vis} \CI{j:load3:V_vis} & \R{j:load6:V_vis} \CI{j:load6:V_vis}\\
H$-$pix & \R{j:load3:H1_hope_nopix} \CI{j:load3:H1_hope_nopix} & \R{j:load6:H1_hope_nopix} \CI{j:load6:H1_hope_nopix}\\
H & \R{j:load3:H1_hope} \CI{j:load3:H1_hope} & \R{j:load6:H1_hope} \CI{j:load6:H1_hope}\\
TA$-$pix & \R{j:load3:TA_nopix} \CI{j:load3:TA_nopix} & \R{j:load6:TA_nopix} \CI{j:load6:TA_nopix}\\
TA & \R{j:load3:TA_full} \CI{j:load3:TA_full} & \R{j:load6:TA_full} \CI{j:load6:TA_full}\\
\midrule
V $-$ GA & \R{j:load3:V_vis-GA_artic} \CI{j:load3:V_vis-GA_artic} & \R{j:load6:V_vis-GA_artic} \CI{j:load6:V_vis-GA_artic}\\
V $-$ GC & \R{j:load3:V_vis-GC_cam} \CI{j:load3:V_vis-GC_cam} & \R{j:load6:V_vis-GC_cam} \CI{j:load6:V_vis-GC_cam}\\
H $-$ GA & \R{j:load3:H1_hope-GA_artic} \CI{j:load3:H1_hope-GA_artic} & \R{j:load6:H1_hope-GA_artic} \CI{j:load6:H1_hope-GA_artic}\\
H $-$ GC & \R{j:load3:H1_hope-GC_cam} \CI{j:load3:H1_hope-GC_cam} & \R{j:load6:H1_hope-GC_cam} \CI{j:load6:H1_hope-GC_cam}\\
H $-$ H$-$pix & \R{j:load3:H1_hope-H1_hope_nopix} \CI{j:load3:H1_hope-H1_hope_nopix} & \R{j:load6:H1_hope-H1_hope_nopix} \CI{j:load6:H1_hope-H1_hope_nopix}\\
TA $-$ GA & \R{j:load3:TA_full-GA_artic} \CI{j:load3:TA_full-GA_artic} & \R{j:load6:TA_full-GA_artic} \CI{j:load6:TA_full-GA_artic}\\
TA $-$ GC & \R{j:load3:TA_full-GC_cam} \CI{j:load3:TA_full-GC_cam} & \R{j:load6:TA_full-GC_cam} \CI{j:load6:TA_full-GC_cam}\\
TA $-$ TA$-$pix & \R{j:load3:TA_full-TA_nopix} \CI{j:load3:TA_full-TA_nopix} & \R{j:load6:TA_full-TA_nopix} \CI{j:load6:TA_full-TA_nopix}\\
H $-$ TA & \R{j:load3:H1_hope-TA_full} \CI{j:load3:H1_hope-TA_full} & \R{j:load6:H1_hope-TA_full} \CI{j:load6:H1_hope-TA_full}\\
\midrule
pairs & \R{j:load3:n_pairs} & \R{j:load6:n_pairs}\\
episodes & \R{j:load3:TA_full:n} & \R{j:load6:TA_full:n}\\
\bottomrule\end{tabular}\end{adjustbox}\normalsize\\[6pt]
\textbf{Loaded pairs.} The gains are slightly smaller than on all matched pairs, as predicted, and stay significant. They are not only a contrast between contact and no contact.

\textbf{Floor of V-IoU.} One constant map per hand, the mean training map times \R{j:floor_factor} (the factor with the best V-IoU on the training frames), scores \R{j:floor} on the test frames. Without the factor it scores \R{j:floor_unscaled}. GA scores \R{tm:GA_artic:viou_pooled}.

\section{All Standard Metrics}
\label{app:metrics}
Table~\ref{tab:metrics} gives the usual metrics of the field for every trained model, on all test frames and averaged over three seeds. The audit does not use them.

\begin{table}[!htb]
\caption{\textbf{Standard metrics on the EgoTouch test frames.} V-IoU, active: mean over frames with contact. Centre error: distance of the predicted to the measured centre of pressure, in glove cells. $r$: correlation of predicted and measured total. Cell error: mean absolute error per cell. HOPE returns empty maps on frames without a detected hand. TouchAnything predicts no contact, so contact metrics do not apply.}
\label{tab:metrics}
\centering {\small\setlength{\tabcolsep}{6pt}\begin{adjustbox}{max width=\linewidth}\begin{tabular}{@{}lrrrrrrr@{}}\toprule
Model & V-IoU & V-IoU, active & Contact IoU & Cell AUC & Centre error & $r$ & Cell error\\\midrule
One constant map per hand & 0.277 & -- & -- & -- & -- & -- & --\\
Pose only & 0.289 & 0.241 & 0.384 & 0.807 & 2.60 & 0.367 & 0.0604\\
Pose only, camera & 0.286 & 0.237 & 0.378 & 0.807 & 2.66 & 0.371 & 0.0642\\
Pose only + time in episode & 0.288 & 0.236 & 0.382 & 0.807 & 2.56 & 0.371 & 0.0625\\
Frame-wise & 0.327 & 0.253 & 0.413 & 0.835 & 2.61 & 0.635 & 0.0512\\
Frame-wise + joints & 0.330 & 0.261 & 0.418 & 0.837 & 2.62 & 0.612 & 0.0512\\
HOPE, no pixels, one frame, no global pose & 0.263 & 0.210 & 0.362 & 0.751 & 2.63 & 0.343 & 0.0602\\
HOPE, no pixels, one frame & 0.272 & 0.213 & 0.373 & 0.760 & 2.64 & 0.410 & 0.0608\\
HOPE, no pixels, no global pose & 0.278 & 0.213 & 0.377 & 0.761 & 2.60 & 0.445 & 0.0590\\
HOPE, no pixels & 0.290 & 0.217 & 0.397 & 0.774 & 2.63 & 0.531 & 0.0554\\
HOPE & 0.343 & 0.251 & 0.450 & 0.804 & 2.49 & 0.687 & 0.0502\\
TouchAnything, no pixels & 0.310 & 0.274 & -- & -- & 2.38 & 0.476 & 0.0616\\
TouchAnything & 0.423 & 0.342 & -- & -- & 2.29 & 0.785 & 0.0426\\
\bottomrule\end{tabular}\end{adjustbox}}
\end{table}

\paragraph{Which metrics separate pose from vision?} The spread between the pose-only baseline and TouchAnything is large for the correlation of the total (\R{tm:GA_artic:tot_r} against \R{tm:TA_full:tot_r}) and small for the centre error (2.60 against 2.29 cells). The centre error is an average over all frames and is dominated by the usual contact area of the hand. The direction test of Section~\ref{sec:spatial} asks about changes instead, and there the pose-only baseline is at chance.

\section{Accuracy by Pose Difference}
\label{app:dose}
\begin{figure}[!htb]
\includegraphics[width=\linewidth]{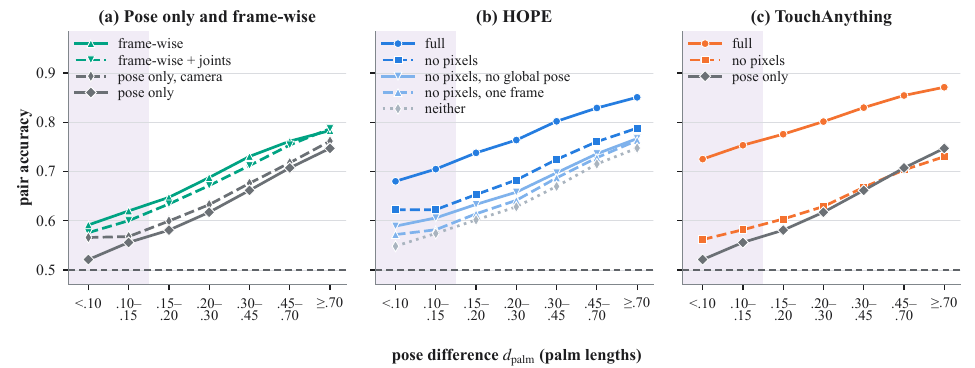}
\caption{\textbf{Accuracy of all models by pose difference.} The shaded bins are the matched pairs. The dashed line is chance. The set of episodes differs between bins, so compare models within a bin.}
\label{fig:appdose}
\end{figure}

Figure~\ref{fig:appdose} and Table~\ref{tab:dose} split all pairs with $|\Delta F|\ge3$ by their pose difference. Matched pairs are the first two bins.

\begin{table}[!htb]
\caption{\textbf{Pair accuracy by pose difference, in palm lengths.} Means over episodes and three seeds. The gains in the last rows are differences of these means.}
\label{tab:dose}
\centering {\small\setlength{\tabcolsep}{6pt}\begin{adjustbox}{max width=\linewidth}\begin{tabular}{@{}lrrrrrrr@{}}\toprule
$\dpalm$ & $<$0.10 & 0.10--0.15 & 0.15--0.20 & 0.20--0.30 & 0.30--0.45 & 0.45--0.70 & $\ge$0.70\\\midrule
Episodes & 43 & 127 & 138 & 164 & 180 & 176 & 159\\
\midrule
Pose only & 0.521 & 0.556 & 0.581 & 0.617 & 0.662 & 0.707 & 0.747\\
Pose only, camera & 0.566 & 0.568 & 0.600 & 0.633 & 0.676 & 0.718 & 0.762\\
Pose only + time in episode & 0.539 & 0.571 & 0.599 & 0.643 & 0.684 & 0.723 & 0.763\\
Frame-wise & 0.592 & 0.620 & 0.648 & 0.688 & 0.731 & 0.762 & 0.783\\
Frame-wise + joints & 0.576 & 0.600 & 0.634 & 0.672 & 0.712 & 0.754 & 0.787\\
HOPE, no pixels, one frame, no global pose & 0.548 & 0.574 & 0.602 & 0.628 & 0.670 & 0.715 & 0.748\\
HOPE, no pixels, one frame & 0.572 & 0.582 & 0.614 & 0.642 & 0.687 & 0.728 & 0.763\\
HOPE, no pixels, no global pose & 0.589 & 0.606 & 0.633 & 0.658 & 0.698 & 0.736 & 0.767\\
HOPE, no pixels & 0.623 & 0.623 & 0.653 & 0.683 & 0.725 & 0.761 & 0.788\\
HOPE & 0.680 & 0.705 & 0.738 & 0.764 & 0.802 & 0.829 & 0.851\\
TouchAnything, no pixels & 0.562 & 0.582 & 0.604 & 0.629 & 0.668 & 0.703 & 0.730\\
TouchAnything & 0.725 & 0.754 & 0.776 & 0.802 & 0.830 & 0.855 & 0.871\\
\midrule
HOPE, pixel gain & $+$0.058 & $+$0.082 & $+$0.085 & $+$0.081 & $+$0.077 & $+$0.068 & $+$0.063\\
TouchAnything, pixel gain & $+$0.163 & $+$0.172 & $+$0.172 & $+$0.172 & $+$0.162 & $+$0.151 & $+$0.141\\
Frame-wise, excess over pose & $+$0.070 & $+$0.064 & $+$0.067 & $+$0.070 & $+$0.069 & $+$0.054 & $+$0.036\\
\bottomrule\end{tabular}\end{adjustbox}}
\end{table}

\paragraph{Pose carries more when it differs more.} The accuracy of the pose-only baseline rises from \R{dose:GA_artic:0} to \R{dose:GA_artic:6}. Models that see pixels rise as well, because they can read the same pose change from the image.

\paragraph{Pixels add less when poses are very different.} The pixel gain of TouchAnything is 0.172 for differences of 0.20 to 0.30 and 0.141 for the largest ones. For HOPE it falls from 0.085 (0.15 to 0.20) to 0.063. Pose already answers many of the pairs with very different poses, so a test on random frame pairs would understate what pixels add. The gain is also lower in the first bin, which has only \R{dose:GA_artic:0:n} episodes.

\paragraph{The versions of HOPE without pixels keep their order.} In every bin the full pose input is best, and removing the time window or the global pose costs accuracy. All versions stay below HOPE with pixels in every bin.

\section{Stability over Seeds, Hands and Missed Detections}
\label{app:stab}
\begin{figure}[!htb]
\includegraphics[width=\linewidth]{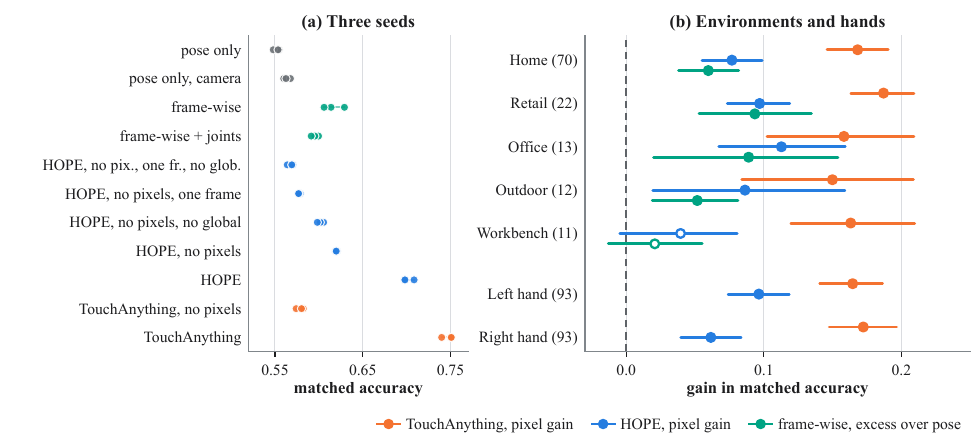}
\caption{\textbf{Stability of the matched accuracy.} (a) Each point is one training run. (b) Gains by environment and by hand, with 95\% CI over episodes. Numbers in brackets are episodes. Open points have an interval that includes 0. We did not compute the split by hand for the frame-wise model.}
\label{fig:appstab}
\end{figure}

\paragraph{Seeds.} The three runs of a model differ by at most 0.023 in matched accuracy (Table~\ref{tab:seeds}). The gaps between the four main models are at least 0.046, and no seed changes their order.

\begin{table}[!htb]
\caption{\textbf{Matched accuracy of every training run.}}
\label{tab:seeds}
\centering {\small\setlength{\tabcolsep}{6pt}\begin{adjustbox}{max width=\linewidth}\begin{tabular}{@{}lrrrr@{}}\toprule
Model & Seed 0 & Seed 1 & Seed 2 & Range\\\midrule
Pose only & 0.555 & 0.548 & 0.554 & 0.006\\
Pose only, camera & 0.560 & 0.568 & 0.563 & 0.008\\
Frame-wise & 0.614 & 0.606 & 0.629 & 0.023\\
Frame-wise + joints & 0.600 & 0.595 & 0.591 & 0.008\\
HOPE, no pixels, one frame, no global pose & 0.564 & 0.570 & 0.569 & 0.006\\
HOPE, no pixels, one frame & 0.579 & 0.577 & 0.577 & 0.002\\
HOPE, no pixels, no global pose & 0.605 & 0.602 & 0.598 & 0.007\\
HOPE, no pixels & 0.621 & 0.619 & 0.620 & 0.002\\
HOPE & 0.709 & 0.698 & 0.698 & 0.011\\
TouchAnything, no pixels & 0.574 & 0.582 & 0.580 & 0.008\\
TouchAnything & 0.751 & 0.751 & 0.740 & 0.011\\
\midrule
HOPE, pixel gain & $+$0.088 & $+$0.079 & $+$0.078 & 0.010\\
TouchAnything, pixel gain & $+$0.176 & $+$0.169 & $+$0.160 & 0.017\\
Frame-wise, excess over pose & $+$0.059 & $+$0.058 & $+$0.076 & 0.018\\
HOPE without pixels, gain from time & $+$0.042 & $+$0.042 & $+$0.043 & 0.001\\
\bottomrule\end{tabular}\end{adjustbox}}
\end{table}

\paragraph{Hands.} HOPE gains more from pixels on left hands ($+$0.096 [$+$0.074, $+$0.119]) than on right hands ($+$0.062 [$+$0.040, $+$0.083]). TouchAnything gains about the same on both ($+$0.165 and $+$0.172). We did not predict this difference and did not test it. The intervals of HOPE overlap.

\paragraph{Frames without a detected hand.} The detector misses the hand in \R{occ:share}\% of the test frames, which carry almost as much force as the others (mean total \R{occ:force_undet} against \R{occ:force_det}). Such frames never enter a pair, so they do not affect the audit, but they matter for a deployed system. Table~\ref{tab:undet} shows how each model copes. TouchAnything and the frame-wise model read the whole frame and lose little. HOPE has no crop to look at and returns an empty map in 95\% of these frames. The pose-only baseline has no input.

\begin{table}[!htb]
\caption{\textbf{Total pressure with and without a detected hand.} Correlation pooled over all frames of each group.}
\label{tab:undet}
\centering {\small\setlength{\tabcolsep}{6pt}\begin{adjustbox}{max width=\linewidth}\begin{tabular}{@{}lrr@{}}\toprule
Correlation $r$ with the measured total & Hand detected (47{,}080 frames) & No hand detected (6{,}605 frames)\\\midrule
Pose only & 0.390 & 0.035\\
Frame-wise & 0.670 & 0.668\\
HOPE & 0.777 & 0.194\\
TouchAnything, no pixels & 0.543 & 0.297\\
TouchAnything & 0.810 & 0.788\\
\bottomrule\end{tabular}\end{adjustbox}}
\end{table}

\section{More Examples}
\label{app:pairs}
\subsection{Two recordings over one minute}
\label{app:minutes}
\begin{figure}[p]
\includegraphics[width=\linewidth]{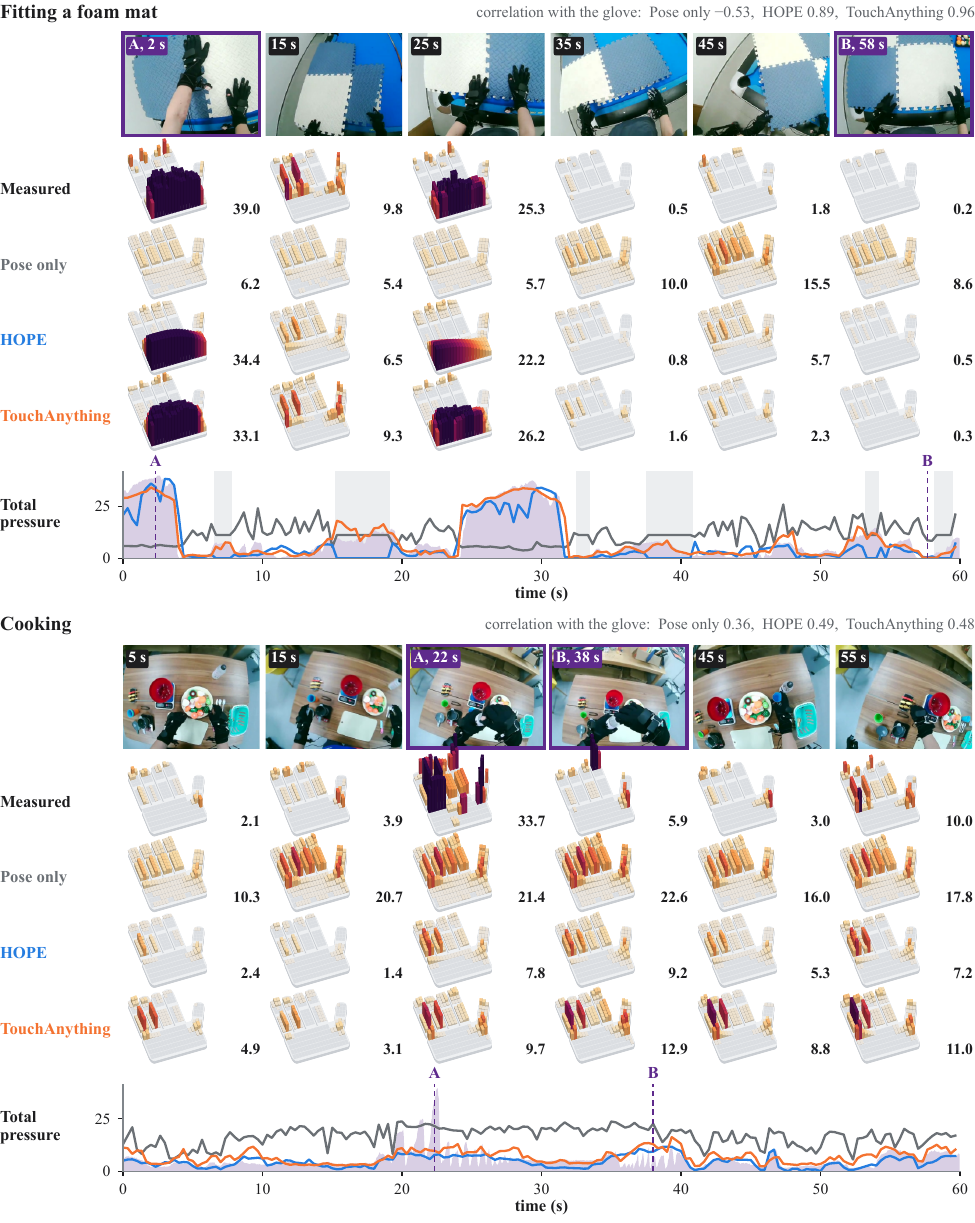}
\caption{\textbf{One minute of two test videos.} Bars show the pressure of each glove cell on one common scale, and numbers are total pressure. Frames A and B are a matched pair, with nearly the same estimated pose and different force. The other frames lie at fixed times. In the plots the purple area is the glove at 30\,Hz and the lines are the models at 3\,Hz, in the colours of the row labels, each the mean of three seeds. Grey marks frames without a detected hand, where HOPE has no output.}
\label{fig:minutes}
\end{figure}

Pair accuracy asks about two frames at a time. Figure~\ref{fig:minutes} shows the same models over a full minute of two test videos, one in which both video models work and one in which they do not. The live demo plays these two recordings and four more.

\paragraph{Fitting a foam mat.} The right hand presses the mat twice with the flat palm. HOPE and TouchAnything follow both presses and place the force on the palm. The pose-only baseline predicts less pressure during the presses than at most other times, so on this video the estimated pose points the wrong way. Its correlation with the measured total is $-$0.53, against 0.89 for HOPE and 0.96 for TouchAnything. The hand is not detected in 20\% of the frames. Without them the correlations are $-$0.54, 0.92 and 0.96.

\paragraph{Cooking.} The measured force comes in short peaks on the fingers. No model reproduces the peaks, and all three rank frames A and B in the wrong order. The correlations are 0.36, 0.49 and 0.48. In the average episode the video models do better, with 0.66 for HOPE and 0.74 for TouchAnything on frames with a detected hand. Both recordings are selected examples and do not show how often each outcome occurs.

\subsection{Nine more matched pairs}
\begin{figure}[p]
\includegraphics[width=\linewidth]{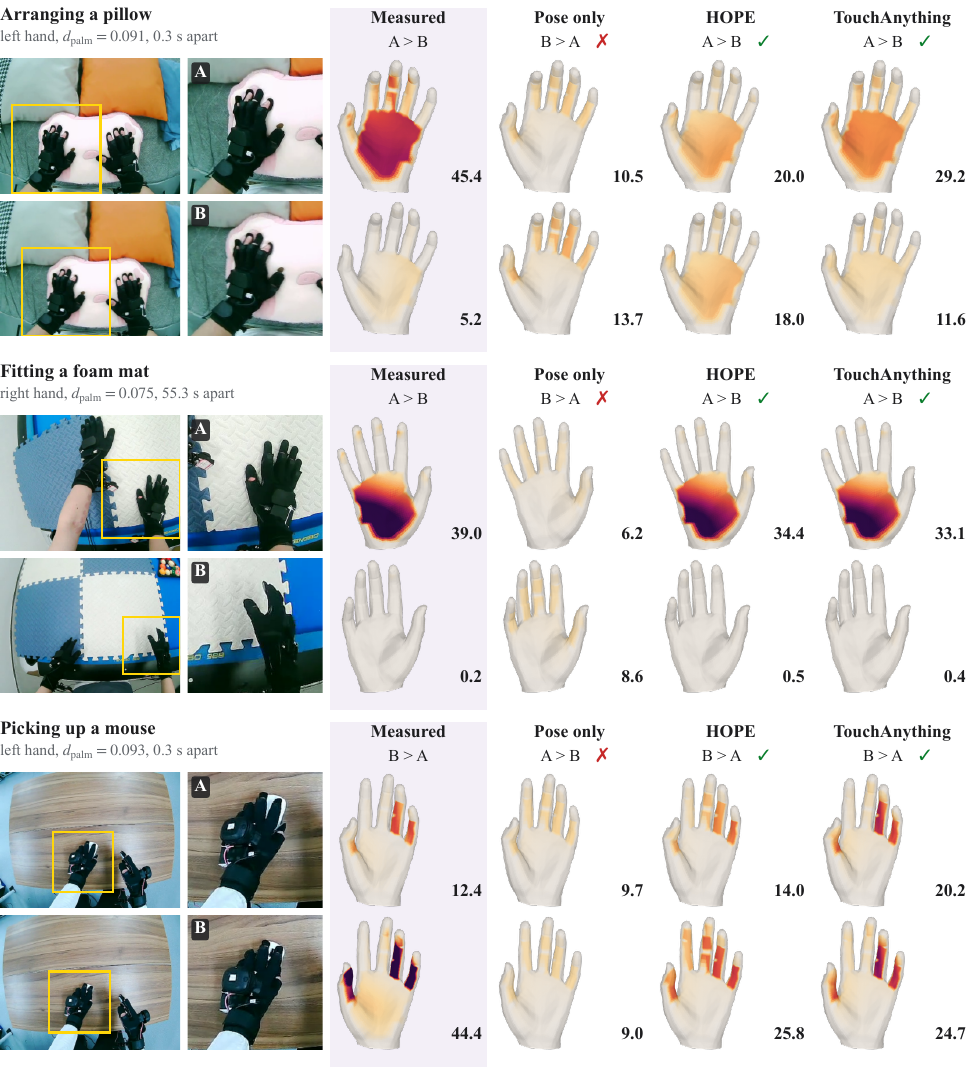}
\caption{\textbf{Pose only is wrong, both video models are right.} From left: full frame with the crop marked, crop, measured map and the maps of three models. Numbers are total pressure, and all maps share the colour scale of Figure~\ref{fig:teaser}. The first pair is the one of that figure.}
\label{fig:pairs1}
\end{figure}

\begin{figure}[p]
\includegraphics[width=\linewidth]{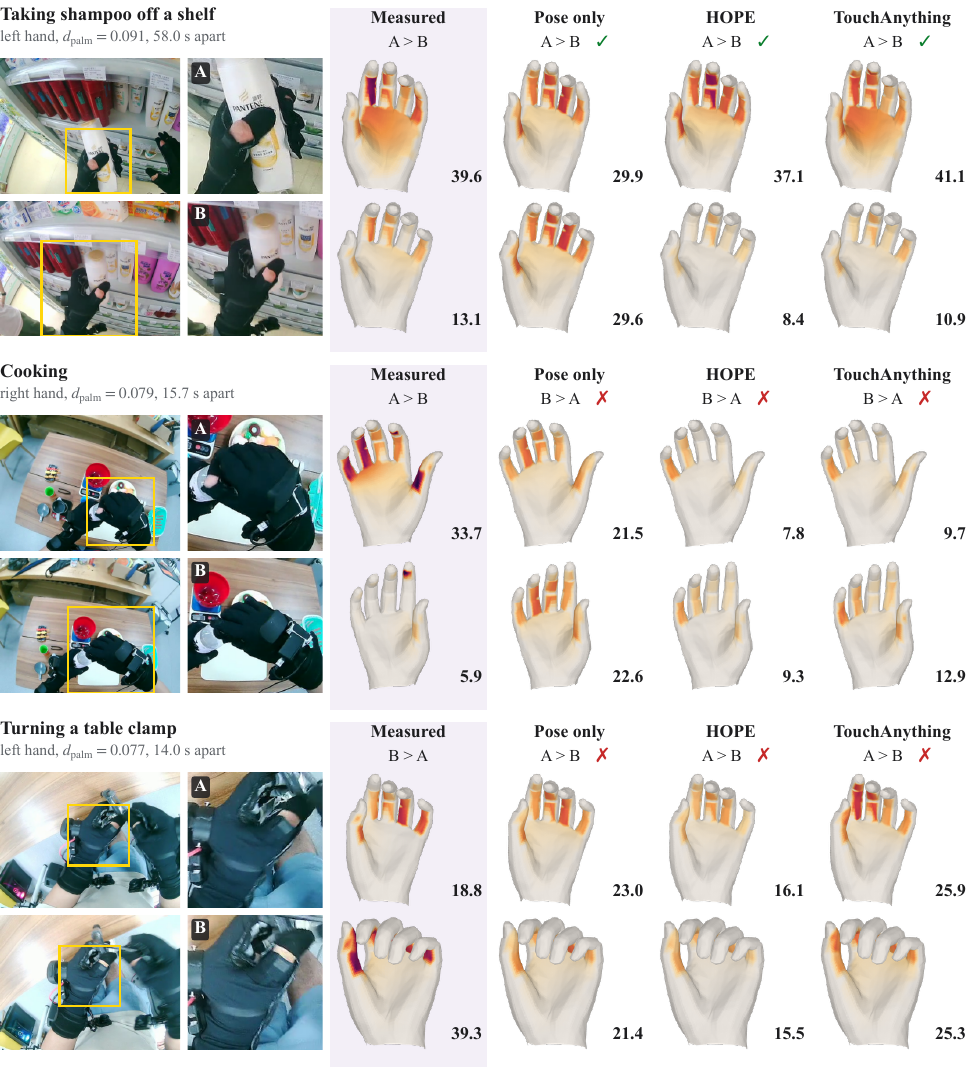}
\caption{\textbf{One pair that all models rank correctly and two that none does.} In the first pair the pose-only baseline is right by a small margin (29.9 against 29.6), while both video models separate the frames clearly.}
\label{fig:pairs2}
\end{figure}

\begin{figure}[p]
\includegraphics[width=\linewidth]{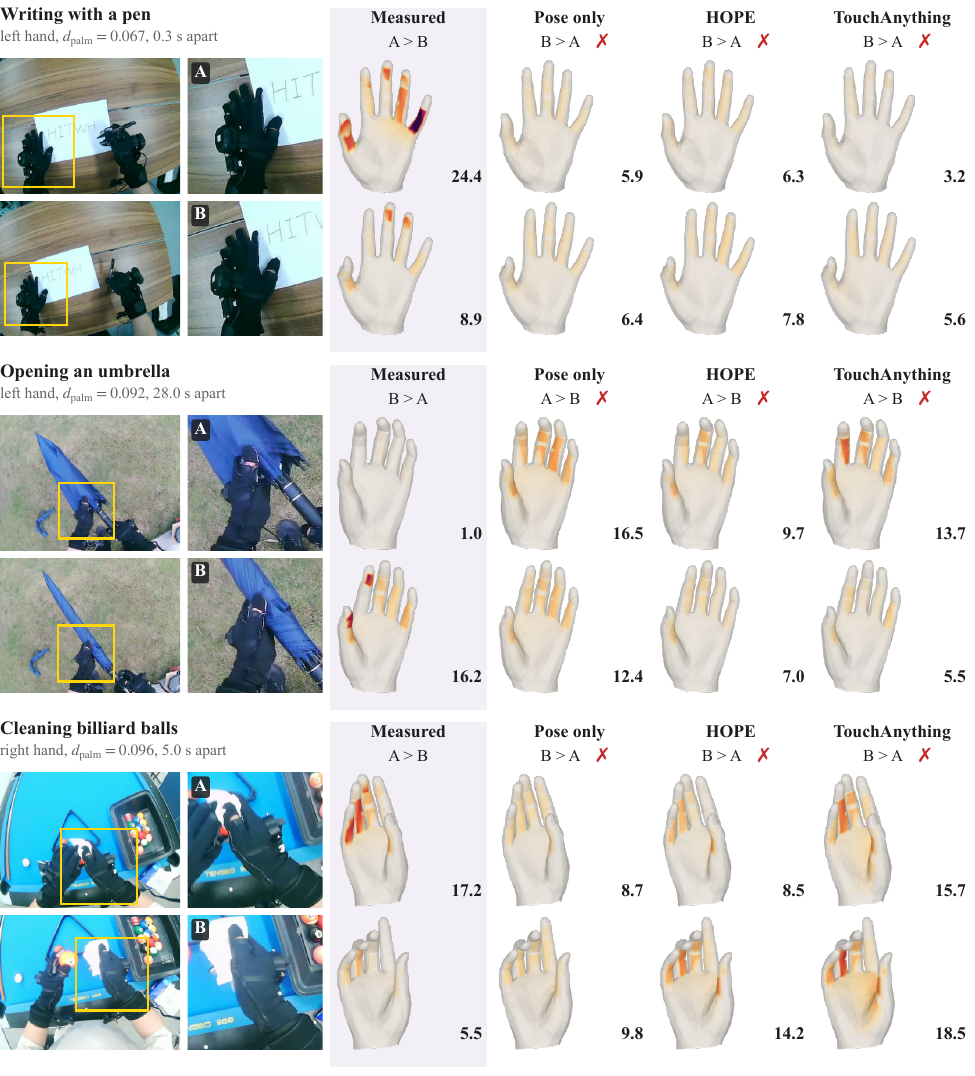}
\caption{\textbf{Three pairs that no model ranks correctly.}}
\label{fig:pairs3}
\end{figure}

Figures~\ref{fig:pairs1} to~\ref{fig:pairs3} show nine more pairs in the style of Figure~\ref{fig:examples}. We picked them for clear images and large force differences, and five of the nine because all models fail. They do not show how often each outcome occurs. The accuracies in Appendix~\ref{app:S1} do.

\paragraph{What the failures have in common.} In the table clamp and umbrella pairs the hand grips a rigid object, and nothing visible deforms. In the pen pair the left hand lies flat on the table and hardly moves while its load changes. In the cooking pair the back of the glove hides the fingers. In the billiard pair all models give more pressure to the frame in which the fingers are more curled. We offer these as observations on single pairs and not as a tested explanation.

\paragraph{Matched joints, different meshes.} The drawn hands are the fitted meshes, while the pairs are matched by the joints of the release. In the table clamp pair the two meshes differ clearly although the joints differ by less than 0.08 palm lengths. Such pairs fail the mesh rule. They show why a single pose estimate is not enough.


\section{Using the Audit: Example, Report Card and Questions}
\label{app:use}
\paragraph{A runnable example.} The package comes with a script that audits artificial models on artificial hands. The grip of each hand sets the range of the force, and a separate squeeze that leaves no trace in the pose does the rest. One model reads only the grip, and one also reads part of the squeeze. The call is

{\small\begin{verbatim}
from touchorpose import Track, audit
tracks = [Track(episode, joints, force,
                scores={"sees pixels": s1, "pose only": s2, "no pixels": s3})
          for episode, joints, force, s1, s2, s3 in data]
result = audit(tracks, "sees pixels", pose_only="pose only", no_pixels="no pixels")
\end{verbatim}
}

and the script prints

{\small\begin{verbatim}
118,533 matched pairs in 40 episodes
  sees pixels  accuracy 0.879 [0.871, 0.887]
  pose only    accuracy 0.545 [0.530, 0.559]
  no pixels    accuracy 0.545 [0.533, 0.557]
  excess_over_pose  +0.334 [+0.317, +0.351]
  pixel_gain        +0.334 [+0.318, +0.351]
\end{verbatim}
}

The data are artificial. The example shows how the output looks and that the audit recovers a known signal.

\paragraph{A report card.} Table~\ref{tab:card} collects what we suggest to report for a vision-to-touch model, filled in for the two models of this report. It fits next to the usual overlap scores.

\begin{table}[!htb]
\caption{\textbf{Report card.} Values with 95\% CI. $^*$Conservative interval. The captured look-up is the pose-only reader of Section~\ref{sec:mocapmethod}.}
\label{tab:card}
\centering {\small\setlength{\tabcolsep}{6pt}\begin{adjustbox}{max width=\linewidth}\begin{tabular}{@{}lll@{}}\toprule
Item & HOPE & TouchAnything\\\midrule
Metric floor, constant map (V-IoU) & 0.277 & 0.277\\
Overlap score (V-IoU) & 0.343 & 0.423\\
\midrule
Matched accuracy & \R{matched:H1_hope} \CI{matched:H1_hope} & \R{matched:TA_full} \CI{matched:TA_full}\\
Pose-only accuracy on the same pairs & \R{matched:GA_artic} \CI{matched:GA_artic} & \R{matched:GA_artic} \CI{matched:GA_artic}\\
Excess over estimated pose & \R{exc:matched:H1_hope-GA_artic} \CI{exc:matched:H1_hope-GA_artic}$^*$ & \R{diff:matched:TA_full-GA_artic} \CI{diff:matched:TA_full-GA_artic}\\
Pixel gain & \R{diff:matched:H1_hope-H1_hope_nopix} \CI{diff:matched:H1_hope-H1_hope_nopix} & \R{diff:matched:TA_full-TA_nopix} \CI{diff:matched:TA_full-TA_nopix}\\
\midrule
Pixel gain, matched by captured pose & $+$0.070 [$+$0.040, $+$0.100] & $+$0.118 [$+$0.084, $+$0.151]\\
Gain over the captured look-up, same pairs & $+$0.050 [$-$0.001, $+$0.105] & $+$0.066 [$+$0.017, $+$0.116]\\
Pixel gain, strict captured match & $+$0.071 [$-$0.014, $+$0.161] & $+$0.142 [$+$0.077, $+$0.211]\\
\midrule
Direction accuracy & 0.632 [0.611, 0.653] & 0.705 [0.683, 0.726]\\
Pixel gain in direction & $+$0.057 [$+$0.035, $+$0.079] & $+$0.151 [$+$0.127, $+$0.175]\\
\midrule
Episodes, matched and captured & 128, 73 & 128, 73\\
Time window & 10 frames, 3.3\,s & 8 frames, 0.5\,s\\
Weights & fine-tuned from the release & trained by us\\
\bottomrule\end{tabular}\end{adjustbox}}
\end{table}

\paragraph{Training runs behind this report.} Table~\ref{tab:jobs} counts them. All tests with masks, time, motion capture, time gaps and load reuse these weights or their stored predictions.

\begin{table}[!htb]
\caption{\textbf{Training runs.} Each model is trained with three seeds.}
\label{tab:jobs}
\centering {\small\setlength{\tabcolsep}{6pt}\begin{adjustbox}{max width=\linewidth}\begin{tabular}{@{}lr@{}}\toprule
Study & Runs\\\midrule
Main audit: ten models & 30\\
Weights for the mask tests: frame-wise model and HOPE & 6\\
Second training of HOPE and its four ablations & 15\\
Training-set size, capped epochs: four models, three sizes & 36\\
Training-set size, equal steps: four models, two sizes & 24\\
EgoTactile: three models & 9\\
TouchAnything with and without pixels & 6\\
\midrule
Total & 126\\
\bottomrule\end{tabular}\end{adjustbox}}
\end{table}

\subsection*{Questions that readers may ask}
\paragraph{Why rank pairs instead of regressing out pose?} A regression needs a model of how pose maps to force, and any error in it would count as evidence for vision. Pairs need only a distance between poses. They also need no common output scale, which matters because the models were trained with different losses.

\paragraph{Why not require identical poses?} No two frames have the same pose. A smaller threshold removes more of the remaining pose signal, but it also removes episodes: \R{matched:GA_artic:n} are left at $\epsilon=0.15$ and \R{dose:GA_artic:0:n} at 0.10. We therefore keep a moderate threshold and measure what pose still explains.

\paragraph{Could a model use the time of the frame instead of touch?} Partly. Telling the pose-only baseline where in the episode a frame lies adds \absR{sens:matched:all:GA_time-GA_artic}, well below the gains of the audited models.

\paragraph{Could the glove reveal the force?} Yes, and the audit would count it. If the glove or its cables deform under load, a model can use this, and it would be a real visual cue for force in this dataset. Whether it transfers to bare hands is a separate question, which these data cannot answer.

\paragraph{Does a large excess over pose make a model useful?} Not by itself. A model can rank two frames correctly and still be wrong about the amount and the place of the pressure. The audit is meant to stand next to error and overlap metrics and not to replace them.

\paragraph{Can the audit be used without motion capture?} Yes, but then the result is an excess over the \emph{estimated} pose, and it should be called that. In our data an independent pose changed the reading of the result more than any other check.

\paragraph{Does it apply to other signals?} The recipe needs a nuisance variable that can be measured and matched, a target that still varies when it is matched, and a baseline that sees only the nuisance variable. We have tested it for hand pressure only.

\end{document}